\pdfoutput=1
\documentclass{article}
\usepackage{iclr2027_conference,times}

\usepackage[T1]{fontenc}
\usepackage{fontawesome5}
\usepackage{amsmath,amssymb,amsthm,mathtools}
\usepackage{dsfont}
\usepackage{booktabs,enumitem,multirow,graphicx,longtable,rotating}
\usepackage{xcolor}
\usepackage{tikz}
\usetikzlibrary{arrows.meta,positioning,calc,fit,backgrounds,shapes.geometric,shapes.misc,matrix,patterns}
\usepackage{pgfplots}
\pgfplotsset{compat=1.18}
\usepgfplotslibrary{groupplots,colormaps,fillbetween}
\usepackage{algorithm}
\usepackage{algpseudocode}
\usepackage{etoc}
\usepackage{hyperref}
\usepackage{url}
\hypersetup{colorlinks=true,linkcolor=linkc,citecolor=linkc,urlcolor=linkc}
\usepackage[font=small,skip=4pt]{caption}

\allowdisplaybreaks

\definecolor{ink}   {HTML}{2B2B2B}
\definecolor{elec}  {HTML}{7570B3}
\definecolor{pairc} {HTML}{E7298A}
\definecolor{okc}   {HTML}{1B9E77}
\definecolor{nogo}  {HTML}{D95F02}
\definecolor{muted} {HTML}{666666}
\definecolor{wash}  {HTML}{F1F0F6}
\definecolor{linkc} {HTML}{7570B3}
\definecolor{modelcolor0}{RGB}{178,24,43}
\definecolor{modelcolor1}{RGB}{27,158,119}
\definecolor{modelcolor2}{RGB}{217,95,2}
\definecolor{modelcolor3}{RGB}{117,112,179}
\definecolor{modelcolor4}{RGB}{231,41,138}
\definecolor{modelcolor5}{RGB}{102,166,30}
\definecolor{modelcolor6}{RGB}{230,171,2}
\definecolor{modelcolor7}{RGB}{116,183,239}
\definecolor{modelcolor8}{RGB}{166,118,29}
\definecolor{modelcolor9}{RGB}{102,102,102}
\newcommand{\xref}[2]{\hyperref[#2]{\textcolor{okc}{#1\ref*{#2}}}}

\newcommand{\tightmu}{\thinmuskip=2mu\relax
  \medmuskip=2.5mu plus 1mu minus 2mu\relax
  \thickmuskip=3mu plus 1mu minus 1mu\relax}

\theoremstyle{plain}
\newtheorem{theorem}{Theorem}
\newtheorem{proposition}[theorem]{Proposition}
\theoremstyle{definition}
\newtheorem{remark}[theorem]{Remark}

\newcommand{\Nfun}{\mathcal{E}}
\newcommand{\Sector}{\mathcal{M}}
\newcommand{\Sheet}{\mathcal{S}}
\newcommand{\Tab}{\mathcal{T}}
\newcommand{\Allow}{\mathcal{A}}
\newcommand{\Cls}{\mathcal{Y}}
\newcommand{\nH}{n^{\mathrm{H}}}
\newcommand{\Bhat}{\widehat{B}}
\newcommand{\ind}{\mathds{1}}
\newcommand{\Stop}{\varnothing}
\newcommand{\Xd}{\mathcal{X}}
\newcommand{\bmax}{\bar b}
\newcommand{\dmod}{d_{\mathrm{model}}}
\newcommand{\tablefont}{\fontsize{7.25pt}{8.6pt}\selectfont\setlength{\tabcolsep}{2.3pt}}
\colorlet{blue}{black}
\newcommand{\rev}[1]{\textcolor{blue}{#1}}
\newcommand{\first}[1]{{\color{okc}\textbf{#1}}}
\newcommand{\second}[1]{{\color{elec}\textbf{#1}}}
\newcommand{\third}[1]{{\color{nogo}\textbf{#1}}}
\newcommand{\nMovesMean}{2.26}
\newcommand{\topOneCeiling}{0.8840}
\newcommand{\pctBranch}{20.2}
\newcommand{\nTabRows}{9580}
\newcommand{\nTabCells}{12675}
\newcommand{\rolloutS}{12}
\newcommand{\validBefore}{0.9754}
\newcommand{\validAfter}{0.9761}
\newcommand{\nBeamCand}{400{,}000}
\newcommand{\nBeamRej}{32}
\DeclareMathOperator*{\argmax}{arg\,max}
\DeclareMathOperator{\supp}{supp}
\DeclareMathOperator{\Var}{Var}
\DeclareMathOperator{\KL}{KL}
\newcommand{\rsn}[1]{&& \parbox[t]{3.5cm}{\raggedright\scriptsize #1}}

\tikzset{
  atom/.style={circle,draw=ink!70,thick,fill=ink!5,minimum size=6.4mm,inner sep=0pt,font=\scriptsize},
  Catom/.style={atom,fill=ink!8},
  Oatom/.style={atom,fill=nogo!13},
  Natom/.style={atom,fill=pairc!15},
  Xatom/.style={atom,fill=okc!16},
  Hatom/.style={atom,minimum size=5.2mm,fill=white,font=\tiny},
  el/.style={circle,fill=elec,inner sep=1.4pt},
  bnd/.style={line width=0.9pt,ink!75},
  pairarrow/.style={-{Stealth[length=4.4pt]},line width=1.1pt,nogo},
  hook/.style={-{Stealth[length=4.2pt,left]},line width=0.9pt,pairc},
  bemat/.style={matrix of nodes, ampersand replacement=\&,
    nodes={draw=muted!55,minimum size=4.5mm,inner sep=0pt,anchor=center,font=\tiny},
    column sep=-\pgflinewidth, row sep=-\pgflinewidth},
  bemate/.style={bemat, nodes in empty cells},
  hdr/.style={font=\tiny\bfseries,text=ink,inner sep=1pt},
  tag/.style={font=\tiny,inner sep=1pt},
  pcap/.style={font=\scriptsize\bfseries,text=ink,inner sep=1pt},
  mv/.style={-{Stealth[length=4.5pt]},ink!65,line width=0.9pt},
}
\newcommand{\lp}[3]{\foreach \ang in {#2} {\node[el] at ($(#1)+({\ang+9}:#3)$) {};
  \node[el] at ($(#1)+({\ang-9}:#3)$) {};}}
\newcommand{\shadediag}[2]{%
  \begin{scope}[on background layer]
    \foreach \i in {2,...,#2} {\fill[elec!24] (#1-\i-\i.north west) rectangle (#1-\i-\i.south east);}
  \end{scope}}
\newcommand{\cellbox}[4]{\draw[#4,line width=1pt] (#1-#2-#3.north west) rectangle (#1-#2-#3.south east);}
\makeatletter
\DeclareMathVersion{standalone}
\SetSymbolFont{operators}{standalone}{OT1}{lmr}{m}{n}
\SetSymbolFont{letters}{standalone}{OML}{lmm}{m}{it}
\SetSymbolFont{symbols}{standalone}{OMS}{lmsy}{m}{n}
\SetSymbolFont{largesymbols}{standalone}{OMX}{lmex}{m}{n}
\newcommand{\plotfigure}[2]{\resizebox{\textwidth}{!}{\setlength{\fboxsep}{#1}\setlength{\fboxrule}{0pt}\fbox{%
  \renewcommand{\rmdefault}{lmr}\renewcommand{\sfdefault}{lmss}\renewcommand{\ttdefault}{lmtt}%
  \def\normalsize{\@setfontsize\normalsize\@xpt\@xiipt}\def\small{\@setfontsize\small\@ixpt{11}}%
  \def\footnotesize{\@setfontsize\footnotesize\@viiipt{9.5}}\def\scriptsize{\@setfontsize\scriptsize\@viipt\@viiipt}%
  \def\tiny{\@setfontsize\tiny\@vpt\@vipt}\def\large{\@setfontsize\large\@xiipt{14}}%
  \mathversion{standalone}\normalfont\normalsize\input{figs/#2.tex}}}}
\makeatother

\title{Arrow Flow Matching for Reaction\\Mechanisms}

\author{Milan Pape\v{z}$^{1,*}$, V\'{i}t\v{e}zslav \v{S}imek$^{1}$, Filip Uhl\'{i}k$^{2}$,
V\'{a}clav \v{S}m\'{i}dl$^{1}$, Tom\'{a}\v{s} Pevn\'{y}$^{1}$ \\
{\normalfont\small $^{1}$Artificial Intelligence Center, Czech Technical University} \\
{\normalfont\small $^{2}$Faculty of Science, Charles University} \\
{\normalfont\small $^{*}$Corresponding author, \texttt{papezmil@fel.cvut.cz}} \\[3pt]
{\normalfont\small \textcolor{black}{\faGithub}\, Code:
\url{https://github.com/mlnpapez/ArrowFlowMatching}} \\
{\normalfont\small \raisebox{-0.25ex}{\includegraphics[height=1em]{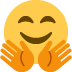}}\, Models:
\url{https://huggingface.co/collections/mlnpapez/arrowflowmatching-v1}}}

\iclrfinalcopy
\begin{document}
\maketitle
\etocsettocdepth.toc{none}

% The title box carries a third line now, so the glue the style leaves above the
% abstract is taken back by the same amount and the body keeps its first page.
\vspace{-0.26in}

\begin{abstract}
Chemists explain a reaction by drawing arrows. Each arrow moves one pair of valence electrons, and
an elementary step made of such arrows creates no atom and no electron. We propose a generative
model of these arrows. Its state is an integer bond--electron matrix, and its dynamics is a Markov
chain trained by discrete flow matching. The central design choice is the \emph{elementary event},
the change that one update of the chain applies to the state. The common choice is an edit of one
entry of the matrix. We prove that a model which draws every entry independently conserves the
electron count exactly only if it is deterministic in every entry. Arrow
Flow Matching instead takes as its elementary event one \emph{move} from a four-element alphabet,
the matrix form of an arrow that chemists draw. Every move leaves the electron count unchanged, and
the chain may stop only where a table of valid per-atom states allows it. Conservation therefore
reduces to an algebraic identity and validity to a lookup on one softmax class, and both hold with
probability one. As every update is an arrow, the trajectory of the model reads as a mechanism that
a chemist can inspect. These guarantees cost almost no accuracy. \rev{Arrow Flow Matching and our entrywise model are
more accurate than every earlier model we retrain. Arrow Flow Matching is as accurate as the
entrywise model, which needs a filter, resampling and several times the network evaluations to be as
valid. Every candidate of
Arrow Flow Matching conserves, so its pathway search never expands a broken intermediate and solves
the most pathways within a small budget of expansions.}
\end{abstract}

\section{Introduction}
\label{sec:intro}

Chemistry explains a reaction by arrows drawn on the reactants. Each arrow moves one pair of valence
electrons, and an ordered collection of them turns reactants into products. We refer to this ordered
sequence of elementary steps as the \emph{mechanism}, and to one recorded such sequence as a
\emph{pathway}. Models that predict reaction outcomes are already in use. They plan syntheses for
robotic platforms~\citep{segler2018,coley2019robot,mikulak2020}, and they rank the reactions worth
trying~\citep{ahneman2018,dai2019,xu2025}. A model of the mechanism gives more, the route the
electrons take rather than the outcome alone~\citep{ren2026,das2026}. An elementary step creates no
atom, and it moves only valence electrons, between lone pairs and bonds. A model of a step must
therefore conserve atoms and electrons exactly and return a chemically valid molecule. For machine
learning, this is a discrete problem on a fixed atom set, with one global constraint, a sum over the
state, and one local constraint per atom.

\textbf{Three approaches to reaction prediction.} The dominant approach translates a reactant string~\citep{weininger1988} into a product
string~\citep{nam2016,schwaller2018,schwaller2019,tu2022}. These models are accurate and remain
strong baselines. However, a string holds no inventory of atoms or electrons, and
nothing stops an incorrect decoding from creating or losing either. A second family edits
the molecular graph at a predicted reaction
centre~\citep{jin2017,coley2019,sacha2021,somnath2021,chen2021}, which preserves the atoms but not
the electron count. A third family predicts the arrows themselves. They rank or generate the
arrows of polar, pericyclic and radical steps~\citep{kayala2012,miller2025}. ELECTRO~\citep{bradshaw2019}
generates a reaction as a path of electron movements, and Reactron~\citep{chen2025} emits the
arrow-pushing diagram of each step. Recent language models write electron flow into an annotated
string~\citep{neukomm2025}. The FlowER of \citet{joung2025}, here called \emph{Continuous FlowER},
transports the reactant bond--electron
matrix~\citep{dugundji1973} into the product matrix by continuous flow matching~\citep{lipman2023}.
MAELLE~\citep{nguyen2026} learns the rearrangement of electrons by discrete flow matching, but on
electron-pair counts over a heavy-atom graph, not on the bond--electron matrix.

\textbf{Three design axes.} A model of an elementary step should return chemically valid molecules,
conserve electrons, and be interpretable. Interpretability means that the internal states of the
model follow the arrows by which a chemist reasons about the step, so that a chemist can check a
prediction arrow by arrow. Every candidate of
ELECTRO is chemically valid, as it only moves electrons over a structure that already exists.
However, its arrows form a single chain that alternates breaking a bond with forming one. This rules
out radical steps and steps in which several bonds change at once. Continuous FlowER conserves the total number of electrons
along its trajectory, but its final matrix is not integer and has to be rounded. The rounding
preserves the total but can break the symmetry of the matrix, create negative entries or overfill
an atom, so part of what it returns is not a valid molecule. MAELLE recovers electron flows that
agree with known mechanisms, but it guarantees neither conservation nor validity. No existing model
satisfies all three requirements.

\textbf{Contributions.} We build two generative models of one elementary step on the same network.
They differ only in the elementary event, and the second one satisfies all three requirements.
\begin{itemize}[nosep,leftmargin=*,before=\vspace{-3pt},after=\vspace{-3pt}]
\item We propose Discrete FlowER (\xref{\S}{sec:dfm}, \xref{Appendix~}{app:dfm}), which applies
  discrete flow matching directly to integer bond--electron matrices. Every state it visits is an
  integer matrix, so it removes the rounding of Continuous FlowER, and it reaches the highest top-1
  step accuracy in our comparison.
\item We show that removing the rounding is not enough. Discrete FlowER edits
  one entry at a time, and its head draws the entries independently. We prove that such a head
  places all its mass on electron-conserving matrices only if it is deterministic in every entry
  (\xref{\S}{sec:limitation}, \xref{Theorem~}{thm:product}).
\item We propose Arrow Flow Matching (\xref{\S}{sec:cons}), whose elementary event is one of four
  moves, the matrix forms of a chemist's arrows. Each move conserves electrons by construction
  (\xref{Proposition~}{prop:conserve}), and the chain may stop only in a state that a per-atom table
  accepts, so every candidate is chemically valid (\xref{Proposition~}{prop:valid}). Every update
  is an arrow, so the trajectory reads as a mechanism.
\item Across five widths and eight baselines (\xref{\S}{sec:exp}), Arrow Flow Matching is the only
  model whose candidates are always chemically valid and always keep the reactant's electron, atom
  and proton counts. \rev{It and Discrete FlowER beat every earlier model at every width
  and are level}, near the ceiling
  that branching imposes on any deterministic model. \rev{Discrete FlowER needs a filter, resampling and
  several times the evaluations to be as valid, and has no arrows with an exact probability.}
\end{itemize}

\xref{Appendix~}{app:related} discusses the related work in detail.

\section{The object and the constraint}
\label{sec:objects}

\textbf{Chemical background.} A molecule is a labelled graph that records a count on every vertex
and every edge. The vertices are atoms, each labelled by its element. The count of an edge is its
\emph{bond order} $\in\{1,2,3\}$, the number of electron \emph{pairs} the two atoms share. The count
of a vertex is its number of \emph{lone-pair electrons}, which belong to that atom
alone~\citep{lewis1916}. Electrons usually move in pairs\footnote{An orbital holds at most two electrons (the Pauli exclusion principle), and stable
molecules usually fill it.}, and
chemists draw a step as curly arrows, each taking one pair from where it is to where it goes. A
single electron is moved by a \emph{fish-hook}, a curly arrow with one barb. An arrow has one tail
and one tip, because the pair leaves one place and arrives at another at once. Finally, each atom
has a limited capacity. Carbon, nitrogen and oxygen take at most four pairs in total, lone and
shared together, and hydrogen at most one. This capacity constraint on a vertex is the \emph{octet
rule}. Each of these three facts becomes one piece of the construction. The counts become the
entries of the bond--electron matrix below, the arrows become the move alphabet of
\xref{\S}{sec:cons}, and the octet rule becomes the condition under which the chain may stop.

\textbf{The bond--electron matrix.} Fix the $N$ mapped atoms of one step and let
$a=(a_1,\dots,a_N)$ record their elements. The atom map is a bijection between the reactant and
product sides, and $a$ is therefore the same vector on both and never changes. A set of molecules on
these atoms is encoded by a symmetric $N\times N$ matrix $B$, the \emph{bond--electron matrix} of
\citet{dugundji1973}. Off the diagonal, $B_{ij}$ is the bond order of the pair $\{i,j\}$. On it,
$B_{ii}$ is the number of lone-pair \emph{electrons} on atom $i$. The units therefore differ on and
off the diagonal, electrons on it and pairs off it. That is the convention of the bond--electron
matrix and the source of every factor of two below. An off-diagonal \emph{entry} is printed twice,
at $(i,j)$ and at $(j,i)$, but it is one entry. Sums and products over the entries of a symmetric
matrix $x$ therefore run over $i\le j$, and $x_{ij}$ is the entry at $(i,j)$. Write $B^r,B^p$ for
the reactant and product matrices and set $\Delta:=B^p-B^r$.

\textbf{Per-atom counts and the electron count.} The \emph{bonding-pair count} $\beta_i$ is the
number of pairs that atom $i$ shares with its neighbours. The \emph{total pair count} $c_i$ is the
number of pairs at atom $i$, lone and shared together, and the octet rule caps it at four,
\begin{equation}
\beta_i(x)=\sum_{j\ne i}x_{ij},\qquad c_i(x)=\tfrac12x_{ii}+\beta_i(x),\qquad c_i(x)\le 4 .
\label{eq:peratom}
\end{equation}
The duet rule of hydrogen caps it at one. Every hydrogen is an explicit, mapped atom with its own
row, so $\beta_i$ is a plain row sum (\xref{Remark~}{rem:nh}). The \emph{electron count} $\Nfun$ is the
global counterpart of $\beta_i$, a linear functional of the whole matrix given by the sum of its
entries,
\begin{equation}
\Nfun(x):=\sum_{i,j}x_{ij}=\sum_i x_{ii}+2\sum_{i<j}x_{ij},\qquad
\Nfun(\Delta)=0 .
\label{eq:Ndef}
\end{equation}
The condition $\Nfun(\Delta)=0$, that is $\Nfun(B^p)=\Nfun(B^r)$, is the physical law the model
must respect.

\textbf{The state space.} Every entry of $B$ is a small non-negative integer
(\xref{Figure~}{fig:threeviews}), so the matrices a model may visit form the \emph{state space}
\begin{equation}
\Xd=\big\{x\ \text{symmetric}:x_{ij}\in\mathcal{V}_{ij}\big\},\qquad
\mathcal{V}_{ii}=\{0,\dots,14\},\quad \mathcal{V}_{ij}=\{0,\dots,3\}\ \ (i<j),
\label{eq:box}
\end{equation}
whose ranges are fixed by the representation and cover the data. Both models run on $\Xd$.

\textbf{Problem definition.} Given $B^r$, we require a conditional distribution $p_\theta(\cdot\mid
B^r)$ that can be both \emph{sampled} and \emph{scored}, as a search over whole pathways needs a
ranked list of candidates at every step. A candidate $\Bhat$ is useful only if it is a valid
molecule, which amounts to four conditions. It must carry the reactant's multiset of heavy atoms
(R1), its count of hydrogens (R2) and its electron count (R3). It must also be \emph{chemically
valid} (R4), meaning that every atom obeys the \emph{valence rules} of its element, the octet rule
\eqref{eq:peratom} and its counterparts for the other elements. For a matrix model R1 and R2 are
automatic, the atom map fixing the vertex set, and R3 is a condition on the matrix alone
(\xref{Appendix~}{app:task}). A perfect score on all four checks (R1--R4) is therefore the target
\begin{equation}
\tightmu
\Pr\big[\Nfun(\Bhat)=\Nfun(B^r)\big]=\Pr\big[\Bhat\mskip5mu\text{is chemically valid}\big]=1 .
\label{eq:target}
\end{equation}
Training steps $(B^r,B^p)$ have the empirical law $\pi$, and the element vector $a$ is left implicit.

\textbf{The conservation sheet and the physical sector.} The first condition of \eqref{eq:target} is
one linear equation on the matrix. The second is not, as valency is a rule per element, but it is
local. Whether atom $i$ obeys the valence rules depends only on its \emph{local state}
$(a_i,x_{ii},\beta_i(x))$, which consists of its element, its lone-pair electron count and its
bonding-pair count. Let $\Tab$ be the table of local states that obey the valence rules. Each
component of a local state ranges over a finite set, so $\Tab$ is finite (\xref{\S}{sec:cons}
constructs it). With $n:=\Nfun(B^r)$, the conserving matrices form the set $\Sheet_n$, and the
valid molecules among them form its subset $\Sector$,
\begin{equation}
\Sheet_n=\big\{x\in\Xd:\Nfun(x)=n\big\},\qquad
\Sector=\big\{x\in\Sheet_n:\big(a_i,x_{ii},\beta_i(x)\big)\in\Tab\ \text{for every}\ i\big\}.
\label{eq:sector}
\end{equation}
We call $\Sheet_n$ the \emph{conservation sheet} and $\Sector$ the \emph{physical sector}. The sheet
is the first condition of \eqref{eq:target}, and the sector adds the $N$ local conditions of the
second. Both endpoints of every training pair lie in $\Sector$. The construction of
\xref{\S}{sec:cons} rests on this decomposition into one global and $N$ local conditions.

\xref{Appendix~}{app:notation} collects the notation, and \xref{Appendix~}{app:background} expands this
section (\xref{Figure~}{fig:threeviews}).

\section{Discrete flow matching over the matrix}
\label{sec:dfm}

Molecules are discrete, and every entry of a bond--electron matrix is an integer. A continuous flow
leaves this domain and must round its endpoint, so the first model stays in $\Xd$. It applies
discrete flow matching~\citep{campbell2024,gat2024} to $\Xd$ without modification. We call it
\textbf{Discrete FlowER} and derive it in full in \xref{Appendix~}{app:dfm}. The process starts at the
reactant $B^r$ rather than at a random prior, so its path is a Markov bridge pinned at two data
points, $B^r$ at $t=0$ and $B^p$ at $t=1$. Each entry independently holds its reactant value with
probability $1-t$ and its product value otherwise. The schedule is linear in $t$, the only one used
here,
\begin{equation}
p_t\big(x\mid B^r,B^p\big)=\prod_{i\le j}\Big[(1-t)\,\ind[x_{ij}=B^r_{ij}]+t\,\ind[x_{ij}=B^p_{ij}]\Big].
\label{eq:bridge}
\end{equation}
The rate that generates the average of \eqref{eq:bridge} over the data depends only on the
posterior distribution of the product value of each entry (\xref{Appendix~}{app:dfmgen}), so the
model predicts the product value of every entry. A
\emph{backbone network} maps the reactant, the current state and the time to one vector per atom,
and an output layer turns these vectors into logits. We call the composition the \emph{network}
$\ell_\theta(x,t)$. It returns one logit vector $\ell_{ij}$ per entry, over the values
$\mathcal{V}_{ij}$ of that entry. For logits $\ell$ over a finite class set $\mathcal{Y}$, we write
$\mathrm{softmax}_{\mathcal{Y}}(\ell)$ for the distribution on $\mathcal{Y}$ that gives each class $y$
a mass proportional to $\exp\ell_y$. The \emph{head} is the distribution that these logits define
over the next state. Here it draws each entry from its own softmax, and training is a plain
cross-entropy at states drawn from the bridge,
\begin{gather}
p_\theta\big(x'\mid x,t\big)=\prod_{i\le j}p^{ij}_\theta\big(x'_{ij}\mid x,t\big),\qquad
p^{ij}_\theta\big(\cdot\mid x,t\big)=\mathrm{softmax}_{\mathcal{V}_{ij}}\big(\ell_{ij}\big),\qquad
\ell=\ell_\theta(x,t),
\label{eq:head0}\\
\mathcal{L}(\theta)=\mathbb{E}_{(B^r,B^p)\sim\pi}\ \mathbb{E}_{t\sim\mathcal{U}[0,1]}\ \mathbb{E}_{x_t\sim p_t(\cdot\mid B^r,B^p)}
\Big[-\sum_{i\le j}\log p^{ij}_\theta\big(B^p_{ij}\mid x_t,t\big)\Big] ,
\label{eq:loss0}
\end{gather}
whose minimiser recovers the exact marginal generator. We call the smallest change of the state to
which a head assigns a probability the \emph{elementary event} of the model. The elementary event
of Discrete FlowER is an \emph{edit}, the change of one entry to a new value. Sampling is an Euler
scheme over $S$ updates. Each update resamples every entry from its endpoint distribution with a
probability rising from $1/S$ to $1$, and leaves it untouched otherwise, so one update applies
several independent edits. The candidate $\Bhat$ is the per-entry arg-max of the head at the last
state. Its \emph{score} $s(\Bhat)$ is the head's log-probability of that candidate, and it covers
the last update only. Every intermediate state is an integer matrix, so decoding is the identity map
and nothing is rounded, projected or repaired (\xref{Figure~}{fig:paths} in
\xref{Appendix~}{app:dfmsampling}). The head, however, never couples two entries.

\section{The limitation of the entrywise head}
\label{sec:limitation}

Discrete FlowER stays in $\Xd$ and yet cannot meet \eqref{eq:target}, because it factorises over
entries in its training path \eqref{eq:bridge} and in its head \eqref{eq:head0}. On the path, the
electron count is correct only in expectation (\xref{Appendix~}{app:pathvar}). Here we show the
consequence for the head.

\textbf{The head.} Every conserving matrix lies on the conservation sheet $\Sheet_n$ of
\eqref{eq:sector}, including $B^r$ and $B^p$. The state space $\Xd$ is a \emph{box}, a product of one
set of values per entry. The sheet is a slice of it, cut out by one linear equation, and is not a
box itself. The support of a product measure, by contrast, is always a box, the product of the
supports of its factors.

\begin{theorem}[A product measure cannot live on the conservation sheet]
\label{thm:product}
Let $\mu=\bigotimes_{i\le j}\mu_{ij}$ be a product measure on $\Xd$ with
$\supp\mu\subseteq\Sheet_n$ for some fixed $n$. Then every $\mu_{ij}$ is a point mass.
\end{theorem}
\noindent The proof is given in \xref{Appendix~}{app:proofthm}, and \xref{Figure~}{fig:sheet}(a,b) draws the
two shapes it compares. The entrywise head \eqref{eq:head0} is a product measure at every state, and
so is any update built from it. As soon as it is uncertain about the product value of even one
entry, part of its mass therefore falls on matrices with the wrong electron count. The cause
is the product form of \eqref{eq:head0}, not the values of $\theta$, so neither more data
nor more training removes it. The same argument applies to validity, as the physical sector lies
inside the sheet. The candidate $\Bhat$ of \xref{\S}{sec:dfm} is an arg-max and thus deterministic,
so the theorem does not apply to it. It conserves electrons only when its errors on individual
entries cancel, which \eqref{eq:head0} does not encourage. \xref{Figure~}{fig:dichotomy}
(\xref{Appendix~}{app:dichot}) draws a deterministic head that conserves and a spread one that does not.

\textbf{Changing the elementary event.} \xref{Theorem~}{thm:product} identifies the component to
change. The loss is a proper scoring rule, and the backbone network already conditions on the whole
matrix, so neither is the cause. The remaining component is the elementary event. If every
elementary event adds an increment $A$ with $\Nfun(A)=0$, it keeps the state on the sheet, and the
head can spread its mass over any subset of the sheet (\xref{Figure~}{fig:sheet}c).
\xref{Section~}{sec:cons} constructs such an elementary event. An autoregressive head that draws the
entries one after another, each conditioned on those already drawn, is not a product measure and
also avoids the theorem. It would need one pass of the network per entry, $N(N+1)/2$ passes for a
single update, and would still have to force its last entries onto the sheet. A move of
\xref{\S}{sec:cons} costs one pass and is an arrow a chemist draws. \xref{Appendix~}{app:repair}
explains why imposing the constraint only at decoding, by projecting or filtering the output, does
not solve the problem.

\begin{figure}[t]
\centering
\begin{tikzpicture}[font=\small,scale=0.90,every node/.append style={transform shape},
  lat/.style={circle,fill=muted!45,inner sep=0.7pt},
  onsheet/.style={circle,fill=okc,inner sep=1.4pt},
  offsheet/.style={circle,fill=nogo,inner sep=1.3pt},
  cube3d/.style={x={(0.56cm,-0.26cm)},y={(-0.33cm,-0.45cm)},z={(0cm,0.40cm)}},
  wire/.style={muted!35,line width=0.5pt}]
\node[anchor=north west,pcap] at (0,0.12) {(a) the target};
\begin{scope}[shift={(2.05,-1.12)},cube3d]
  \foreach \i in {0,2}\foreach \j in {0,2} \draw[wire] (\i,\j,0)--(\i,\j,2);
  \foreach \i in {0,2}\foreach \k in {0,2} \draw[wire] (\i,0,\k)--(\i,2,\k);
  \foreach \j in {0,2}\foreach \k in {0,2} \draw[wire] (0,\j,\k)--(2,\j,\k);
  \foreach \i in {0,1,2}\foreach \j in {0,1,2}\foreach \k in {0,1,2} \node[lat] at (\i,\j,\k) {};
  \fill[okc,opacity=0.16] (0,0,2) -- (2,0,1) -- (2,2,0) -- (0,2,1) -- cycle;
  \draw[okc,line width=0.8pt] (0,0,2) -- (2,0,1) -- (2,2,0) -- (0,2,1) -- cycle;
  \foreach \i/\j/\k in {2/2/0, 0/2/1, 1/1/1, 2/0/1, 0/0/2} \node[onsheet] at (\i,\j,\k) {};
  \draw[-{Stealth[length=4.2pt]},ink!80,line width=0.9pt] (1.10,1.10,0.95) -- (1.93,1.93,0.04);
  \node[font=\tiny,anchor=east,inner sep=2.4pt] at (1,1,1) {$B^r$};
  \node[font=\tiny,anchor=north,inner sep=2.6pt] at (2,2,0) {$B^p$};
\end{scope}
\node[anchor=north,font=\tiny,text=okc] at (2.05,-2.86)
 {$27$ matrices, $5$ of them conserve};
\node[anchor=north west,pcap] at (4.72,0.12) {(b) one draw of an entrywise head};
\begin{scope}[shift={(6.77,-1.12)},cube3d]
  \foreach \i in {0,2}\foreach \j in {0,2} \draw[wire] (\i,\j,0)--(\i,\j,2);
  \foreach \i in {0,2}\foreach \k in {0,2} \draw[wire] (\i,0,\k)--(\i,2,\k);
  \foreach \j in {0,2}\foreach \k in {0,2} \draw[wire] (0,\j,\k)--(2,\j,\k);
  \foreach \i in {0,1,2}\foreach \j in {0,1,2}\foreach \k in {0,1,2} \node[lat] at (\i,\j,\k) {};
  \fill[okc,opacity=0.11] (0,0,2) -- (2,0,1) -- (2,2,0) -- (0,2,1) -- cycle;
  \draw[okc,line width=0.6pt,opacity=0.55] (0,0,2) -- (2,0,1) -- (2,2,0) -- (0,2,1) -- cycle;
  \draw[nogo,line width=0.9pt] (1,1,0)--(2,1,0)--(2,2,0)--(1,2,0)--cycle;
  \draw[nogo,line width=0.9pt] (1,1,1)--(2,1,1)--(2,2,1)--(1,2,1)--cycle;
  \foreach \i/\j in {1/1,2/1,1/2,2/2} \draw[nogo,line width=0.9pt] (\i,\j,0)--(\i,\j,1);
  \foreach \i/\j/\k in {1/1/0, 2/1/0, 1/2/0, 2/1/1, 1/2/1, 2/2/1} \node[offsheet] at (\i,\j,\k) {};
  \foreach \i/\j/\k in {2/2/0, 1/1/1} \node[onsheet] at (\i,\j,\k) {};
  \node[font=\tiny,okc,anchor=east,inner sep=2.4pt] at (1,1,1) {$B^r$};
  \node[font=\tiny,okc,anchor=north,inner sep=2.6pt] at (2,2,0) {$B^p$};
  \draw[nogo,line width=0.9pt,-{Stealth[length=4pt]}] (1.13,1,1) -- (1.87,1,1);
\end{scope}
\node[anchor=north,font=\tiny,text=nogo] at (6.77,-2.86)
 {$8$ corners, only $2$ conserve};
\node[anchor=north west,pcap] at (9.44,0.12) {(c) one draw of a move head};
\begin{scope}[shift={(11.49,-1.12)},cube3d]
  \foreach \i in {0,2}\foreach \j in {0,2} \draw[wire] (\i,\j,0)--(\i,\j,2);
  \foreach \i in {0,2}\foreach \k in {0,2} \draw[wire] (\i,0,\k)--(\i,2,\k);
  \foreach \j in {0,2}\foreach \k in {0,2} \draw[wire] (0,\j,\k)--(2,\j,\k);
  \foreach \i in {0,1,2}\foreach \j in {0,1,2}\foreach \k in {0,1,2} \node[lat] at (\i,\j,\k) {};
  \fill[okc,opacity=0.16] (0,0,2) -- (2,0,1) -- (2,2,0) -- (0,2,1) -- cycle;
  \draw[okc,line width=0.8pt] (0,0,2) -- (2,0,1) -- (2,2,0) -- (0,2,1) -- cycle;
  \foreach \i/\j/\k in {2/2/0, 0/2/1, 2/0/1, 0/0/2} \node[onsheet] at (\i,\j,\k) {};
  \node[circle,fill=okc,inner sep=1.4pt] at (1,1,1) {};
  \draw[-{Stealth[length=4.2pt]},elec,line width=1.0pt] (1.12,1.12,0.94) -- (1.90,1.90,0.07);
  \draw[-{Stealth[length=4.2pt]},elec,line width=1.0pt] (0.88,0.88,1.06) -- (0.10,0.10,1.93);
  \node[font=\tiny,anchor=east,inner sep=2.4pt] at (1,1,1) {$B^r$};
  \node[font=\tiny,anchor=north,inner sep=2.6pt] at (2,2,0) {$B^p$};
\end{scope}
\node[anchor=north,font=\tiny,text=okc] at (11.49,-2.86)
 {every move conserves};
\end{tikzpicture}
\caption{\xref{Theorem~}{thm:product}, drawn on three entries (\xref{Figure~}{fig:paths}) with the
rest of the matrix frozen. All $27$ lattice points are matrices, and the five carrying the
reactant's electron count form the rhombus {\color{okc}$x_{11}+x_{44}+2x_{14}=n$}, the sheet $\Sheet_n$ in (a). Panels (b) and (c) both run
from $B^r$ to $B^p$, and differ only in what a single draw of the head may change. In (b) every
entry is drawn on its own, so one draw lands on any corner of the orange box, and six of the
eight corners miss the rhombus. In (c) one draw is a whole move and lands back on the rhombus, and
the two blue moves are the \textsc{homolysis} and its inverse the \textsc{colligation}.}
\label{fig:sheet}
\end{figure}
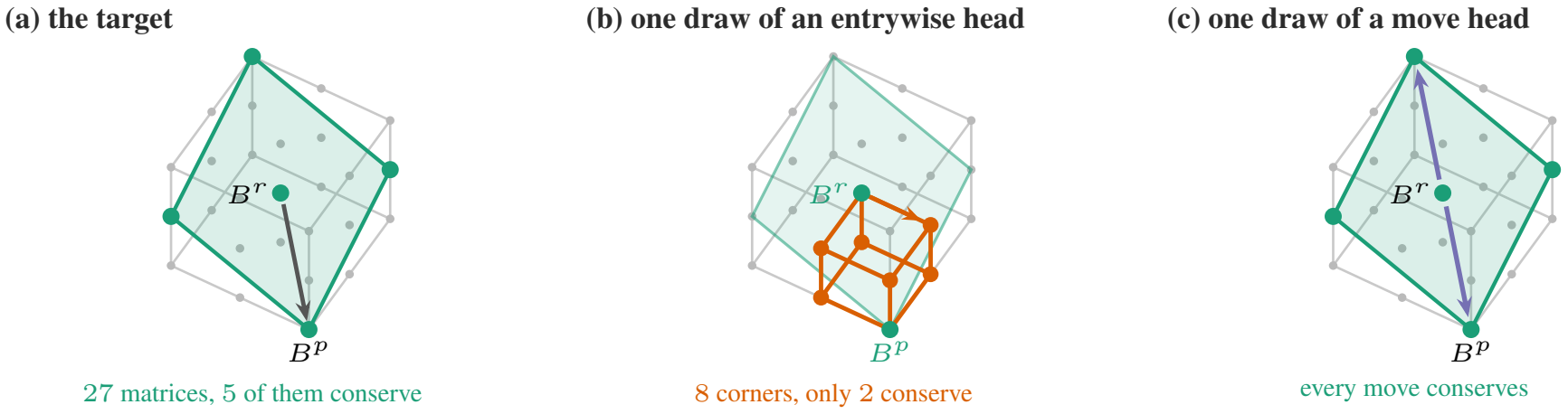

\section{Arrow Flow Matching}
\label{sec:cons}

Arrow Flow Matching replaces the edit of Discrete FlowER by a \emph{move} as its elementary event.
An edit changes one entry and therefore always changes the electron count. A move changes several
entries jointly. A pair move takes one pair from one entry, its tail, and places it at another
entry, its tip, so the electron count stays the same. The move must also be named by few enough
indices that the network can score every move of the alphabet in one fixed tensor of logits, the
same shape at every state. The backbone network and the cross-entropy carry over from
\xref{\S}{sec:dfm}, while the bridge, the conditioning and the sampler are rebuilt on moves.
\xref{Table~}{tab:compare} (\xref{Appendix~}{app:bridgeapp}) compares both models.

\textbf{Four move types.} The alphabet has \emph{four} move types $\tau$, listed in
\xref{Table~}{tab:moves}. A move
$y=(\tau,i,j)$ is named by its type and an ordered pair of distinct atoms, so the network scores
a dense $(4,N,N)$ grid of classes. It changes at most three entries, $x_{ii}$, $x_{jj}$ and
$x_{ij}=x_{ji}$, by the increments $\delta^{ii}_\tau$, $\delta^{jj}_\tau$ and $\delta^{ij}_\tau$, and maps a state $x$
to $x+A_y$, where $A_y$ is zero except for these increments,
\begin{equation}
\begin{bmatrix}(A_y)_{ii}&(A_y)_{ij}\\(A_y)_{ji}&(A_y)_{jj}\end{bmatrix}
=\begin{bmatrix}\delta^{ii}_\tau&\delta^{ij}_\tau\\\delta^{ij}_\tau&\delta^{jj}_\tau\end{bmatrix},
\qquad
\Nfun(A_y)=\delta^{ii}_\tau+\delta^{jj}_\tau+2\,\delta^{ij}_\tau=0 .
\label{eq:rowsum}
\end{equation}
By \eqref{eq:Ndef}, $\Nfun(A_y)$ is the sum in the second identity, and the fifth column of
\xref{Table~}{tab:moves} shows that it vanishes for every type. \xref{Figure~}{fig:moves} draws each row.
\begin{center}\small\setlength{\tabcolsep}{4pt}
\captionof{table}{The four move types.}\label{tab:moves}
\begin{tabular}{@{}llrrrrl@{}}
\toprule
type $\tau$ & what it does & $\delta^{ii}_\tau$ & $\delta^{jj}_\tau$ & $\delta^{ij}_\tau$ & $\Nfun(A_y)$ & requires \\
\midrule
\textsc{lone}$\to$\textsc{bond} & lone pair on $i$ becomes a bond to $j$ & $-2$ & $0$  & $+1$ & $0$ & $x_{ii}\ge2$, $x_{ij}\le2$ \\
\textsc{bond}$\to$\textsc{lone} & bond $i$--$j$ breaks, pair onto $j$     & $0$  & $+2$ & $-1$ & $0$ & $x_{ij}\ge1$ \\
\textsc{homolysis}              & bond $i$--$j$ breaks, one electron each & $+1$ & $+1$ & $-1$ & $0$ & $x_{ij}\ge1$ \\
\textsc{colligation}            & one electron on each of $i,j$ pair up   & $-1$ & $-1$ & $+1$ & $0$ & $x_{ii},x_{jj}\ge1$, $x_{ij}\le2$ \\
\bottomrule
\end{tabular}
\end{center}
The first two rows are pair moves, the arrows from $(i,i)$ to $(i,j)$ and from $(i,j)$ to $(j,j)$.
\xref{Appendix~}{app:arrow} shows that every arrow conserves $\Nfun$ whichever two entries it joins,
as one pair is worth two electrons wherever it sits. The last two rows are single-electron moves,
each drawn as two fish-hooks. They are needed whenever a step changes a diagonal entry by an odd
amount, which the pair moves cannot do. Radical chemistry does this
(\xref{Appendix~}{app:radicals}). The two pair moves depend on the order of $i$ and $j$. The two
single-electron moves do not, so they are offered only for $i<j$, and each move is exactly one
class. \xref{Appendix~}{app:alphabet} establishes two facts. First, the
third arrow type used by chemists is the \emph{bond migration}, from the bond $(i,j)$ to an adjacent
bond at $j$. It is named by an atom \emph{triple} and would make the class set ragged, a different
set of classes at every state. It is also the composition of two halves, a
\textsc{bond}$\to$\textsc{lone} followed by a \textsc{lone}$\to$\textsc{bond} at the shared atom,
and is therefore not needed (\xref{Remark~}{rem:migration}). Second,
the alphabet is closed under inversion, so \emph{no reachable state has an empty admissible set}
(\xref{Remark~}{rem:inverse}).

\newcommand{\mcell}[5]{\fill[#4] (#1,#2) rectangle ++(0.50,0.50);
  \draw[#5] (#1,#2) rectangle ++(0.50,0.50);
  \node[font=\tiny] at (#1+0.25,#2+0.25) {#3};}
% 2x2 block [x_ii x_ij ; x_ij x_jj]: #1 left, #2 bottom, #3 x_ii, #4 x_ij, #5 x_jj.
\newcommand{\twoblock}[5]{%
\mcell{#1}{#2+0.50}{#3}{elec!24}{muted!50} \mcell{#1+0.50}{#2+0.50}{#4}{white}{muted!50}
\mcell{#1}{#2}{#4}{white}{muted!50} \mcell{#1+0.50}{#2}{#5}{elec!24}{muted!50}}

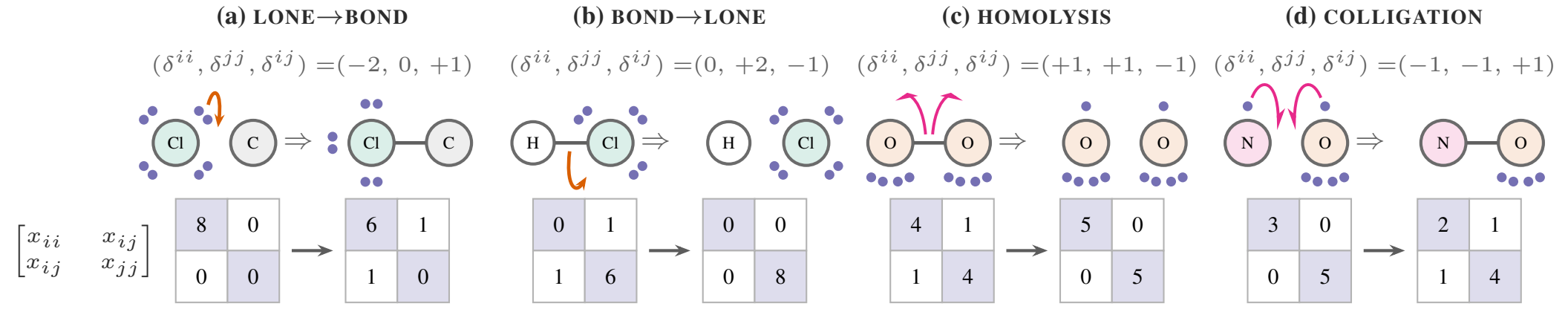
\begin{figure}[t]
\centering
\resizebox{\textwidth}{!}{%
\begin{tikzpicture}[font=\small,scale=0.94,every node/.append style={transform shape},
  mv/.style={-{Stealth[length=4pt]},muted!90!black,line width=0.8pt},
  pa/.style={-{Stealth[length=3.4pt,width=2.6pt]},line width=0.9pt,nogo,rounded corners=0pt},
  hk/.style={-{Stealth[length=4.6pt,width=3.6pt,left]},line width=0.75pt,pairc},
  hkr/.style={hk,-{Stealth[length=4.6pt,width=3.6pt,right]}}]
\foreach \x/\lab/\inc in {%
  0.00/{(a) \textsc{lone}$\to$\textsc{bond}}/{$(-2,\,0,\,+1)$},
  3.45/{(b) \textsc{bond}$\to$\textsc{lone}}/{$(0,\,+2,\,-1)$},
  6.90/{(c) \textsc{homolysis}}/{$(+1,\,+1,\,-1)$},
  10.35/{(d) \textsc{colligation}}/{$(-1,\,-1,\,+1)$}} {
  \node[pcap,anchor=north] at (\x+1.80,0.34) {\lab};
  \node[font=\tiny,anchor=north,text=ink!75] at (\x+1.80,0.00)
    {$(\delta^{ii},\delta^{jj},\delta^{ij})=$\inc};}
% ---- (a) lone -> bond, on chloride and a carbon centre
\begin{scope}[shift={(0.48,-1.02)},scale=0.68,every node/.append style={transform shape}]
  \node[Xatom] (ai) at (0,0) {Cl}; \node[Catom] (aj) at (1.10,0) {C};
  \lp{ai}{45,135,225,315}{0.56}
  \draw[pa] (0.46,0.54) .. controls (0.54,0.84) and (0.66,0.72) .. (0.60,0.22);
  \node[font=\large,muted!90!black] at (1.74,0) {$\Rightarrow$};
  \node[Xatom] (bi) at (2.78,0) {Cl}; \node[Catom] (bj) at (3.88,0) {C};
  \draw[bnd] (bi)--(bj); \lp{bi}{90,180,270}{0.56}
\end{scope}
% ---- (b) bond -> lone, on hydrogen chloride
\begin{scope}[shift={(3.93,-1.02)},scale=0.68,every node/.append style={transform shape}]
  \node[Hatom,minimum size=6.0mm,font=\scriptsize] (ci) at (0,0) {H}; \node[Xatom] (cj) at (1.10,0) {Cl};
  \draw[bnd] (ci)--(cj); \lp{cj}{45,135,315}{0.56}
  \draw[pa] (0.52,-0.12) .. controls (0.46,-0.60) and (0.60,-0.74) .. (0.76,-0.48);
  \node[font=\large,muted!90!black] at (1.74,0) {$\Rightarrow$};
  \node[Hatom,minimum size=6.0mm,font=\scriptsize] (di) at (2.78,0) {H}; \node[Xatom] (dj) at (3.88,0) {Cl};
  \lp{dj}{45,135,225,315}{0.56}
\end{scope}
% ---- (c) homolysis, on a peroxide bond
\begin{scope}[shift={(7.38,-1.02)},scale=0.68,every node/.append style={transform shape}]
  \node[Oatom] (ei) at (0,0) {O}; \node[Oatom] (ej) at (1.10,0) {O};
  \draw[bnd] (ei)--(ej); \lp{ei}{250,290}{0.56} \lp{ej}{250,290}{0.56}
  \draw[hk] (0.50,0.12) .. controls (0.46,0.60) and (0.26,0.70) .. (0.08,0.58);
  \draw[hkr] (0.60,0.12) .. controls (0.64,0.60) and (0.84,0.70) .. (1.02,0.58);
  \node[font=\large,muted!90!black] at (1.74,0) {$\Rightarrow$};
  \node[Oatom] (fi) at (2.78,0) {O}; \node[Oatom] (fj) at (3.88,0) {O};
  \lp{fi}{250,290}{0.56} \lp{fj}{250,290}{0.56}
  \node[el] at (2.78,0.52) {}; \node[el] at (3.88,0.52) {};
\end{scope}
% ---- (d) colligation, on two radicals
\begin{scope}[shift={(10.83,-1.02)},scale=0.68,every node/.append style={transform shape}]
  \node[Natom] (gi) at (0,0) {N}; \node[Oatom] (gj) at (1.10,0) {O}; \lp{gj}{250,290}{0.56}
  \node[el] at (0,0.52) {}; \node[el] at (1.10,0.52) {};
  \draw[hk] (0.06,0.64) .. controls (0.18,0.94) and (0.42,0.90) .. (0.44,0.18);
  \draw[hkr] (1.04,0.64) .. controls (0.92,0.94) and (0.68,0.90) .. (0.66,0.18);
  \node[font=\large,muted!90!black] at (1.74,0) {$\Rightarrow$};
  \node[Natom] (hi) at (2.78,0) {N}; \node[Oatom] (hj) at (3.88,0) {O};
  \draw[bnd] (hi)--(hj); \lp{hj}{250,290}{0.56}
\end{scope}
% ---- the three matrix entries each move touches
\foreach \x/\a/\b/\c/\d/\e/\f in {%
  0.48/8/0/0/6/1/0,
  3.93/0/1/6/0/0/8,
  7.38/4/1/4/5/0/5,
  10.83/3/0/5/2/1/4} {
  \twoblock{\x}{-2.56}{\a}{\b}{\c}
  \draw[mv] (\x+1.12,-2.06) -- (\x+1.52,-2.06);
  \twoblock{\x+1.64}{-2.56}{\d}{\e}{\f}}
\node[font=\tiny,anchor=east,text=ink,align=right] at (0.40,-2.06)
  {$\begin{bmatrix}x_{ii}&x_{ij}\\x_{ij}&x_{jj}\end{bmatrix}$};
\end{tikzpicture}}
\caption{The move alphabet. Above, a chemist's arrows on the smallest fragment
showing each type. Below, the matrix entries each type touches, before and after. An
orange double-barbed arrow moves a pair, a magenta fish-hook moves a single electron, and a dot is
one valence electron. Columns (a) and (b) are pair moves, which take a whole pair from one entry to
another. Columns (c) and (d) are single-electron moves. In the matrices the shaded cells are
the diagonal and count \emph{electrons}. The plain cell is the bond and counts \emph{pairs}, which
the symmetric layout prints twice. So the diagonal changes by $2$ where the off-diagonal
changes by $1$. Every column satisfies \eqref{eq:rowsum}, so $\Nfun$ is unchanged. Columns (a) and
(b) are inverse to one another, and so are (c) and (d).}
\label{fig:moves}
\end{figure}

\textbf{The two guarantees.} The construction discharges the global condition of \eqref{eq:sector} by
the \emph{algebra} of the moves, and the local ones by a \emph{gate} on the stop class.

\begin{proposition}[Conservation]
\label{prop:conserve}
Let $(x_k)_{k\ge0}$ be any chain every update of which is a move of the alphabet. Then
$\Nfun(x_k)=\Nfun(x_0)$ \emph{surely}, not in expectation, and however the moves are chosen.
\end{proposition}
\noindent The proof is an induction on $k$ using the linearity of $\Nfun$ and \eqref{eq:rowsum}
(\xref{Appendix~}{app:proofconserve}). A move is \emph{admissible} at $x$ when the new state $x+A_y$ still
lies in the state space $\Xd$ of \eqref{eq:box} and the bonding-pair counts of its two atoms stay
below the bound $\bmax=12$ of the representation, which is above any capacity the valence rules
impose,
\begin{equation}
\Allow(x)=\big\{y=(\tau,i,j):\ x+A_y\in\Xd,\quad \beta_i(x+A_y)\le\bmax,\quad
\beta_j(x+A_y)\le\bmax\big\}.
\label{eq:allowed}
\end{equation}
A move changes only the entries $(i,i)$, $(j,j)$ and $(i,j)$ and the bonding-pair counts $\beta_i$
and $\beta_j$, so the three clauses reduce to five scalar tests, one on each of these three entries
and one on each of the two counts. \xref{Appendix~}{app:admissible} works them through at one real
reactant, and \xref{Figure~}{fig:mask} draws the whole of $\Allow(x)$ there.

\begin{proposition}[Validity]
\label{prop:valid}
Let a chain start at $B^r$, take moves in $\Allow(x_k)$, and be permitted to terminate only at a
state $x$ with $(a_i,x_{ii},\beta_i(x))\in\Tab$ for every $i$. Then it terminates in $\Sector$.
\end{proposition}
\noindent The proof is in \xref{Appendix~}{app:proofvalid}. \xref{Proposition~}{prop:valid} turns
validity from a check after generation into a \emph{precondition of the stop class}. This
is not repair, as no candidate is filtered, projected or rounded.

\textbf{The gate on the stop class.} The table $\Tab$ is fixed once, before any training, by listing
every local state and keeping those that obey the valence rules of their element
(\xref{Appendices~}{app:probe} and~\xref{}{app:tabread}), so it is not a modelling choice. At run time it
is a boolean tensor indexed by $(a_i,x_{ii},\beta_i)$, so the gate is one lookup per atom.
For almost every element, $\Tab$ keeps the local states whose total pair count $c_i$ of
\eqref{eq:peratom} is at most a capacity $C_{a_i}$ of the element (\xref{Appendix~}{app:tab}), and the
octet rule is the case $C_{a_i}=4$. Only the stop class is gated, because the valence rules describe
the molecules before and after a step, and \xref{Appendix~}{app:jam} shows why a gate on every move
would block a chain of arrows.

\textbf{The bridge over moves.} The move bridge takes the place of the bridge \eqref{eq:bridge}.
A state of \eqref{eq:bridge} applies a random subset of the edits of a step, whereas a state of the
move bridge applies a prefix of its ordered moves. Every such state lies on the sheet, and the
network is trained on exactly the states that the sampler visits. \emph{Decomposition.} We factorise $\Delta$ into moves the way a chemist
factorises a step into curly arrows. Such a factorisation always exists, as every degree-preserving
transformation of this kind decomposes into cyclic electron-pushing diagrams~\citep{flamm2023}. We
expand each bond migration into its two halves (\xref{Remark~}{rem:migration}) and take each
odd-parity change by \textsc{homolysis} or \textsc{colligation}, which writes $\Delta$ as a sum of
$m$ moves. \emph{Ordering.} The $m$ moves are a \emph{multiset}, and every intermediate state must
satisfy \eqref{eq:allowed}. We order them by a greedy admissible ordering, computed once offline
(\xref{Appendix~}{app:ordering}). \emph{The path.} The ordered moves $y_0,\dots,y_{m-1}$ and the stop class
$y_m:=\Stop$ give the bridge
\begin{equation}
x_0=B^r,\qquad x_{k+1}=x_k+A_{y_k}\ \ \text{with}\ \ y_k\in\Allow(x_k)\quad(k<m),
\qquad x_m=B^p ,
\label{eq:movebridge}
\end{equation}
whose states are the \emph{prefixes} of the ordered moves, the subscript $k$ counting the moves
applied so far. Every prefix is admissible whenever the greedy ordering succeeds, which it did for
every step of the data\footnote{The mechanistic dataset of \citet{joung2025}, described in
\xref{\S}{sec:exp} and \xref{Appendix~}{app:data}. The greedy ordering succeeded on every step of
its training and test splits.}. Training draws $k\sim\mathcal{U}\{0,\dots,m\}$, a uniform prefix length on a path of $m+1$ points.
The move count $k$ plays the role that $t$ plays in \eqref{eq:bridge}, and the head is conditioned
on it.
An \emph{identity step}, one with $m=0$ in which the reactant is the product, contributes only $k=0$
and marks the end of a pathway. \xref{Figure~}{fig:bridge} in the appendix shows this paragraph on a real step.

\textbf{The head and the loss.} The backbone network of \xref{\S}{sec:dfm}, with the move count in
place of the time, turns the reactant and the current state into one vector $z_i$ per atom
(\xref{Appendix~}{app:netparam}). The output layer scores each of the four move types $\tau$ at the
pair $(i,j)$ by a small bilinear product of $z_i$ and $z_j$, plus a bias learned for the pair's
entry code, and reads one \emph{stop} logit off the pooled molecule (\xref{Figure~}{fig:head},
\xref{Appendix~}{app:headapp}). The \emph{class set} $\Cls(x)$ at a state $x$, over which the
softmax of \xref{\S}{sec:dfm} normalises, is $\Allow(x)$, joined by the stop class $\Stop$ when
$x\in\Sector$. The head and
the loss take the form of \eqref{eq:head0} and \eqref{eq:loss0},
\begin{gather}
p_\theta\big(\cdot\mid x,k\big)=\mathrm{softmax}_{\Cls(x)}\big(\ell\big),\qquad
\ell=\ell_\theta(x,k),
\label{eq:head}\\
\mathcal{L}(\theta)=\mathbb{E}_{(B^r,B^p)\sim\pi}\ \mathbb{E}_{k\sim\mathcal{U}\{0,\dots,m\}}
\Big[-\log p_\theta\big(y_k\mid x_k,k\big)\Big] ,
\label{eq:loss}
\end{gather}
The two heads differ in two places only. The entrywise head \eqref{eq:head0} is a product of one softmax per entry. The move head \eqref{eq:head} is a single softmax, over the
classes admissible at the current state. \xref{Propositions~}{prop:conserve} and~\xref{}{prop:valid}
therefore hold for the \emph{parameterisation}, not only for the sampler. An inadmissible move is not
a move given low probability but a class the distribution does not contain.

The trajectory likelihood factorises over its moves, so training is again a plain cross-entropy,
with the endpoint target of \eqref{eq:loss0} replaced by the next class. Drawing $k$ uniformly
weights every class of a step by $1/(m+1)$, so \eqref{eq:loss} is a length-normalised
cross-entropy on the ordered trajectory rather than a likelihood of it. The target is admissible by
construction, with $y_k\in\Allow(x_k)$ for $k<m$ by the ordering and $B^p\in\Sector$, so it always
carries finite mass and the loss is finite for every example. Stopping is an ordinary class of an
ordinary softmax, competing with the moves, so \emph{when to stop is learned exactly as what to do
next is learned}. As in \xref{\S}{sec:dfm}, the cross-entropy fits the whole distribution of the next
class rather than its most likely value (\xref{Remark~}{rem:proper}).

\rev{\textbf{Flow matching and autoregression.} Both models follow the marginals of a bridge. Discrete FlowER predicts the endpoint $p_{1|t}$, and its Euler update follows them only as
the step shrinks. Arrow Flow Matching predicts the next move, and the minimiser of
\eqref{eq:loss} is $p_{k+1|k}(y\mid x)$, the share of training bridges through $x$ after $k$ moves
whose next class is $y$. A chain that draws from $p_{k+1|k}$ has the marginals of the bridge exactly
at every $k$, so it ends at the products of the training steps, each step weighted by $1/(m+1)$
(\xref{Appendix~}{app:fm}). Along one fixed order of moves every step has a single path, and
\eqref{eq:loss} is then length-normalised autoregression over moves, with teacher forcing and
ancestral sampling. An autoregressive model conditions on the history of its moves. The head
\eqref{eq:head} conditions on the reactant, the current state and the move count alone, which
suffices for the marginals, so the order is a choice of the training data. We
therefore also train Arrow Flow Matching along a fresh random admissible order of its moves in every
batch (\xref{\S}{sec:exp}).}

\textbf{Sampling, ranking and cost.} Candidates are produced by running the chain forward, each
chain carrying its own running matrix. After every move the state is re-encoded and \eqref{eq:head}
is formed, and the chain then either stops or applies one more move,
\begin{equation}
\begin{aligned}
&x_0=B^r,\qquad y_k\sim p_\theta\big(\cdot\mid x_k,k\big),\qquad x_{k+1}=x_k+A_{y_k}\ \ (k<\hat m),\\[3pt]
&\Bhat=x_{\hat m},\qquad s\big(\Bhat\big)=\sum_{k\le\hat m}\log p_\theta\big(y_k\mid x_k,k\big),
\end{aligned}
\label{eq:rollout}
\end{equation}
where $\hat m$ is the first $k$ with $y_k=\Stop$. This is the bridge \eqref{eq:movebridge} with the
classes drawn rather than given, hence the same symbols. The score $s(\Bhat)$ is now the exact
log-probability of the whole trajectory, not of the last update as in \xref{\S}{sec:dfm}, so candidates
can be ranked by score as well as by sampling frequency. The model also admits a \emph{beam}
decoder, which Discrete FlowER does not (\xref{Appendix~}{app:decoder}). A chain that has not stopped
within $S$ moves emits the last state at which it \emph{was} allowed to stop, which always exists
because $B^r\in\Sector$. The mask costs no throughput, as it is one boolean tensor of fixed shape
(\xref{Appendix~}{app:gpu}).

\section{Experiments}
\label{sec:exp}

The experiments address \rev{six} questions. \textbf{Q1.} Do the two guarantees hold in practice,
exactly and at every width, and does any other model provide them? \textbf{Q2.} What is the trade-off
between them and predictive accuracy? \textbf{Q3.} How many parameters does the construction
need, since a constraint that has to be learned costs parameters and one built in should not?
\textbf{Q4.} Does the mechanism a model computes give the arrows a chemist draws? \rev{\textbf{Q5.}
What does a mechanism built arrow by arrow with an exact probability allow?} \textbf{\rev{Q6.}} Do
the guarantees hold, and what do they cost in accuracy, when the test steps move away from the
training steps?

\begin{table}[t]
\centering\footnotesize\setlength{\tabcolsep}{3.2pt}
\caption{All nine models at the smallest width, roughly $1.3$M parameters, under sampling with
frequency ranking. \rev{The entries up to the score are means} over $10$ random seeds, and
\xref{Table~}{tab:nanopm} gives the standard deviations. Path@1 is
the recursive pathway metric, \rev{validity and electron, heavy-atom and
proton conservation are} each averaged over the candidate budget, and the score is the composite
score of \xref{\S}{sec:exp}. \rev{\emph{+ filter + resample} keeps the candidates that are valid and
keep all three counts, drawing up to $30$ chains per step until ten pass. \emph{Random orders} is
Arrow Flow Matching trained along random orders of its moves (\xref{\S}{sec:cons}). An evaluation is one
call of the network on one state or partial string.} In each column, the {\color{okc}\textbf{1st}},
{\color{elec}\textbf{2nd}} and {\color{nogo}\textbf{3rd}} best entry is coloured, ties sharing a
place. \xref{Figure~}{fig:nano} plots the same comparison.}
\label{tab:nano}
\resizebox{\textwidth}{!}{%
\begin{tabular}{@{}lrrrrrrrrrrrrr@{}}
\toprule
& & & & & & & & & & & & \rev{evaluations} & \rev{time per} \\
model & params & top-1 & top-3 & top-5 & top-10 & path@1 & valid. & elec. & atom & prot. & score & \rev{per step} & \rev{step (ms)} \\
\midrule
Molecular Transformer & 1.29\,M & 0.645 & 0.754 & 0.776 & 0.785 & 0.377 & 0.904 & 0.730 & 0.724 & 0.694 & 0.628 & \rev{1{,}005} & {\color{nogo}\textbf{8.4}} \\
Graph2SMILES & 2.36\,M & 0.735 & 0.855 & 0.875 & 0.884 & 0.686 & 0.958 & 0.807 & 0.804 & 0.789 & 0.788 & \rev{1{,}081} & \rev{11.3} \\
MechT5 & 3.77\,M & 0.841 & 0.940 & 0.947 & 0.948 & 0.715 & 0.964 & 0.963 & 0.964 & 0.964 & 0.865 & \rev{538} & \rev{10.3} \\
MechLLaMa & 2.05\,M & 0.789 & 0.882 & 0.889 & 0.889 & 0.508 & 0.884 & 0.883 & 0.884 & 0.884 & 0.748 & \rev{661} & \rev{10.2} \\
Reactron & 1.48\,M & 0.815 & 0.920 & 0.925 & 0.925 & 0.799 & {\color{nogo}\textbf{0.981}} & 0.980 & {\color{nogo}\textbf{0.981}} & {\color{nogo}\textbf{0.981}} & 0.890 & {\color{okc}\textbf{30}} & \rev{18.3} \\
\midrule
ELECTRO & 1.27\,M & 0.662 & 0.759 & 0.765 & 0.766 & 0.316 & {\color{okc}\textbf{1.000}} & {\color{nogo}\textbf{0.995}} & {\color{okc}\textbf{1.000}} & {\color{okc}\textbf{1.000}} & 0.675 & {\color{okc}\textbf{30}} & \rev{36.3} \\
Continuous FlowER & 1.30\,M & 0.843 & 0.959 & 0.968 & 0.969 & 0.861 & 0.814 & 0.807 & 0.814 & 0.814 & 0.832 & \rev{100} & \rev{16.7} \\
\rev{\quad + filter + resample} & \rev{1.30\,M} & \rev{0.845} & \rev{0.965} & \rev{0.976} & \rev{0.977} & \rev{0.863} & {\color{elec}\textbf{0.998}} & {\color{elec}\textbf{0.998}} & {\color{elec}\textbf{0.998}} & {\color{elec}\textbf{0.998}} & \rev{0.923} & \rev{128} & \rev{30.6} \\
Discrete FlowER (\xref{\S}{sec:dfm}) & 1.26\,M & {\color{okc}\textbf{0.872}} & {\color{nogo}\textbf{0.973}} & 0.983 & 0.985 & {\color{elec}\textbf{0.949}} & 0.977 & 0.955 & 0.977 & 0.977 & 0.941 & \rev{100} & \rev{9.3} \\
\rev{\quad + filter + resample} & \rev{1.26\,M} & {\color{okc}\textbf{0.872}} & {\color{elec}\textbf{0.978}} & {\color{elec}\textbf{0.986}} & {\color{elec}\textbf{0.987}} & {\color{okc}\textbf{0.951}} & {\color{okc}\textbf{1.000}} & {\color{okc}\textbf{1.000}} & {\color{okc}\textbf{1.000}} & {\color{okc}\textbf{1.000}} & {\color{okc}\textbf{0.954}} & \rev{105} & \rev{17.3} \\
\textbf{Arrow Flow Matching} (\xref{\S}{sec:cons}) & 1.27\,M & {\color{nogo}\textbf{0.869}} & {\color{elec}\textbf{0.978}} & {\color{nogo}\textbf{0.985}} & {\color{nogo}\textbf{0.986}} & 0.934 & {\color{okc}\textbf{1.000}} & {\color{okc}\textbf{1.000}} & {\color{okc}\textbf{1.000}} & {\color{okc}\textbf{1.000}} & {\color{nogo}\textbf{0.949}} & {\color{elec}\textbf{31}} & {\color{okc}\textbf{6.5}} \\
\rev{\quad random orders} & \rev{1.27\,M} & {\color{elec}\textbf{0.870}} & {\color{okc}\textbf{0.980}} & {\color{okc}\textbf{0.988}} & {\color{okc}\textbf{0.988}} & {\color{nogo}\textbf{0.943}} & {\color{okc}\textbf{1.000}} & {\color{okc}\textbf{1.000}} & {\color{okc}\textbf{1.000}} & {\color{okc}\textbf{1.000}} & {\color{elec}\textbf{0.952}} & {\color{nogo}\textbf{32}} & {\color{elec}\textbf{7.9}} \\
\bottomrule
\end{tabular}}
\end{table}

\textbf{Datasets.} We use the mechanistic dataset of Continuous FlowER~\citep{joung2025},
in which expert-curated mechanistic templates are applied to USPTO reactions to impute an ordered
pathway of elementary steps for each recorded transformation. We take the released splits unchanged
(\xref{Appendix~}{app:data}).

\textbf{Models.} We re-implement nine models in one framework and train them on the same data with
the same schedule family at comparable parameter counts (\xref{Table~}{tab:hparams}), so the numbers
are ours. Four predict a product, the Molecular
Transformer~\citep{schwaller2019}, Graph2SMILES~\citep{tu2022}, and MechT5 and MechLLaMa
of~\citet{neukomm2025}. Two predict the mechanism, ELECTRO~\citep{bradshaw2019} and
Reactron~\citep{chen2025}. Three are flow models over
the bond--electron matrix, Continuous FlowER~\citep{joung2025}, Discrete FlowER (\xref{\S}{sec:dfm})
and Arrow Flow Matching (\xref{\S}{sec:cons}). They share one backbone, one featurisation and every
architecture hyper-parameter, so they differ only in the elementary event.

\textbf{Metrics.} \emph{Step accuracy at $k$} is the fraction of steps whose recorded product is among
the $k$ highest-ranked candidates. \emph{Pathway accuracy at $1$} applies the model recursively from a
pathway's initial reactants and counts a pathway as correct when some branch reaches its recorded
final product. \emph{Validity} is the fraction of candidates satisfying R4, and \emph{electron},
\emph{atom} and \emph{proton conservation} are the fractions keeping the reactant's valence-electron
count, heavy-atom multiset and hydrogen count. A chemically invalid candidate fails all of R1--R4
rather than being dropped. The \emph{composite score} is the geometric mean of top-1 step accuracy,
top-1 pathway accuracy, validity and the mean of the three conservation checks \rev{(alternatives in
\xref{Table~}{tab:scores})}.
\xref{Appendix~}{app:fair} gives the ceiling that branching in the data sets on top-1 accuracy, the
candidate budgets and the counting conventions.

\textbf{Settings.} All models are trained with AdamW for at most $100$ epochs, and the checkpoint
with the best validation loss is evaluated. Every model is trained at five widths from about
$1.2$M to $21$M parameters. \xref{Appendix~}{app:settings} and \xref{Table~}{tab:hparams} give all
settings. Every model is decoded by sampling with frequency ranking, the one protocol all nine share, and \xref{Appendix~}{app:further} reports
the other four regimes.

\textbf{Results.} \xref{Appendix~}{app:mainfigs} plots \xref{Table~}{tab:nano}
(\xref{Figure~}{fig:nano}) and the width sweep (\xref{Figure~}{fig:sweep}). \textbf{Q1.} The
guarantees hold exactly for Arrow Flow Matching at every one of the five widths. ELECTRO is valid by
construction, but it does not always conserve electrons. Continuous FlowER loses conservation in
rounding its off-lattice endpoint, and Discrete FlowER in the arg-max over independently predicted
entries. \textbf{Q2.} The guarantees cost almost no accuracy. Branching in the data caps the top-1
step accuracy of any model at $\topOneCeiling$. Arrow Flow Matching comes within $0.017$ of this
ceiling and within $0.004$ of the best top-1 step accuracy at every width. At the smallest width
\rev{Arrow Flow Matching, Discrete FlowER and their variants are level, within $0.007$ in step
accuracy at every $k$ and within $0.017$ in pathway accuracy. In the recursive pathway search, no
pathway is ever solved from a state reached by a step that broke conservation. Discrete FlowER
spends a third of its expansions on such states and Arrow Flow Matching none, so it solves more
pathways within $10$ expansions, $0.786$ against $0.690$
(\xref{Table~}{tab:search}, ablation in \xref{Appendix~}{app:increments}). Filtering and resampling make Discrete
FlowER valid at this accuracy but raise its cost to $105$ evaluations per step, against $31$.} \textbf{Q3.} Its accuracy
is flat over the $15\times$ width range, and its composite score at the smallest width beats every
other model at every width \rev{except the filtered Discrete FlowER, level within
the seed spread (\xref{Table~}{tab:nanopm})}.

\begin{table}[t]
\centering\tablefont
\caption{The mechanism of each model read as curly arrows at the smallest width, on $728$ test steps
whose arrows chemists drew ($273$ polar, $455$ radical). \emph{Account} is the share of steps on
which the mechanism gives arrows. \emph{Chemist} is the share on which the arrows of the top-1
candidate equal the chemist's. \emph{First} and \emph{drawn} come from $100$ mechanisms sampled per
step. \emph{First} is the share on which the chemist's arrows score best among them, and
\emph{drawn} the share on which they are among them. A dash marks a model
with no probability over arrows. Each model is given as trained and
fine-tuned on the curated training steps (\xref{Appendix~}{app:interp}). \rev{A \emph{decomposed}
row factorises the change from the reactant to the top-1 candidate into arrows as in
\xref{Appendix~}{app:bridgeapp}, and ranks the mechanisms decomposed
from $100$ sampled candidates by frequency. \emph{+ filter + resample} keeps $100$ of $300$ samples.} Values are means over three
seeds, in \%, coloured as in \xref{Table~}{tab:nano}.}
\label{tab:arrows}
\begin{tabular}{@{}l*{16}{r}@{}}
\toprule
& \multicolumn{8}{c}{polar steps} & \multicolumn{8}{c}{radical steps} \\
\cmidrule(lr){2-9}\cmidrule(lr){10-17}
& \multicolumn{2}{c}{account} & \multicolumn{2}{c}{chemist} & \multicolumn{2}{c}{first} & \multicolumn{2}{c}{drawn}
& \multicolumn{2}{c}{account} & \multicolumn{2}{c}{chemist} & \multicolumn{2}{c}{first} & \multicolumn{2}{c}{drawn} \\
\cmidrule(lr){2-3}\cmidrule(lr){4-5}\cmidrule(lr){6-7}\cmidrule(lr){8-9}\cmidrule(lr){10-11}\cmidrule(lr){12-13}\cmidrule(lr){14-15}\cmidrule(lr){16-17}
fine-tuned & no & yes & no & yes & no & yes & no & yes & no & yes & no & yes & no & yes & no & yes \\
\midrule
ELECTRO & 62.6 & 67.2 & 36.8 & 40.8 & 43.8 & 48.2 & 57.1 & 65.2 & 3.7 & 2.2 & 0.0 & 0.0 & 0.0 & 0.0 & 0.0 & 0.0 \\
Continuous FlowER & 43.0 & 40.5 & 0.0 & 0.0 & -- & -- & -- & -- & 31.3 & 29.4 & 16.0 & 15.4 & -- & -- & -- & -- \\
\rev{\quad decomposed} & \rev{97.1} & \rev{96.6} & \rev{33.6} & \rev{34.2} & \rev{36.0} & \rev{38.6} & \rev{57.0} & \rev{60.0} & \rev{98.6} & \rev{98.5} & \rev{70.0} & \rev{70.1} & \rev{70.8} & \rev{71.2} & \rev{88.5} & \rev{89.2} \\
\rev{\quad + filter + resample, decomposed} & {\color{nogo}\textbf{99.6}} & {\color{nogo}\textbf{98.3}} & \rev{33.6} & \rev{36.8} & \rev{35.9} & \rev{38.1} & \rev{59.7} & \rev{62.3} & {\color{elec}\textbf{99.3}} & {\color{elec}\textbf{99.6}} & \rev{70.3} & \rev{71.5} & \rev{71.0} & \rev{71.3} & \rev{89.2} & \rev{89.2} \\
Discrete FlowER & 9.8 & 4.3 & 0.6 & 0.6 & -- & -- & -- & -- & 0.4 & 0.4 & 0.4 & 0.4 & -- & -- & -- & -- \\
\rev{\quad decomposed} & \rev{90.7} & \rev{92.6} & {\color{elec}\textbf{46.0}} & {\color{elec}\textbf{54.0}} & {\color{elec}\textbf{50.2}} & {\color{elec}\textbf{57.4}} & \rev{73.9} & \rev{78.4} & \rev{97.3} & \rev{97.5} & \rev{79.0} & {\color{nogo}\textbf{80.9}} & {\color{elec}\textbf{81.4}} & {\color{elec}\textbf{83.3}} & \rev{98.3} & {\color{nogo}\textbf{98.5}} \\
\rev{\quad + filter + resample, decomposed} & {\color{elec}\textbf{99.8}} & {\color{elec}\textbf{99.5}} & {\color{okc}\textbf{47.4}} & {\color{okc}\textbf{56.5}} & {\color{okc}\textbf{50.9}} & {\color{okc}\textbf{58.4}} & {\color{nogo}\textbf{75.7}} & {\color{nogo}\textbf{79.2}} & {\color{nogo}\textbf{99.1}} & {\color{nogo}\textbf{99.3}} & {\color{elec}\textbf{79.8}} & {\color{okc}\textbf{82.8}} & {\color{okc}\textbf{82.1}} & {\color{okc}\textbf{83.4}} & {\color{elec}\textbf{98.8}} & {\color{elec}\textbf{98.8}} \\
\textbf{Arrow Flow Matching} & {\color{okc}\textbf{100.0}} & {\color{okc}\textbf{100.0}} & {\color{nogo}\textbf{45.2}} & 47.3 & 46.5 & 49.6 & {\color{elec}\textbf{75.9}} & {\color{elec}\textbf{81.0}} & {\color{okc}\textbf{100.0}} & {\color{okc}\textbf{100.0}} & {\color{nogo}\textbf{79.3}} & 80.5 & 78.9 & 80.4 & {\color{nogo}\textbf{98.7}} & {\color{okc}\textbf{99.3}} \\
\rev{\quad random orders} & {\color{okc}\textbf{100.0}} & {\color{okc}\textbf{100.0}} & {\color{elec}\textbf{46.0}} & {\color{nogo}\textbf{50.3}} & {\color{nogo}\textbf{47.3}} & {\color{nogo}\textbf{49.8}} & {\color{okc}\textbf{81.6}} & {\color{okc}\textbf{85.6}} & {\color{okc}\textbf{100.0}} & {\color{okc}\textbf{100.0}} & {\color{okc}\textbf{80.2}} & {\color{elec}\textbf{82.4}} & {\color{nogo}\textbf{80.2}} & {\color{nogo}\textbf{81.8}} & {\color{okc}\textbf{98.9}} & {\color{okc}\textbf{99.3}} \\
\bottomrule
\end{tabular}
\end{table}

\begin{table}[t]
\centering
\caption{The four models of \xref{Table~}{tab:arrows} under three shifts from
training at the smallest width. The \emph{move signature} of a step
is the multiset of its moves, each written as its type and the elements of its atoms.
\emph{Unseen combination} scores a model retrained without a tenth of the signatures, drawn per decade
of training frequency, on the test steps of these signatures, whose moves all occur in training. \emph{Ten examples} scores the
same model on the same steps after fine-tuning on ten training steps of each held-out signature.
\emph{$1\%$ of the data} scores a model trained on $1\%$ of the training split on test steps whose
signature occurs in training. The score is the geometric mean of top-1, validity and the mean of the
three conservation checks. \rev{Variants and colours as in} \xref{Table~}{tab:nano}.}
\label{tab:shift}
\tablefont
\begin{tabular}{@{}lrrrrrrrrrrrr@{}}
\toprule
& \multicolumn{4}{c}{unseen combination} & \multicolumn{4}{c}{ten examples} & \multicolumn{4}{c}{1\% of the data} \\
\cmidrule(lr){2-5}\cmidrule(lr){6-9}\cmidrule(l){10-13}
model & top-1 & valid. & elec. & score & top-1 & valid. & elec. & score & top-1 & valid. & elec. & score \\
\midrule
ELECTRO & 0.324 & {\color{okc}\bfseries 1.000} & {\color{nogo}\bfseries 0.987} & 0.686 & 0.319 & {\color{okc}\bfseries 1.000} & {\color{nogo}\bfseries 0.981} & 0.682 & 0.526 & {\color{okc}\bfseries 1.000} & {\color{nogo}\bfseries 0.990} & 0.806 \\
Continuous FlowER & 0.360 & 0.670 & 0.657 & 0.544 & 0.394 & 0.669 & 0.653 & 0.559 & 0.335 & 0.535 & 0.512 & 0.455 \\
\color{blue}\quad + filter + resample & \color{blue}0.368 & \color{blue}{\color{nogo}\bfseries 0.961} & \color{blue}0.961 & \color{blue}0.698 & \color{blue}0.410 & \color{blue}{\color{nogo}\bfseries 0.962} & \color{blue}0.962 & \color{blue}0.724 & \color{blue}0.350 & \color{blue}{\color{nogo}\bfseries 0.937} & \color{blue}0.937 & \color{blue}0.675 \\
Discrete FlowER & {\color{elec}\bfseries 0.493} & 0.936 & 0.885 & 0.752 & {\color{nogo}\bfseries 0.554} & 0.929 & 0.871 & 0.777 & {\color{elec}\bfseries 0.755} & 0.914 & 0.828 & 0.848 \\
\color{blue}\quad + filter + resample & \color{blue}{\color{okc}\bfseries 0.497} & \color{blue}{\color{elec}\bfseries 0.996} & \color{blue}{\color{elec}\bfseries 0.996} & \color{blue}{\color{okc}\bfseries 0.790} & \color{blue}{\color{elec}\bfseries 0.566} & \color{blue}{\color{elec}\bfseries 0.996} & \color{blue}{\color{elec}\bfseries 0.996} & \color{blue}{\color{elec}\bfseries 0.825} & \color{blue}{\color{okc}\bfseries 0.765} & \color{blue}{\color{elec}\bfseries 0.991} & \color{blue}{\color{elec}\bfseries 0.991} & \color{blue}{\color{okc}\bfseries 0.909} \\
\textbf{Arrow Flow Matching} & {\color{nogo}\bfseries 0.468} & {\color{okc}\bfseries 1.000} & {\color{okc}\bfseries 1.000} & {\color{elec}\bfseries 0.776} & {\color{okc}\bfseries 0.607} & {\color{okc}\bfseries 1.000} & {\color{okc}\bfseries 1.000} & {\color{okc}\bfseries 0.847} & 0.729 & {\color{okc}\bfseries 1.000} & {\color{okc}\bfseries 1.000} & {\color{nogo}\bfseries 0.900} \\
\color{blue}\quad random orders & \color{blue}0.451 & \color{blue}{\color{okc}\bfseries 1.000} & \color{blue}{\color{okc}\bfseries 1.000} & \color{blue}{\color{nogo}\bfseries 0.767} & \color{blue}0.546 & \color{blue}{\color{okc}\bfseries 1.000} & \color{blue}{\color{okc}\bfseries 1.000} & \color{blue}{\color{nogo}\bfseries 0.817} & \color{blue}{\color{nogo}\bfseries 0.742} & \color{blue}{\color{okc}\bfseries 1.000} & \color{blue}{\color{okc}\bfseries 1.000} & \color{blue}{\color{elec}\bfseries 0.905} \\
\bottomrule
\end{tabular}

\end{table}

\textbf{Q4.} Arrow Flow Matching computes a sequence of moves and ELECTRO an electron path. The
FlowER models compute a chain of matrices, and an update of the chain is a set of arrows when it
conserves electrons. \xref{Table~}{tab:arrows} compares these arrows with those that chemists
drew in PMechDB~\citep{tavakoli2024} and RMechDB~\citep{tavakoli2023} (\xref{Appendix~}{app:interp}),
and \xref{Figure~}{fig:chemist} draws two examples. Only Arrow Flow Matching gives arrows on every
step, and on every step whose product it predicts correctly its arrows are the chemist's. Its share
of the chemist's arrows is its accuracy on these steps. Among $100$ sampled mechanisms
it draws the chemist's on $98.7\%$ of the radical and $75.9\%$ of the polar steps, whereas
ELECTRO draws no radical one. Fine-tuning all four models on the curated steps, under $1\%$ of the
training data, raises the chemist's share of Arrow Flow Matching and ELECTRO, while the FlowER chains
still rarely give the chemist's arrows. \rev{Decomposed into arrows, a correct
top-1 product of a FlowER model gives the chemist's arrows, as the product determines them on these
steps. These arrows come after the product, so a chemist can neither fix nor edit one to steer a FlowER
model, whereas Arrow Flow Matching completes a mechanism from any fixed arrow and reaches another
product from an edited one (Q5).}

\rev{\textbf{Q5.} Arrow Flow Matching builds its product arrow by arrow and gives every
mechanism an exact probability. Discrete FlowER can do neither, and \xref{Table~}{tab:mech} compares
what each allows.
Trained along random orders, Arrow Flow Matching completes a mechanism from any fixed arrow and
corrects more of its errors with a tenth of the draws. It follows every forced arrow to a product,
and the chains of Discrete FlowER follow far fewer. Its probability marks the first wrong arrow, is better calibrated and flags unseen
combinations of arrows, and it solves the most pathways within a budget of expansions at about a
third of the evaluations each. Forced to its second-ranked first move and completed
greedily, Arrow Flow Matching reaches another recorded product of its reactant
on $13.2\%$ of test steps ($14.7\%$ along random orders, $4.3\%$ for ELECTRO), always
validly (\xref{Appendix~}{app:interp}).}

\begin{table}[h]
\centering\tablefont\color{blue}
\caption{\rev{Uses of the mechanism at the smallest width, coloured as in \xref{Table~}{tab:nano}.
Full tables in \xref{Appendix~}{app:uses}.}}
\label{tab:mech}
\begin{tabular}{@{}lrrr@{}}
\toprule
& \multicolumn{2}{c}{Arrow Flow Matching} & Discrete FlowER + filter \\
\cmidrule(lr){2-3}
& one order & random orders & + decomposition \\
\midrule
errors corrected from a fixed arrow & \third{0.465} & \first{0.745} & \second{0.683} \\
forced arrows of one order to a new product followed (\%) & \first{100} & -- & \second{6.6} \\
forced arrows of random orders to a new product followed (\%) & -- & \first{100} & \second{59.0} \\
first wrong arrow found / calibration error & \first{0.948} / \first{0.066} & \second{0.943} / \second{0.085} & \third{0.740} / \third{0.112} \\
novelty AUROC & \first{0.926} & \second{0.901} & \third{0.882} \\
pathways within $10$ expansions / evaluations each & \first{0.786} / \first{39} & \second{0.756} / \second{43} & \third{0.755} / \third{110} \\
\bottomrule
\end{tabular}
\end{table}

\textbf{\rev{Q6.}} Three shifts move the test steps away from the training steps (\xref{Table~}{tab:shift},
\xref{Appendix~}{app:shift}). A held-out step combines known moves in a new way, the model sees ten
examples of each such combination, or it is trained on $1\%$ of the data. Every shift lowers the top-1 of every model.
Arrow Flow Matching keeps validity and electron conservation at $1$ under every shift. The FlowER heads lose validity and conservation where data are
scarce or the combination new, and with $1\%$ of the data the electron conservation of Discrete
FlowER falls from $0.953$ to $0.828$ (\xref{Table~}{tab:g4}). The guarantees cost at most
$0.03$ in top-1, and the score of \xref{Table~}{tab:shift} is highest for Arrow Flow Matching under
every shift, with a margin that grows as the data shrink (\xref{Figure~}{fig:shift}c), \rev{except
for the filtered Discrete FlowER, which is level within $0.014$ on an unseen combination and with $1\%$
of the data but needs two to three times the evaluations. Beam search on the exact probability of Arrow Flow Matching lifts its
top-10 above the filtered model under every shift (\xref{Appendix~}{app:filter}).} With ten examples of each unseen combination, Arrow
Flow Matching learns faster (\xref{Figure~}{fig:shift}b), $0.607$ against $0.554$ in top-1.

\section{Conclusion and Limitations}
\label{sec:limits}

A discrete flow-matching model of an elementary step that draws the entries of the bond--electron
matrix independently places all its mass on electron-conserving matrices only if it is
deterministic in every entry. Changing the elementary event removes this limitation. With one move
of a four-element alphabet as the elementary event, Arrow Flow Matching makes conservation an
algebraic identity and validity a table lookup on one softmax class, and every update is an arrow
that a chemist can read. \rev{It is more accurate than every earlier model we retrain. Its pathway
search spends every expansion on a state that conserves, so errors accumulate less along a pathway
and it solves the most pathways within a small budget. A chemist can steer it by fixing or editing
any arrow, and it completes the mechanism and scores it with an exact probability. Without a
filter, the entrywise model breaks conservation and wastes a third of its search on broken states.
Filtered, it is level only at over three times the evaluations, with no arrows or exact
probability.} A few limitations point to future work. \rev{The move bridge needs every training step
decomposed offline into moves, taken in any order.} Several orderings of one multiset of moves can
reach the same product, so the score \eqref{eq:rollout} is a lower bound on $\log
p_\theta(\Bhat\mid B^r)$. Intermediate states need not be valid, as the table gates only the stop
class, and non-local validity conditions, such as aromaticity, lie beyond any per-atom
table \rev{and are checked on read-back, which rejected no candidate on the test split
(\xref{Appendix~}{app:checks})}. Three-centre changes would need the alphabet extended, with
\eqref{eq:rowsum} the only condition on new increments.

\subsection*{Acknowledgements}

The research has been supported by GA\v{C}R grant GF25-17259K. The access to the computational infrastructure of
the OP VVV funded project CZ.02.1.01/0.0/0.0/16\_019/0000765 ``Research Center for
Informatics'' is also gratefully acknowledged.

\subsection*{Reproducibility statement}

The construction is given in full in \xref{\S}{sec:dfm}, \xref{\S}{sec:cons} and \xref{Appendices~}{app:dfm}
to~\xref{}{app:bridgeapp}, together with the derivations that the main text compresses. The network
and a summary algorithm are in \xref{Appendices~}{app:network} and~\xref{}{app:algo}. The enumeration
of $\Tab$ and the ordering procedure are in \xref{Appendices~}{app:probe} and~\xref{}{app:ordering}, and
every proof is given in the appendix that expands the section of its statement. \xref{Appendix~}{app:settings} lists the data splits, the architecture and
optimiser hyper-parameters of all nine models at all five widths, the schedule and the decoding
budgets. The dataset is the public mechanistic dataset of~\citet{joung2025}.
\xref{Appendix~}{app:further} reports every evaluation regime rather than the one in the main text.

\subsection*{AI use statement}

Generative AI tools were used for coding assistance, editing prose, preparing figures and tables, and running the experiments. They were not used to
generate research ideas, and they assisted in drafting and checking the proofs. All AI-assisted output was reviewed by the authors, and we take responsibility for the final
content of this work.

\bibliographystyle{iclr2027_conference}
\renewcommand{\bibfont}{\footnotesize}
\setlength{\bibsep}{1.5pt}
\bibliography{references}

\clearpage
\appendix
\etocsettocdepth.toc{subsection}
\etocsetnexttocdepth{subsection}
\tableofcontents
\clearpage
\section{Related work}
\label{app:related}

This appendix places the paper between data-driven reaction prediction and generative modelling on
discrete spaces.

\textbf{Mechanistic reaction prediction.} Data-driven reaction prediction divides according to
what the model emits. Sequence models emit a product string, and the analogy with machine
translation was proposed by
\citet{nam2016} and \citet{schwaller2018} and refined into the Molecular
Transformer~\citep{schwaller2019}, with graph encoders replacing the reactant string
later~\citep{tu2022}. Graph-edit models emit a change to the molecular graph, either by ranking
candidate products generated at a predicted reaction centre~\citep{jin2017,coley2017,coley2019} or by
generating the edits themselves as a sequence~\citep{sacha2021}. The same decomposition drives
retrosynthesis models that predict a graph edit and then complete the
fragments~\citep{somnath2021,chen2021}, which together with search~\citep{segler2018} is what a
synthesis planner consumes. None of these represents electrons, and
\citet{sabanzagil2023} show how easily aggregate accuracy hides the resulting failures. Mechanistic
models instead emit the elementary steps. \citet{kayala2012} rank polar, pericyclic and radical
elementary reactions between approximate molecular orbitals. \citet{miller2025} predict polar
elementary steps from the PMechDB data, and their ArrowFinder model recovers the arrow-pushing
mechanism that connects given reactants and products.
ELECTRO~\citep{bradshaw2019} generates a reaction as a sequence of electron-path steps and is the
closest antecedent of our move alphabet, though its paths are linear and alternate removal with
addition. Reactron~\citep{chen2025} predicts a product by generating the arrow-pushing diagram of
each mechanistic step, and \citet{neukomm2025} teach a language model an annotated SMILES encoding
of electron flow. That arrow-pushing is expressive enough to be a complete formalism, rather than a
convenient notation, is a theorem. Every atom-to-atom map decomposes into cyclic electron-pushing
diagrams~\citep{flamm2023}. \citet{joung2025} assembled the mechanistic dataset on which all of
these can now be measured.

\textbf{Flow matching in mechanistic reaction prediction.} Continuous FlowER~\citep{joung2025} is the direct
ancestor of this paper, transporting the reactant bond--electron matrix to the product matrix by
continuous flow matching, with a zero-sum training target and zero-sum noise, so that the drift
conserves electrons exactly. The guarantee covers neither the rounding of the endpoint, whose
consequences \xref{\S}{sec:intro} lists, nor the $N$ local per-atom conditions. Elsewhere in
chemistry the same machinery appears with a different state space.
\citet{tuo2026} use conditional flow matching with deterministic optimal
transport for transition states and reaction products in three dimensions. \citet{duan2025} pose
transition-state generation as an optimal-transport problem between reactant and product geometries,
having previously solved it by an object-aware diffusion model~\citep{duan2023}, and
\citet{kim2024} generate transition-state geometries from 2D graphs by diffusion. On the
retrosynthesis side, RetroBridge~\citep{igashov2024} and RetroSynFlow~\citep{yadav2025} make the same
choice of coupling we do, pinning the path at two data points rather than at a prior. They work over
molecular graphs and synthons rather than over an electron budget, and neither carries a
conservation law. The present work differs in that the constraint is enforced by the \emph{support
of the elementary event} rather than by the geometry of the state space or the target
of a regression. MAELLE~\citep{nguyen2026} is the closest work in method. It also applies discrete
flow matching to an integer state, builds its path from electron moves that an integer
optimal-transport problem finds, and needs no annotated elementary steps. Its trajectories recover
electron flows that agree with known mechanisms, which is the interpretability that
\xref{\S}{sec:intro} asks for. It differs from Arrow Flow Matching in five respects. First, its state is
indexed by the heavy atoms only, and the hydrogens of each heavy atom are pooled into one count
instead of being mapped atoms, and protonation and deprotonation are simplified. Second, its lone-pair
entries count pairs rather than electrons, so it has no single-electron moves and no radical steps.
Third, besides moves that transfer a pair from one entry to another, its elementary events include
adding and deleting a pair, so its electron count is not fixed by construction. Fourth, no per-atom
table restricts where its chain may stop, so validity is not guaranteed. Fifth, one update applies
several elementary events, one per entry that fires, whereas one update of Arrow Flow Matching
applies exactly one move. At the time of writing, no official implementation of MAELLE had been
released, so it is not among the models of \xref{\S}{sec:exp}.

\textbf{Flow matching.} Continuous flow matching regresses a velocity field onto the time
derivative of a conditional interpolation between a source and a target sample, so that a single
simulation-free regression yields a probability path between two
distributions~\citep{lipman2023,liu2023,albergo2023}. The three constructions were introduced
independently and were shown to be instances of one stochastic-interpolant
framework~\citep{albergo2023si} which also contains score-based
diffusion~\citep{ho2020,song2021} as a special case. The practical variants differ mainly in how the
source and target are coupled, minibatch optimal transport straightening the paths and reducing the
number of solver steps~\citep{tong2024}, and the recipe carries to Riemannian
manifolds~\citep{chen2024} and to large-scale image synthesis~\citep{esser2024}. A recent
tutorial~\citep{lipman2024} collects the design choices. On a discrete space there is no velocity,
and the field's role is taken by a rate matrix. Categorical diffusion supplied the first such
models, multinomial diffusion~\citep{hoogeboom2021} and the discrete-state denoising processes of
\citet{austin2021}, whose absorbing-\textsc{mask} and uniform corruptions are still the two default
priors, and \citet{campbell2022} put them in continuous time as Markov chains. Discrete flow
matching proper~\citep{campbell2024,gat2024} then carries the conditional-to-marginal argument
over. A bridge between two points induces a conditional rate, and the rate generating the marginal
path is its posterior mean, which is \eqref{eq:marg}. Subsequent work widens the design
space with arbitrary
discrete probability paths under a kinetic-optimality criterion~\citep{shaul2025}, score-entropy
parameterisations~\citep{lou2024}, the simplified masked objectives of \citet{sahoo2024} and
\citet{shi2024}, and continuous relaxations onto the simplex~\citep{stark2024}. Generator
matching~\citep{holderrieth2025} then shows all of them, jump processes included, to be instances of
one construction over an arbitrary Markov generator. Graph-structured discrete
diffusion~\citep{vignac2023} is the closest of these to our state space. Our Discrete FlowER (\xref{\S}{sec:dfm} and
\xref{Appendix~}{app:dfm}) is this recipe instantiated on bond--electron matrices, written out in full precisely because
\xref{\S}{sec:cons} is the same recipe with one substitution. The novelty there is not a path or a
loss but the \emph{elementary event}, and \xref{Theorem~}{thm:product} is the reason to change it.

\textbf{Constraints in generative models.} The usual devices are a penalty, a rejection filter, or a
projection applied to the output. Diffusion and flow models have been adapted to constrained domains
by changing the noising process, using reflected stochastic differential
equations~\citep{lou2023}, barrier and reflected metrics on manifolds~\citep{fishman2023} or mirror
maps into a dual space~\citep{liu2023mirror}, or by making sampling itself a constrained
optimisation~\citep{christopher2024}. These handle convex sets and smooth manifolds well, but a level set
of a linear functional intersected with a lattice is neither, and none makes the
\emph{intermediate} states of the process admissible. Neuro-symbolic layers instead compile a
logical
constraint into the output distribution, either as a differentiable penalty~\citep{xu2018} or as a
tractable circuit that renormalises over the satisfying assignments~\citep{ahmed2022}, which is
exact at a cost that grows with the circuit size of the constraint. The device used here is the
least expensive member of that family, a \emph{masked support}, in which violating classes are removed
before the softmax is normalised, as in lexically constrained and grammar-constrained
decoding~\citep{hokamp2017,post2018,willard2023}. It applies here because of the elementary event
rather than the mask. That elementary event leaves $\Nfun$ unchanged by construction, and the mask
costs $O(1)$ per move and is provably non-empty (\xref{Remark~}{rem:inverse}).

\raggedbottom
\section{Notation}
\label{app:notation}

Every symbol is defined once, at its first use, and the symbols used in more than one place are
collected here, in five groups. The last column justifies each symbol that serves more than one
role. Calligraphic letters denote sets, with the electron count $\Nfun$, the loss $\mathcal{L}$ and
the uniform law $\mathcal{U}$ as the exceptions.

\textbf{Atoms, entries and sets.} Sums and products over the entries of a symmetric matrix run over
$i\le j$, so each off-diagonal entry is counted once.
{\footnotesize
\begin{longtable}{@{}p{2.8cm}p{6.1cm}p{4.2cm}@{}}
\toprule
symbol & meaning & remark \\ \midrule \endhead
$N$ & number of mapped atoms & \\
$i,j,l$; $i',j'$ & atoms; a second pair of atoms, or any atom other than $i,j$ & \\
$k$ & moves applied so far \eqref{eq:movebridge} & also the list cut-off of the accuracy metrics, scopes that never meet \\
$a=(a_i)_i$ & the element vector, over the elements of the data & \\
$x_{ij}$; $\mathcal{V}_{ij}$ & the entry $(i,j)$, $i\le j$; its values, $\{0,\dots,14\}$ if $i=j$ and $\{0,\dots,3\}$ otherwise & \\
$\Xd$; $\mu$ & the state space \eqref{eq:box}; a product measure on it & \\
$\Tab$; $(a,d,b)$; $\bmax$ & per-atom table; a local state of element, lone-pair electrons and bonding pairs; $\bmax=12$ & \\
$\Sheet_n$; $\Sector$ & conservation sheet, physical sector \eqref{eq:sector}, $n=\Nfun(B^r)$ & \\
$\Allow(x)$; $\Cls(x)$ & admissible moves at $x$ \eqref{eq:allowed}; class set of the move head, $\Allow(x)$ with $\Stop$ when $x\in\Sector$ & \\
\bottomrule
\end{longtable}
}

\textbf{Matrices and per-atom quantities.} A per-atom quantity carries the atom as a subscript, and a
per-element quantity carries the element.
{\footnotesize
\begin{longtable}{@{}p{2.8cm}p{6.1cm}p{4.2cm}@{}}
\toprule
symbol & meaning & remark \\ \midrule \endhead
$B^r,B^p,\Bhat$; $\Delta$ & reactant, product and candidate matrices; $\Delta=B^p-B^r$ & \\
$x,x'$; $\nu,\nu'$ & states; values of one entry & \\
$\beta_i$; $c_i$; $q_i$ & bonding pairs \eqref{eq:peratom}; total pairs \eqref{eq:peratom}; formal charge \eqref{eq:charge} & \\
$G_a$; $C_a$; $\nH_i$ & group valence; per-element capacity \eqref{eq:tabalg}; implicit hydrogens & \\
$E_{ij}$ & matrix of one pair at entry $(i,j)$ \eqref{eq:quantum} & \\
$\Nfun$ & electron count \eqref{eq:Ndef} & \\
$\mathbf{1}_{ij}$; $\ind[\cdot]$ & symmetric unit matrix at entry $(i,j)$; indicator & \\
\bottomrule
\end{longtable}
}

\textbf{Moves.} A move changes three entries, and $\delta$ with a superscript names these
increments.
{\footnotesize
\begin{longtable}{@{}p{2.8cm}p{6.1cm}p{4.2cm}@{}}
\toprule
symbol & meaning & remark \\ \midrule \endhead
$\tau$; $y=(\tau,i,j)$; $\Stop$ & move type; a move, one class of the head; the stop class & \\
$\delta^{ii}_\tau,\delta^{jj}_\tau,\delta^{ij}_\tau$; $A_y$ & increments of a type; the matrix a move adds \eqref{eq:rowsum} & \\
$\delta f$ & change of $f$ under one move or arrow & lower-case as $\delta x_{ii}=\delta^{ii}_\tau$, capital $\Delta$ kept for a step \\
$\delta_x$, $\delta_\nu$ & point mass at $x$ or $\nu$ & \\
$m$ & number of moves of a step & \\
\bottomrule
\end{longtable}
}

\textbf{Processes.} A subscript $t$ or $k$ on a state counts the time of the entrywise bridge, $x_t$,
or the moves of the move bridge, $x_k$, and the entries of such a state are written $(x_t)_{ij}$. A
parenthesised superscript counts Euler updates $x^{(n)}$ or network layers $z^{(l)}$.
{\footnotesize
\begin{longtable}{@{}p{2.8cm}p{6.1cm}p{4.2cm}@{}}
\toprule
symbol & meaning & remark \\ \midrule \endhead
$\pi$ & empirical law of steps $(B^r,B^p)$ & \\
$t$; $x_t$ & time; state of the entrywise bridge, from $B^r$ at $t=0$ to $B^p$ at $t=1$ & \\
$p_t$; $\xi_{ij}$; $\alpha,\omega$ & path \eqref{eq:bridge}; its Bernoulli switch; $B^r_{ij},B^p_{ij}$ & \\
$u_t,\bar u_t,u^\theta_t$; $U_t$ & conditional, marginal and model rates; matrix of $\bar u_t$ & \\
$\lambda_t$; $\rho_n$ & rate $1/(1-t)$; resampling probability $1/(S-n)$ & $\rho_n\in[0,1]$, unlike a rate \\
$p_{1|t}$; $v_t$ & posterior endpoint marginal; continuous velocity & \\
$\mathbb{Q},\mathbb{P}_\theta$ & path laws of \xref{App.~}{app:elbo} & \\
$S$; $t_n$ & updates per candidate; $n/S$ & Euler updates, or the cap on the number of moves \\
$x_k$; $y_k$; $\hat m$ & the chain after $k$ moves; class taken at $x_k$, $y_m=\Stop$; sampled chain length & ordered move in \eqref{eq:movebridge}, target in \eqref{eq:loss}, drawn in \eqref{eq:rollout} \\
\bottomrule
\end{longtable}
}

\textbf{Model.} Both models share the names of the logits, the loss and the score.
{\footnotesize
\begin{longtable}{@{}p{2.8cm}p{6.1cm}p{4.2cm}@{}}
\toprule
symbol & meaning & remark \\ \midrule \endhead
$p_\theta(\cdot\mid B^r)$ & law of the emitted candidate & \\
$\mathrm{softmax}_{\mathcal{Y}}(\ell)$ & distribution on a class set $\mathcal{Y}$ with mass proportional to $\exp\ell_y$ & \\
$p_\theta(\cdot\mid x,t)$, $p^{ij}_\theta$ & entrywise head \eqref{eq:head0} and its factors & real second argument \\
$p_\theta(\cdot\mid x,k)$ & move head \eqref{eq:head} & integer second argument \\
$\ell_\theta$; $\ell_{ij}$; $\mathcal{L}$; $s(\Bhat)$ & logits; logit vector of entry $(i,j)$; loss; score of a candidate & one name per role in both models \\
$z^{(l)}_i$, $z_i$; $R_{ij}$; $h$ & hidden state, last one; pair representation; attention head & \\
$\dmod,d_{\mathrm{head}},d_{\mathrm{ff}}$ & widths & \\
$\beta_1,\beta_2,\varepsilon$ & AdamW constants & conventional, unrelated to $\beta_i$ \\
$N_{\mathrm{batch}},N_{\mathrm{beam}}$; $\sigma$ & batch size, beam width; noise of Continuous FlowER & \\
\bottomrule
\end{longtable}
}

\flushbottom
\section{The encoding}
\label{app:background}

This appendix expands \xref{\S}{sec:objects}.

\subsection{The task}
\label{app:task}

A reaction mechanism is an ordered sequence of elementary steps. One elementary step is a pair of
molecule sets, a reactant side and a product side, together with an \emph{atom map}, which is a
bijection between the atoms of the two sides. As this map is a bijection, both sides carry one
indexing $1,\dots,N$, and no atom is created or destroyed. The nuclei stay put, and what changes is
where the valence electrons sit. Given $B^r$, we require a conditional distribution
$p_\theta(\cdot\mid B^r)$ from which candidates can be drawn and scored. A further requirement is
the subject of this paper. A candidate is useful only if it is a \emph{valid molecule}. The emitted matrix
must be reconstructible into a chemical structure, and it must carry the same number of valence
electrons as the reactant. A model that is accurate but occasionally emits a five-valent carbon has
not solved this task but a relaxation of it. Of the conditions R1--R4 of \xref{\S}{sec:objects}, R1 and
R2 are automatic, the atom map fixing the vertex set, and R3 is a condition on the matrix alone,
as follows. Let $G_a$ be the
group valence of element $a$, i.e., its outer-shell electron count as a neutral free atom, so that
$G_{\mathrm{C}}=4$, $G_{\mathrm{O}}=6$ and $G_{\mathrm{H}}=1$. The formal charge of atom $i$ is
\begin{equation}
q_i(x)=G_{a_i}-x_{ii}-\beta_i(x),
\label{eq:charge}
\end{equation}
where the subtracted terms are the electrons assigned to atom $i$. Summing over $i$ and using
$x_{ij}=x_{ji}$ gives $\sum_i(G_{a_i}-q_i(x))=\sum_ix_{ii}+2\sum_{i<j}x_{ij}=\Nfun(x)$, so the
electron count of a candidate is fixed by its matrix alone.

\subsection{Three descriptions of one molecule}
\label{app:threeviews}

\xref{Figure~}{fig:threeviews} carries one reactant of the dataset through all three descriptions used
in this paper at once, the string that the file stores, the structure that a chemist draws, and the
matrix that the model is handed. They carry the same information, and the atom map is what makes
passing between them a bijection rather than a matching problem. The off-diagonal entries are
integers, as aromatic rings are resolved into alternating single and double bonds before the matrix
is built. Panels (d) and (e) of the figure read
the per-atom quantities of \xref{\S}{sec:objects} off this matrix.

\begin{figure}[h]
\centering
\resizebox{\textwidth}{!}{%
\begin{tikzpicture}[font=\small,scale=0.96,every node/.append style={transform shape}]
\node[anchor=north west,pcap] at (0,0) {(a) text, what the dataset stores};
\node[anchor=north west,font=\ttfamily\scriptsize,text=ink!85] at (0.2,-0.40)
  {[O:1]([C:2]([Cl:3])([H:6])[H:7])[O:4][O:5]};
\node[anchor=north west,font=\tiny,text=ink!65,align=left,text width=7.4cm] at (0.2,-0.82)
  {Each \texttt{:$i$} is the atom map. It names the row and column the atom owns in~(c), and is
  the \emph{same} name on the product side, so no atom is created or destroyed.};
\node[anchor=north west,pcap] at (0,-1.72) {(b) graph, the Lewis structure a chemist draws};
\begin{scope}[shift={(1.30,-3.50)},scale=0.88,every node/.append style={transform shape}]
  \node[Xatom] (Cl) at (0,0) {Cl$_3$};
  \node[Catom] (C)  at (1.45,0) {C$_2$};
  \node[Oatom] (O1) at (2.90,0) {O$_1$};
  \node[Oatom] (O4) at (4.15,0.68) {O$_4$};
  \node[Oatom] (O5) at (5.40,0) {O$_5$};
  \node[Hatom] (H6) at (1.45,0.96) {H$_6$};
  \node[Hatom] (H7) at (1.45,-0.96) {H$_7$};
  \foreach \a/\b in {Cl/C,C/O1,O1/O4,O4/O5,C/H6,C/H7} \draw[bnd] (\a)--(\b);
  \lp{Cl}{180,90,270}{0.58} \lp{O1}{250,290}{0.58}
  \lp{O4}{90,180}{0.58} \lp{O5}{250,290}{0.58}
  \node[el] at ($(O5)+(0.58,0)$) {};
  \draw[nogo,line width=0.6pt] ($(O5)+(0.70,0.06)$) -- ($(O5)+(1.00,0.42)$);
  \node[tag,nogo,anchor=south west] at ($(O5)+(0.96,0.36)$) {$B_{55}=5$: odd,};
  \node[tag,nogo,anchor=south west] at ($(O5)+(0.96,0.12)$) {one unpaired electron};
\end{scope}
\node[anchor=north west,font=\tiny,text=ink!65] at (0.2,-4.68)
  {\textcolor{elec}{$\bullet$}~one electron \quad \textcolor{elec}{$\bullet\bullet$}~one lone pair
   \quad \textbf{---}~one unit of bond order};
\node[anchor=north west,pcap] at (8.70,0) {(c) matrix, what the model sees, $B^r$};
\matrix (m) [bemat,anchor=north west] at (9.40,-0.45) {
  |[draw=none,hdr]| \& |[draw=none,hdr]| O$_1$ \& |[draw=none,hdr]| C$_2$ \& |[draw=none,hdr]| Cl$_3$ \& |[draw=none,hdr]| O$_4$ \& |[draw=none,hdr]| O$_5$ \& |[draw=none,hdr]| H$_6$ \& |[draw=none,hdr]| H$_7$ \\
  |[draw=none,hdr]| O$_1$  \& 4 \& 1 \& 0 \& 1 \& 0 \& 0 \& 0 \\
  |[draw=none,hdr]| C$_2$  \& 1 \& 0 \& 1 \& 0 \& 0 \& 1 \& 1 \\
  |[draw=none,hdr]| Cl$_3$ \& 0 \& 1 \& 6 \& 0 \& 0 \& 0 \& 0 \\
  |[draw=none,hdr]| O$_4$  \& 1 \& 0 \& 0 \& 4 \& 1 \& 0 \& 0 \\
  |[draw=none,hdr]| O$_5$  \& 0 \& 0 \& 0 \& 1 \& 5 \& 0 \& 0 \\
  |[draw=none,hdr]| H$_6$  \& 0 \& 1 \& 0 \& 0 \& 0 \& 0 \& 0 \\
  |[draw=none,hdr]| H$_7$  \& 0 \& 1 \& 0 \& 0 \& 0 \& 0 \& 0 \\
};
\shadediag{m}{8}
\begin{scope}[on background layer]
  \foreach \r/\c in {2/3,2/5,3/4,3/7,3/8,5/6} {
    \fill[pairc!18] (m-\r-\c.north west) rectangle (m-\r-\c.south east);
    \fill[pairc!18] (m-\c-\r.north west) rectangle (m-\c-\r.south east);}
\end{scope}
\node[anchor=north west,font=\tiny,text=elec!62!black] at (8.70,-4.68)
  {\tikz[baseline=-0.5ex]{\fill[elec!24,draw=muted!55](0,0)rectangle(0.22,0.22);}\;
   \textbf{diagonal}: lone-pair \emph{electrons}, counted once};
\node[anchor=north west,font=\tiny,text=pairc] at (8.70,-4.98)
  {\tikz[baseline=-0.5ex]{\fill[pairc!18,draw=muted!55](0,0)rectangle(0.22,0.22);}\;
   \textbf{off-diagonal}: bond order, shared \emph{pairs}, counted twice};
\begin{scope}[yshift=-0.30cm]
\node[anchor=north west,pcap] at (0,-5.48) {(d) what \eqref{eq:peratom}, \eqref{eq:Ndef} and \eqref{eq:charge} read off that matrix};
\node[anchor=north west,font=\scriptsize,align=left,text width=7.9cm] at (0.2,-5.93)
  {$\beta_{\mathrm{O}_1}=\textcolor{pairc}{B_{12}+B_{14}}=1+1=2$ and $\beta_{\mathrm{O}_5}=\textcolor{pairc}{B_{45}}=1$, the bonding pairs
   of two oxygens.\\[5pt]
   $q_i=G_{a_i}-B_{ii}-\sum_{j\ne i}B_{ij}=0$ at every atom, so the molecule is neutral.\\[5pt]
   $\Nfun(B^r)=\underbrace{\textcolor{elec}{19}}_{\text{diagonal}}+\;2\cdot\underbrace{\textcolor{pairc}{6}}_{\text{bond orders}}=\;31$,
   which agrees with the valence electrons of the free atoms, $3\cdot6+4+7+2\cdot1=31$
   \textcolor{okc}{\checkmark}.};
\node[anchor=north west,pcap] at (8.70,-5.48) {(e) the total pair count $c_i$ at each atom};
\foreach \y/\atom/\cols/\arith in {%
  -6.08/{O$_1$}/{elec,elec,pairc,pairc}/{$c_{\mathrm{O}_1}=\tfrac12\cdot4+2=4$},
  -6.52/{C$_2$}/{pairc,pairc,pairc,pairc}/{$c_{\mathrm{C}_2}=\tfrac12\cdot0+4=4$},
  -6.96/{Cl$_3$}/{elec,elec,elec,pairc}/{$c_{\mathrm{Cl}_3}=\tfrac12\cdot6+1=4$},
  -7.40/{O$_4$}/{elec,elec,pairc,pairc}/{$c_{\mathrm{O}_4}=\tfrac12\cdot4+2=4$},
  -7.84/{O$_5$}/{elec,elec,pairc}/{$c_{\mathrm{O}_5}=\tfrac12\cdot5+1=3\tfrac12$},
  -8.28/{H$_6$}/{pairc}/{$c_{\mathrm{H}_6}=\tfrac12\cdot0+1=1$},
  -8.72/{H$_7$}/{pairc}/{$c_{\mathrm{H}_7}=\tfrac12\cdot0+1=1$}}{
  \node[font=\tiny\bfseries,anchor=east,text=ink] at (9.45,\y) {\atom};
  \foreach \c [count=\k] in \cols {
    \draw[fill=\c!28,draw=\c!75,line width=0.4pt]
      ({9.15+0.38*\k},{\y-0.12}) rectangle ({9.43+0.38*\k},{\y+0.12});}
  \node[font=\tiny,anchor=west,text=ink] at (11.10,\y) {\arith};}
\draw[draw=elec!75,line width=0.4pt] (10.67,-7.96) rectangle (10.95,-7.72);
\fill[elec!28] (10.67,-7.96) rectangle (10.81,-7.72);
\end{scope}
\end{tikzpicture}}
\caption{One molecule of the mechanism dataset, the alkyl trioxide radical
$\mathrm{ClCH_2{-}O{-}O{-}O^{\bullet}}$, written in the three ways used in this paper in (a) to (c),
with the per-atom quantities read off its matrix in (d) and (e). The units on and off the diagonal
deliberately differ. The shaded diagonal counts \emph{electrons} and everything off it counts
\emph{pairs}, which is why $\Nfun$ of \eqref{eq:Ndef} counts them once and twice. Panels (c) to (e) share one colour code, purple for the diagonal and pink for the bonds. In (e),
one slot is one pair, coloured by the entry that holds it, and the half slot at $\mathrm{O}_5$ is its unpaired
electron. The octet rule is therefore not a statement about the matrix as a whole but a limit on the
total pair count $c_i$ of \eqref{eq:peratom} at each atom, which involves only the entries that
touch it. Every entry is a small non-negative integer, which is the observation on which
\xref{\S}{sec:dfm} turns.}
\label{fig:threeviews}
\end{figure}

\begin{remark}[The dataset makes every hydrogen its own atom]
\label{rem:nh}
On this dataset, all but a handful of hydrogens are written explicitly and carry an atom map
(\xref{Appendix~}{app:data}), so each has a row of the matrix like any other atom. On data that leaves $\nH_i$ hydrogens on atom $i$ implicit, $\nH_i$ is
added to $\beta_i$ in \eqref{eq:peratom} and hence subtracted in \eqref{eq:charge}. Then
$\sum_i(G_{a_i}-q_i(x))$ becomes $\Nfun(x)+\sum_i\nH_i$, whose last term is fixed by the atom map.
\end{remark}

\section{Discrete FlowER}
\label{app:dfm}

This appendix derives Discrete FlowER, which \xref{\S}{sec:dfm} summarises.

\subsection{The state space and the path}
\label{app:dfmpath}

\textbf{State space and coupling.} We keep the integrality that the data possess. The state space
$\Xd$ of \eqref{eq:box} is a finite set of size $4^{N(N-1)/2}\cdot15^{N}$. Finiteness is what makes
categorical distributions, rate matrices and exact likelihoods
available~\citep{austin2021,campbell2022}. The
coupling is the one place where this construction differs from generative modelling as it is usually
presented, as \emph{the source is the conditioning object}. Generic discrete constructions have to
choose a prior, because the target is unconditional and there is nothing else to start from. The
usual choices are an absorbing \textsc{mask} state~\citep{austin2021,sahoo2024,shi2024}, whose
reverse process is a masked language model, or a uniform draw over
$\Xd$~\citep{hoogeboom2021,campbell2022,lou2024}. Here the reactant is already a point of $\Xd$, and
so is the product. The path is therefore a \emph{Markov bridge} pinned at two data points, as in
RetroBridge~\citep{igashov2024} and RetroSynFlow~\citep{yadav2025}. The continuous setting does the
same in data-to-data bridge constructions~\citep{liu2023i2sb,shi2023dsbm}. No prior appears anywhere
below.

\textbf{The choice of a jump process.} Maximum likelihood needs a normalised density, and the
decisive observation concerns the \emph{data}. By \eqref{eq:box}, a normalised distribution over a
\emph{single entry of $B$} is a softmax over at most fifteen classes, which is writable,
differentiable, exactly normalised and cheap to evaluate. The \emph{joint} distribution over all $O(N^2)$
entries is the object that is unavailable. A product of per-entry softmaxes normalises trivially,
but it asserts something false, as a bond order cannot be chosen independently of the lone-pair
electron counts on the two atoms it touches, as \eqref{eq:peratom} ties them together. Anything
richer needs a normalising constant that sums over a set exponentially large in $N$, or the
entry-by-entry factorisation of \xref{\S}{sec:limitation}. The
solution is the one that generative modelling always uses~\citep{ho2020,song2021,lipman2023}. The
joint distribution is not \emph{written} but \emph{defined} as the law of the output of a procedure.
If a process $(x_t)_{t\in[0,1]}$ starts at something we already hold and ends distributed as $B^p$,
then sampling means simulating it, and no normalising constant is formed. The model learns the
\emph{local} behaviour of the process, and a network can fit such an object.
Two choices remain. \emph{What it runs on.} We keep the lattice $\Xd$, so the state is an integer
matrix at all times. No state lies between two adjacent points of $\Xd$, so such a process must sit
at a point, wait, and \emph{jump}. It is therefore a continuous-time Markov chain, and its local
behaviour is a matrix of jump \emph{rates} rather than a velocity~\citep{campbell2022,gat2024}.
\emph{What path it takes.} The simplest choice is to move probability mass rather than a point, so
that each entry holds its reactant value for a while and, at a random time, switches once and for
all to its product value~\citep{campbell2024,gat2024}.

\textbf{The conditional path.} In the path \eqref{eq:bridge}, $t$ is \emph{the probability that a
given entry has already switched}, and $\delta_x$ below denotes the point mass at $x$. The path is
the discrete counterpart of the straight-line
interpolation of continuous flow matching~\citep{lipman2023,liu2023,albergo2023}. In a vector space
one moves a \emph{point} along a segment, whereas here one moves \emph{probability mass} between the
two atoms of a two-point measure, independently at each entry~\citep{campbell2024,gat2024}. The
path is sampled by
\begin{equation}
\xi_{ij}\overset{\text{iid}}\sim\mathrm{Bernoulli}(t),\qquad
(x_t)_{ij}=(1-\xi_{ij})B^r_{ij}+\xi_{ij} B^p_{ij}\ \ (i\le j),\qquad (x_t)_{ji}:=(x_t)_{ij},
\label{eq:bridgesample}
\end{equation}
where the draw is made on the upper triangle and mirrored, so symmetry is a property of the
representation and never has to be projected. Substituting $t=0$ and $t=1$ gives $p_0=\delta_{B^r}$
and $p_1=\delta_{B^p}$, so both endpoints are hit \emph{exactly}, and there is no residual noise
scale to trade off. Every entry always holds a value in $\mathcal{V}_{ij}$, so $x_t\in\Xd$ for every $t$ and
every draw, and an intermediate state is an integer matrix like any other (\xref{Figure~}{fig:paths}a).

\subsection{The generator, the marginal rate and the minimiser}
\label{app:dfmgen}

The path, the head and the loss all factorise over entries, so we work at one entry $(i,j)$ and
return to the matrix only where needed. The entry takes values $\nu\in\mathcal{V}_{ij}$. A
distribution on $\mathcal{V}_{ij}$ is a vector indexed by $\nu$, and $\delta_\nu$ is the point mass
at $\nu$. We write $\alpha:=B^r_{ij}$ and $\omega:=B^p_{ij}$, so that the bridge \eqref{eq:bridge}
at this entry is $p_t=(1-t)\delta_\alpha+t\delta_\omega$.

\textbf{Rates.} A continuous-time Markov chain on a finite set is specified by its rates. We write
$u_t(\cdot,\nu)$ for the vector of rates at which the chain leaves the current value $\nu$ for each
other value. It must satisfy
\begin{equation}
\underbrace{u_t(\nu',\nu)\ge0\ (\nu'\ne\nu)}_{\text{non-negative}},\qquad
\underbrace{\textstyle\sum_{\nu'} u_t(\nu',\nu)=0}_{\text{entries sum to zero}},\qquad
\underbrace{\partial_t p_t=\textstyle\sum_\nu u_t(\cdot,\nu)\,p_t(\nu)}_{\text{Kolmogorov forward equation}} ,
\label{eq:master}
\end{equation}
which is the standard object of continuous-time discrete generative
modelling~\citep{campbell2022,campbell2024,gat2024,holderrieth2025}. The second condition makes
$-u_t(\nu,\nu)$ the total rate of leaving $\nu$, and the third is the discrete continuity equation.
A rate vector whose only target is $\omega$ is therefore a positive multiple of
$\delta_\omega-\delta_\nu$, the point mass where the chain goes minus the point mass where it stands.
On the matrix, a chain that changes one entry per jump moves from $x$ to a state $x'$ that differs
from $x$ at $(i,j)$ only at the rate of that entry, and it never moves to a state that differs from
$x$ at two entries.

\begin{proposition}[The generator of Discrete FlowER]
\label{prop:dfm}
Let $\lambda_t=1/(1-t)$, and let $p_{1|t}(\nu\mid x):=\Pr[B^p_{ij}=\nu\mid x_t=x]$ be the
\emph{posterior endpoint marginal} of entry $(i,j)$.
\begin{enumerate}[label=(\roman*),leftmargin=*,topsep=2pt,itemsep=1pt]
\item The conditional rate
\begin{equation}
u_t\big(\cdot,\nu\mid B^r,B^p\big)=\lambda_t\big(\delta_\omega-\delta_\nu\big)
\label{eq:condrate}
\end{equation}
satisfies \eqref{eq:master} and generates the bridge \eqref{eq:bridge}.
\item The marginal rate
\begin{equation}
\bar u_t(x',x):=\mathbb{E}\big[u_t(x',x\mid B^r,B^p)\,\big|\,x_t=x\big]
\label{eq:marg}
\end{equation}
generates the marginal path $p_t(x)=\sum_{B^r,B^p}\pi(B^r,B^p)\,p_t(x\mid B^r,B^p)$, and at entry
$(i,j)$ it reads
\begin{equation}
\bar u_t(\cdot,x)=\lambda_t\big(p_{1|t}(\cdot\mid x)-\delta_{x_{ij}}\big).
\label{eq:endpointform}
\end{equation}
\item For fixed $t$ and $x$, the expected cross-entropy $-\mathbb{E}[\log p(B^p_{ij})\mid x_t=x]$
over distributions $p$ on $\mathcal{V}_{ij}$ is minimised uniquely at $p=p_{1|t}(\cdot\mid x)$.
\end{enumerate}
\end{proposition}
\begin{proof}
\emph{(i)} For $\nu'\ne\nu$ the rate is $\lambda_t\delta_\omega(\nu')\ge0$, and the entries of the
vector sum to $\lambda_t(1-1)=0$. The rate is linear in the point masses, and $p_t$ sums to one, so
\begin{equation*}
\sum_\nu u_t(\cdot,\nu)\,p_t(\nu)=\lambda_t\big(\delta_\omega-p_t\big)
=\lambda_t(1-t)\big(\delta_\omega-\delta_\alpha\big)=\delta_\omega-\delta_\alpha=\partial_t p_t .
\end{equation*}
\emph{(ii)} The marginal path is a mixture of conditional paths. We differentiate under the finite
sum, apply \eqref{eq:master} to each conditional path, and use Bayes' rule
$\pi(B^r,B^p)\,p_t(x\mid B^r,B^p)=p_t(x)\,\pi(B^r,B^p\mid x_t=x)$. This gives
\begin{equation*}
\partial_t p_t(x')=\sum_{B^r,B^p}\pi(B^r,B^p)\sum_x u_t(x',x\mid B^r,B^p)\,p_t(x\mid B^r,B^p)
=\sum_x p_t(x)\,\bar u_t(x',x),
\end{equation*}
so $\bar u_t$ generates the marginal path. At entry $(i,j)$ the conditional rate
$\lambda_t(\delta_{B^p_{ij}}-\delta_{x_{ij}})$ is linear in $\delta_{B^p_{ij}}$, and the conditional
mean of the point mass at a random value is the law of that value, $p_{1|t}(\cdot\mid x)$. This is
\eqref{eq:endpointform}.
\emph{(iii)} The expected cross-entropy is $-\sum_\nu p_{1|t}(\nu\mid x)\log p(\nu)
=H(p_{1|t})+\KL(p_{1|t}\,\|\,p)$. The entropy is free of $p$, and by Gibbs' inequality the
divergence is non-negative and zero only at $p=p_{1|t}$.
\end{proof}

Part (ii) is the discrete instance of the conditional-to-marginal argument of flow
matching~\citep{lipman2023,campbell2024,gat2024}, which generator matching~\citep{holderrieth2025}
shows to hold for an arbitrary Markov generator. Set beside the endpoint form of a continuous
flow-matching velocity~\citep{lipman2023,lipman2024}, $v_t(x)=\lambda_t(\mathbb{E}[B^p\mid x_t{=}x]-x)$,
the rate \eqref{eq:endpointform} has the same shape. A difference of \emph{points} has become a
difference of \emph{distributions}, with the current value represented by the point mass
$\delta_{x_{ij}}$. The reformulation is a substitution rather than a redesign, which is why a
backbone network designed for one transfers unchanged to the other.

\subsection{The parameterisation and the loss}
\label{app:dfmloss}

By \eqref{eq:endpointform}, knowing $p_{1|t}$ is the same as knowing the generator. The network
therefore predicts the \emph{endpoint} of every entry, and it is trained by maximum likelihood
for that endpoint at states drawn from the bridge, by a plain cross-entropy, as in the clean-data
prediction parameterisations of discrete diffusion~\citep{austin2021,campbell2024,gat2024}. This is
the head \eqref{eq:head0} and the loss \eqref{eq:loss0}. In words, the product is corrupted back towards the reactant along the bridge, and the network is
asked to name the product value of every entry. Nothing is simulated or estimated. Inside the
expectation over $t$ and $x_t$, the loss at entry $(i,j)$ is the expected cross-entropy of
\xref{Proposition~}{prop:dfm}(iii). Its minimiser is therefore $p^{ij}_{\theta^\star}=p_{1|t}$, and by
\eqref{eq:endpointform} the model recovers the exact marginal generator.

\begin{remark}[Why cross-entropy]
\label{rem:proper}
Cross-entropy is a \emph{strictly proper scoring rule}~\citep{gneiting2007}, so its optimum is the
entire predictive distribution rather than a summary of it. We take a reactant that admits two
products, with $\pi(B^p\mid
B^r)=\tfrac12\delta_{B^{p,\mathrm{I}}}+\tfrac12\delta_{B^{p,\mathrm{II}}}$. At $t=0$ the state
carries no information about the branch, so at an entry where the two products differ the optimum
of \eqref{eq:loss0} is $p^{ij}_\theta=\tfrac12\delta_{B^{p,\mathrm{I}}_{ij}}+\tfrac12\delta_{B^{p,\mathrm{II}}_{ij}}$.
A draw from it is one of the two product values. A squared error would instead fit their mean, which
is neither of them and need not be an integer. \xref{Figure~}{fig:bimodal} draws the two optima.
\end{remark}

\begin{figure}[h]
\centering
\begin{tikzpicture}[font=\small,>=Stealth,scale=0.94,every node/.append style={transform shape}]
\begin{scope}
\node[font=\scriptsize,anchor=west,text=ink] at (-0.1,3.0) {squared error fits \emph{one number} per entry};
\draw[->,muted!70] (0,0)--(4.4,0) node[right,font=\scriptsize,text=ink]{value};
\draw[->,muted!70] (0,0)--(0,2.5);
\draw[muted!45,dashed] (1.0,0)--(1.0,2.1); \draw[muted!45,dashed] (3.0,0)--(3.0,2.1);
\node[font=\scriptsize,below,text=ink] at (1.0,-0.05) {$B^{p,\mathrm{I}}_{ij}$};
\node[font=\scriptsize,below,text=ink] at (3.0,-0.05) {$B^{p,\mathrm{II}}_{ij}$};
\draw[nogo,very thick,->] (2.0,0)--(2.0,2.1);
\node[nogo,font=\scriptsize,above] at (2.0,2.1) {the mean};
\node[font=\scriptsize,below,nogo] at (2.0,-0.42) {neither, and not integral};
\end{scope}
\begin{scope}[shift={(7.6,0)}]
\node[font=\scriptsize,anchor=west,text=ink] at (-0.1,3.0) {cross-entropy fits \emph{a distribution} per entry};
\draw[->,muted!70] (0,0)--(4.4,0) node[right,font=\scriptsize,text=ink]{value};
\draw[->,muted!70] (0,0)--(0,2.5);
\draw[okc,very thick,->] (1.0,0)--(1.0,1.4);
\draw[okc,very thick,->] (3.0,0)--(3.0,1.4);
\node[font=\scriptsize,below,text=ink] at (1.0,-0.05) {$B^{p,\mathrm{I}}_{ij}$};
\node[font=\scriptsize,below,text=ink] at (3.0,-0.05) {$B^{p,\mathrm{II}}_{ij}$};
\node[okc,font=\scriptsize,above] at (1.0,1.4) {$\tfrac12$};
\node[okc,font=\scriptsize,above] at (3.0,1.4) {$\tfrac12$};
\node[font=\scriptsize,below,okc] at (2.0,-0.42) {either, and both integral};
\end{scope}
\end{tikzpicture}
\caption{Why the objective matters, at one matrix entry of a reactant that admits two products. A
squared-error optimum is the posterior mean and lands between the modes, whereas a cross-entropy
optimum is the posterior itself and keeps them apart. Only the right-hand object can be sampled to
give either product, and only the right-hand object is supported on integers.}
\label{fig:bimodal}
\end{figure}
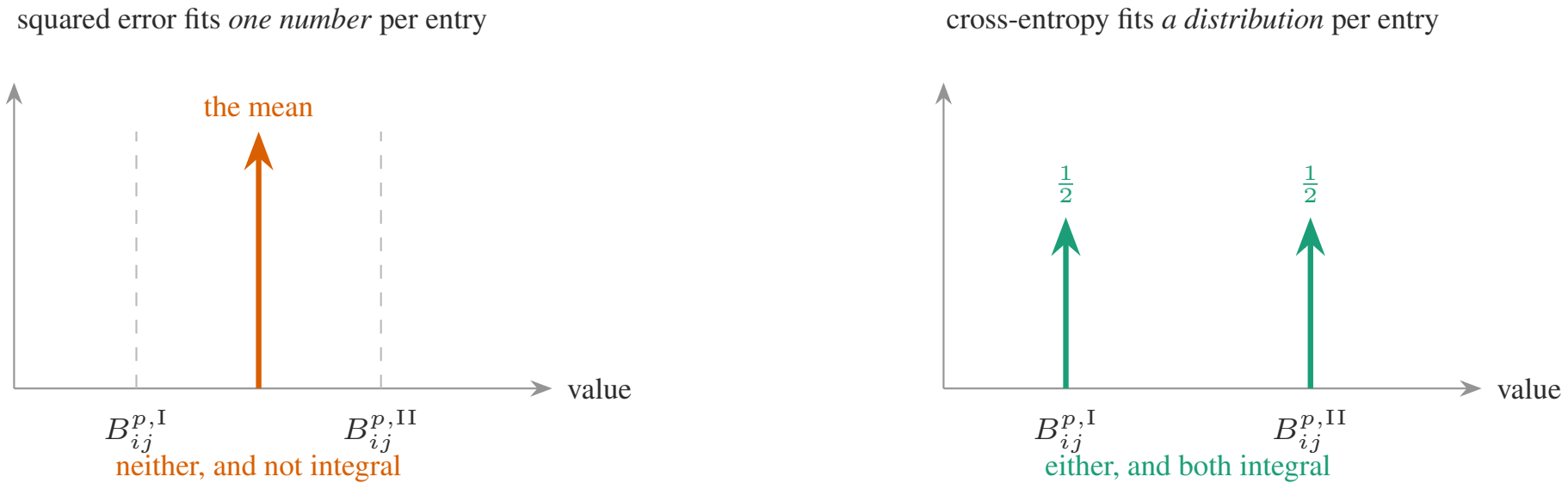

\subsection{Relation to the evidence bound}
\label{app:elbo}

The cross-entropy \eqref{eq:loss0} was written down directly, as a fit of the endpoint. It also
serves the likelihood of the product, because it has the same minimiser as an upper bound on
$-\log\mathbb{P}_\theta(B^p)$.

\textbf{The bound.} Let $\mathbb{Q}$ and $\mathbb{P}_\theta$ be the path laws of two
continuous-time Markov chains on $\Xd$ with the same initial law and with rate matrices
$u^{\mathbb{Q}}_t$ and $u^\theta_t$. The blackboard letters keep them apart from the heads. Their
divergence is~\citep{campbell2022}
\begin{equation}
\KL\big(\mathbb{Q}\,\|\,\mathbb{P}_\theta\big)=\mathbb{E}_{\mathbb{Q}}\!\left[\int_0^1\sum_{x'\ne x_t}
\left(u^\theta_t(x',x_t)-u^{\mathbb{Q}}_t(x',x_t)+u^{\mathbb{Q}}_t(x',x_t)\log\frac{u^{\mathbb{Q}}_t(x',x_t)}{u^\theta_t(x',x_t)}\right)dt\right] .
\label{eq:pathkl}
\end{equation}
The integrand compares the two chains at the current state $x_t$. Its first two terms compare their
total rates of leaving $x_t$, and the logarithm compares where they jump. We take $\mathbb{Q}$ to be
the bridge \eqref{eq:condrate}, whose final law is the point mass at $B^p$. The divergence between
the final laws is then $-\log\mathbb{P}_\theta(B^p)$, and it cannot exceed the divergence between
the path laws. Keeping the terms of \eqref{eq:pathkl} that depend on $\theta$ gives
\begin{equation}
-\log \mathbb{P}_\theta(B^p)\ \le\ \mathbb{E}_{\mathbb{Q}}\!\left[\int_0^1\sum_{x'\ne x_t}\Big(u^\theta_t(x',x_t)-u^{\mathbb{Q}}_t(x',x_t)\log u^\theta_t(x',x_t)\Big)dt\right]+\mathrm{const}.
\label{eq:bound}
\end{equation}
\textbf{The bound for Discrete FlowER.} Two facts evaluate the sums over $x'$. First, the model
changes one entry per jump. By \eqref{eq:endpointform}, with $p^{ij}_\theta$ in place of $p_{1|t}$,
it moves entry $(i,j)$ to a value $\nu\ne x_{ij}$ at rate
$\lambda_t p^{ij}_\theta(\nu\mid x,t)$. Each $p^{ij}_\theta$ normalises,
so the total rate of leaving is
\begin{equation*}
\sum_{x'\ne x_t}u^\theta_t(x',x_t)=\lambda_t\sum_{i\le j}\Big(1-p^{ij}_\theta\big((x_t)_{ij}\mid x_t,t\big)\Big).
\end{equation*}
Second, the bridge makes one kind of jump only. It moves entry $(i,j)$ to $B^p_{ij}$ at rate
$\lambda_t$, and only while that entry has not yet switched. Its sum therefore keeps one term per
unswitched entry,
\begin{equation*}
\sum_{x'\ne x_t}u^{\mathbb{Q}}_t(x',x_t)\log u^\theta_t(x',x_t)
=\lambda_t\sum_{i\le j}\ind\big[B^p_{ij}\ne(x_t)_{ij}\big]\Big(\log\lambda_t+\log p^{ij}_\theta\big(B^p_{ij}\mid x_t,t\big)\Big).
\end{equation*}
Under $\mathbb{Q}$ the state $x_t$ is drawn from the bridge \eqref{eq:bridge}. Substituting both sums
into \eqref{eq:bound} and dropping $\log\lambda_t$, which is free of $\theta$, gives
\begin{multline*}
-\log \mathbb{P}_\theta(B^p)\le\int_0^1\lambda_t\,\mathbb{E}_{x_t}\bigg[\sum_{i\le j}\Big(
\underbrace{1-p^{ij}_\theta\big((x_t)_{ij}\mid x_t,t\big)}_{\text{(i) rate of leaving }x_t}\\
\underbrace{-\,\ind\big[B^p_{ij}\ne(x_t)_{ij}\big]\log p^{ij}_\theta\big(B^p_{ij}\mid x_t,t\big)}_{\text{(ii) cross-entropy, unswitched}}\Big)\bigg]dt+\mathrm{const}.
\end{multline*}
\textbf{The minimiser of the bound.} Both terms carry $\theta$, and neither may be dropped. Term (i)
is the total rate at which the model leaves $x_t$, and it is the only term that rewards mass
\emph{at} the current value. Term (ii) is a cross-entropy against the endpoint, taken only at the
entries that have not yet switched. We fix $t$, $x_t$ and one entry $(i,j)$, and we write
$q:=p_{1|t}(\cdot\mid x_t)$ for the posterior marginal there, $p$ for the head and $x_{ij}$ for the
current value. We average the bracket over the posterior and substitute
$1-p(x_{ij})=\sum_{\nu\ne x_{ij}}p(\nu)$. The bracket at this entry becomes
\begin{equation*}
\sum_{\nu\ne x_{ij}}\Big(p(\nu)-q(\nu)\log p(\nu)\Big).
\end{equation*}
Each summand depends on one value $p(\nu)$ only and is convex in it, with derivative
$1-q(\nu)/p(\nu)$. The summands are therefore minimised separately, at $p(\nu)=q(\nu)$, which is
feasible as $\sum_{\nu\ne x_{ij}}q(\nu)\le1$. Normalisation then gives
$p(x_{ij})=1-\sum_{\nu\ne x_{ij}}q(\nu)=q(x_{ij})$. The bound is therefore minimised where
\eqref{eq:loss0} is, at $p^{ij}_\theta=p_{1|t}$ (\xref{Proposition~}{prop:dfm}). Term (i) is what makes
this so. Term (ii) alone would be minimised by a head that puts \emph{no} mass on the current value,
which is never its target.

\textbf{The bound and the implemented loss.} The loss \eqref{eq:loss0} reaches the same minimiser by
another route. It weights all times equally rather than by $\lambda_t$, and it scores \emph{every}
entry rather than only the unswitched ones, so that keeping the current value is itself a target
wherever $B^p_{ij}=(x_t)_{ij}$. The two objectives agree on what they fit and differ only in the
variance and conditioning of the gradient estimator.

\subsection{Sampling and decoding}
\label{app:dfmsampling}

We write $U_t$ for the marginal rate matrix of \eqref{eq:marg}, the array whose $(x',x)$ entry is
$\bar u_t(x',x)$. Over an update of length $1/S$ with $U_t$ held fixed, the exact transition kernel
is the matrix exponential $\exp(U_t/S)=I+U_t/S+O(S^{-2})$, and truncating it gives the Euler scheme,
which is the discrete-space analogue of an ODE solver update and a first-order case of the
tau-leaping used for continuous-time discrete models~\citep{campbell2022,gat2024}. Entrywise, with
$S$ updates on $t_n=n/S$, the model rate \eqref{eq:endpointform} with $p^{ij}_\theta$ in place of
$p_{1|t}$ gives the law of the next value of entry $(i,j)$,
\begin{equation}
\begin{aligned}
\mathrm{Law}\big(x^{(n+1)}_{ij}\big)
&=\delta_{x^{(n)}_{ij}}+\tfrac1S\lambda_{t_n}\Big(p^{ij}_\theta\big(\cdot\mid x^{(n)},t_n\big)-\delta_{x^{(n)}_{ij}}\Big)\\[2pt]
&=\big(1-\rho_n\big)\,\delta_{x^{(n)}_{ij}}+\rho_n\,p^{ij}_\theta\big(\cdot\mid x^{(n)},t_n\big),
\qquad \rho_n:=\tfrac1S\lambda_{t_n}=\tfrac{1}{S-n},
\end{aligned}
\label{eq:euler}
\end{equation}
a mixture of two distributions with weights that sum to one. The
resampling probability $\rho_n$ gets its own letter because, unlike the rate $\lambda_t$, it lies in
$[0,1]$. \emph{Read as an algorithm, this resamples entry $(i,j)$ from the endpoint distribution with
probability $\rho_n$ and leaves it untouched otherwise.} Since $\rho_0=1/S$ rises to $\rho_{S-1}=1$,
the early updates are conservative and the last one would resample every entry at once, the
divergence of $\lambda_t$ as $t\to1$ being absorbed by the discretisation. We replace that
last draw by its mode, so the chain is run for $S-1$ updates and the emitted candidate is
$\Bhat_{ij}=\argmax_{\nu}p^{ij}_\theta(\nu\mid x^{(S-1)},t_{S-1})$, whose log-probability under that
head is read off at a \emph{single} sample,
\begin{equation}
s\big(\Bhat\big)=\sum_{i\le j}\log p^{ij}_\theta\big(\Bhat_{ij}\mid x^{(S-1)},t_{S-1}\big)
=\log p_\theta\big(\Bhat\mid x^{(S-1)},t_{S-1}\big).
\label{eq:score0}
\end{equation}
The score \eqref{eq:score0} covers the last update alone. It is neither $\log p_\theta(\Bhat\mid B^r)$,
which would marginalise over the Euler paths that reach $x^{(S-1)}$, nor the probability of the
emitted candidate under the arg-max rule, which is one. It is nevertheless the only score that a
one-shot head provides, and we rank by it. Decoding is then the identity map, as $\Bhat$ is already
an integer matrix. Continuous FlowER~\citep{joung2025} instead ends its trajectory off the lattice
and must round it, with the consequences listed in \xref{\S}{sec:intro}. \xref{Figure~}{fig:paths}
contrasts the paths of the three flow models on one step.

\subsection{The algorithm}
\label{app:algo}

Equations \eqref{eq:box}, \eqref{eq:bridge}, \eqref{eq:head0}, \eqref{eq:loss0} and \eqref{eq:euler},
with the backbone and the entrywise output layer of \xref{Appendix~}{app:network}, are the whole of \textbf{Discrete FlowER}.
\xref{Algorithm~}{alg:dfm} collects its training and sampling in one place.

% integer state 0, N = 31
\def\INTsta{4,1,0,1,0,0,0,1,0,1,0,0,1,1,0,1,6,0,0,0,0,1,0,0,4,1,0,0,0,0,0,1,5,0,0,0,1,0,0,0,0,0,0,1,0,0,0,0,0}
% integer state 1, N = 32
\def\INTstb{5,1,0,1,0,0,0,1,0,1,0,0,1,1,0,1,6,0,0,0,0,1,0,0,4,1,0,0,0,0,0,1,5,0,0,0,1,0,0,0,0,0,0,1,0,0,0,0,0}
% integer state 2, N = 33
\def\INTstc{5,1,0,1,0,0,0,1,0,1,0,0,1,1,0,1,6,0,0,0,0,1,0,0,5,1,0,0,0,0,0,1,5,0,0,0,1,0,0,0,0,0,0,1,0,0,0,0,0}
% integer state 3, N = 31
\def\INTstd{5,1,0,0,0,0,0,1,0,1,0,0,1,1,0,1,6,0,0,0,0,0,0,0,5,1,0,0,0,0,0,1,5,0,0,0,1,0,0,0,0,0,0,1,0,0,0,0,0}
% continuous state t=0, N = 31.0
\def\CTSsta{4.1,1.1,-0.1,0.9,0.2,-0.2,0.1,1.1,-0.2,0.9,0.1,0.2,0.8,1.1,-0.1,0.9,6.2,-0.1,0.1,-0.1,0.1,0.9,0.1,-0.1,3.9,1.2,-0.2,0.1,0.2,0.2,0.1,1.2,5.1,0.1,-0.1,-0.2,0.8,-0.1,-0.2,0.1,-0.2,-0.2,0.1,1.1,0.1,0.1,-0.1,-0.2,0.1}
% continuous state t=0.4, N = 31.0
\def\CTSstb{4.5,1.1,-0.1,0.5,0.2,-0.2,0.1,1.1,-0.2,0.9,0.1,0.2,0.8,1.1,-0.1,0.9,6.2,-0.1,0.1,-0.1,0.1,0.5,0.1,-0.1,4.3,1.2,-0.2,0.1,0.2,0.2,0.1,1.2,5.1,0.1,-0.1,-0.2,0.8,-0.1,-0.2,0.1,-0.2,-0.2,0.1,1.1,0.1,0.1,-0.1,-0.2,0.1}
% continuous state t=0.7, N = 31.0
\def\CTSstc{4.8,1.1,-0.1,0.2,0.2,-0.2,0.1,1.1,-0.2,0.9,0.1,0.2,0.8,1.1,-0.1,0.9,6.2,-0.1,0.1,-0.1,0.1,0.2,0.1,-0.1,4.6,1.2,-0.2,0.1,0.2,0.2,0.1,1.2,5.1,0.1,-0.1,-0.2,0.8,-0.1,-0.2,0.1,-0.2,-0.2,0.1,1.1,0.1,0.1,-0.1,-0.2,0.1}
% continuous state t=1.0, N = 31.0
\def\CTSstd{5.1,1.1,-0.1,-0.1,0.2,-0.2,0.1,1.1,-0.2,0.9,0.1,0.2,0.8,1.1,-0.1,0.9,6.2,-0.1,0.1,-0.1,0.1,-0.1,0.1,-0.1,4.9,1.2,-0.2,0.1,0.2,0.2,0.1,1.2,5.1,0.1,-0.1,-0.2,0.8,-0.1,-0.2,0.1,-0.2,-0.2,0.1,1.1,0.1,0.1,-0.1,-0.2,0.1}
% ---------------------------------------------------------------------------
% One 7x7 bond--electron matrix drawn cell by cell, used for both rows of
% \xref{Figure~}{fig:paths} so that the two rows are geometrically identical and
% their columns line up.  #1 shift, #2 the 49 values row-major, #3 the cell
% font, #4 a list of 0-indexed r/c cells to outline as "already switched".
\def\bcell{0.33}
\newcommand{\Bmat}[4]{%
\begin{scope}[shift={#1}]
  \edef\bmatvals{#2}%
  \foreach \v [count=\kk from 0] in \bmatvals {
    \pgfmathtruncatemacro{\rr}{int(\kk/7)}%
    \pgfmathtruncatemacro{\cc}{int(mod(\kk,7))}%
    \pgfmathsetmacro{\xx}{\cc*\bcell}%
    \pgfmathsetmacro{\yy}{-\rr*\bcell-\bcell}%
    \pgfmathtruncatemacro{\isdia}{ifthenelse(\rr==\cc,1,0)}%
    \pgfmathtruncatemacro{\isneg}{ifthenelse(\v<0,1,0)}%
    \ifnum\isdia=1\relax
      \fill[elec!20] (\xx,\yy) rectangle ++(\bcell,\bcell);
    \fi
    \draw[muted!45,line width=0.25pt] (\xx,\yy) rectangle ++(\bcell,\bcell);
    \ifnum\isneg=1\relax
      \node[font=#3,text=nogo] at (\xx+0.5*\bcell,\yy+0.5*\bcell) {\v};
    \else
      \node[font=#3,text=ink] at (\xx+0.5*\bcell,\yy+0.5*\bcell) {\v};
    \fi
  }
  \def\bmatouts{#4}%
  \ifx\bmatouts\empty\else
    \foreach \r/\c in {#4} {
      \draw[okc,line width=0.85pt] (\c*\bcell,-\r*\bcell-\bcell) rectangle ++(\bcell,\bcell);}
  \fi
\end{scope}}

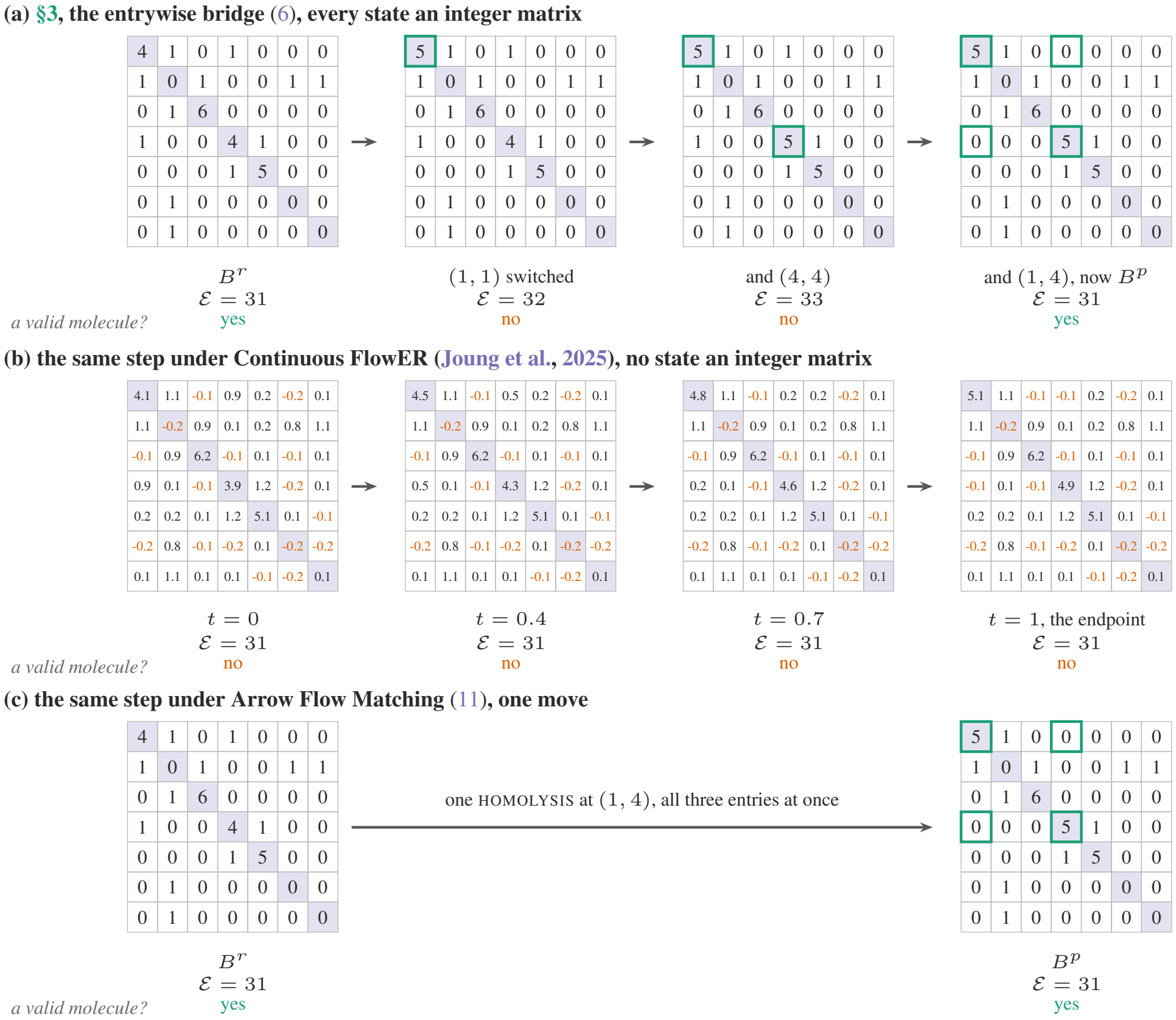
\begin{figure}[t]
\centering
\begin{tikzpicture}[font=\small,scale=0.99,every node/.append style={transform shape},
  mv/.style={-{Stealth[length=4pt]},muted!85!black,line width=0.8pt}]
% =============== (a) the discrete bridge ===============
\node[pcap,anchor=north west] at (0,0.42) {(a) \xref{\S}{sec:dfm}, the entrywise bridge \eqref{eq:bridge}, every state an integer matrix};
\Bmat{(1.40,0.04)}{\INTsta}{\tiny}{}
\Bmat{(4.45,0.04)}{\INTstb}{\tiny}{0/0}
\Bmat{(7.50,0.04)}{\INTstc}{\tiny}{0/0,3/3}
\Bmat{(10.55,0.04)}{\INTstd}{\tiny}{0/0,3/3,0/3,3/0}
\foreach \x in {3.86, 6.91, 9.96} \draw[mv] (\x,-1.12) -- (\x+0.28,-1.12);
\foreach \x/\lab/\n/\ok in {%
  2.56/{$B^r$}/{31}/{\textcolor{okc}{yes}},
  5.61/{$(1,1)$ switched}/{32}/{\textcolor{nogo}{no}},
  8.66/{and $(4,4)$}/{33}/{\textcolor{nogo}{no}},
  11.71/{and $(1,4)$, now $B^p$}/{31}/{\textcolor{okc}{yes}}} {
  \node[font=\tiny,anchor=north,text=ink] at (\x,-2.38) {\lab};
  \node[font=\tiny,anchor=north,text=ink] at (\x,-2.64) {$\Nfun=\n$};
  \node[font=\tiny,anchor=north] at (\x,-2.90) {\ok};}
\node[font=\tiny,anchor=north west,text=ink!70] at (0,-2.90) {\emph{a valid molecule?}};
% =============== (b) the continuous path ===============
\node[pcap,anchor=north west] at (0,-3.36) {(b) the same step under Continuous FlowER~\citep{joung2025}, no state an integer matrix};
\Bmat{(1.40,-3.74)}{\CTSsta}{\fontsize{4.2}{4.6}\selectfont}{}
\Bmat{(4.45,-3.74)}{\CTSstb}{\fontsize{4.2}{4.6}\selectfont}{}
\Bmat{(7.50,-3.74)}{\CTSstc}{\fontsize{4.2}{4.6}\selectfont}{}
\Bmat{(10.55,-3.74)}{\CTSstd}{\fontsize{4.2}{4.6}\selectfont}{}
\foreach \x in {3.86, 6.91, 9.96} \draw[mv] (\x,-4.90) -- (\x+0.28,-4.90);
\foreach \x/\lab in {2.56/{$t=0$}, 5.61/{$t=0.4$}, 8.66/{$t=0.7$}, 11.71/{$t=1$, the endpoint}} {
  \node[font=\tiny,anchor=north,text=ink] at (\x,-6.16) {\lab};
  \node[font=\tiny,anchor=north,text=ink] at (\x,-6.42) {$\Nfun=31$};}
\node[font=\tiny,anchor=north west,text=ink!70] at (0,-6.68) {\emph{a valid molecule?}};
\foreach \x in {2.56, 5.61, 8.66, 11.71}
  \node[font=\tiny,anchor=north,nogo] at (\x,-6.68) {no};
% =============== (c) the move bridge ===============
\node[pcap,anchor=north west] at (0,-7.10) {(c) the same step under Arrow Flow Matching \eqref{eq:movebridge}, one move};
\Bmat{(1.40,-7.48)}{\INTsta}{\tiny}{}
\Bmat{(10.55,-7.48)}{\INTstd}{\tiny}{0/0,3/3,0/3,3/0}
\draw[mv] (3.86,-8.64) -- (10.24,-8.64);
\node[font=\tiny,anchor=south,text=ink] at (7.05,-8.58) {one \textsc{homolysis} at $(1,4)$, all three entries at once};
\foreach \x/\lab in {2.56/{$B^r$}, 11.71/{$B^p$}} {
  \node[font=\tiny,anchor=north,text=ink] at (\x,-9.90) {\lab};
  \node[font=\tiny,anchor=north,text=ink] at (\x,-10.16) {$\Nfun=31$};
  \node[font=\tiny,anchor=north] at (\x,-10.42) {\textcolor{okc}{yes}};}
\node[font=\tiny,anchor=north west,text=ink!70] at (0,-10.42) {\emph{a valid molecule?}};
\end{tikzpicture}
\caption{Three ways to move a bond--electron matrix from $B^r$ to $B^p$, shown on the homolysis of
the peroxide bond of \xref{Figure~}{fig:threeviews}. Every row draws the same seven-by-seven matrix in
the same columns. The diagonal cells are tinted, and a negative value is set in orange.
\textbf{(a)} The entrywise bridge of Discrete FlowER. The three entries that the step changes switch
one at a time, and the outlined cells are those that have already switched. The order drawn is one
of six, the eight states that such orders reach are the corners of the box of
\xref{Figure~}{fig:sheet}(b), and the middle two states drawn carry $32$ and $33$ electrons.
\textbf{(b)} The path of Continuous FlowER, drawn schematically, with only the entries that the step
changes moving. $\Nfun$ is $31$ at every $t$ and every matrix is symmetric, but every entry is
fractional and the endpoint is off the lattice. \textbf{(c)} The move bridge of Arrow Flow
Matching. The same three increments form one \textsc{homolysis}, so this step has no intermediate
state and $\Nfun$ stays at $31$.}
\label{fig:paths}
\end{figure}

\begin{algorithm}[h]
\caption{Discrete FlowER, training and sampling.}
\label{alg:dfm}
\begin{algorithmic}[1]
\Statex \textbf{Training (one update).}
\State draw a step $(B^r,B^p)\sim\pi$ and a time $t\sim\mathcal{U}[0,1]$
\State draw $\xi_{ij}\sim\mathrm{Bernoulli}(t)$ independently for $i\le j$ and set
       $(x_t)_{ij}=(1-\xi_{ij})B^r_{ij}+\xi_{ij} B^p_{ij}$, mirrored to the lower triangle
       \Comment{\eqref{eq:bridgesample}}
\State form the codes $\gamma,\tilde\gamma$ from $(B^r,x_t)$, run the backbone, read off
       $p^{ij}_\theta(\cdot\mid x_t,t)$ \Comment{\eqref{eq:head0}}
\State take one optimiser update on $-\sum_{i\le j}\log p^{ij}_\theta\big(B^p_{ij}\mid x_t,t\big)$
       \Comment{\eqref{eq:loss0}}
\Statex
\Statex \textbf{Sampling (one candidate, $S-1$ draws and one arg-max).}
\State $x^{(0)}\gets B^r$
\For{$n=0,\dots,S-2$}
  \State $t_n\gets n/S$, \quad $\rho_n\gets 1/(S-n)$
  \State evaluate $p^{ij}_\theta(\cdot\mid x^{(n)},t_n)$ for every $i\le j$
  \For{$i\le j$}
    \State with probability $\rho_n$ resample $x^{(n+1)}_{ij}\sim p^{ij}_\theta(\cdot\mid x^{(n)},t_n)$,
           else $x^{(n+1)}_{ij}\gets x^{(n)}_{ij}$ \Comment{\eqref{eq:euler}}
  \EndFor
  \State mirror the upper triangle onto the lower one
\EndFor
\State $\Bhat_{ij}\gets\argmax_\nu p^{ij}_\theta(\nu\mid x^{(S-1)},t_{S-1})$ and
       $s(\Bhat)\gets\sum_{i\le j}\log p^{ij}_\theta(\Bhat_{ij}\mid x^{(S-1)},t_{S-1})$ \Comment{\eqref{eq:score0}}
\State \Return $\Bhat$, which is an integer matrix and needs no decoding
\end{algorithmic}
\end{algorithm}

\section{The limitation of the entrywise head}
\label{app:limitation}

This appendix expands \xref{\S}{sec:limitation}. \rev{On the test steps, the chains of Discrete
FlowER break conservation where its head is uncertain (\xref{Table~}{tab:chains}).}

\subsection{Proof of \xref{Theorem~}{thm:product}}
\label{app:proofthm}

\noindent\textbf{\xref{Theorem~}{thm:product}} (A product measure cannot live on the conservation
sheet)\textbf{.}\ \itshape
Let $\mu=\bigotimes_{i\le j}\mu_{ij}$ be a product measure on $\Xd$ with
$\supp\mu\subseteq\Sheet_n$ for some fixed $n$. Then every $\mu_{ij}$ is a point mass.
\upshape\par\medskip
\begin{proof}
The proof is by contradiction, and it has three stages.

\emph{Stage 1, the support is a box.} A configuration $x$ has positive probability under $\mu$
exactly when each $x_{ij}$ has positive probability under its own factor $\mu_{ij}$, because the
factors are independent. Hence
\begin{equation*}
\supp\mu=\prod_{i\le j}\supp\mu_{ij} .
\end{equation*}
The right-hand side is a product of sets, one per entry, so the support is a box. Its defining
feature is that the entries may be varied one at a time without leaving it.

\emph{Stage 2, two support points one entry apart.} Suppose, for contradiction, that some entry
$(i,j)$ is not deterministic, so that $\supp\mu_{ij}$ contains two distinct values $\nu\ne\nu'$. We
pick any $x\in\supp\mu$ with $x_{ij}=\nu$, which is possible because every other entry may take any
value in its own support. Let $x'$ agree with $x$ everywhere except at $(i,j)$, where
$x'_{ij}=\nu'$. By Stage 1, the point $x'$ also lies in $\supp\mu$. The box therefore contains two
points that differ at $(i,j)$ and nowhere else.

\emph{Stage 3, the two points have different electron counts.} $\Nfun$ is linear, so the difference
of its values at two points depends only on where they differ,
\begin{equation*}
\Nfun(x')-\Nfun(x)=\begin{cases}\nu'-\nu,&i=j,\\ 2(\nu'-\nu),&i<j,\end{cases}
\end{equation*}
by \eqref{eq:Ndef}. Neither value is zero, as $\nu'\ne\nu$, so
$\Nfun(x')\ne\Nfun(x)$. At most one of the two can equal $n$, so at least one of them lies outside
$\Sheet_n$. This contradicts $\supp\mu\subseteq\Sheet_n$.

No entry can therefore carry two values, so every $\mu_{ij}$ is a point mass.
\end{proof}

\subsection{Conservation on the training path}
\label{app:pathvar}

Discrete FlowER couples no two entries, neither in its path \eqref{eq:bridge}, nor in its head
\eqref{eq:head0}, nor in its sampler \eqref{eq:euler}. On the path, this makes the electron count
correct in expectation but not with probability one.
From \eqref{eq:bridgesample}, $(x_t)_{ij}=B^r_{ij}+\xi_{ij}\Delta_{ij}$ with
$\xi_{ij}\sim\mathrm{Bernoulli}(t)$ independent, so by linearity of $\Nfun$ and \eqref{eq:Ndef}
we have $\Nfun(x_t)-\Nfun(B^r)=\sum_i\xi_{ii}\Delta_{ii}+2\sum_{i<j}\xi_{ij}\Delta_{ij}$ and
\begin{align}
\mathbb{E}\big[\Nfun(x_t)\big]-\Nfun(B^r)
&=t\Big(\sum_i\Delta_{ii}+2\sum_{i<j}\Delta_{ij}\Big)=t\Nfun(\Delta)=0 , \rsn{linearity of expectation, then \eqref{eq:Ndef}}
\label{eq:Nmean}\\
\Var\big[\Nfun(x_t)\big]
&=t\big(1-t\big)\Big(\sum_i\Delta_{ii}^2+4\sum_{i<j}\Delta_{ij}^2\Big)>0 .
\rsn{independence, and $\Var[\xi_{ij}]=t(1{-}t)$; positive for $0<t<1$ and $\Delta\ne0$}
\label{eq:Nvar}
\end{align}
Only the \emph{first moment} is correct. A six-entry step, with three bonds formed and three broken,
has $|\Delta_{ij}|=1$ at each of six off-diagonal entries, so that the bracket of \eqref{eq:Nvar} is
$4\cdot6=24$ and the standard deviation at $t=\tfrac12$ is
$\sqrt6\approx2.4$ electrons. Such a state conserves exactly when as many
formed as broken entries have switched, which, averaged over $t$, happens with probability
$\sum_\kappa\binom{3}{\kappa}^2(2\kappa)!\,(6-2\kappa)!/7!=\tfrac{2304}{5040}$. About half of the states on which the
network is trained therefore carry the wrong electron count. \xref{Figure~}{fig:paths}(a) draws one
trajectory of this kind on a three-entry step.

\subsection{Repair at the end}
\label{app:repair}

Imposing the constraint only at decoding, by filtering or projecting the output, delivers a valid
candidate at two costs. Filtering censors a distribution that was never shaped by the constraint, so
the model spends parameters on candidates that it will never be allowed to emit, and the retained
mass is not the conditional that the training objective fitted. Projection maps an inadmissible
candidate onto an admissible one by a rule that the network never saw, so the emitted law is the
model pushed through an untrained map, which is neither the fitted conditional nor a calibrated
approximation to it. Neither device touches the intermediate states, which still carry the wrong
electron count (\xref{Figure~}{fig:paths}a). \xref{\S}{sec:cons} removes both costs by moving the
constraint into the support of the elementary event, so that it holds at every move.

\subsection{The two ends of the dichotomy}
\label{app:dichot}

\xref{Theorem~}{thm:product} is a dichotomy rather than a bound, so we draw both of its ends on the
same axes. \xref{Figure~}{fig:dichotomy} does this on the three entries that the step of
\xref{Figure~}{fig:paths} touches. Their values are $x_{11}=4$, $x_{44}=4$ and $x_{14}=1$ at the
reactant and $5$, $5$ and $0$ at the product, so the sheet within these three entries is
$x_{11}+x_{44}+2x_{14}=10$. Panel (a) is the head that the theorem permits, and panel (b) is what
any spread costs. Panel (c) is the head that \xref{\S}{sec:cons} builds, which is neither of the two,
as it is not a product measure at all.

% ---- one factor marginal: #1 shift, #2 subscript, #3 first tick, #4 bars as idx/height/label
\newcommand{\mchart}[4]{%
\begin{scope}[shift={#1}]
  \draw[muted!60,line width=0.5pt] (0.02,0) -- (1.42,0);
  \foreach \k in {1,...,5}{\pgfmathtruncatemacro{\lab}{#3+\k-1}
    \node[font=\tiny,text=muted!80!black] at ({0.28*\k-0.10},-0.24) {\lab};}
  \foreach \i/\h/\l in {#4}{
    \fill[okc] ({0.28*\i-0.20},0) rectangle ({0.28*\i},\h);
    \node[font=\tiny,text=okc,anchor=south,inner sep=0.8pt] at ({0.28*\i-0.10},\h) {\l};}
  \node[font=\scriptsize,text=ink,anchor=south] at (0.70,1.16) {$\mu_{#2}$};
\end{scope}}
% ---- the induced electron count: #1 shift, #2 bars as idx/height/label/colour
\newcommand{\nchart}[2]{%
\begin{scope}[shift={#1}]
  \draw[muted!60,line width=0.5pt] (0.02,0) -- (1.98,0);
  \foreach \k in {1,...,5}{\pgfmathtruncatemacro{\lab}{7+\k}
    \node[font=\tiny,text=muted!80!black] at ({0.36*\k-0.14},-0.24) {\lab};}
  \foreach \i/\h/\l/\c in {#2}{
    \fill[\c] ({0.36*\i-0.26},0) rectangle ({0.36*\i-0.02},\h);
    \node[font=\tiny,text=\c,anchor=south,inner sep=0.8pt] at ({0.36*\i-0.14},\h) {\l};}
\end{scope}}

\begin{figure}[t]
\centering
\begin{tikzpicture}[font=\small,scale=0.96,every node/.append style={transform shape}]
% =============================== (a) ===============================
\node[anchor=north west,pcap] at (0,0.34) {(a) the head the theorem permits};
\node[anchor=north west,font=\tiny,text=ink!75,align=left,text width=4.3cm] at (0,-0.06)
 {Every factor a point mass. The other $25$ entries look the same.};
\mchart{(0.10,-2.30)}{11}{2}{3/1.00/{$1$}}
\mchart{(1.55,-2.30)}{44}{2}{4/1.00/{$1$}}
\mchart{(3.00,-2.30)}{14}{0}{1/1.00/{$1$}}
\node[anchor=north,font=\tiny,text=ink!70] at (2.20,-2.72) {the electron count this induces};
\nchart{(1.20,-4.10)}{3/1.00/{$1$}/okc}
\node[anchor=north west,font=\tiny,text=ink!75,align=left,text width=4.3cm] at (0,-4.50)
 {All the mass is on the sheet, and on one point of it. The head puts probability $1$ on $B^p$ and
 its entropy is zero at every entry, so it cannot report that a step might go two ways, and it
 is a lookup table rather than a distribution.};
% =============================== (b) ===============================
\node[anchor=north west,pcap] at (4.72,0.34) {(b) what any spread costs};
\node[anchor=north west,font=\tiny,text=ink!75,align=left,text width=4.3cm] at (4.72,-0.06)
 {The same three entries under the entrywise bridge at $t=\tfrac12$, each switched independently.};
\mchart{(4.82,-2.30)}{11}{2}{3/0.50/{$\tfrac12$},4/0.50/{$\tfrac12$}}
\mchart{(6.27,-2.30)}{44}{2}{3/0.50/{$\tfrac12$},4/0.50/{$\tfrac12$}}
\mchart{(7.72,-2.30)}{14}{0}{1/0.50/{$\tfrac12$},2/0.50/{$\tfrac12$}}
\node[anchor=north,font=\tiny,text=ink!70] at (6.92,-2.72) {the electron count this induces};
\nchart{(5.92,-4.10)}{1/0.25/{$\tfrac18$}/nogo,2/0.50/{$\tfrac28$}/nogo,3/0.50/{$\tfrac28$}/okc,4/0.50/{$\tfrac28$}/nogo,5/0.25/{$\tfrac18$}/nogo}
\node[anchor=north west,font=\tiny,text=ink!75,align=left,text width=4.3cm] at (4.72,-4.50)
 {Each marginal is still centred on the right value, and the eight equally likely joint outcomes
 are the corners of the box of \xref{Figure~}{fig:sheet}(b). Two of them carry $10$ electrons, so the
 count is exact in expectation and wrong on three draws in four.};
% =============================== (c) ===============================
\node[anchor=north west,pcap] at (9.44,0.34) {(c) the head of \xref{\S}{sec:cons}};
\node[anchor=north west,font=\tiny,text=ink!75,align=left,text width=4.3cm] at (9.44,-0.06)
 {One softmax over the moves admissible at $B^r$, here three of them with probabilities
  $0.5$, $0.3$, $0.2$.};
\mchart{(9.54,-2.30)}{11}{2}{1/0.20/{.2},3/0.50/{.5},4/0.30/{.3}}
\mchart{(10.99,-2.30)}{44}{2}{3/0.20/{.2},4/0.30/{.3},5/0.50/{.5}}
\mchart{(12.44,-2.30)}{14}{0}{1/0.80/{.8},3/0.20/{.2}}
\node[anchor=north,font=\tiny,text=ink!70] at (11.64,-2.72) {the electron count this induces};
\nchart{(10.64,-4.10)}{3/1.00/{$1$}/okc}
\node[anchor=north west,font=\tiny,text=ink!75,align=left,text width=4.3cm] at (9.44,-4.50)
 {Every marginal now carries two or three values, so the head has entropy everywhere, and the
 electron count is still a point mass. There is no contradiction with the theorem, because the
 three outcomes $(4,6,0)$, $(5,5,0)$ and $(2,4,2)$ are not the corners of a box. The joint
 distribution is not a product of its marginals, and it is the move alphabet that makes it so.};
\end{tikzpicture}
\caption{The two ends of the dichotomy that \xref{Theorem~}{thm:product} forces, and the third
possibility that changing the elementary event opens, on the three entries that the step of
\xref{Figure~}{fig:paths} touches. The diagonal alphabets $\{0,\dots,14\}$ are drawn truncated, and all
three electron-count axes are on one scale. \textbf{(a)} The conclusion of the theorem drawn, where
exact conservation is available to a factorised head at the price of the spread of every factor.
\textbf{(b)} The entrywise bridge of Discrete FlowER at $t=\tfrac12$. \textbf{(c)} The move head
\eqref{eq:head}, whose support lies on $\Nfun=10$ while its marginals are spread out.}
\label{fig:dichotomy}
\end{figure}
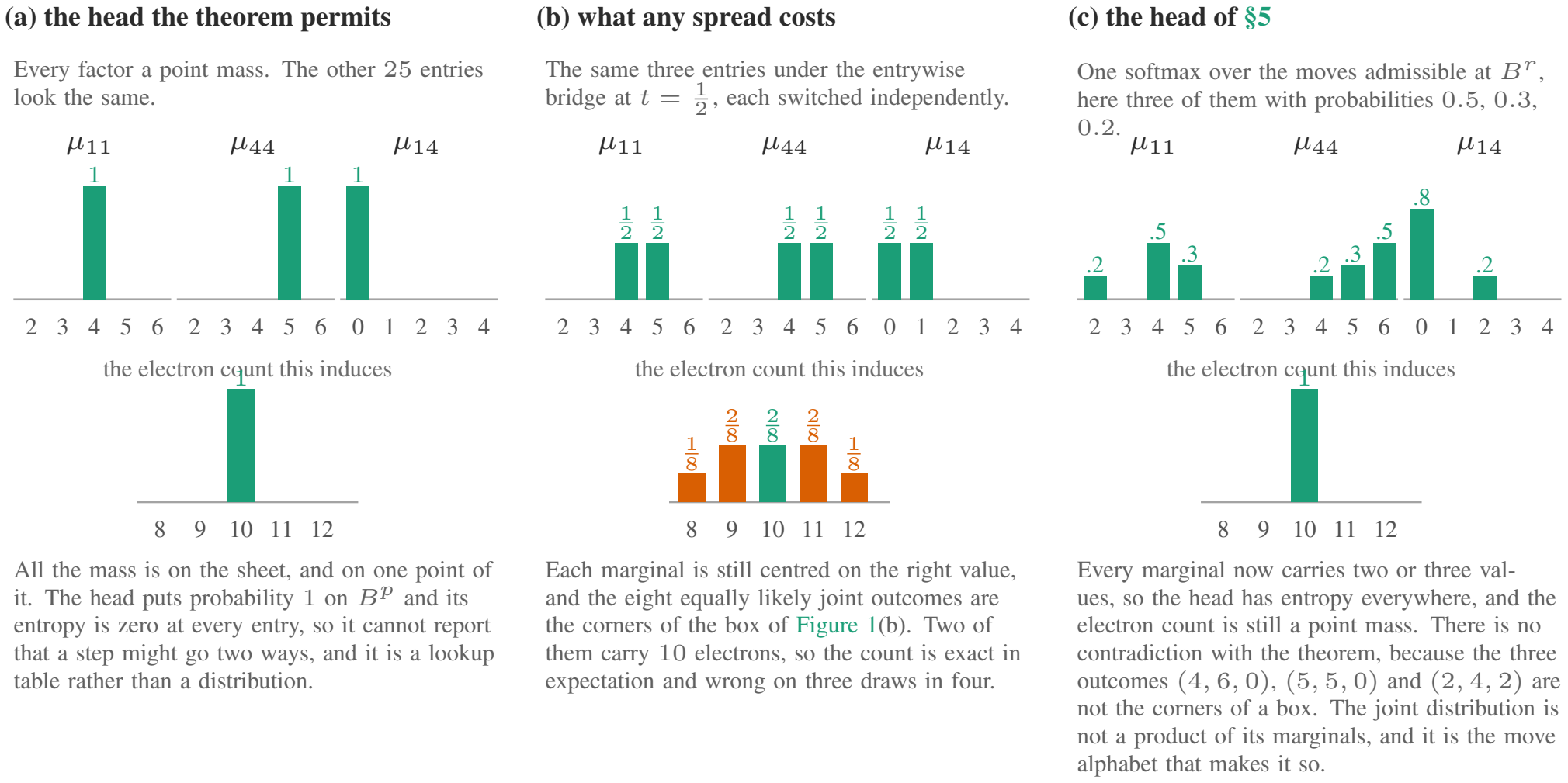

\section{The move alphabet}
\label{app:alphabet}

This appendix expands the move alphabet of \xref{\S}{sec:cons}.

\subsection{The arrow identity}
\label{app:arrow}

The diagonal of the matrix counts electrons and everything off it counts pairs
(\xref{Figure~}{fig:threeviews}), so one pair changes a diagonal entry by two units and an off-diagonal
entry by one. Let $\mathbf{1}_{ij}$ be the symmetric unit matrix at entry $(i,j)$, a $1$ there and
zeros elsewhere, which off the diagonal means a $1$ at $(i,j)$ \emph{and} at $(j,i)$, as these are
one entry and not two. By \eqref{eq:Ndef}, $\Nfun(\mathbf{1}_{ii})=1$ and $\Nfun(\mathbf{1}_{ij})=2$
for $i<j$. The matrix $E_{ij}$ of one pair placed at entry $(i,j)$ is therefore
\begin{equation}
E_{ii}:=2\,\mathbf{1}_{ii},\qquad E_{ij}:=\mathbf{1}_{ij}\ \ (i<j),
\qquad\text{so that}\qquad
\Nfun(E_{ij})=2\ \ \text{for all}\ i\le j ,
\label{eq:quantum}
\end{equation}
which says that one pair is worth two electrons \emph{wherever it sits}. An arrow transfers one pair
from a source entry $(i,j)$ to a sink entry $(i',j')$,
\begin{equation}
A=E_{i'j'}-E_{ij}
\qquad\Longrightarrow\qquad
\Nfun(A)=2-2=0 .
\label{eq:arrow}
\end{equation}
The implication follows from the
linearity of $\Nfun$ and from \eqref{eq:quantum} at both entries. Conservation is therefore not a
constraint imposed on the arrow. \emph{It is an identity forced by the arrow having a tail and a
head that carry the same quantum}, which is the mathematical content of the drawing convention of
chemists. Nothing about which entries these are, which molecule it is, or how large $N$ is enters the
argument. The first two move types of \xref{\S}{sec:cons} are arrows, namely
\textsc{lone}$\to$\textsc{bond} from $(i,i)$ to $(i,j)$ and \textsc{bond}$\to$\textsc{lone} from
$(i,j)$ to $(j,j)$, so for them \eqref{eq:rowsum} is \eqref{eq:arrow} written out.

\xref{Figure~}{fig:arrow} writes two steps of the reactant of \xref{Figure~}{fig:threeviews} out in
this form. The first is an arrow, the heterolysis of the $\mathrm{C}_2{-}\mathrm{Cl}_3$ bond, so it is
\eqref{eq:arrow} with the bond entry as the source and the diagonal entry of chlorine as the sink. The
second is a homolysis, which is not an arrow, as it sends one electron to each end of the broken bond.
In both steps the entries that change carry different units. A bond entry counts pairs and a diagonal
entry counts electrons, so the increments differ, and the electron count cancels because a pair is
worth two electrons at every entry. The total pair counts $c_i$ of \eqref{eq:peratom} do not cancel.
They pass from atom to atom, and keeping them within the capacities is the task of the table $\Tab$ of
\xref{\S}{sec:cons}, not of the algebra. The pattern of the three entries that change is what
\xref{\S}{sec:cons} turns into the move alphabet.
\begin{figure}[t]
\centering
\resizebox{\textwidth}{!}{%
\begin{tikzpicture}[font=\small]
% ---- column titles --------------------------------------------------------------------
\foreach \x/\t in {0/what a chemist draws,5.10/{$\Delta=B^p-B^r$},9.35/{electron count, entry by entry},
  13.95/{total pair count, atom by atom}}
  \node[pcap,anchor=south west] at (\x,0.35) {\t};
% ===================== (a) one arrow ====================================================
\node[font=\scriptsize,anchor=north west,text=ink] at (0,0.05) {(a) one arrow, \textsc{bond}$\to$\textsc{lone} at $(\mathrm{C}_2,\mathrm{Cl}_3)$};
\begin{scope}[shift={(0.55,-1.70)},scale=0.86,every node/.append style={transform shape}]
  \node[Xatom] (cl) at (0,0) {Cl$_3$}; \node[Catom] (c2) at (1.30,0) {C$_2$};
  \draw[bnd] (cl)--(c2);
  \lp{cl}{90,180,270}{0.58}
  \draw[pairarrow] (0.66,-0.10) .. controls (0.70,-0.48) and (0.58,-0.62) .. (0.44,-0.52);
  \node[font=\small,text=muted!90!black] at (2.10,0) {$\Rightarrow$};
  \node[Xatom] (cl2) at (2.95,0) {Cl$_3$}; \node[Catom] (c2b) at (4.30,0) {C$_2$};
  \lp{cl2}{45,135,225,315}{0.58}
  \node[tag,nogo] at (2.95,-0.80) {$\mathrm{Cl}^-$};
  \node[tag,nogo] at (4.30,-0.80) {$\mathrm{C}^+$};
\end{scope}
\matrix (A) [bemate,anchor=north west] at (5.10,-0.25) {
  |[draw=none,hdr]| \& |[draw=none,hdr]| O$_1$ \& |[draw=none,hdr]| C$_2$ \& |[draw=none,hdr]| Cl$_3$ \& |[draw=none,hdr]| O$_4$ \& |[draw=none,hdr]| O$_5$ \& |[draw=none,hdr]| H$_6$ \& |[draw=none,hdr]| H$_7$ \\
  |[draw=none,hdr]| O$_1$  \& \& \& \& \& \& \& \\
  |[draw=none,hdr]| C$_2$  \& \& \& $-1$ \& \& \& \& \\
  |[draw=none,hdr]| Cl$_3$ \& \& $-1$ \& $+2$ \& \& \& \& \\
  |[draw=none,hdr]| O$_4$  \& \& \& \& \& \& \& \\
  |[draw=none,hdr]| O$_5$  \& \& \& \& \& \& \& \\
  |[draw=none,hdr]| H$_6$  \& \& \& \& \& \& \& \\
  |[draw=none,hdr]| H$_7$  \& \& \& \& \& \& \& \\
};
\shadediag{A}{8}
\cellbox{A}{4}{4}{elec!75!black}\cellbox{A}{3}{4}{pairc}\cellbox{A}{4}{3}{pairc}
\node[anchor=north west,font=\scriptsize,inner sep=0pt] at (9.35,-0.45) {%
  \begin{tabular}{@{}lrlr@{}}
  entry & $\delta x$ & counted & $\delta\Nfun$ \\ \midrule
  \textcolor{elec!75!black}{$(\mathrm{Cl}_3,\mathrm{Cl}_3)$} & $+2$ & once & $+2$ \\
  \textcolor{pairc}{$(\mathrm{C}_2,\mathrm{Cl}_3)$} & $-1$ & twice & $-2$ \\ \midrule
  & & sum & $\mathbf{0}$
  \end{tabular}};
\node[anchor=north west,font=\scriptsize,inner sep=0pt] at (13.95,-0.45) {%
  \begin{tabular}{@{}lrrrc@{}}
  atom & $\tfrac12\delta x_{ii}$ & $\delta\beta_i$ & $\delta c_i$ & $c_i$ \\ \midrule
  $\mathrm{Cl}_3$ & $+1$ & $-1$ & $0$ & $4\to4$ \\
  $\mathrm{C}_2$ & $0$ & $-1$ & $\textcolor{nogo}{-1}$ & $4\to3$
  \end{tabular}};
% ===================== (b) two fish-hooks ===============================================
\begin{scope}[yshift=-4.35cm]
\node[font=\scriptsize,anchor=north west,text=ink] at (0,0.05) {(b) two fish-hooks, \textsc{homolysis} at $(\mathrm{O}_1,\mathrm{O}_4)$};
\begin{scope}[shift={(0.80,-1.70)},scale=0.75,every node/.append style={transform shape}]
  \node[Oatom] (o1) at (0,0) {O$_1$}; \node[Oatom] (o4) at (1.50,0) {O$_4$};
  \draw[bnd] (o1)--(o4);
  \draw[bnd] (o1)--(-0.60,0); \node[tag,anchor=east,text=ink] at (-0.62,0) {C$_2$};
  \draw[bnd] (o4)--(2.10,0); \node[tag,anchor=west,text=ink] at (2.12,0) {O$_5$};
  \lp{o1}{240,300}{0.58} \lp{o4}{240,300}{0.58}
  \draw[hook] (0.72,0.10) .. controls (0.66,0.52) and (0.34,0.64) .. (0.12,0.54);
  \draw[hook] (0.78,0.10) .. controls (0.84,0.52) and (1.16,0.64) .. (1.38,0.54);
  \node[font=\small,text=muted!90!black] at (2.95,0) {$\Rightarrow$};
  \node[Oatom] (p1) at (3.70,0) {O$_1$}; \node[Oatom] (p4) at (5.20,0) {O$_4$};
  \lp{p1}{240,300}{0.58} \lp{p4}{240,300}{0.58}
  \node[el] at ($(p1)+(0,0.55)$) {}; \node[el] at ($(p4)+(0,0.55)$) {};
  \node[tag,nogo] at (4.45,-0.95) {two radicals};
\end{scope}
\matrix (D) [bemate,anchor=north west] at (5.10,-0.25) {
  |[draw=none,hdr]| \& |[draw=none,hdr]| O$_1$ \& |[draw=none,hdr]| C$_2$ \& |[draw=none,hdr]| Cl$_3$ \& |[draw=none,hdr]| O$_4$ \& |[draw=none,hdr]| O$_5$ \& |[draw=none,hdr]| H$_6$ \& |[draw=none,hdr]| H$_7$ \\
  |[draw=none,hdr]| O$_1$  \& $+1$ \& \& \& $-1$ \& \& \& \\
  |[draw=none,hdr]| C$_2$  \& \& \& \& \& \& \& \\
  |[draw=none,hdr]| Cl$_3$ \& \& \& \& \& \& \& \\
  |[draw=none,hdr]| O$_4$  \& $-1$ \& \& \& $+1$ \& \& \& \\
  |[draw=none,hdr]| O$_5$  \& \& \& \& \& \& \& \\
  |[draw=none,hdr]| H$_6$  \& \& \& \& \& \& \& \\
  |[draw=none,hdr]| H$_7$  \& \& \& \& \& \& \& \\
};
\shadediag{D}{8}
\cellbox{D}{2}{2}{elec!75!black}\cellbox{D}{5}{5}{elec!75!black}\cellbox{D}{2}{5}{pairc}\cellbox{D}{5}{2}{pairc}
\node[anchor=north west,font=\scriptsize,inner sep=0pt] at (9.35,-0.45) {%
  \begin{tabular}{@{}lrlr@{}}
  entry & $\delta x$ & counted & $\delta\Nfun$ \\ \midrule
  \textcolor{elec!75!black}{$(\mathrm{O}_1,\mathrm{O}_1)$} & $+1$ & once & $+1$ \\
  \textcolor{elec!75!black}{$(\mathrm{O}_4,\mathrm{O}_4)$} & $+1$ & once & $+1$ \\
  \textcolor{pairc}{$(\mathrm{O}_1,\mathrm{O}_4)$} & $-1$ & twice & $-2$ \\ \midrule
  & & sum & $\mathbf{0}$
  \end{tabular}};
\node[anchor=north west,font=\scriptsize,inner sep=0pt] at (13.95,-0.45) {%
  \begin{tabular}{@{}lrrrc@{}}
  atom & $\tfrac12\delta x_{ii}$ & $\delta\beta_i$ & $\delta c_i$ & $c_i$ \\ \midrule
  $\mathrm{O}_1$ & $+\tfrac12$ & $-1$ & $\textcolor{nogo}{-\tfrac12}$ & $4\to3\tfrac12$ \\
  $\mathrm{O}_4$ & $+\tfrac12$ & $-1$ & $\textcolor{nogo}{-\tfrac12}$ & $4\to3\tfrac12$
  \end{tabular}};
\end{scope}
\end{tikzpicture}}
\caption{Two steps of the reactant of \xref{Figure~}{fig:threeviews}, written out in the same four
columns. (a) The heterolysis of the $\mathrm{C}_2{-}\mathrm{Cl}_3$ bond, one arrow that moves a pair.
(b) The homolysis of the $\mathrm{O}_1{-}\mathrm{O}_4$ bond, two fish-hooks that move one electron
each. From left to right, what a chemist draws, the matrix $\Delta$, its electron count entry by
entry, and the total pair count \eqref{eq:peratom} atom by atom. Purple marks diagonal entries and
pink marks bond entries, as in \xref{Figure~}{fig:threeviews}, and $\Delta$ is zero at every entry left
blank. The electron count sums to zero in both steps, and by \eqref{eq:quantum} it would for any pair
of entries. The total pair count does not. It falls at $\mathrm{C}_2$ in (a) and at both oxygens in
(b), and whether the new values are allowed is decided by the table $\Tab$, not by the algebra.}
\label{fig:arrow}
\end{figure}

\subsection{The bond migration}
\label{app:migration}

\begin{remark}[The bond migration is a composition]
\label{rem:migration}
The third arrow type of chemists is the \emph{bond migration}, in which a pair moves from the bond
$(i,j)$ to an adjacent bond $(j,l)$ that shares one atom with it. It is not in the alphabet, as it
is named by an atom \emph{triple} and would force the network to score a ragged set of candidates. It is
also unnecessary, being the composition of two moves that are already present,
\begin{equation*}
\underbrace{(i,j)\to(j,j)}_{\textsc{bond}\to\textsc{lone}}
\ \text{then}\
\underbrace{(j,j)\to(j,l)}_{\textsc{lone}\to\textsc{bond}}
\quad\Longrightarrow\quad
\delta x_{ij}=-1,\ \ \delta x_{jj}=2-2=0,\ \ \delta x_{jl}=+1 ,
\end{equation*}
which is the migration. The price is that the intermediate state, in which the pair sits on
$j$ as a lone pair before moving on, has to be a state that the chain is allowed to occupy, and the
cost in path length is one extra move per migration. The expansion also provides something that the
alphabet was not designed for. \xref{Appendix~}{app:jam} shows that splitting the migration in two is
exactly what unlocks the concerted steps, which as single arrows cannot be started at all.
\end{remark}

\noindent \xref{Figure~}{fig:bridge} carries a real test step through both readings. The step contains
two migrations, and the figure shows the intermediate state that each expansion adds.
\begin{figure}[tp]
\centering
\resizebox{\textwidth}{!}{%
\begin{tikzpicture}[font=\small,
  mv/.style={-{Stealth[length=4.5pt]},ink!65,line width=0.9pt}]
% ================= (a) what a chemist draws =================
\node[font=\scriptsize\bfseries,anchor=north west] at (0,10.05)
  {(a) what a chemist draws,
  $\mathrm{HC(O)O{-}CH_2^{\bullet}}\longrightarrow\mathrm{CH_2{=}O}+{}^{\bullet}\mathrm{CH{=}O}$:
  two bond migrations};
\begin{scope}[shift={(1.35,8.35)},scale=0.86,every node/.append style={transform shape}]
  \node[Catom] (a1) at (0,0) {C$_1$};  \node[Oatom] (a2) at (-1.00,0.85) {O$_2$};
  \node[Oatom] (a3) at (1.15,-0.62) {O$_3$}; \node[Catom] (a4) at (2.30,0) {C$_4$};
  \node[Hatom,minimum size=5.8mm] (a6) at (2.30,1.05) {H$_6$};
  \draw[bnd,double,double distance=1.4pt] (a1)--(a2);
  \draw[bnd] (a1)--(a3); \draw[bnd] (a3)--(a4); \draw[bnd] (a4)--(a6);
  \lp{a3}{250,320}{0.55} \node[el] at ($(a4)+(0.58,-0.30)$) {};
  \draw[pairarrow] (0.62,-0.22) .. controls (0.85,0.22) and (1.45,0.22) .. (1.68,-0.22);
  \draw[pairarrow] (2.18,0.52) .. controls (1.95,0.95) and (1.45,0.95) .. (1.22,0.62);
\end{scope}
\node[font=\small,text=muted!90!black] at (4.95,8.35) {$\Longrightarrow$};
\begin{scope}[shift={(6.55,8.35)},scale=0.86,every node/.append style={transform shape}]
  \node[Catom] (b1) at (0,0) {C$_1$};  \node[Oatom] (b2) at (-1.00,0.85) {O$_2$};
  \node[Oatom] (b3) at (1.15,-0.62) {O$_3$}; \node[Catom] (b4) at (2.30,0) {C$_4$};
  \node[Hatom,minimum size=5.8mm] (b6) at (0.55,1.05) {H$_6$};
  \draw[bnd,double,double distance=1.4pt] (b1)--(b2);
  \draw[bnd,double,double distance=1.4pt] (b3)--(b4);
  \draw[bnd] (b1)--(b6);
  \lp{b3}{250,320}{0.55} \node[el] at ($(b4)+(0.58,-0.30)$) {};
\end{scope}
\node[anchor=north west,font=\scriptsize,align=left,text width=5.4cm] at (10.10,9.45)
  {Each arrow moves a pair from one bond to an adjacent bond, so it is named by an atom triple and
   is not a move of the alphabet. Panel (b) replaces each arrow by two moves at the shared atom,
   $\mathrm{O}_3$ for the first and $\mathrm{H}_6$ for the second.};
\node[font=\scriptsize\bfseries,anchor=north west] at (0,6.95)
  {(b) what the alphabet does: $m=4$ moves through three intermediates, five states};
% ================= x0 =================
\begin{scope}[shift={(1.35,5.05)},scale=0.86,every node/.append style={transform shape}]
  \node[Catom] (u1) at (0,0) {C$_1$};  \node[Oatom] (u2) at (-1.00,0.85) {O$_2$};
  \node[Oatom] (u3) at (1.15,-0.62) {O$_3$}; \node[Catom] (u4) at (2.30,0) {C$_4$};
  \node[Hatom,minimum size=5.8mm] (u6) at (2.30,1.05) {H$_6$};
  \draw[bnd,double,double distance=1.4pt] (u1)--(u2);
  \draw[bnd] (u1)--(u3); \draw[bnd] (u3)--(u4); \draw[bnd] (u4)--(u6);
  \lp{u3}{250,320}{0.55} \node[el] at ($(u4)+(0.58,-0.30)$) {};
  \node[font=\scriptsize,anchor=north] at (0.65,-1.55) {$B^r$};
\end{scope}
% ================= x1 =================
\begin{scope}[shift={(6.55,5.05)},scale=0.86,every node/.append style={transform shape}]
  \node[Catom] (v1) at (0,0) {C$_1$};  \node[Oatom] (v2) at (-1.00,0.85) {O$_2$};
  \node[Oatom] (v3) at (1.15,-0.62) {O$_3$}; \node[Catom] (v4) at (2.30,0) {C$_4$};
  \node[Hatom,minimum size=5.8mm] (v6) at (2.30,1.05) {H$_6$};
  \draw[bnd,double,double distance=1.4pt] (v1)--(v2);
  \draw[bnd] (v3)--(v4); \draw[bnd] (v4)--(v6);
  \lp{v3}{180,250,320}{0.55} \node[el] at ($(v4)+(0.58,-0.30)$) {};
  \node[font=\scriptsize,anchor=north] at (0.65,-1.55) {$x_{1}$};
\end{scope}
% ================= x2 =================
\begin{scope}[shift={(11.75,5.05)},scale=0.86,every node/.append style={transform shape}]
  \node[Catom] (w1) at (0,0) {C$_1$};  \node[Oatom] (w2) at (-1.00,0.85) {O$_2$};
  \node[Oatom] (w3) at (1.15,-0.62) {O$_3$}; \node[Catom,draw=nogo] (w4) at (2.30,0) {C$_4$};
  \node[Hatom,minimum size=5.8mm] (w6) at (2.30,1.05) {H$_6$};
  \draw[bnd,double,double distance=1.4pt] (w1)--(w2);
  \draw[bnd,double,double distance=1.4pt,nogo] (w3)--(w4); \draw[bnd] (w4)--(w6);
  \lp{w3}{250,320}{0.55} \node[el] at ($(w4)+(0.58,-0.30)$) {};
  \node[font=\tiny,nogo,anchor=west] at ($(w4)+(0.40,0.45)$) {$c_{\mathrm{C}_4}=4.5$};
  \node[font=\scriptsize,anchor=north] at (0.65,-1.55) {$x_{2}$};
\end{scope}
% ================= x3 =================
\begin{scope}[shift={(1.35,1.95)},scale=0.86,every node/.append style={transform shape}]
  \node[Catom] (y1) at (0,0) {C$_1$};  \node[Oatom] (y2) at (-1.00,0.85) {O$_2$};
  \node[Oatom] (y3) at (1.15,-0.62) {O$_3$}; \node[Catom] (y4) at (2.30,0) {C$_4$};
  \node[Hatom,minimum size=5.8mm] (y6) at (2.30,1.15) {H$_6^{-}$};
  \draw[bnd,double,double distance=1.4pt] (y1)--(y2);
  \draw[bnd,double,double distance=1.4pt] (y3)--(y4);
  \lp{y3}{250,320}{0.55} \node[el] at ($(y4)+(0.58,-0.30)$) {};
  \lp{y6}{0}{0.48}
  \node[font=\scriptsize,anchor=north] at (0.65,-1.55) {$x_{3}$};
\end{scope}
% ================= x4 =================
\begin{scope}[shift={(6.55,1.95)},scale=0.86,every node/.append style={transform shape}]
  \node[Catom] (z1) at (0,0) {C$_1$};  \node[Oatom] (z2) at (-1.00,0.85) {O$_2$};
  \node[Oatom] (z3) at (1.15,-0.62) {O$_3$}; \node[Catom] (z4) at (2.30,0) {C$_4$};
  \node[Hatom,minimum size=5.8mm] (z6) at (0.55,1.05) {H$_6$};
  \draw[bnd,double,double distance=1.4pt] (z1)--(z2);
  \draw[bnd,double,double distance=1.4pt] (z3)--(z4);
  \draw[bnd] (z1)--(z6);
  \lp{z3}{250,320}{0.55} \node[el] at ($(z4)+(0.58,-0.30)$) {};
  \node[font=\scriptsize,anchor=north] at (0.65,-1.55) {$B^p$};
\end{scope}
% ================= the move arrows =================
\draw[mv] (4.05,5.05) -- (4.95,5.05);
\node[font=\tiny,anchor=south,align=center] at (4.50,5.18) {\textsc{bond}$\to$\textsc{lone}\\$(\mathrm{C}_1,\mathrm{O}_3)$};
\draw[mv] (9.25,5.05) -- (10.15,5.05);
\node[font=\tiny,anchor=south,align=center] at (9.70,5.18) {\textsc{lone}$\to$\textsc{bond}\\$(\mathrm{O}_3,\mathrm{C}_4)$};
\draw[mv,rounded corners=4pt] (14.55,4.05) -- (15.25,4.05) -- (15.25,3.30) -- (0.06,3.30) -- (0.06,1.95) -- (0.95,1.95);
\node[font=\tiny,anchor=south,align=center] at (9.60,3.36) {\textsc{bond}$\to$\textsc{lone} $(\mathrm{C}_4,\mathrm{H}_6)$};
\draw[mv] (4.05,1.95) -- (4.95,1.95);
\node[font=\tiny,anchor=south,align=center] at (4.50,2.08) {\textsc{lone}$\to$\textsc{bond}\\$(\mathrm{H}_6,\mathrm{C}_1)$};
% ================= the bookkeeping strip =================
\node[anchor=north east,font=\tiny,align=right] at (11.15,3.00)
  {$k$\\[2pt] $\Nfun(x_k)$\\[2pt] $c_{\mathrm{C}_4}$\\[2pt] $c_{\mathrm{H}_6}$\\[2pt] $x_k\in\Sector$?\\[2pt] target $y_k$};
\foreach \x/\K/\cd/\cf/\ok/\tg in {%
  11.75/0/{3.5}/{1}/{\textcolor{okc}{yes}}/{$y_{0}$},
  12.65/1/{3.5}/{1}/{\textcolor{okc}{yes}}/{$y_{1}$},
  13.55/2/{\textcolor{nogo}{\textbf{4.5}}}/{1}/{\textcolor{nogo}{\textbf{no}}}/{$y_{2}$},
  14.45/3/{3.5}/{1}/{\textcolor{okc}{yes}}/{$y_{3}$},
  15.35/4/{3.5}/{1}/{\textcolor{okc}{yes}}/{$\Stop$}}
  \node[font=\tiny,anchor=north,align=center] at (\x,3.00) {$\K$\\[2pt] $23$\\[2pt] $\cd$\\[2pt] $\cf$\\[2pt] \ok\\[2pt] \tg};
% ================= the commentary =================
\node[anchor=north west,font=\scriptsize,align=left,text width=15.4cm] at (0,0.10)
  {Training draws $k\sim\mathcal{U}\{0,\dots,4\}$, forms $x_k$, and scores the class in the
   bottom row of the table under the masked softmax \eqref{eq:head}. Four of the five targets are
   moves and the fifth is $\Stop$. In $x_1$ the pair of the broken $\mathrm{C}_1{-}\mathrm{O}_3$ bond waits on $\mathrm{O}_3$ as a lone pair. Every target is admissible at its own state, so the
   loss is finite at every draw. Every state on the path carries $\Nfun=23$ electrons, by
   \xref{Proposition~}{prop:conserve}. In $x_{2}$ the carbon $\mathrm{C}_4$ holds four and a half
   pairs for one move, so $\Tab$ offers no $\Stop$ there and the chain moves on. $x_{3}$ carries
   the hydride, a lone pair on a hydrogen, with $c_{\mathrm{H}_6}=1$, which the table accepts. The spectator hydrogens
   $\mathrm{H}_5$ on $\mathrm{C}_1$ and $\mathrm{H}_7$ on $\mathrm{C}_4$, and the two lone pairs
   of $\mathrm{O}_2$, are not drawn.};
\end{tikzpicture}
}
\caption{The bridge, on a multi-move step of the test split. (a) A chemist draws the step as two bond
migrations. The pair of the $\mathrm{C}_1{-}\mathrm{O}_3$ bond moves to the $\mathrm{O}_3{-}\mathrm{C}_4$
bond, and the pair of the $\mathrm{C}_4{-}\mathrm{H}_6$ bond moves to a new $\mathrm{H}_6{-}\mathrm{C}_1$
bond. (b) Expanded by \xref{Remark~}{rem:migration} and ordered greedily
(\xref{Appendix~}{app:ordering}), each migration becomes \textsc{bond}$\to$\textsc{lone} followed by
\textsc{lone}$\to$\textsc{bond} at the shared atom. Each expansion adds one intermediate,
$x_1$ with a lone pair on $\mathrm{O}_3$ and $x_3$ with a hydride, a lone pair on $\mathrm{H}_6$.
The whole $\mathrm{H}_6$ atom thereby crosses from $\mathrm{C}_4$ to $\mathrm{C}_1$.}
\label{fig:bridge}
\end{figure}

\subsection{Single-electron moves}
\label{app:radicals}

Pair coordinates would simplify the alphabet, halving every diagonal entry so that every arrow
becomes a unit increment. This is legitimate only when every diagonal entry is even, and on this
dataset it is not. Odd diagonal entries occur on hypervalent phosphorus and on organometallic
centres, and some steps change a diagonal entry by an odd amount. These
steps are not miscellaneous. Most of them are a single palladium--phosphorus bond breaking with one
electron going to each atom, or the same bond forming from two such electrons. Most of the rest are
the same two changes on an organic bond, such as $\mathrm{O}{-}\mathrm{O}$, $\mathrm{N}{-}\mathrm{O}$ or
$\mathrm{C}{-}\mathrm{Br}$. These are the last two rows of \xref{Table~}{tab:moves}. A small remainder, $443$ steps or $0.2\%$ of the test split,
combines an odd change with further changes in the same step. The decomposition writes such a step
with several moves. It first reads the step by half-arrows alone, one \textsc{homolysis} for each
unit of bond order lost and one \textsc{colligation} for each unit gained. This covers hydrogen
abstractions, radical additions and several metal--ligand bonds changing at once. A step that also
moves an electron pair has no such reading. For it, the decomposition splits off the smallest set of
at most four single-electron moves on the changed bonds that leaves every diagonal change even, and
factorises the rest into pair moves. Their conservation is the same identity
\eqref{eq:rowsum}, which \xref{Figure~}{fig:arrow}(b) checks for \textsc{homolysis}, and \textsc{colligation}
is its reverse.

\begin{remark}[The alphabet is closed under inversion]
\label{rem:inverse}
Reversing \textsc{lone}$\to$\textsc{bond} at $(i,j)$ gives \textsc{bond}$\to$\textsc{lone} at
$(j,i)$, and \textsc{homolysis} and \textsc{colligation} are the reverse of each other. Every move
can therefore be undone by another move of the alphabet, and that undo is admissible at the state
which the move produced, as it merely restores a state that was admissible a moment ago. At $B^r$
itself, which no move produced, the stop class is available, as $B^r\in\Sector$. Hence \emph{no
reachable state has an empty admissible set}, and the class set $\Cls(x)$ of the masked softmax
\eqref{eq:head} is never empty, so the mask is safe to apply with no fallback branch.
\end{remark}

\subsection{Proof of \xref{Proposition~}{prop:conserve}}
\label{app:proofconserve}

\noindent\textbf{\xref{Proposition~}{prop:conserve}} (Conservation)\textbf{.}\ \itshape
Let $(x_k)_{k\ge0}$ be any chain every update of which is a move of the alphabet. Then
$\Nfun(x_k)=\Nfun(x_0)$ surely.
\upshape\par\medskip
\begin{proof}
By induction on $k$. The base case $k=0$ is the identity $\Nfun(x_0)=\Nfun(x_0)$.

For the inductive step, we assume $\Nfun(x_k)=\Nfun(x_0)$. The next state is $x_{k+1}=x_k+A_y$ for
some move $y=(\tau,i,j)$, where $A_y$ is the symmetric matrix of \eqref{eq:rowsum}. Since $\Nfun$
is linear,
\begin{equation*}
\Nfun\big(x_{k+1}\big)=\Nfun\big(x_k\big)+\Nfun(A_y) .
\end{equation*}
The matrix $A_y$ is non-zero only at $(i,i)$, $(j,j)$ and the two copies of $(i,j)$, so that
$\Nfun(A_y)=\delta^{ii}_\tau+\delta^{jj}_\tau+2\delta^{ij}_\tau$, where the factor $2$ counts the
two copies. This sum is zero for each of the four types, which is \eqref{eq:rowsum}. Hence
$\Nfun(x_{k+1})=\Nfun(x_k)=\Nfun(x_0)$. The argument uses neither the probabilities of the moves nor
the set $\Allow$, so conservation holds along every path and does not need admissibility.
\end{proof}

\section{Admissibility and the table}
\label{app:mask}

This appendix expands the admissible set and the table $\Tab$ of \xref{\S}{sec:cons}.

\subsection{Admissible moves at a real reactant}
\label{app:admissible}

Everything in \eqref{eq:allowed} follows from one counting fact. We write $\delta
f:=f(x+A_y)-f(x)$ for the change of a quantity $f$ under one move, or under one arrow in
\xref{Figure~}{fig:jam}, where the lower-case $\delta$ matches the increments $\delta^{ii}_\tau$ and
leaves $\Delta$ for a whole step. A move $y=(\tau,i,j)$ changes exactly three entries, and hence
exactly five of the scalars that appear anywhere in \eqref{eq:sector},
\begin{equation}
\delta x_{ii}=\delta^{ii}_\tau,\quad
\delta x_{jj}=\delta^{jj}_\tau,\quad
\delta x_{ij}=\delta^{ij}_\tau,\quad
\delta\beta_i=\delta\beta_j=\delta^{ij}_\tau,\quad
\delta\beta_{i'}=0\ \ (i'\ne i,j).
\label{eq:moveeffect}
\end{equation}
The $\beta$ increments are the row sums of \eqref{eq:peratom}, the only off-diagonal entry that the
move touches in row $i$ is $x_{ij}$, and the only one in row $j$ is $x_{ji}=x_{ij}$. Every other
atom of the molecule is untouched, whatever $N$ is. This locality is what turns the three clauses of \eqref{eq:allowed} into five scalar tests.

\textbf{From three clauses to five tests.} The first clause, $x+A_y\in\Xd$, asks every entry of
$x+A_y$ to lie in its range $\mathcal{V}_{ij}$ of \eqref{eq:box}. The entries that the move does not
touch are those of $x$, which already lies in $\Xd$, so only the first three lines of
\eqref{eq:moveeffect} need a test. By the fourth line, the second and third clauses are
$\beta_i(x)+\delta^{ij}_\tau\le\bmax$ and $\beta_j(x)+\delta^{ij}_\tau\le\bmax$. They need no lower
bound, as a bonding-pair count is a sum of entries that the first clause keeps non-negative. By the
last line, no other atom needs a test. Written out,
\begin{equation}
y\in\Allow(x)\iff
\underbrace{\begin{aligned}&0\le x_{ii}+\delta^{ii}_\tau\le14,\\ &0\le x_{jj}+\delta^{jj}_\tau\le14,\\
&0\le x_{ij}+\delta^{ij}_\tau\le3,\end{aligned}}_{x+A_y\in\Xd}
\qquad
\underbrace{\beta_i(x)+\delta^{ij}_\tau\le\bmax}_{\beta_i(x+A_y)\le\bmax},
\qquad
\underbrace{\beta_j(x)+\delta^{ij}_\tau\le\bmax}_{\beta_j(x+A_y)\le\bmax}.
\label{eq:fivetests}
\end{equation}
Each test reads one of the five scalars of \eqref{eq:moveeffect}, whatever the move type and $N$.

\textbf{The tests at a real reactant.} Everything that \eqref{eq:fivetests} needs is read off
two per-atom vectors and one entry of the matrix. For the reactant $B^r$ of
\xref{Figure~}{fig:threeviews}, the diagonal $x_{ii}$ and the row sums $\beta_i$ of \eqref{eq:peratom}
are
\begin{center}\footnotesize
\begin{tabular}{@{}lccccccc@{}}
\toprule
& $\mathrm{O}_1$ & $\mathrm{C}_2$ & $\mathrm{Cl}_3$ & $\mathrm{O}_4$ & $\mathrm{O}_5$ & $\mathrm{H}_6$ & $\mathrm{H}_7$ \\
\midrule
$x_{ii}$ \ (lone-pair electrons) & $4$ & $0$ & $6$ & $4$ & $5$ & $0$ & $0$ \\
$\beta_i$ \ (bonding pairs)      & $2$ & $4$ & $1$ & $2$ & $1$ & $1$ & $1$ \\
\bottomrule
\end{tabular}
\end{center}
We take \textsc{lone}$\to$\textsc{bond} at the ordered pair $(i,j)=(\mathrm{O}_1,\mathrm{C}_2)$,
whose increments are $(\delta^{ii}_\tau,\delta^{jj}_\tau,\delta^{ij}_\tau)=(-2,0,+1)$. The five
tests, in the order of \eqref{eq:fivetests}, are
\begin{gather*}
\underbrace{0\le \underset{4}{x_{ii}}-2=2\le 14}_{\mathrm{O}_1\text{ has a lone pair to give}},\qquad
\underbrace{0\le \underset{0}{x_{jj}}+0=0\le 14}_{\mathrm{C}_2\text{'s diagonal is untouched}},\qquad
\underbrace{0\le \underset{1}{x_{ij}}+1=2\le 3}_{\text{the bond may grow to a double}},\\*[4pt]
\underbrace{\underset{2}{\beta_i}+1=3\le 12}_{\mathrm{O}_1\text{ gains a bonding pair}},\qquad
\underbrace{\underset{4}{\beta_j}+1=5\le 12}_{\mathrm{C}_2\text{ gains one too}} ,
\end{gather*}
where the value from which each test starts is written under its symbol. The first line is the
clause $x+A_y\in\Xd$, and the second line holds the two bonding-pair clauses. All five tests pass, so the
cell $(\mathrm{O}_1,\mathrm{C}_2)$ of \xref{Figure~}{fig:mask}(a) is admissible. We now take the
\emph{same} move at the reversed pair $(\mathrm{C}_2,\mathrm{O}_1)$, where the first test reads
$0\le 0-2=-2$ and fails, because $\mathrm{C}_2$ has no lone pair to give away. One failure is
enough, and the whole $\mathrm{C}_2$ row of that panel is empty for the same reason. This is why the
panels are not symmetric. A move is indexed by an \emph{ordered} pair, and $(i,j)$ asks something of
$i$ that $(j,i)$ asks of $j$.
\begin{figure}[tp]
\centering
\resizebox{\textwidth}{!}{%
\begin{tikzpicture}[font=\small]
\node[font=\scriptsize,anchor=south west] at (0.100,0.66) {(a) \textsc{lone}$\to$\textsc{bond}};
\node[font=\tiny,anchor=south west,text=okc] at (0.100,0.40) {24 of 49 admissible};
\node[font=\tiny,inner sep=0pt,anchor=south] at (0.807,0.06) {O$_1$};
\node[font=\tiny,inner sep=0pt,anchor=south] at (1.183,0.06) {C$_2$};
\node[font=\tiny,inner sep=0pt,anchor=south] at (1.558,0.06) {Cl$_3$};
\node[font=\tiny,inner sep=0pt,anchor=south] at (1.933,0.06) {O$_4$};
\node[font=\tiny,inner sep=0pt,anchor=south] at (2.308,0.06) {O$_5$};
\node[font=\tiny,inner sep=0pt,anchor=south] at (2.683,0.06) {H$_6$};
\node[font=\tiny,inner sep=0pt,anchor=south] at (3.058,0.06) {H$_7$};
\node[font=\tiny,inner sep=0pt,anchor=east] at (0.560,-0.232) {O$_1$};
\node[font=\tiny,inner sep=0pt,anchor=east] at (0.560,-0.608) {C$_2$};
\node[font=\tiny,inner sep=0pt,anchor=east] at (0.560,-0.983) {Cl$_3$};
\node[font=\tiny,inner sep=0pt,anchor=east] at (0.560,-1.357) {O$_4$};
\node[font=\tiny,inner sep=0pt,anchor=east] at (0.560,-1.732) {O$_5$};
\node[font=\tiny,inner sep=0pt,anchor=east] at (0.560,-2.107) {H$_6$};
\node[font=\tiny,inner sep=0pt,anchor=east] at (0.560,-2.482) {H$_7$};
\fill[black!14] (0.620,-0.375) rectangle (0.995,0.000);
\fill[okc!45] (0.995,-0.375) rectangle (1.370,0.000);
\fill[okc!45] (1.370,-0.375) rectangle (1.745,0.000);
\fill[okc!45] (1.745,-0.375) rectangle (2.120,0.000);
\fill[okc!45] (2.120,-0.375) rectangle (2.495,0.000);
\fill[okc!45] (2.495,-0.375) rectangle (2.870,0.000);
\fill[okc!45] (2.870,-0.375) rectangle (3.245,0.000);
\fill[white] (0.620,-0.750) rectangle (0.995,-0.375);
\fill[black!14] (0.995,-0.750) rectangle (1.370,-0.375);
\fill[white] (1.370,-0.750) rectangle (1.745,-0.375);
\fill[white] (1.745,-0.750) rectangle (2.120,-0.375);
\fill[white] (2.120,-0.750) rectangle (2.495,-0.375);
\fill[white] (2.495,-0.750) rectangle (2.870,-0.375);
\fill[white] (2.870,-0.750) rectangle (3.245,-0.375);
\fill[okc!45] (0.620,-1.125) rectangle (0.995,-0.750);
\fill[okc!45] (0.995,-1.125) rectangle (1.370,-0.750);
\fill[black!14] (1.370,-1.125) rectangle (1.745,-0.750);
\fill[okc!45] (1.745,-1.125) rectangle (2.120,-0.750);
\fill[okc!45] (2.120,-1.125) rectangle (2.495,-0.750);
\fill[okc!45] (2.495,-1.125) rectangle (2.870,-0.750);
\fill[okc!45] (2.870,-1.125) rectangle (3.245,-0.750);
\fill[okc!45] (0.620,-1.500) rectangle (0.995,-1.125);
\fill[okc!45] (0.995,-1.500) rectangle (1.370,-1.125);
\fill[okc!45] (1.370,-1.500) rectangle (1.745,-1.125);
\fill[black!14] (1.745,-1.500) rectangle (2.120,-1.125);
\fill[okc!45] (2.120,-1.500) rectangle (2.495,-1.125);
\fill[okc!45] (2.495,-1.500) rectangle (2.870,-1.125);
\fill[okc!45] (2.870,-1.500) rectangle (3.245,-1.125);
\fill[okc!45] (0.620,-1.875) rectangle (0.995,-1.500);
\fill[okc!45] (0.995,-1.875) rectangle (1.370,-1.500);
\fill[okc!45] (1.370,-1.875) rectangle (1.745,-1.500);
\fill[okc!45] (1.745,-1.875) rectangle (2.120,-1.500);
\fill[black!14] (2.120,-1.875) rectangle (2.495,-1.500);
\fill[okc!45] (2.495,-1.875) rectangle (2.870,-1.500);
\fill[okc!45] (2.870,-1.875) rectangle (3.245,-1.500);
\fill[white] (0.620,-2.250) rectangle (0.995,-1.875);
\fill[white] (0.995,-2.250) rectangle (1.370,-1.875);
\fill[white] (1.370,-2.250) rectangle (1.745,-1.875);
\fill[white] (1.745,-2.250) rectangle (2.120,-1.875);
\fill[white] (2.120,-2.250) rectangle (2.495,-1.875);
\fill[black!14] (2.495,-2.250) rectangle (2.870,-1.875);
\fill[white] (2.870,-2.250) rectangle (3.245,-1.875);
\fill[white] (0.620,-2.625) rectangle (0.995,-2.250);
\fill[white] (0.995,-2.625) rectangle (1.370,-2.250);
\fill[white] (1.370,-2.625) rectangle (1.745,-2.250);
\fill[white] (1.745,-2.625) rectangle (2.120,-2.250);
\fill[white] (2.120,-2.625) rectangle (2.495,-2.250);
\fill[white] (2.495,-2.625) rectangle (2.870,-2.250);
\fill[black!14] (2.870,-2.625) rectangle (3.245,-2.250);
\draw[muted!40,step=0.375cm,shift={(0.620,-2.625)}] (0,0) grid (2.625,2.625);
\draw[muted!62] (0.620,-2.625) rectangle (3.245,0);
\node[font=\scriptsize,anchor=south west] at (3.700,0.66) {(b) \textsc{bond}$\to$\textsc{lone}};
\node[font=\tiny,anchor=south west,text=okc] at (3.700,0.40) {12 of 49 admissible};
\node[font=\tiny,inner sep=0pt,anchor=south] at (4.407,0.06) {O$_1$};
\node[font=\tiny,inner sep=0pt,anchor=south] at (4.782,0.06) {C$_2$};
\node[font=\tiny,inner sep=0pt,anchor=south] at (5.157,0.06) {Cl$_3$};
\node[font=\tiny,inner sep=0pt,anchor=south] at (5.532,0.06) {O$_4$};
\node[font=\tiny,inner sep=0pt,anchor=south] at (5.907,0.06) {O$_5$};
\node[font=\tiny,inner sep=0pt,anchor=south] at (6.282,0.06) {H$_6$};
\node[font=\tiny,inner sep=0pt,anchor=south] at (6.657,0.06) {H$_7$};
\node[font=\tiny,inner sep=0pt,anchor=east] at (4.160,-0.232) {O$_1$};
\node[font=\tiny,inner sep=0pt,anchor=east] at (4.160,-0.608) {C$_2$};
\node[font=\tiny,inner sep=0pt,anchor=east] at (4.160,-0.983) {Cl$_3$};
\node[font=\tiny,inner sep=0pt,anchor=east] at (4.160,-1.357) {O$_4$};
\node[font=\tiny,inner sep=0pt,anchor=east] at (4.160,-1.732) {O$_5$};
\node[font=\tiny,inner sep=0pt,anchor=east] at (4.160,-2.107) {H$_6$};
\node[font=\tiny,inner sep=0pt,anchor=east] at (4.160,-2.482) {H$_7$};
\fill[black!14] (4.220,-0.375) rectangle (4.595,0.000);
\fill[okc!45] (4.595,-0.375) rectangle (4.970,0.000);
\fill[white] (4.970,-0.375) rectangle (5.345,0.000);
\fill[okc!45] (5.345,-0.375) rectangle (5.720,0.000);
\fill[white] (5.720,-0.375) rectangle (6.095,0.000);
\fill[white] (6.095,-0.375) rectangle (6.470,0.000);
\fill[white] (6.470,-0.375) rectangle (6.845,0.000);
\fill[okc!45] (4.220,-0.750) rectangle (4.595,-0.375);
\fill[black!14] (4.595,-0.750) rectangle (4.970,-0.375);
\fill[okc!45] (4.970,-0.750) rectangle (5.345,-0.375);
\fill[white] (5.345,-0.750) rectangle (5.720,-0.375);
\fill[white] (5.720,-0.750) rectangle (6.095,-0.375);
\fill[okc!45] (6.095,-0.750) rectangle (6.470,-0.375);
\fill[okc!45] (6.470,-0.750) rectangle (6.845,-0.375);
\fill[white] (4.220,-1.125) rectangle (4.595,-0.750);
\fill[okc!45] (4.595,-1.125) rectangle (4.970,-0.750);
\fill[black!14] (4.970,-1.125) rectangle (5.345,-0.750);
\fill[white] (5.345,-1.125) rectangle (5.720,-0.750);
\fill[white] (5.720,-1.125) rectangle (6.095,-0.750);
\fill[white] (6.095,-1.125) rectangle (6.470,-0.750);
\fill[white] (6.470,-1.125) rectangle (6.845,-0.750);
\fill[okc!45] (4.220,-1.500) rectangle (4.595,-1.125);
\fill[white] (4.595,-1.500) rectangle (4.970,-1.125);
\fill[white] (4.970,-1.500) rectangle (5.345,-1.125);
\fill[black!14] (5.345,-1.500) rectangle (5.720,-1.125);
\fill[okc!45] (5.720,-1.500) rectangle (6.095,-1.125);
\fill[white] (6.095,-1.500) rectangle (6.470,-1.125);
\fill[white] (6.470,-1.500) rectangle (6.845,-1.125);
\fill[white] (4.220,-1.875) rectangle (4.595,-1.500);
\fill[white] (4.595,-1.875) rectangle (4.970,-1.500);
\fill[white] (4.970,-1.875) rectangle (5.345,-1.500);
\fill[okc!45] (5.345,-1.875) rectangle (5.720,-1.500);
\fill[black!14] (5.720,-1.875) rectangle (6.095,-1.500);
\fill[white] (6.095,-1.875) rectangle (6.470,-1.500);
\fill[white] (6.470,-1.875) rectangle (6.845,-1.500);
\fill[white] (4.220,-2.250) rectangle (4.595,-1.875);
\fill[okc!45] (4.595,-2.250) rectangle (4.970,-1.875);
\fill[white] (4.970,-2.250) rectangle (5.345,-1.875);
\fill[white] (5.345,-2.250) rectangle (5.720,-1.875);
\fill[white] (5.720,-2.250) rectangle (6.095,-1.875);
\fill[black!14] (6.095,-2.250) rectangle (6.470,-1.875);
\fill[white] (6.470,-2.250) rectangle (6.845,-1.875);
\fill[white] (4.220,-2.625) rectangle (4.595,-2.250);
\fill[okc!45] (4.595,-2.625) rectangle (4.970,-2.250);
\fill[white] (4.970,-2.625) rectangle (5.345,-2.250);
\fill[white] (5.345,-2.625) rectangle (5.720,-2.250);
\fill[white] (5.720,-2.625) rectangle (6.095,-2.250);
\fill[white] (6.095,-2.625) rectangle (6.470,-2.250);
\fill[black!14] (6.470,-2.625) rectangle (6.845,-2.250);
\draw[muted!40,step=0.375cm,shift={(4.220,-2.625)}] (0,0) grid (2.625,2.625);
\draw[muted!62] (4.220,-2.625) rectangle (6.845,0);
\node[font=\scriptsize,anchor=south west] at (7.300,0.66) {(c) \textsc{homolysis}};
\node[font=\tiny,anchor=south west,text=okc] at (7.300,0.40) {6 of 49 admissible};
\node[font=\tiny,inner sep=0pt,anchor=south] at (8.008,0.06) {O$_1$};
\node[font=\tiny,inner sep=0pt,anchor=south] at (8.383,0.06) {C$_2$};
\node[font=\tiny,inner sep=0pt,anchor=south] at (8.758,0.06) {Cl$_3$};
\node[font=\tiny,inner sep=0pt,anchor=south] at (9.133,0.06) {O$_4$};
\node[font=\tiny,inner sep=0pt,anchor=south] at (9.508,0.06) {O$_5$};
\node[font=\tiny,inner sep=0pt,anchor=south] at (9.883,0.06) {H$_6$};
\node[font=\tiny,inner sep=0pt,anchor=south] at (10.258,0.06) {H$_7$};
\node[font=\tiny,inner sep=0pt,anchor=east] at (7.760,-0.232) {O$_1$};
\node[font=\tiny,inner sep=0pt,anchor=east] at (7.760,-0.608) {C$_2$};
\node[font=\tiny,inner sep=0pt,anchor=east] at (7.760,-0.983) {Cl$_3$};
\node[font=\tiny,inner sep=0pt,anchor=east] at (7.760,-1.357) {O$_4$};
\node[font=\tiny,inner sep=0pt,anchor=east] at (7.760,-1.732) {O$_5$};
\node[font=\tiny,inner sep=0pt,anchor=east] at (7.760,-2.107) {H$_6$};
\node[font=\tiny,inner sep=0pt,anchor=east] at (7.760,-2.482) {H$_7$};
\fill[black!14] (7.820,-0.375) rectangle (8.195,0.000);
\fill[okc!45] (8.195,-0.375) rectangle (8.570,0.000);
\fill[white] (8.570,-0.375) rectangle (8.945,0.000);
\fill[okc!45] (8.945,-0.375) rectangle (9.320,0.000);
\fill[white] (9.320,-0.375) rectangle (9.695,0.000);
\fill[white] (9.695,-0.375) rectangle (10.070,0.000);
\fill[white] (10.070,-0.375) rectangle (10.445,0.000);
\fill[ink!6] (7.820,-0.750) rectangle (8.195,-0.375);
\fill[black!14] (8.195,-0.750) rectangle (8.570,-0.375);
\fill[okc!45] (8.570,-0.750) rectangle (8.945,-0.375);
\fill[white] (8.945,-0.750) rectangle (9.320,-0.375);
\fill[white] (9.320,-0.750) rectangle (9.695,-0.375);
\fill[okc!45] (9.695,-0.750) rectangle (10.070,-0.375);
\fill[okc!45] (10.070,-0.750) rectangle (10.445,-0.375);
\fill[ink!6] (7.820,-1.125) rectangle (8.195,-0.750);
\fill[ink!6] (8.195,-1.125) rectangle (8.570,-0.750);
\fill[black!14] (8.570,-1.125) rectangle (8.945,-0.750);
\fill[white] (8.945,-1.125) rectangle (9.320,-0.750);
\fill[white] (9.320,-1.125) rectangle (9.695,-0.750);
\fill[white] (9.695,-1.125) rectangle (10.070,-0.750);
\fill[white] (10.070,-1.125) rectangle (10.445,-0.750);
\fill[ink!6] (7.820,-1.500) rectangle (8.195,-1.125);
\fill[ink!6] (8.195,-1.500) rectangle (8.570,-1.125);
\fill[ink!6] (8.570,-1.500) rectangle (8.945,-1.125);
\fill[black!14] (8.945,-1.500) rectangle (9.320,-1.125);
\fill[okc!45] (9.320,-1.500) rectangle (9.695,-1.125);
\fill[white] (9.695,-1.500) rectangle (10.070,-1.125);
\fill[white] (10.070,-1.500) rectangle (10.445,-1.125);
\fill[ink!6] (7.820,-1.875) rectangle (8.195,-1.500);
\fill[ink!6] (8.195,-1.875) rectangle (8.570,-1.500);
\fill[ink!6] (8.570,-1.875) rectangle (8.945,-1.500);
\fill[ink!6] (8.945,-1.875) rectangle (9.320,-1.500);
\fill[black!14] (9.320,-1.875) rectangle (9.695,-1.500);
\fill[white] (9.695,-1.875) rectangle (10.070,-1.500);
\fill[white] (10.070,-1.875) rectangle (10.445,-1.500);
\fill[ink!6] (7.820,-2.250) rectangle (8.195,-1.875);
\fill[ink!6] (8.195,-2.250) rectangle (8.570,-1.875);
\fill[ink!6] (8.570,-2.250) rectangle (8.945,-1.875);
\fill[ink!6] (8.945,-2.250) rectangle (9.320,-1.875);
\fill[ink!6] (9.320,-2.250) rectangle (9.695,-1.875);
\fill[black!14] (9.695,-2.250) rectangle (10.070,-1.875);
\fill[white] (10.070,-2.250) rectangle (10.445,-1.875);
\fill[ink!6] (7.820,-2.625) rectangle (8.195,-2.250);
\fill[ink!6] (8.195,-2.625) rectangle (8.570,-2.250);
\fill[ink!6] (8.570,-2.625) rectangle (8.945,-2.250);
\fill[ink!6] (8.945,-2.625) rectangle (9.320,-2.250);
\fill[ink!6] (9.320,-2.625) rectangle (9.695,-2.250);
\fill[ink!6] (9.695,-2.625) rectangle (10.070,-2.250);
\fill[black!14] (10.070,-2.625) rectangle (10.445,-2.250);
\draw[muted!40,step=0.375cm,shift={(7.820,-2.625)}] (0,0) grid (2.625,2.625);
\draw[muted!62] (7.820,-2.625) rectangle (10.445,0);
\node[font=\scriptsize,anchor=south west] at (10.900,0.66) {(d) \textsc{colligation}};
\node[font=\tiny,anchor=south west,text=okc] at (10.900,0.40) {6 of 49 admissible};
\node[font=\tiny,inner sep=0pt,anchor=south] at (11.607,0.06) {O$_1$};
\node[font=\tiny,inner sep=0pt,anchor=south] at (11.982,0.06) {C$_2$};
\node[font=\tiny,inner sep=0pt,anchor=south] at (12.357,0.06) {Cl$_3$};
\node[font=\tiny,inner sep=0pt,anchor=south] at (12.732,0.06) {O$_4$};
\node[font=\tiny,inner sep=0pt,anchor=south] at (13.107,0.06) {O$_5$};
\node[font=\tiny,inner sep=0pt,anchor=south] at (13.482,0.06) {H$_6$};
\node[font=\tiny,inner sep=0pt,anchor=south] at (13.857,0.06) {H$_7$};
\node[font=\tiny,inner sep=0pt,anchor=east] at (11.360,-0.232) {O$_1$};
\node[font=\tiny,inner sep=0pt,anchor=east] at (11.360,-0.608) {C$_2$};
\node[font=\tiny,inner sep=0pt,anchor=east] at (11.360,-0.983) {Cl$_3$};
\node[font=\tiny,inner sep=0pt,anchor=east] at (11.360,-1.357) {O$_4$};
\node[font=\tiny,inner sep=0pt,anchor=east] at (11.360,-1.732) {O$_5$};
\node[font=\tiny,inner sep=0pt,anchor=east] at (11.360,-2.107) {H$_6$};
\node[font=\tiny,inner sep=0pt,anchor=east] at (11.360,-2.482) {H$_7$};
\fill[black!14] (11.420,-0.375) rectangle (11.795,0.000);
\fill[white] (11.795,-0.375) rectangle (12.170,0.000);
\fill[okc!45] (12.170,-0.375) rectangle (12.545,0.000);
\fill[okc!45] (12.545,-0.375) rectangle (12.920,0.000);
\fill[okc!45] (12.920,-0.375) rectangle (13.295,0.000);
\fill[white] (13.295,-0.375) rectangle (13.670,0.000);
\fill[white] (13.670,-0.375) rectangle (14.045,0.000);
\fill[ink!6] (11.420,-0.750) rectangle (11.795,-0.375);
\fill[black!14] (11.795,-0.750) rectangle (12.170,-0.375);
\fill[white] (12.170,-0.750) rectangle (12.545,-0.375);
\fill[white] (12.545,-0.750) rectangle (12.920,-0.375);
\fill[white] (12.920,-0.750) rectangle (13.295,-0.375);
\fill[white] (13.295,-0.750) rectangle (13.670,-0.375);
\fill[white] (13.670,-0.750) rectangle (14.045,-0.375);
\fill[ink!6] (11.420,-1.125) rectangle (11.795,-0.750);
\fill[ink!6] (11.795,-1.125) rectangle (12.170,-0.750);
\fill[black!14] (12.170,-1.125) rectangle (12.545,-0.750);
\fill[okc!45] (12.545,-1.125) rectangle (12.920,-0.750);
\fill[okc!45] (12.920,-1.125) rectangle (13.295,-0.750);
\fill[white] (13.295,-1.125) rectangle (13.670,-0.750);
\fill[white] (13.670,-1.125) rectangle (14.045,-0.750);
\fill[ink!6] (11.420,-1.500) rectangle (11.795,-1.125);
\fill[ink!6] (11.795,-1.500) rectangle (12.170,-1.125);
\fill[ink!6] (12.170,-1.500) rectangle (12.545,-1.125);
\fill[black!14] (12.545,-1.500) rectangle (12.920,-1.125);
\fill[okc!45] (12.920,-1.500) rectangle (13.295,-1.125);
\fill[white] (13.295,-1.500) rectangle (13.670,-1.125);
\fill[white] (13.670,-1.500) rectangle (14.045,-1.125);
\fill[ink!6] (11.420,-1.875) rectangle (11.795,-1.500);
\fill[ink!6] (11.795,-1.875) rectangle (12.170,-1.500);
\fill[ink!6] (12.170,-1.875) rectangle (12.545,-1.500);
\fill[ink!6] (12.545,-1.875) rectangle (12.920,-1.500);
\fill[black!14] (12.920,-1.875) rectangle (13.295,-1.500);
\fill[white] (13.295,-1.875) rectangle (13.670,-1.500);
\fill[white] (13.670,-1.875) rectangle (14.045,-1.500);
\fill[ink!6] (11.420,-2.250) rectangle (11.795,-1.875);
\fill[ink!6] (11.795,-2.250) rectangle (12.170,-1.875);
\fill[ink!6] (12.170,-2.250) rectangle (12.545,-1.875);
\fill[ink!6] (12.545,-2.250) rectangle (12.920,-1.875);
\fill[ink!6] (12.920,-2.250) rectangle (13.295,-1.875);
\fill[black!14] (13.295,-2.250) rectangle (13.670,-1.875);
\fill[white] (13.670,-2.250) rectangle (14.045,-1.875);
\fill[ink!6] (11.420,-2.625) rectangle (11.795,-2.250);
\fill[ink!6] (11.795,-2.625) rectangle (12.170,-2.250);
\fill[ink!6] (12.170,-2.625) rectangle (12.545,-2.250);
\fill[ink!6] (12.545,-2.625) rectangle (12.920,-2.250);
\fill[ink!6] (12.920,-2.625) rectangle (13.295,-2.250);
\fill[ink!6] (13.295,-2.625) rectangle (13.670,-2.250);
\fill[black!14] (13.670,-2.625) rectangle (14.045,-2.250);
\draw[muted!40,step=0.375cm,shift={(11.420,-2.625)}] (0,0) grid (2.625,2.625);
\draw[muted!62] (11.420,-2.625) rectangle (14.045,0);
\draw[nogo,line width=1.1pt] (8.945,-0.375) rectangle (9.320,0);
\node[font=\tiny,nogo,anchor=north west,align=left] at (7.300,-2.725) {the boxed cell is the move drawn in \xref{Figure~}{fig:arrow}(b)};
\node[draw=okc,fill=okc!45,rounded corners=2pt,minimum width=1.15cm,minimum height=0.62cm,
  inner sep=1pt,font=\scriptsize] (stopbox) at (15.10,-1.05) {$\Stop$};
\node[font=\tiny,anchor=north,align=center,text width=1.60cm] at (15.10,-1.52) {the stop class, offered because $B^r\in\Sector$};
\node[anchor=north west,font=\scriptsize,align=left,text width=15.4cm] at (0,-3.55)
  {\textbf{How to read a panel.} There is one panel per move type. The row is the first atom $i$
   of the move and the column is its second atom $j$, so a cell \emph{is} a candidate move
   $(\tau,i,j)$. \textcolor{okc}{\textbf{Teal}} marks that all five tests of \eqref{eq:fivetests}
   pass, so the move is offered. \textbf{White} marks that at least one test fails, so the class
   lies outside $\Cls(x)$ and receives no mass. \textbf{Grey} marks what is not a move at all, namely
   the diagonal $i=j$, which no move indexes, and the lower triangle of \textsc{homolysis} and
   \textsc{colligation}, which are symmetric in their two atoms and so are offered once per
   unordered pair. Across the four panels, $48$ of the $4\times49=196$ cells are teal, and with
   the stop class this gives $49$ admissible classes against $148$ inadmissible ones.};
\end{tikzpicture}
}
\caption{The admissible set $\Allow(x)$ at the reactant of \xref{Figure~}{fig:threeviews}, drawn in
full, with every move that the model may consider at that one state. The tests are worked out in
\xref{Appendix~}{app:admissible}. \textsc{bond}$\to$\textsc{lone} and \textsc{homolysis} need a bond to break, so
their panels \emph{are} the adjacency matrix of the molecule. \textsc{lone}$\to$\textsc{bond} needs
a lone pair to donate, so the rows of $\mathrm{C}_2$, $\mathrm{H}_6$ and $\mathrm{H}_7$, which have
none, are empty, whereas their \emph{columns} are not, as these atoms are able to receive.
\textsc{colligation} needs a spare electron at both ends, so it appears only among the four atoms
whose diagonal is non-zero.}
\label{fig:mask}
\end{figure}

\subsection{The closed form of the table}
\label{app:tab}

We write a local state $(a_i,x_{ii},\beta_i(x))$ of \xref{\S}{sec:objects} as a triple $(a,d,b)$ of an
element $a$, a lone-pair electron count $d$ and a bonding-pair count $b$. $\Tab$ is the set of local
states that obey the valence rules. We
obtain it by enumeration, against the implementation of these rules that the evaluation uses
(\xref{Appendix~}{app:aromatic}). The enumeration returns almost a single inequality, the octet rule $c_i\le4$ of
\eqref{eq:peratom}, with the constant $4$ replaced by a per-element capacity $C_a$,
\begin{equation}
(a,d,b)\in\Tab \iff \tfrac12 d + b \;\le\; C_a
\qquad\text{that is}\qquad
\big(a_i,x_{ii},\beta_i(x)\big)\in\Tab \iff c_i(x)\le C_{a_i} .
\label{eq:tabalg}
\end{equation}
The $N$ local clauses of \eqref{eq:sector} are therefore $N$ integer comparisons against a lookup of
one number, and $\Sector$ is a set of lattice points cut out by one linear equation and $O(N^2)$
linear inequalities. Read in this way, $\Tab$ leaves exactly one quantity that the algebra does not
supply, namely the capacities $C_a$, one per element of the data. Chemistry answers $C_{\mathrm{C}}=4$ and
$C_{\mathrm{H}}=1$, and if \eqref{eq:target} were a statement about chemistry, this would end the
matter, but it is not such a statement. Its second probability is decided by the evaluation, and a capacity asserted on paper would guarantee
validity only against itself. \rev{Under a second checker that shares no code with this implementation,
a table built from the Lewis rules keeps every candidate of Arrow Flow Matching valid
(\xref{Table~}{tab:checker}), and the fallbacks of the decoder almost never fire
(\xref{Table~}{tab:audit}).}

\subsection{Measurement of the capacities}
\label{app:probe}

We fix one element $a$ and ask which pairs $(d,b)$ it may wear. The question is finite, as $d$ runs
over $\mathcal{V}_{ii}=\{0,\dots,14\}$ and $b$ over $\{0,\dots,\bmax\}$ with $\bmax=12$. We therefore enumerate
the whole grid, every element of the data with every such pair, and decide each of them by building the
smallest molecule that wears it and seeing whether the evaluation gives it back unchanged.
\xref{Figure~}{fig:table}(c) draws the five stages on one cell.

\textbf{Stage 1, list the neighbourhoods.} The number $b$ says how many bonding pairs the atom holds
in total, but \emph{not} how they are shared out among its neighbours. Three pairs may be three
single bonds, or one double and one single bond, or one triple bond, which is the same $b=3$ but
three different molecules. We write such a sharing-out as
\begin{equation*}
b \;=\; o_1+o_2+\dots+o_L ,\qquad 1\le o_j\le 3 ,
\end{equation*}
where $L$ is how many neighbours the atom has and $o_j$ is the bond order to neighbour $j$, capped
at three because that is all the representation can express. These neighbourhoods are not
interchangeable to the evaluation, and the model may produce any of them, so all of them must be
tested.

\textbf{Stage 2, build one probe per splitting.} A splitting is turned into a molecule by giving the
atom exactly $L$ neighbours, one per $o_j$, and nothing else. This is a bond--electron matrix like
any other, of size $1+L$,
\begin{equation}
\underbrace{P_{00}=d}_{\text{the lone pairs being tested}},\qquad
\underbrace{P_{0j}=P_{j0}=o_j}_{\text{the bond to neighbour }j},\qquad
\underbrace{P_{jj}=8-2o_j}_{\text{the neighbour's own lone pairs}} .
\label{eq:probe}
\end{equation}
Every neighbour is a fluorine, which constrains the probe least. It is univalent, so it cannot
attach itself to a second atom and change the neighbourhood being tested, its capacity is a plain
octet, and its own lone-pair electron count can be set to whatever the bond order demands. The last
point is what $P_{jj}=8-2o_j$ achieves. Reading $c_j$ off \eqref{eq:peratom} gives
$c_j=\tfrac12(8-2o_j)+o_j=4$. A neighbour therefore sits at a full octet whether the bond to it is
single, double or triple, so \emph{no fluorine neighbour is ever the reason a probe is rejected}.
That the verdict then carries over to the same local state in any other neighbourhood is an
assumption, which \xref{Appendix~}{app:qualif} audits.

\textbf{Stages 3 and 4, run the evaluation and demand the probe back.} We hand $P$ to the two checks
that the evaluation itself performs, and to no others. The first is the reconstruction, which turns
a matrix into a molecule. The second is the valency check, which reads that molecule back and
reports an atom multiset and a valence-electron count. Both checks must return what went in. Demanding the
count, and not merely a successful reconstruction, is what makes the measurement mean something. The
valency rules are stated only for the main-group elements that have them and accept everything else,
metals and hydrogen included, so a doubly bonded hydrogen is accepted while the electron count
recovered for it differs from the one that $P$ specified, its formal charge having been read
differently. Such a state would pass a naive stop mask and fail the metric, which is the gap
that \eqref{eq:target} forbids.

\textbf{Stage 5, accept the cell only if every splitting survived.} A cell records a property of the
pair $(d,b)$, and the model may realise that pair by any of the splittings of stage~1, so the cell is
accepted only when all of them come back intact. One failure among them condemns the whole cell.
Both quantifiers are necessary. A naive probe, which uses one splitting and no electron count,
lets an untrained roll-out emit non-conserving candidates, and the procedure above does not. We roll
out Arrow Flow Matching at its smallest width, untrained, on a fixed random sample of $19{,}772$ test
steps with ten candidates per step. With the naive probe $416$ of the $197{,}720$ candidates are
non-conserving, and with the procedure above none is.
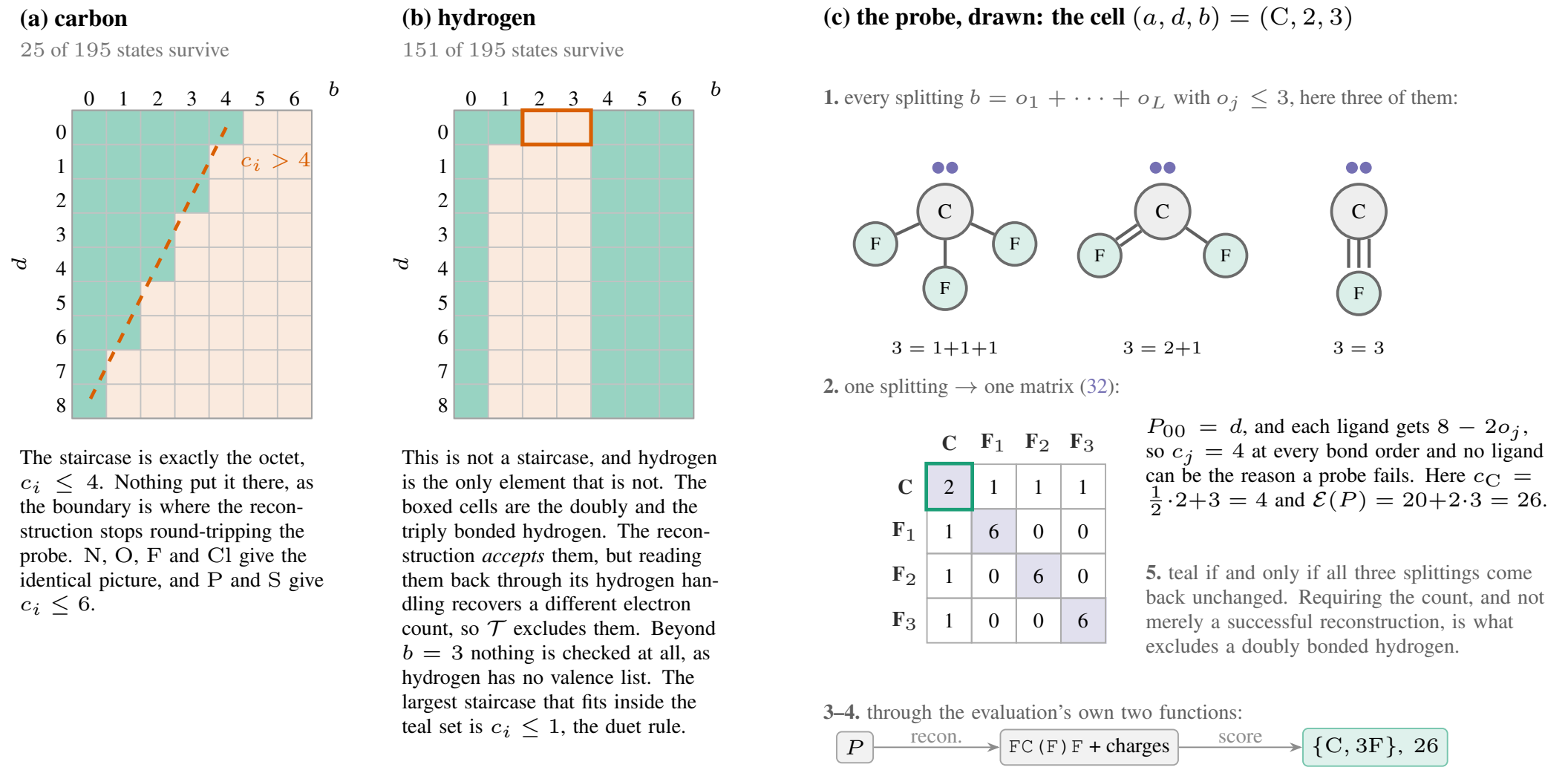
\begin{figure}[tp]
\centering
\resizebox{\textwidth}{!}{%
\begin{tikzpicture}[font=\small]
\node[font=\scriptsize\bfseries,anchor=south west] at (0.10,0.68) {(a) carbon};
\node[font=\tiny,anchor=south west,text=ink!65] at (0.10,0.42) {$25$ of $195$ states survive};
\node[font=\tiny,inner sep=0pt,anchor=south] at (0.922,0.040) {0};
\node[font=\tiny,inner sep=0pt,anchor=south] at (1.268,0.040) {1};
\node[font=\tiny,inner sep=0pt,anchor=south] at (1.612,0.040) {2};
\node[font=\tiny,inner sep=0pt,anchor=south] at (1.958,0.040) {3};
\node[font=\tiny,inner sep=0pt,anchor=south] at (2.302,0.040) {4};
\node[font=\tiny,inner sep=0pt,anchor=south] at (2.647,0.040) {5};
\node[font=\tiny,inner sep=0pt,anchor=south] at (2.992,0.040) {6};
\node[font=\tiny,inner sep=0pt,anchor=east] at (0.700,-0.214) {0};
\node[font=\tiny,inner sep=0pt,anchor=east] at (0.700,-0.559) {1};
\node[font=\tiny,inner sep=0pt,anchor=east] at (0.700,-0.904) {2};
\node[font=\tiny,inner sep=0pt,anchor=east] at (0.700,-1.249) {3};
\node[font=\tiny,inner sep=0pt,anchor=east] at (0.700,-1.594) {4};
\node[font=\tiny,inner sep=0pt,anchor=east] at (0.700,-1.939) {5};
\node[font=\tiny,inner sep=0pt,anchor=east] at (0.700,-2.284) {6};
\node[font=\tiny,inner sep=0pt,anchor=east] at (0.700,-2.629) {7};
\node[font=\tiny,inner sep=0pt,anchor=east] at (0.700,-2.974) {8};
\fill[okc!45] (0.750,-0.345) rectangle (1.095,0.000);
\fill[okc!45] (1.095,-0.345) rectangle (1.440,0.000);
\fill[okc!45] (1.440,-0.345) rectangle (1.785,0.000);
\fill[okc!45] (1.785,-0.345) rectangle (2.130,0.000);
\fill[okc!45] (2.130,-0.345) rectangle (2.475,0.000);
\fill[nogo!13] (2.475,-0.345) rectangle (2.820,0.000);
\fill[nogo!13] (2.820,-0.345) rectangle (3.165,0.000);
\fill[okc!45] (0.750,-0.690) rectangle (1.095,-0.345);
\fill[okc!45] (1.095,-0.690) rectangle (1.440,-0.345);
\fill[okc!45] (1.440,-0.690) rectangle (1.785,-0.345);
\fill[okc!45] (1.785,-0.690) rectangle (2.130,-0.345);
\fill[nogo!13] (2.130,-0.690) rectangle (2.475,-0.345);
\fill[nogo!13] (2.475,-0.690) rectangle (2.820,-0.345);
\fill[nogo!13] (2.820,-0.690) rectangle (3.165,-0.345);
\fill[okc!45] (0.750,-1.035) rectangle (1.095,-0.690);
\fill[okc!45] (1.095,-1.035) rectangle (1.440,-0.690);
\fill[okc!45] (1.440,-1.035) rectangle (1.785,-0.690);
\fill[okc!45] (1.785,-1.035) rectangle (2.130,-0.690);
\fill[nogo!13] (2.130,-1.035) rectangle (2.475,-0.690);
\fill[nogo!13] (2.475,-1.035) rectangle (2.820,-0.690);
\fill[nogo!13] (2.820,-1.035) rectangle (3.165,-0.690);
\fill[okc!45] (0.750,-1.380) rectangle (1.095,-1.035);
\fill[okc!45] (1.095,-1.380) rectangle (1.440,-1.035);
\fill[okc!45] (1.440,-1.380) rectangle (1.785,-1.035);
\fill[nogo!13] (1.785,-1.380) rectangle (2.130,-1.035);
\fill[nogo!13] (2.130,-1.380) rectangle (2.475,-1.035);
\fill[nogo!13] (2.475,-1.380) rectangle (2.820,-1.035);
\fill[nogo!13] (2.820,-1.380) rectangle (3.165,-1.035);
\fill[okc!45] (0.750,-1.725) rectangle (1.095,-1.380);
\fill[okc!45] (1.095,-1.725) rectangle (1.440,-1.380);
\fill[okc!45] (1.440,-1.725) rectangle (1.785,-1.380);
\fill[nogo!13] (1.785,-1.725) rectangle (2.130,-1.380);
\fill[nogo!13] (2.130,-1.725) rectangle (2.475,-1.380);
\fill[nogo!13] (2.475,-1.725) rectangle (2.820,-1.380);
\fill[nogo!13] (2.820,-1.725) rectangle (3.165,-1.380);
\fill[okc!45] (0.750,-2.070) rectangle (1.095,-1.725);
\fill[okc!45] (1.095,-2.070) rectangle (1.440,-1.725);
\fill[nogo!13] (1.440,-2.070) rectangle (1.785,-1.725);
\fill[nogo!13] (1.785,-2.070) rectangle (2.130,-1.725);
\fill[nogo!13] (2.130,-2.070) rectangle (2.475,-1.725);
\fill[nogo!13] (2.475,-2.070) rectangle (2.820,-1.725);
\fill[nogo!13] (2.820,-2.070) rectangle (3.165,-1.725);
\fill[okc!45] (0.750,-2.415) rectangle (1.095,-2.070);
\fill[okc!45] (1.095,-2.415) rectangle (1.440,-2.070);
\fill[nogo!13] (1.440,-2.415) rectangle (1.785,-2.070);
\fill[nogo!13] (1.785,-2.415) rectangle (2.130,-2.070);
\fill[nogo!13] (2.130,-2.415) rectangle (2.475,-2.070);
\fill[nogo!13] (2.475,-2.415) rectangle (2.820,-2.070);
\fill[nogo!13] (2.820,-2.415) rectangle (3.165,-2.070);
\fill[okc!45] (0.750,-2.760) rectangle (1.095,-2.415);
\fill[nogo!13] (1.095,-2.760) rectangle (1.440,-2.415);
\fill[nogo!13] (1.440,-2.760) rectangle (1.785,-2.415);
\fill[nogo!13] (1.785,-2.760) rectangle (2.130,-2.415);
\fill[nogo!13] (2.130,-2.760) rectangle (2.475,-2.415);
\fill[nogo!13] (2.475,-2.760) rectangle (2.820,-2.415);
\fill[nogo!13] (2.820,-2.760) rectangle (3.165,-2.415);
\fill[okc!45] (0.750,-3.105) rectangle (1.095,-2.760);
\fill[nogo!13] (1.095,-3.105) rectangle (1.440,-2.760);
\fill[nogo!13] (1.440,-3.105) rectangle (1.785,-2.760);
\fill[nogo!13] (1.785,-3.105) rectangle (2.130,-2.760);
\fill[nogo!13] (2.130,-3.105) rectangle (2.475,-2.760);
\fill[nogo!13] (2.475,-3.105) rectangle (2.820,-2.760);
\fill[nogo!13] (2.820,-3.105) rectangle (3.165,-2.760);
\draw[muted!40,step=0.345cm,shift={(0.750,-3.105)}] (0,0) grid (2.415,3.105);
\draw[muted!62] (0.750,-3.105) rectangle (3.165,0.000);
\node[font=\tiny,anchor=south west] at (3.205,0.020) {$b$};
\node[font=\tiny,anchor=south,rotate=90] at (0.410,-1.552) {$d$};
\draw[nogo,dashed,line width=1.0pt] (2.302,-0.172) -- (0.922,-2.932);
\node[font=\tiny,nogo,anchor=west] at (2.320,-0.520) {$c_i>4$};
\node[anchor=north west,font=\tiny,align=left,text width=3.2cm] at (0.10,-3.30)
  {The staircase is exactly the octet, $c_i\le4$. Nothing put it there, as the boundary is where
  the reconstruction stops round-tripping the probe. $\mathrm{N}$, $\mathrm{O}$, $\mathrm{F}$ and
  $\mathrm{Cl}$ give the identical picture, and $\mathrm{P}$ and $\mathrm{S}$ give $c_i\le6$.};
\node[font=\scriptsize\bfseries,anchor=south west] at (3.95,0.68) {(b) hydrogen};
\node[font=\tiny,anchor=south west,text=ink!65] at (3.95,0.42) {$151$ of $195$ states survive};
\node[font=\tiny,inner sep=0pt,anchor=south] at (4.772,0.040) {0};
\node[font=\tiny,inner sep=0pt,anchor=south] at (5.117,0.040) {1};
\node[font=\tiny,inner sep=0pt,anchor=south] at (5.462,0.040) {2};
\node[font=\tiny,inner sep=0pt,anchor=south] at (5.807,0.040) {3};
\node[font=\tiny,inner sep=0pt,anchor=south] at (6.152,0.040) {4};
\node[font=\tiny,inner sep=0pt,anchor=south] at (6.497,0.040) {5};
\node[font=\tiny,inner sep=0pt,anchor=south] at (6.842,0.040) {6};
\node[font=\tiny,inner sep=0pt,anchor=east] at (4.550,-0.214) {0};
\node[font=\tiny,inner sep=0pt,anchor=east] at (4.550,-0.559) {1};
\node[font=\tiny,inner sep=0pt,anchor=east] at (4.550,-0.904) {2};
\node[font=\tiny,inner sep=0pt,anchor=east] at (4.550,-1.249) {3};
\node[font=\tiny,inner sep=0pt,anchor=east] at (4.550,-1.594) {4};
\node[font=\tiny,inner sep=0pt,anchor=east] at (4.550,-1.939) {5};
\node[font=\tiny,inner sep=0pt,anchor=east] at (4.550,-2.284) {6};
\node[font=\tiny,inner sep=0pt,anchor=east] at (4.550,-2.629) {7};
\node[font=\tiny,inner sep=0pt,anchor=east] at (4.550,-2.974) {8};
\fill[okc!45] (4.600,-0.345) rectangle (4.945,0.000);
\fill[okc!45] (4.945,-0.345) rectangle (5.290,0.000);
\fill[nogo!13] (5.290,-0.345) rectangle (5.635,0.000);
\fill[nogo!13] (5.635,-0.345) rectangle (5.980,0.000);
\fill[okc!45] (5.980,-0.345) rectangle (6.325,0.000);
\fill[okc!45] (6.325,-0.345) rectangle (6.670,0.000);
\fill[okc!45] (6.670,-0.345) rectangle (7.015,0.000);
\fill[okc!45] (4.600,-0.690) rectangle (4.945,-0.345);
\fill[nogo!13] (4.945,-0.690) rectangle (5.290,-0.345);
\fill[nogo!13] (5.290,-0.690) rectangle (5.635,-0.345);
\fill[nogo!13] (5.635,-0.690) rectangle (5.980,-0.345);
\fill[okc!45] (5.980,-0.690) rectangle (6.325,-0.345);
\fill[okc!45] (6.325,-0.690) rectangle (6.670,-0.345);
\fill[okc!45] (6.670,-0.690) rectangle (7.015,-0.345);
\fill[okc!45] (4.600,-1.035) rectangle (4.945,-0.690);
\fill[nogo!13] (4.945,-1.035) rectangle (5.290,-0.690);
\fill[nogo!13] (5.290,-1.035) rectangle (5.635,-0.690);
\fill[nogo!13] (5.635,-1.035) rectangle (5.980,-0.690);
\fill[okc!45] (5.980,-1.035) rectangle (6.325,-0.690);
\fill[okc!45] (6.325,-1.035) rectangle (6.670,-0.690);
\fill[okc!45] (6.670,-1.035) rectangle (7.015,-0.690);
\fill[okc!45] (4.600,-1.380) rectangle (4.945,-1.035);
\fill[nogo!13] (4.945,-1.380) rectangle (5.290,-1.035);
\fill[nogo!13] (5.290,-1.380) rectangle (5.635,-1.035);
\fill[nogo!13] (5.635,-1.380) rectangle (5.980,-1.035);
\fill[okc!45] (5.980,-1.380) rectangle (6.325,-1.035);
\fill[okc!45] (6.325,-1.380) rectangle (6.670,-1.035);
\fill[okc!45] (6.670,-1.380) rectangle (7.015,-1.035);
\fill[okc!45] (4.600,-1.725) rectangle (4.945,-1.380);
\fill[nogo!13] (4.945,-1.725) rectangle (5.290,-1.380);
\fill[nogo!13] (5.290,-1.725) rectangle (5.635,-1.380);
\fill[nogo!13] (5.635,-1.725) rectangle (5.980,-1.380);
\fill[okc!45] (5.980,-1.725) rectangle (6.325,-1.380);
\fill[okc!45] (6.325,-1.725) rectangle (6.670,-1.380);
\fill[okc!45] (6.670,-1.725) rectangle (7.015,-1.380);
\fill[okc!45] (4.600,-2.070) rectangle (4.945,-1.725);
\fill[nogo!13] (4.945,-2.070) rectangle (5.290,-1.725);
\fill[nogo!13] (5.290,-2.070) rectangle (5.635,-1.725);
\fill[nogo!13] (5.635,-2.070) rectangle (5.980,-1.725);
\fill[okc!45] (5.980,-2.070) rectangle (6.325,-1.725);
\fill[okc!45] (6.325,-2.070) rectangle (6.670,-1.725);
\fill[okc!45] (6.670,-2.070) rectangle (7.015,-1.725);
\fill[okc!45] (4.600,-2.415) rectangle (4.945,-2.070);
\fill[nogo!13] (4.945,-2.415) rectangle (5.290,-2.070);
\fill[nogo!13] (5.290,-2.415) rectangle (5.635,-2.070);
\fill[nogo!13] (5.635,-2.415) rectangle (5.980,-2.070);
\fill[okc!45] (5.980,-2.415) rectangle (6.325,-2.070);
\fill[okc!45] (6.325,-2.415) rectangle (6.670,-2.070);
\fill[okc!45] (6.670,-2.415) rectangle (7.015,-2.070);
\fill[okc!45] (4.600,-2.760) rectangle (4.945,-2.415);
\fill[nogo!13] (4.945,-2.760) rectangle (5.290,-2.415);
\fill[nogo!13] (5.290,-2.760) rectangle (5.635,-2.415);
\fill[nogo!13] (5.635,-2.760) rectangle (5.980,-2.415);
\fill[okc!45] (5.980,-2.760) rectangle (6.325,-2.415);
\fill[okc!45] (6.325,-2.760) rectangle (6.670,-2.415);
\fill[okc!45] (6.670,-2.760) rectangle (7.015,-2.415);
\fill[okc!45] (4.600,-3.105) rectangle (4.945,-2.760);
\fill[nogo!13] (4.945,-3.105) rectangle (5.290,-2.760);
\fill[nogo!13] (5.290,-3.105) rectangle (5.635,-2.760);
\fill[nogo!13] (5.635,-3.105) rectangle (5.980,-2.760);
\fill[okc!45] (5.980,-3.105) rectangle (6.325,-2.760);
\fill[okc!45] (6.325,-3.105) rectangle (6.670,-2.760);
\fill[okc!45] (6.670,-3.105) rectangle (7.015,-2.760);
\draw[muted!40,step=0.345cm,shift={(4.600,-3.105)}] (0,0) grid (2.415,3.105);
\draw[muted!62] (4.600,-3.105) rectangle (7.015,0.000);
\node[font=\tiny,anchor=south west] at (7.055,0.020) {$b$};
\node[font=\tiny,anchor=south,rotate=90] at (4.260,-1.552) {$d$};
\draw[nogo,line width=1.1pt] (5.290,-0.345) rectangle (5.980,0.000);
\node[anchor=north west,font=\tiny,align=left,text width=3.2cm] at (3.95,-3.30)
  {This is not a staircase, and hydrogen is the only element that is not. The boxed cells are the
  doubly and the triply bonded hydrogen. The reconstruction \emph{accepts} them, but reading
  them back through its hydrogen handling recovers a different electron count, so
  $\Tab$ excludes them. Beyond $b=3$ nothing is checked at all, as hydrogen has no valence list.
  The largest staircase that fits inside the teal set is $c_i\le1$, the duet rule.};
\node[font=\scriptsize\bfseries,anchor=south west] at (8.20,0.68) {(c) the probe, drawn: the cell $(a,d,b)=(\mathrm{C},2,3)$};
% --- step 1: the neighbourhoods -------------------------------------------------
\node[font=\tiny,anchor=north west,text=ink!75] at (8.20,0.34)
  {\textbf{1.}\ every splitting $b=o_1+\dots+o_L$ with $o_j\le3$, here three of them:};
\begin{scope}[shift={(9.55,-1.02)},scale=0.86,every node/.append style={transform shape}]
\node[Catom] (pa) at (0,0) {C};  \lp{pa}{90}{0.52}
\foreach \ang in {205,270,335} {\node[Xatom,minimum size=5.0mm,font=\tiny] (pa\ang) at (\ang:0.90) {F};
  \draw[bnd] (pa)--(pa\ang);}
\node[font=\tiny,anchor=north] at (0,-1.40) {$3=1{+}1{+}1$};
\node[Catom] (pb) at (2.55,0) {C};  \lp{pb}{90}{0.52}
\node[Xatom,minimum size=5.0mm,font=\tiny] (pb0) at ($(pb)+(215:0.90)$) {F};
\draw[bnd,double,double distance=1.3pt] (pb)--(pb0);
\node[Xatom,minimum size=5.0mm,font=\tiny] (pb1) at ($(pb)+(325:0.90)$) {F};
\draw[bnd] (pb)--(pb1);
\node[font=\tiny,anchor=north] at (2.55,-1.40) {$3=2{+}1$};
\node[Catom] (pc) at (4.85,0) {C};  \lp{pc}{90}{0.52}
\node[Xatom,minimum size=5.0mm,font=\tiny] (pc0) at (4.85,-0.96) {F};
\foreach \o in {-0.12,0,0.12} {\draw[bnd] ({4.85+\o},-0.32) -- ({4.85+\o},-0.66);}
\node[font=\tiny,anchor=north] at (4.85,-1.40) {$3=3$};
\end{scope}
% --- step 2: the matrix ---------------------------------------------------------
\node[font=\tiny,anchor=north west,text=ink!75] at (8.20,-2.58)
  {\textbf{2.}\ one splitting $\to$ one matrix \eqref{eq:probe}:};
\matrix (P) [bemat,anchor=north west] at (8.80,-3.00) {
  |[draw=none,hdr]| \& |[draw=none,hdr]| C \& |[draw=none,hdr]| F$_1$ \& |[draw=none,hdr]| F$_2$ \& |[draw=none,hdr]| F$_3$ \\
  |[draw=none,hdr]| C    \& 2 \& 1 \& 1 \& 1 \\
  |[draw=none,hdr]| F$_1$ \& 1 \& 6 \& 0 \& 0 \\
  |[draw=none,hdr]| F$_2$ \& 1 \& 0 \& 6 \& 0 \\
  |[draw=none,hdr]| F$_3$ \& 1 \& 0 \& 0 \& 6 \\
};
\begin{scope}[on background layer]
  \foreach \i in {2,...,5} {\fill[elec!22] (P-\i-\i.north west) rectangle (P-\i-\i.south east);}
\end{scope}
\cellbox{P}{2}{2}{okc}
\node[font=\tiny,anchor=north west,align=left,text width=4.05cm] at (11.45,-2.98)
  {$P_{00}=d$, and each ligand gets $8-2o_j$, so $c_j=4$ at every bond order and no ligand can be
  the reason a probe fails. Here $c_{\mathrm{C}}=\tfrac12\cdot2+3=4$ and
  $\Nfun(P)=20+2\cdot3=26$.};
\node[font=\tiny,anchor=north west,align=left,text width=4.05cm,text=ink!75] at (11.45,-4.46)
  {\textbf{5.}\ teal if and only if all three splittings come back unchanged. Requiring the count,
  and not merely a successful reconstruction, is what excludes a doubly bonded hydrogen.};
% --- steps 3-4: the pipeline ----------------------------------------------------
\node[font=\tiny,anchor=north west,align=left,text width=7.3cm,text=ink!75] at (8.20,-5.86)
  {\textbf{3--4.}\ through the evaluation's own two functions:};
\node[draw=muted!60,fill=ink!6,rounded corners=1.5pt,inner sep=2.4pt,font=\tiny,anchor=west]
  (pm) at (8.45,-6.42) {$P$};
\node[draw=muted!60,fill=ink!6,rounded corners=1.5pt,inner sep=2.4pt,font=\tiny,anchor=west]
  (ps) at (10.10,-6.42) {\texttt{FC(F)F} + charges};
\node[draw=okc!60,fill=okc!14,rounded corners=1.5pt,inner sep=2.4pt,font=\tiny,anchor=west]
  (pv) at (13.15,-6.42) {$\{\mathrm{C},3\mathrm{F}\}$,\ \ $26$};
\draw[-{Stealth[length=3.6pt]},muted!75] (pm.east) -- node[font=\tiny,above,inner sep=1.2pt] {recon.} (ps.west);
\draw[-{Stealth[length=3.6pt]},muted!75] (ps.east) -- node[font=\tiny,above,inner sep=1.2pt] {score} (pv.west);
\end{tikzpicture}
}
\caption{How the capacities $C_a$ of \eqref{eq:tabalg} are measured. A cell is one local state, with
$d=x_{ii}$ lone-pair electrons down the side and $b=\beta_i$ bonding pairs across the top, and teal
means that the reconstruction and the valency check both returned the probe unchanged. (a) For
carbon the enumeration returns exactly the staircase $\tfrac12d+b\le4$, so $C_{\mathrm{C}}=4$ is
read off rather than assumed. Nitrogen, oxygen, fluorine and chlorine give the same picture, and
phosphorus and sulphur give $C_a=6$. (b) Hydrogen is the single element of the data whose teal set
is not a staircase, and its shape is an artefact of the evaluation rather than a fact about chemistry
(\xref{Appendix~}{app:tabread}). (c) The procedure of \xref{Appendix~}{app:probe} on one cell.}
\label{fig:table}
\end{figure}

\subsection{What the enumeration returns}
\label{app:tabread}

The closed form \eqref{eq:tabalg} summarises almost all of what the enumeration accepts. For every
element except hydrogen, the accepted set is \emph{exactly} the staircase
$\tfrac12 d+b\le C_a$. The capacity is therefore well defined and the closed form is exact, and
$C_a$ takes only four values.
\begin{center}\footnotesize
\begin{tabular}{@{}cp{4.4cm}p{6.6cm}@{}}
\toprule
$C_a$ & elements & why \\
\midrule
$4$ & C, N, O, F, Cl, Ge, Br, Sn, Pb & the octet \eqref{eq:peratom}, recovered and not assumed \\
$5$ & Si & \\
$6$ & P, S, As, Se, Sb, Te, I, Bi & the expanded shell of a third-row atom \\
$\infty$ & the remaining elements, every metal, and He, Li, Be, B, \dots &
  no valence list is checked, so the only cap is the extent of the grid \\
\bottomrule
\end{tabular}
\end{center}
The three finite groups are the elements for which the evaluation states a valency rule, and
$C_a=\infty$ means that the whole grid is accepted, so for those elements the table imposes nothing
beyond the ranges of the state space that \eqref{eq:allowed} already enforces. Of the $\nTabCells$ cells of
the grid, $\nTabRows$ are accepted. Over the test split, C, N, O, F, Cl and Br reach exactly $c_i=4$,
so the octet is attained and not only respected.

\textbf{The exception and its cost.} Hydrogen alone returns something that is not a staircase
(\xref{Figure~}{fig:table}(b)). Here $b=0$ is accepted at every $d$, $b=1$ is accepted only at $d=0$,
$b\in\{2,3\}$ is rejected everywhere, and $b\ge4$ is accepted everywhere again. The rejections are
real, being the doubly and triply bonded hydrogens of stage~4. The acceptances beyond them are not a
chemical statement at all. The evaluation states no valency rule for hydrogen, so beyond the doubly
and triply bonded cases it accepts every state. The largest staircase that
fits inside the accepted set of hydrogen is $c_i\le1$, the duet rule, and no hydrogen of the data
leaves it.

\begin{remark}[The enumeration audits the algebra rather than replacing it]
\label{rem:algebraic}
The construction needs \eqref{eq:tabalg} together with one capacity per element, and the enumeration
is how these capacities are \emph{audited} against the evaluation that grades the output. The audit
passes wherever the evaluation states a valency rule. Adopting $C_{\mathrm{H}}=1$ for the one element where it
has none would make $\Tab$ the closed form at every element. It would shrink $\Tab$ from $\nTabRows$
local states to $9433$, forbidding states that the evaluation accepts and that no molecule of the data contains. We ship the enumerated table because \xref{Proposition~}{prop:valid} is stated
against \eqref{eq:target}, and the enumeration is what the evaluation supports. The
algebraic table is a subset of it, and it is the choice to make if the guarantee is to be stated
against chemistry instead.
\end{remark}

\subsection{The jam}
\label{app:jam}

Suppose the table were imposed at \emph{every} move rather than only at termination. By
\eqref{eq:tabalg}, this means keeping $c_i\le C_{a_i}$ at every atom throughout, so the question is
what a move does to $c$. Substituting \eqref{eq:moveeffect} into \eqref{eq:peratom} answers it
completely,
\begin{equation}
\delta c_i = \tfrac12\delta^{ii}_\tau + \delta^{ij}_\tau,
\qquad
\delta c_j = \tfrac12\delta^{jj}_\tau + \delta^{ij}_\tau,
\qquad
\delta c_{i'} = 0 \ \ (i'\ne i,j),
\label{eq:dc}
\end{equation}
and reading the four rows of the alphabet off it gives its whole effect.
\textsc{lone}$\to$\textsc{bond} has $(\delta c_i,\delta c_j)=(0,+1)$, as the pair already touched
$i$ and now also touches $j$, \textsc{bond}$\to$\textsc{lone} has $(-1,0)$, and \textsc{homolysis}
and \textsc{colligation} have $(-\tfrac12,-\tfrac12)$ and $(+\tfrac12,+\tfrac12)$, the shared pair
becoming half a pair each and back again. Summing these and using
$\delta^{ii}_\tau+\delta^{jj}_\tau=-2\delta^{ij}_\tau$ from \eqref{eq:rowsum} gives $\delta
c_i+\delta c_j = \delta^{ij}_\tau$, so a move that forms one unit of bond order raises $c_i+c_j$ by
one and a move that breaks one lowers it by one. Moreover, \emph{a move that raises $c$ at an atom does
not lower it there first}, as the two atoms move independently and a pair move raises $c$ at one of
them while leaving the other alone. An atom already at its capacity therefore blocks every move that
would raise it, whatever the rest of the chain is trying to do. This is the octet rule acting as a
\emph{dynamical} selection rule. It can block a chain of arrows completely. We call a step a \emph{jam} when no ordering of its arrows
keeps every atom within its capacity. On the test split, about one step in twenty that a chemist
draws with arrows alone is a jam.

\xref{Figure~}{fig:jam} works out the canonical instance, the Diels--Alder reaction. Six carbons close
a ring, three bonds lose a pair and three gain one, and every carbon holds four pairs before and after
the step. A chemist draws the step as three bond migrations. Each migration lowers $c$ by one at one
carbon and raises it by one at another, so every possible first arrow leaves some carbon with five
pairs, and a chain of arrows gated at every move cannot start. The move alphabet removes this jam,
because the two halves of a migration are separate moves (\xref{Remark~}{rem:migration}). By
\eqref{eq:dc}, the \textsc{bond}$\to$\textsc{lone} half lowers $c$ at one atom and raises it nowhere,
and the \textsc{lone}$\to$\textsc{bond} half raises it at one atom. A chain can take the three halves
that make room first and the three that fill it afterwards, so no carbon ever holds more than four
pairs.

Arrow Flow Matching nevertheless gates the stop class alone, because the valence rules describe the
molecules before and after a step. The chain moves freely in between, and each intermediate state
shows where a pair sits between two arrows, such as a pair held as a lone pair on an atom or a
hydrogen between its old and new partner.
\begin{figure}[t]
\centering
\resizebox{\textwidth}{!}{%
\begin{tikzpicture}[font=\small,
  cc/.style={circle,draw=ink!75,thick,fill=ink!8,minimum size=7.0mm,inner sep=0pt,font=\scriptsize}]
% ---------------- (a) one hop alone ----------------
\node[font=\scriptsize\bfseries,anchor=south] at (2.05,4.85) {(a) any \emph{one} migration alone};
\begin{scope}
\foreach \i/\x/\y in {1/0.55/2.75, 2/0.55/1.45, 3/2.05/0.70, 4/3.55/1.45, 5/3.55/2.75, 6/2.05/3.50}
  \node[cc] (a\i) at (\x,\y) {C$_\i$};
\draw[bnd,double,double distance=1.4pt] (a1)--(a2);
\draw[bnd] (a2)--(a3);
\draw[bnd,double,double distance=1.4pt] (a3)--(a4);
\draw[bnd,double,double distance=1.4pt] (a5)--(a6);
\draw[pairarrow] (0.13,2.18) .. controls (-0.85,2.80) and (0.30,3.85) .. (1.45,3.35);
\node[font=\tiny,muted!75] at (0.55,2.75) {}; % keep bounding box
\foreach \i/\dx/\dy in {1/-0.62/0.05, 2/-0.62/-0.05, 3/0.00/0.60, 4/0.62/-0.05, 5/0.62/0.05}
  \node[font=\tiny,muted!75] at ($(a\i)+(\dx,\dy)$) {$4$};
\node[font=\tiny,nogo,anchor=west] at ($(a6)+(0.48,0.34)$) {$c_6\!:4\!\to\!5$};
\node[font=\scriptsize,nogo,anchor=north,align=center,text width=4.3cm] at (2.05,-0.62)
  {\textbf{inadmissible}:\\ carbon 6 would hold five pairs};
\end{scope}
% ---------------- (b) all three together ----------------
\node[font=\scriptsize\bfseries,anchor=south] at (7.25,4.85) {(b) all three \emph{simultaneously}};
\begin{scope}[shift={(5.20,0)}]
\foreach \i/\x/\y in {1/0.55/2.75, 2/0.55/1.45, 3/2.05/0.70, 4/3.55/1.45, 5/3.55/2.75, 6/2.05/3.50}
  \node[cc] (b\i) at (\x,\y) {C$_\i$};
\draw[bnd,double,double distance=1.4pt] (b1)--(b2);
\draw[bnd] (b2)--(b3);
\draw[bnd,double,double distance=1.4pt] (b3)--(b4);
\draw[bnd,double,double distance=1.4pt] (b5)--(b6);
\draw[pairarrow,okc] (0.13,2.18) .. controls (-0.85,2.80) and (0.30,3.85) .. (1.45,3.35);
\draw[pairarrow,okc] (2.62,0.40) .. controls (2.56,-0.34) and (1.32,-0.34) .. (1.28,0.40);
\draw[pairarrow,okc] (2.65,3.35) .. controls (3.80,3.85) and (4.95,2.80) .. (3.97,2.18);
\foreach \i/\dx/\dy in {1/-0.62/0.05, 2/-0.62/-0.05, 3/0.00/0.60, 4/0.62/-0.05, 5/0.62/0.05, 6/0.00/0.62}
  \node[font=\tiny,muted!75] at ($(b\i)+(\dx,\dy)$) {$4$};
\node[font=\scriptsize,okc,anchor=north,align=center,text width=4.3cm] at (2.05,-0.62)
  {\textbf{admissible}:\\ every $\Delta c_i=0$};
\end{scope}
% ---------------- (c) the arithmetic and the decision ----------------
\node[font=\scriptsize\bfseries,anchor=north west] at (10.80,4.95) {(c) the total pair counts};
\node[anchor=north west,font=\tiny,align=left,text width=4.7cm] at (10.80,4.50)
  {Three bonds lose a pair, $\{12,34,56\}$, and three gain one, $\{23,45,16\}$, and adjacency
  matches them in exactly two ways, the two orientations of the ring. Each migration moves a pair
  across one shared atom, so by \eqref{eq:dc} it lowers $c$ at one neighbour and raises it at
  another, in one arrow,};
\node[anchor=north west,font=\tiny] at (10.95,2.45)
  {$12\to16$: $\delta c_2=-1$, $\delta c_6=+1$};
\node[anchor=north west,font=\tiny] at (10.95,2.12)
  {$34\to23$: $\delta c_4=-1$, $\delta c_2=+1$};
\node[anchor=north west,font=\tiny] at (10.95,1.79)
  {$56\to45$: $\delta c_6=-1$, $\delta c_4=+1$};
\node[anchor=north west,font=\tiny] at (10.95,1.44)
  {\hphantom{$12\to16$: }\;$\Delta c_i=0$ \ for every $i$};
\node[anchor=north west,font=\tiny,align=left,text width=4.7cm] at (10.80,0.92)
  {Every partial sum leaves some carbon at five, and only the full sum is admissible. This is what
  \emph{concerted} means, and it is a fact about the \emph{migration} rather than about this
  alphabet.};
\node[font=\scriptsize\bfseries,anchor=north west] at (10.80,-0.32) {(d) the alphabet's way out};
\node[anchor=north west,font=\tiny,align=left,text width=4.7cm] at (10.80,-0.72)
  {\textsc{bond}$\to$\textsc{lone} has $(\delta c_i,\delta c_j)=(-1,0)$ and
   \textsc{lone}$\to$\textsc{bond} has $(0,+1)$, so the half that \emph{makes room} is a move of
   its own. Taking the three breakings first and the three formings after, no carbon ever reaches
   five, and the jam is gone.};
\end{tikzpicture}
}
\caption{The Diels--Alder reaction is jammed \emph{as arrows} and not as moves. Butadiene and
ethylene close a six-membered ring, three bonds lose a pair and three gain one, and every carbon
starts and ends with a full octet, $c_i=4$. (a) Any single migration towards the product raises some
carbon to five pairs before it has lost one. The same happens for all six migrations of both
orientations, so there is no admissible \emph{first} arrow and hence no admissible ordering of
arrows at all. (b) The three migrations applied together change no total pair count anywhere,
which is what \emph{concerted} means. (c)--(d) The migration is not in the alphabet
(\xref{Remark~}{rem:migration}). Expanded into its two moves, its lowering half becomes a move that can
be taken on its own, and the jam disappears.}
\label{fig:jam}
\end{figure}

\subsection{The place where the table is checked}
\label{app:decision}

The construction gates the \emph{stop} move alone with $\Tab$, as \eqref{eq:allowed} and
\xref{Proposition~}{prop:valid} do. Once the step is cut into moves, a gate on every move also becomes
possible, as the jam of arrows disappears. The greedy procedure then finds an admissible ordering under it for
every test step, so gating the stop class alone is a choice and not a necessity. \xref{\S}{sec:cons} explains why we gate the stop class
alone. The intermediate states that this choice allows are the ones a chemist draws between two
arrows. \xref{Figure~}{fig:bridge} passes through both, a hydride between its old and new partner and a
carbon that holds four and a half pairs for one move.

\subsection{Proof of \xref{Proposition~}{prop:valid}}
\label{app:proofvalid}

\noindent\textbf{\xref{Proposition~}{prop:valid}} (Validity)\textbf{.}\ \itshape
Let a chain start at $B^r$, take moves in $\Allow(x_k)$, and be permitted to terminate only at a
state $x$ with $(a_i,x_{ii},\beta_i(x))\in\Tab$ for every $i$. Then it terminates in $\Sector$.
\upshape\par\medskip
\begin{proof}
By \eqref{eq:sector}, membership in $\Sector$ consists of three conditions at once. The terminal
state must be a point of the state space $\Xd$, it must carry the electron count of the reactant (R3), and
it must satisfy the $N$ local conditions (R4). We check them in turn.

\emph{The state space.} We show that $x_k\in\Xd$ for every $k$, by induction. The chain starts at
$x_0=B^r$, which lies in $\Xd$ because it is the bond--electron matrix of a real molecule. For the
inductive step, the move $y$ taken at $x_k$ lies in $\Allow(x_k)$ by hypothesis, and the first
clause of \eqref{eq:allowed} is $x_k+A_y\in\Xd$. Hence $x_{k+1}\in\Xd$.

\emph{The electron count.} Every update is a move of the alphabet, so $\Nfun(x_k)=\Nfun(B^r)$ for
every $k$ by \xref{Proposition~}{prop:conserve}. This holds at the terminal state in particular.

\emph{The local conditions.} The chain is permitted to terminate only at a state every atom of which
has $(a_i,x_{ii},\beta_i(x))\in\Tab$. This is the hypothesis, and it is the $N$ local
clauses of \eqref{eq:sector}.

The three conditions together are membership in $\Sector$.
\end{proof}

\section{The move bridge}
\label{app:bridgeapp}

This appendix expands the bridge over moves of \xref{\S}{sec:cons}. \xref{Table~}{tab:compare} sets
Discrete FlowER and Arrow Flow Matching side by side.

\begin{table}[t]
\centering\footnotesize
\caption{The two constructions. Only the elementary event changes, and the backbone network, the bridge
idea and the proper scoring rule are shared.}
\label{tab:compare}
\begin{tabular}{@{}p{2.7cm}p{4.5cm}p{5.6cm}@{}}
\toprule
& Discrete FlowER (\xref{\S}{sec:dfm}) & Arrow Flow Matching (\xref{\S}{sec:cons}) \\
\midrule
state space & $\Xd$ \eqref{eq:box} & $\Xd$ met with the sheet, stopping only in $\Sector$ \\
elementary event & an edit, the change of one entry & a move, $\Nfun(A_y)=0$ \\
head & $N(N{+}1)/2$ softmaxes, over $\mathcal{V}_{ij}$ of $\le15$ classes each \eqref{eq:head0} & one softmax, over $\Cls(x)$ of $\le4N^2{+}1$ classes \eqref{eq:head} \\
loss & cross-entropy on the endpoint \eqref{eq:loss0} & cross-entropy on the next move \eqref{eq:loss} \\
conservation & mean exact, variance $>0$ for $0<t<1$ \eqref{eq:Nvar} & surely, every moment (\xref{Prop.~}{prop:conserve}) \\
validity & not guaranteed (\xref{\S}{sec:limitation}) & surely (\xref{Prop.~}{prop:valid}) \\
score; beam & factorised \eqref{eq:score0}; no beam & exact trajectory \eqref{eq:rollout}; beam \\
\bottomrule
\end{tabular}
\end{table}

\subsection{Decomposition}
\label{app:decomp}

Read as a picture, $\Delta$ marks every entry it touches with a sign. An off-diagonal
$\Delta_{ij}<0$ is a bond \emph{broken} and $\Delta_{ij}>0$ a bond \emph{formed}, whereas a diagonal
$\Delta_{ii}<0$ is an atom \emph{donating} a lone pair and $\Delta_{ii}>0$ an atom \emph{accepting}
one. Cutting $\Delta$ into arrows means threading these marks together. The rule is
\emph{alternation}. An arrow takes a pair out of one place and puts it into the next, so along a
chain of atoms the bonds must read break, form, break, form, and so on. The marks are grouped into
walks
\begin{equation*}
i_0 \;\xrightarrow{\ \pm\ }\; i_1 \;\xrightarrow{\ \mp\ }\; i_2 \;\xrightarrow{\ \pm\ }\; \cdots
\end{equation*}
whose consecutive bond changes alternate in sign. The two ends of a walk are settled by the
diagonal. A walk that \emph{begins} with a formation must start at an atom donating a lone pair, as
something has to supply the new bond. A walk that \emph{ends} with a break must end at an atom
accepting one, as the broken pair has to land somewhere. A walk that closes into a cycle has no
ends, so it neither donates nor accepts. This is the pericyclic case, and the Diels--Alder reaction
of \xref{Appendix~}{app:jam} is one such six-atom cycle. Every consecutive break-and-form pair
along a walk is one curly arrow. Leftover donations matched to leftover acceptances with no bond
change between them are lone-pair transfers, and they become single arrows of their own. Each arrow
is then rewritten in the alphabet. An arrow into or out of a diagonal is already one of the two pair
moves, an arrow from bond to bond is a migration and expands into the two moves of
\xref{Remark~}{rem:migration}, and a step of odd parity is written with the single-electron moves of
\xref{Appendix~}{app:radicals}. That such a decomposition always exists is a theorem about
degree-preserving transformations~\citep{flamm2023}. \rev{Read move by move, a decomposed step
passes through more valid intermediate states than the chemist's arrows read one at a time
(\xref{Table~}{tab:intermediate}).}

\subsection{Ordering}
\label{app:ordering}

The $m$ moves of a step are a \emph{multiset} rather than a sequence, and their sum is $\Delta$
whatever order they are applied in. Not every order is usable, however, because every intermediate
matrix must satisfy \eqref{eq:allowed}, and a step that both forms and breaks the same bond can
drive its order to four on the way if the two moves are taken in the wrong order. We order them
greedily, at each point taking any remaining move that is admissible at the current state. This
carries no guarantee of success, because a step may contain two moves acting on the same entry in
opposite directions, so the counts need not evolve monotonically. It has not failed on the training or the test split.
It finds an admissible order also for the rare steps whose unordered factorisation would produce a
bond of order four. The ordering is deterministic per step, so it is computed once, offline, and cached with the
rest of the featurisation. \xref{Figure~}{fig:bridge} in \xref{Appendix~}{app:migration} shows this subsection and the preceding one
on one step, with the decomposition, the order, the states of the path and the target at each $k$.
\rev{Training along a fresh random admissible order of every step keeps accuracy and validity
(\xref{Table~}{tab:randomorder}).}

\subsection{\rev{The marginals of the move bridge}}
\label{app:fm}

{\color{blue}
This subsection shows that a chain that samples the minimiser of \eqref{eq:loss} has the marginals
of the move bridge, the discrete-time counterpart of the conditional-to-marginal argument of flow
matching~\citep{campbell2024,gat2024}. Fix a reactant $B^r$ and condition everything on it. The loss
\eqref{eq:loss} draws $k$ uniformly from the $m+1$ prefixes of a training step, so it weights the
step by $1/(m+1)$, and its training steps follow
$\tilde\pi(B^p\mid B^r)\propto\pi(B^p\mid B^r)/(m+1)$. Under $\tilde\pi$, let
$p_k(x)=\Pr[k\le m,\ x_k=x]$ be the probability that the bridge \eqref{eq:movebridge} has not stopped
after $k$ moves and sits at $x$. The cross-entropy is a strictly proper scoring rule
(\xref{Remark~}{rem:proper}), so the minimiser of \eqref{eq:loss} at a state $x$ after $k$ moves is
\begin{equation}
p_{k+1|k}(y\mid x)=\Pr\nolimits_{\tilde\pi}\big[y_k=y\mid k\le m,\ x_k=x\big],
\label{eq:nextmarginal}
\end{equation}
the share of training bridges through $x$ after $k$ moves whose next class is $y$.

\begin{proposition}[Marginals]
\label{prop:marginal}
A chain that starts at $x_0=B^r$, draws $y_k\sim p_{k+1|k}(\cdot\mid x_k)$, moves to
$x_{k+1}=x_k+A_{y_k}$ and stops at the first $y_k=\Stop$ has the marginals $p_k$ at every $k$, and
it stops at $x$ with probability $\tilde\pi(B^p=x\mid B^r)$.
\end{proposition}

\begin{proof}
By \eqref{eq:nextmarginal}, $\Pr_{\tilde\pi}[k\le m,\ x_k=x,\ y_k=y]=p_k(x)\,p_{k+1|k}(y\mid x)$.
The bridge applies another move after $k$ moves exactly when $y_k\ne\Stop$, and it stops at
$x_m=B^p$, so
\begin{equation*}
p_{k+1}(x')=\sum_{y\ne\Stop,\ x+A_y=x'}p_k(x)\,p_{k+1|k}(y\mid x),\qquad
\tilde\pi(B^p=x\mid B^r)=\sum_{k\ge0}p_k(x)\,p_{k+1|k}(\Stop\mid x).
\end{equation*}
The chain obeys the same recursion from the same start $p_0(x)=\ind[x=B^r]$, so by induction on $k$
it has the marginals $p_k$, and it stops at $x$ with probability $\tilde\pi(B^p=x\mid B^r)$.
\end{proof}

The head therefore needs the current state and $k$, and no history of moves. Training along random
orders adds the order of the moves to the training step and leaves the argument unchanged. The law
$\tilde\pi$ equals $\pi$ for every reactant whose recorded products need equally many moves.
}

\subsection{The choice of discrete time}
\label{app:ctime}

A continuous-time version of \xref{\S}{sec:cons} is available. It gives each move a rate and
integrates the path-space divergence \eqref{eq:pathkl} against a bridge whose unapplied moves fire
at rate $\lambda_t$. This is strictly more machinery for the same content, and it costs
three things. First, the weight that the time change puts on a training state, $\lambda_t$ times the
number $m-k_t$ of moves still to be applied, has unbounded variance as $t\to1$. Second, stopping
becomes a limit rather than a class of the softmax. Third, there is no per-candidate likelihood to rank by without integrating. The prefix
length of \eqref{eq:movebridge} avoids all three.

\section{The shared network and the two heads}
\label{app:network}

Discrete FlowER and Arrow Flow Matching share one backbone network and differ in the output layer
that turns its per-atom vectors into logits.

\subsection{The backbone}
\label{app:netparam}

The network must see both where the bridge started and where it currently stands, as the difference
is what identifies the entries that have already moved. Both are small integers, so we pack them
into a single index per entry and embed them with a lookup table,
\begin{align*}
\gamma_{ij} &= 4\cdot B^r_{ij}+(x_t)_{ij}\in\{0,\dots,15\}\quad(i\ne j),
\qquad \gamma_{ii}:=0,\\
\tilde\gamma_i &= 15\cdot B^r_{ii}+(x_t)_{ii}\in\{0,\dots,224\} ,
\end{align*}
where $4$ and $15$ are the sizes of $\mathcal{V}_{ij}$ off and on the diagonal.
The diagonal is removed from the pairwise code, whose alphabet of $15\times15=225$ values would
overflow the sixteen bond codes, and it is carried per atom instead, which also reduces its storage
from $N^2$ to $N$. With $z^{(l)}_i\in\mathbb{R}^{\dmod}$ the hidden state of atom $i$ at layer $l$,
$\dmod$ the width, $\zeta(t)$ a sinusoidal time embedding and
$\mathrm{emb}^{\mathrm{pair}},\mathrm{emb}^{\mathrm{el}},\mathrm{emb}^{\mathrm{dia}}$ learned lookup
tables, each of which is an affine map of a one-hot code, we have
\begin{equation*}
R_{ij}=\mathrm{GELU}\big(\mathrm{emb}^{\mathrm{pair}}[\gamma_{ij}]\big),
\qquad
z^{(0)}_i=\sqrt{\dmod}\Big(\mathrm{emb}^{\mathrm{el}}[a_i]+\mathrm{emb}^{\mathrm{dia}}[\tilde\gamma_i]\Big),
\end{equation*}
and, for attention head $h$,
\begin{equation*}
\mathrm{bias}^{(l)}_{h,ij}=\big\langle \mathsf{Q}^{(l)}_{h,i}+\mathsf{Q}^{(l)}_{h,0},\ [R_{ij};\zeta(t)]_h\big\rangle,
\qquad
z^{(l+1)}=\mathrm{Attn}^{(l)}\big(z^{(l)};\mathrm{bias}^{(l)}\big),
\end{equation*}
where $\mathsf{Q}^{(l)}_{h,i}$ is the query of atom $i$ in head $h$, $\mathsf{Q}^{(l)}_{h,0}$ is a
learned query shared by all atoms and $[\cdot]_h$ is the slice of head $h$, so that the pairwise
code enters as a relative attention bias rather than as an $O(N^2 \dmod)$ tensor. Sans-serif letters
denote learned projections. In Arrow Flow Matching the move count $k$ enters through the same
sinusoidal embedding, so that $\zeta(k)$ replaces $\zeta(t)$ wherever it appears, and $x_k$ replaces
$x_t$ in the codes.

\subsection{The entrywise output layer}
\label{app:entryhead}

The logit vectors $\ell_{ij}$ of \eqref{eq:head0} come from two output layers,
$\ell_{ij}=\ell^{\mathrm{bond}}_{ij,\cdot}$ off the diagonal and $\ell_{ii}=\ell^{\mathrm{lone}}_{i,\cdot}$
on it, where
\begin{equation*}
\ell^{\mathrm{bond}}_{ij,\nu}=\frac{\big\langle \mathsf{Q}_{i,\nu},\mathsf{K}_{j,\nu}\big\rangle+\big\langle \mathsf{Q}_{j,\nu},\mathsf{K}_{i,\nu}\big\rangle}{\sqrt{d_{\mathrm{head}}}}+\Gamma^{\mathrm{bond}}[\gamma_{ij}]_\nu+\psi^{\mathrm{bond}}_\nu(t),
\qquad \nu\in\mathcal{V}_{ij}\ \ (i<j),
\end{equation*}
\begin{equation*}
\ell^{\mathrm{lone}}_{i,\nu}=\big(W_o z_i\big)_\nu+\Gamma^{\mathrm{lone}}[\tilde\gamma_i]_\nu+\psi^{\mathrm{lone}}_\nu(t),
\qquad \nu\in\mathcal{V}_{ii} ,
\end{equation*}
where $\mathsf{Q}_{i,\nu},\mathsf{K}_{i,\nu}$ are low-rank projections of the last hidden state
$z_i$, $\Gamma^{\mathrm{bond}},\Gamma^{\mathrm{lone}}$ are learned bias tables and
$\psi^{\mathrm{bond}}_\nu,\psi^{\mathrm{lone}}_\nu$ are learned time biases. The bond logit is a
\emph{symmetrised} bilinear form, so that
$\ell^{\mathrm{bond}}_{ij,\nu}=\ell^{\mathrm{bond}}_{ji,\nu}$ for all $i,j,\nu$. Symmetry is
therefore a property of the parameterisation, and it is never imposed afterwards on a raw asymmetric
field.

\textbf{Copy initialisation.} Most entries do not change during a step, so the correct output is
overwhelmingly ``keep the current value''. With $\Lambda>0$, setting
$\Gamma^{\mathrm{bond}}[\gamma]_\nu|_{\mathrm{init}}=\Lambda\,\ind[\nu=\gamma\bmod4]$ and
$\Gamma^{\mathrm{lone}}[\tilde\gamma]_\nu|_{\mathrm{init}}=\Lambda\,\ind[\nu=
\tilde\gamma\bmod15]$ makes the network do that at initialisation, as by construction of
the codes $\gamma_{ij}\bmod4=(x_t)_{ij}$ and $\tilde\gamma_i\bmod15=(x_t)_{ii}$, so the logit
at the current value exceeds the others by $\Lambda$ and
$p^{ij}_\theta(x_{ij})|_{\mathrm{init}}=\exp\Lambda/(\exp\Lambda+3)\approx0.999$ for $\Lambda=8$ and
$i<j$. The rationale is quantitative, since the identity map is correct for all but $O(1)$ of the
$N(N+1)/2$ entries, while an Adam update at learning rate $\eta$ moves a logit by at most $O(\eta)$, so discovering it from a random start costs $O(\Lambda/\eta)$ updates spent on
learning to copy.

\subsection{The move head}
\label{app:headapp}

The move head replaces the two output layers of \xref{Appendix~}{app:entryhead}. \xref{Figure~}{fig:head}
draws the four stages of \eqref{eq:head}. The backbone produces one vector per atom. Four low-rank
bilinear grids, one per move type, give the move logits, and the pooled molecule gives the stop logit.
The mask \eqref{eq:allowed} and the stop gate $x\in\Sector$ then fix the class set $\Cls(x)$, and a
single softmax normalises over it. No mass reaches a move that would leave the state space, or a
stop at a state outside $\Sector$. By \xref{Remark~}{rem:inverse} the class set is never empty, so
\eqref{eq:head} is always a well-defined distribution. \xref{Figure~}{fig:mask} shows stage (c) at a
real state.
\begin{figure}[t]
\centering
\resizebox{\textwidth}{!}{%
\begin{tikzpicture}[font=\small,
  fl/.style={-{Stealth[length=4pt]},muted!75,line width=0.8pt},
  hbox/.style={draw=muted!60,fill=pairc!12,minimum width=0.30cm,minimum height=0.80cm,inner sep=0pt}]
% ---------------- (a) the backbone ----------------
\node[font=\scriptsize\bfseries,anchor=north west] at (0,3.95) {(a) the backbone, unchanged};
\foreach \i in {1,...,5} \node[atom,minimum size=4.6mm,font=\tiny] (at\i) at (0.30+0.62*\i,2.55) {$\i$};
\node[font=\tiny,anchor=north,align=center,text width=3.9cm] at (2.15,2.22)
  {entry codes of $(B^r,x)$, then relative self-attention over atoms};
\foreach \i in {1,...,5} \node[hbox] (hb\i) at (0.30+0.62*\i,0.90) {};
\node[font=\tiny,anchor=north] at (2.15,0.36) {one vector $z_i$ per atom};
\draw[fl] (2.15,1.62) -- (2.15,1.36);
% ---------------- (b) the logits ----------------
\node[font=\scriptsize\bfseries,anchor=north west] at (4.40,3.95) {(b) the output layer};
\foreach \l/\dx/\dy/\op in {3/0.27/0.27/0.30, 2/0.18/0.18/0.45, 1/0.09/0.09/0.65, 0/0/0/1} {
  \fill[muted!30,opacity=\op] (4.75+\dx,1.05+\dy) rectangle (6.35+\dx,2.65+\dy);
  \draw[muted!62,opacity=\op] (4.75+\dx,1.05+\dy) rectangle (6.35+\dx,2.65+\dy);}
\draw[muted!45,step=0.32cm,shift={(4.75,1.05)}] (0,0) grid (1.60,1.60);
\node[font=\tiny,anchor=north,align=center,text width=2.6cm] at (5.55,0.94)
  {$\ell_\theta(x,k)_y$, a low-rank bilinear form on $z_i,z_j$, one grid per type, of shape $(4,N,N)$};
\node[draw=muted!62,fill=muted!30,minimum width=0.68cm,minimum height=0.40cm,inner sep=0pt,
  font=\tiny] at (7.25,3.40) {$\ell_\theta(x,k)_{\Stop}$};
\node[font=\tiny,anchor=north,align=center,text width=1.15cm] at (7.25,3.14) {from the pooled atoms};
\draw[fl] (3.60,1.85) -- (4.55,1.85);
% ---------------- (c) the mask ----------------
\node[font=\scriptsize\bfseries,anchor=north west] at (8.15,3.95) {(c) the mask};
\foreach \l/\dx/\dy/\op in {3/0.27/0.27/0.30, 2/0.18/0.18/0.45, 1/0.09/0.09/0.65} {
  \fill[okc!25,opacity=\op] (8.50+\dx,1.05+\dy) rectangle (10.10+\dx,2.65+\dy);
  \draw[muted!62,opacity=\op] (8.50+\dx,1.05+\dy) rectangle (10.10+\dx,2.65+\dy);}
\foreach \i/\j in {0/1, 0/3, 1/0, 1/4, 2/2, 3/1, 3/4, 4/0, 4/3}
  \fill[okc!45] (8.50+0.32*\j,2.65-0.32*\i-0.32) rectangle (8.50+0.32*\j+0.32,2.65-0.32*\i);
\draw[muted!45,step=0.32cm,shift={(8.50,1.05)}] (0,0) grid (1.60,1.60);
\draw[muted!62] (8.50,1.05) rectangle (10.10,2.65);
\node[font=\tiny,anchor=north,align=center,text width=2.6cm] at (9.30,0.94)
  {$\Allow(x)$: three clauses \eqref{eq:allowed}, five tests \eqref{eq:fivetests}};
\node[draw=muted!62,fill=okc!45,minimum width=0.68cm,minimum height=0.40cm,inner sep=0pt,
  font=\tiny] at (11.00,3.40) {$x\in\Sector$};
\node[font=\tiny,anchor=north,align=center,text width=1.15cm] at (11.00,3.14) {one table lookup per atom};
\draw[fl] (7.60,1.85) -- (8.30,1.85);
% ---------------- (d) the distribution ----------------
\node[font=\scriptsize\bfseries,anchor=north west] at (11.90,3.95) {(d) one softmax};
\node[anchor=north west,font=\scriptsize,align=left,text width=3.6cm] at (11.90,3.45)
  {Every class outside $\Cls(x)$, that is every inadmissible move, and $\Stop$ itself when $x\notin\Sector$, is set to $-\infty$
  \emph{before} the normalisation,};
\node[anchor=north west,font=\scriptsize] at (12.05,1.60) {$p_\theta(\,\cdot\mid x,k)=\mathrm{softmax}_{\Cls(x)}(\ell)$};
\node[anchor=north west,font=\tiny,align=left,text width=3.6cm] at (11.90,1.05)
  {so that no mass reaches a move that would leave the state space, or a stop outside $\Sector$.};
\draw[fl] (11.25,1.85) -- (11.80,1.85);
% ---------------- the footer ----------------
\node[anchor=north west,font=\scriptsize,align=left,text width=15.4cm] at (0,-0.40)
  {Nothing in (a) changes from the entrywise formulation, and only (b)--(d) do. The class set has
  no ragged shape and no dynamic size, as it is the fixed grid of (b) with the boolean tensor of
  (c) laid over it, so the mask costs less than the backbone (\xref{Appendix~}{app:gpu}).};
\end{tikzpicture}
}
\caption{The head. There are four grids of move logits, one per type and each indexed by an ordered
atom pair, plus one stop logit from the pooled molecule, then a boolean tensor of the same shape
plus one boolean for stopping, and finally a single softmax over what survives.}
\label{fig:head}
\end{figure}

\subsection{The mask on a GPU}
\label{app:gpu}

The state-dependent alphabet costs no throughput, because every move is named by a type and an
ordered atom pair. The class set is a fixed $(4,N,N)$ grid plus one class, the same shape as the
output of the entrywise output layer, and the mask is a boolean tensor of that shape. The softmax over
$\Cls(x)$ in \eqref{eq:head} is computed by setting every class outside $\Cls(x)$ to $-\infty$
\emph{before} the normalisation, as in constrained decoding for
language~\citep{hokamp2017,post2018,willard2023}. Four of the five tests of \eqref{eq:fivetests}
read a \emph{per-atom} quantity, so they are vectors of length $N$ broadcast along the axis on which
they do not depend. The remaining test, on $x_{ij}$, is the only one whose quantity varies over both
atom axes. The sign of $\delta^{ij}_\tau$ fixes the direction of its inequality, so it reduces to a
choice between two boolean grids, room to grow a bond or a pair to give up, and no integer tensor of
size $[N_{\mathrm{batch}},4,N,N]$ is ever materialised. The stop gate reads $\Tab$, stored as a flat
boolean tensor indexed by $(a_i,x_{ii},\beta_i)$ with a few thousand entries resident on the device.
The only admissible local state of the padding element is the all-zero one that padded atoms hold,
so padding never blocks the stop class. The stages are the following.
\begin{center}\footnotesize
\begin{tabular}{@{}p{5.3cm}p{4.2cm}p{3.2cm}@{}}
\toprule
stage & shape & cost \\
\midrule
backbone network (unchanged) & $[N_{\mathrm{batch}},N,d_{\mathrm{model}}]$, $N^2$ attention & dominant, unchanged \\
move logits, bilinear per type & $[N_{\mathrm{batch}},4,N,N]$ & one \texttt{matmul} \\
stop logit, from pooled atoms & $[N_{\mathrm{batch}}]$ & negligible \\
per-atom $x_{ii}$ and $\beta_i$ & $[N_{\mathrm{batch}},N]$ & a diagonal and a row sum \\
\textbf{move mask}, the five tests \eqref{eq:fivetests} & $[N_{\mathrm{batch}},4,N,N]$ & four of the five broadcast over one axis \\
\textbf{stop mask}, one lookup per atom & $[N_{\mathrm{batch}},N]$ & an \texttt{index\_select}, then \texttt{all} \\
state update & $[N_{\mathrm{batch}},N,N]$ & four scatter-adds \\
\bottomrule
\end{tabular}
\end{center}
Building $\Allow(x)$ thus costs one diagonal, one row sum, four broadcast comparisons and one select,
and the roll-out has no dynamic shapes and no host synchronisation. \xref{Figure~}{fig:gpu} draws the
broadcast structure.
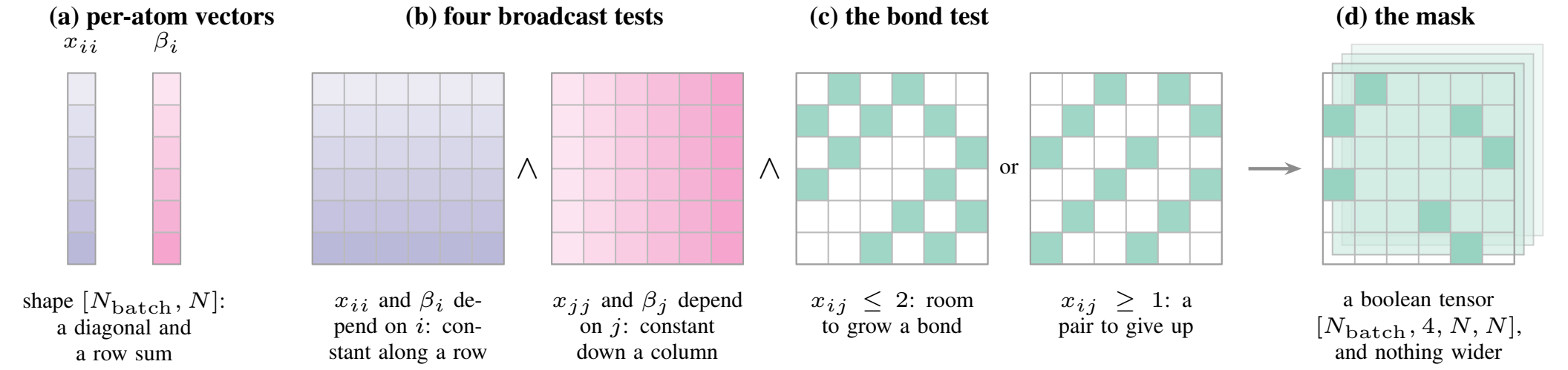
\begin{figure}[t]
\centering
\resizebox{\textwidth}{!}{%
\begin{tikzpicture}[font=\small,
  fl/.style={-{Stealth[length=4.5pt]},muted!75,line width=0.9pt}]
\def\c{0.30}
% ---------------- (a) the two per-atom vectors ----------------
\node[font=\scriptsize\bfseries,anchor=north west] at (0,3.30) {(a) per-atom vectors};
\node[font=\tiny,anchor=south] at (0.43,2.62) {$x_{ii}$};
\node[font=\tiny,anchor=south] at (1.23,2.62) {$\beta_i$};
\foreach \k in {0,...,5} {
  \fill[elec!\the\numexpr14+7*\k\relax] (0.30,{2.55-\c-\c*\k}) rectangle (0.56,{2.55-\c*\k});
  \fill[pairc!\the\numexpr12+6*\k\relax] (1.10,{2.55-\c-\c*\k}) rectangle (1.36,{2.55-\c*\k});}
\foreach \x in {0.30,1.10} {
  \draw[muted!62] (\x,{2.55-6*\c}) rectangle ({\x+0.26},2.55);
  \foreach \k in {1,...,5} \draw[muted!45] (\x,{2.55-\c*\k})--({\x+0.26},{2.55-\c*\k});}
\node[font=\tiny,anchor=north,align=center,text width=2.1cm] at (0.83,0.62)
  {shape $[N_{\mathrm{batch}},N]$: a diagonal and a row sum};
% ---------------- (b) four tests that broadcast ----------------
\node[font=\scriptsize\bfseries,anchor=north west] at (3.35,3.30) {(b) four broadcast tests};
\foreach \k in {0,...,5}
  \fill[elec!\the\numexpr14+7*\k\relax] (2.60,{2.55-\c-\c*\k}) rectangle ({2.60+6*\c},{2.55-\c*\k});
\draw[muted!45,step=\c cm,shift={(2.60,{2.55-6*\c})}] (0,0) grid ({6*\c},{6*\c});
\draw[muted!62] (2.60,{2.55-6*\c}) rectangle ({2.60+6*\c},2.55);
\node[font=\tiny,anchor=north,align=center,text width=1.95cm] at (3.50,0.62)
  {$x_{ii}$ and $\beta_i$ depend on $i$: constant along a row};
\node[font=\small] at (4.62,1.65) {$\wedge$};
\foreach \k in {0,...,5}
  \fill[pairc!\the\numexpr12+6*\k\relax] ({4.85+\c*\k},{2.55-6*\c}) rectangle ({4.85+\c+\c*\k},2.55);
\draw[muted!45,step=\c cm,shift={(4.85,{2.55-6*\c})}] (0,0) grid ({6*\c},{6*\c});
\draw[muted!62] (4.85,{2.55-6*\c}) rectangle ({4.85+6*\c},2.55);
\node[font=\tiny,anchor=north,align=center,text width=1.95cm] at (5.75,0.62)
  {$x_{jj}$ and $\beta_j$ depend on $j$: constant down a column};
% ---------------- (c) the one test on both axes ----------------
\node[font=\small] at (6.90,1.65) {$\wedge$};
\node[font=\scriptsize\bfseries,anchor=north west] at (7.15,3.30) {(c) the bond test};
\foreach \i/\j in {0/1,0/3,1/0,1/2,1/4,2/1,2/5,3/0,3/4,4/3,4/5,5/2,5/4}
  \fill[okc!42] ({7.15+\c*\j},{2.55-\c-\c*\i}) rectangle ({7.15+\c+\c*\j},{2.55-\c*\i});
\draw[muted!45,step=\c cm,shift={(7.15,{2.55-6*\c})}] (0,0) grid ({6*\c},{6*\c});
\draw[muted!62] (7.15,{2.55-6*\c}) rectangle ({7.15+6*\c},2.55);
\node[font=\tiny,anchor=north,align=center,text width=1.95cm] at (8.05,0.62)
  {$x_{ij}\le2$: room to grow a bond};
\node[font=\tiny] at (9.15,1.65) {or};
\foreach \i/\j in {0/2,0/4,1/1,1/5,2/0,2/3,3/2,3/5,4/1,4/4,5/0,5/3}
  \fill[okc!42] ({9.35+\c*\j},{2.55-\c-\c*\i}) rectangle ({9.35+\c+\c*\j},{2.55-\c*\i});
\draw[muted!45,step=\c cm,shift={(9.35,{2.55-6*\c})}] (0,0) grid ({6*\c},{6*\c});
\draw[muted!62] (9.35,{2.55-6*\c}) rectangle ({9.35+6*\c},2.55);
\node[font=\tiny,anchor=north,align=center,text width=1.95cm] at (10.25,0.62)
  {$x_{ij}\ge1$: a pair to give up};
% ---------------- (d) the mask ----------------
\draw[fl] (11.40,1.65) -- (11.90,1.65);
\node[font=\scriptsize\bfseries,anchor=north west] at (12.10,3.30) {(d) the mask};
\foreach \l/\dx/\dy/\op in {3/0.27/0.27/0.30, 2/0.18/0.18/0.45, 1/0.09/0.09/0.65} {
  \fill[okc!22,opacity=\op] ({12.10+\dx},{2.55-6*\c+\dy}) rectangle ({12.10+6*\c+\dx},{2.55+\dy});
  \draw[muted!62,opacity=\op] ({12.10+\dx},{2.55-6*\c+\dy}) rectangle ({12.10+6*\c+\dx},{2.55+\dy});}
\foreach \i/\j in {0/1,1/0,1/4,2/5,3/0,4/3,5/4}
  \fill[okc!45] ({12.10+\c*\j},{2.55-\c-\c*\i}) rectangle ({12.10+\c+\c*\j},{2.55-\c*\i});
\draw[muted!45,step=\c cm,shift={(12.10,{2.55-6*\c})}] (0,0) grid ({6*\c},{6*\c});
\draw[muted!62] (12.10,{2.55-6*\c}) rectangle ({12.10+6*\c},2.55);
\node[font=\tiny,anchor=north,align=center,text width=2.4cm] at (13.00,0.62)
  {a boolean tensor $[N_{\mathrm{batch}},4,N,N]$, and nothing wider};
\end{tikzpicture}
}
\caption{How the mask of \xref{Figure~}{fig:mask} is computed. The grids are schematic, with $N=6$,
and the shading shows the axis on which each factor depends. The mask costs less than the backbone
network, which is quadratic in $N$ and shared with Discrete FlowER.}
\label{fig:gpu}
\end{figure}

\section{Decoding}
\label{app:decoding}

This appendix expands the sampling of \xref{\S}{sec:cons} and records which decoders and ranking rules
each model supports.

\subsection{The move decoder}
\label{app:decoder}

\textbf{The beam decoder, and where it applies.} The model of \xref{\S}{sec:cons} admits a \emph{beam} decoder
and Discrete FlowER does not, for the reason that a beam always needs. A beam extends partial
hypotheses and compares their partial scores, so the output must factorise as an ordered chain of
conditionals, each of which is conditioned on the prefix already committed to. Here it does, as
\eqref{eq:rollout} is that chain rule, $x_k$ \emph{is} the prefix, and truncating the sum at $k$
gives a partial score on which every hypothesis of the same length is comparable. In
\eqref{eq:euler} nothing is committed. The head is re-formed from scratch at each of the $S$ Euler
updates, the whole matrix is resampled, and the emitted candidate is read off the last update alone. The
intermediate distributions are therefore not the conditionals of any factorisation of
$p_\theta(\Bhat\mid B^r)$, so there is no prefix, no partial score and nothing that a beam could
extend. \xref{Figure~}{fig:beam} draws both decoders. The rest of this subsection records the one way in
which a beam can break a guarantee, and how the roll-out budget is handled.

\textbf{A beam wider than the alphabet.} There is one way in which a decoder can break
a guarantee that the parameterisation holds. A beam of width $N_{\mathrm{beam}}$ asks each
hypothesis for its $N_{\mathrm{beam}}$ best continuations, and a small molecule can have fewer
admissible classes than that. A top-$N_{\mathrm{beam}}$ selection over a masked row then fills the
surplus slots with classes whose log-probability is $-\infty$, which are the moves that the
mask was built to forbid. Applying one of them takes the state out of the state space, and the
candidate does not reconstruct. Before the fix, such slots lowered the validity of beam candidates
below one on the small molecules, and the defect is invisible under sampling, where a Gumbel
arg-max over $-\infty$ can never select a masked class. The fix is to read the surplus slots off the
running \emph{score} rather than off the class index. A slot whose cumulative log-probability is not
finite holds no trajectory, so it takes no move and emits its last stoppable state. \emph{The mask
makes the guarantee true of the distribution, and the decoder has to be careful not to sample
outside its support.}

\textbf{The roll-out budget.} The chain is capped at $S=\rolloutS$ moves, well above the $\nMovesMean$ moves of an
average test step. A hypothesis that has not stopped by then emits the
last state at which it was allowed to stop, which always exists because the chain starts at
$B^r\in\Sector$. The guarantee therefore holds for
every budget, including $S=0$, and the cap is a compute knob rather than a correctness assumption.
The same fallback serves the residue of states inside $\Sector$ that the evaluation rejects
(\xref{Appendix~}{app:qualif}).
\xref{Figure~}{fig:beam}(a) draws a roll-out.
\begin{figure}[t]
\centering
\resizebox{\textwidth}{!}{%
\begin{tikzpicture}[font=\small,
  st/.style={circle,draw=ink!65,fill=ink!6,minimum size=7.2mm,inner sep=0pt,font=\tiny},
  stp/.style={draw=okc,fill=okc!35,rounded corners=1.5pt,minimum size=5.2mm,inner sep=1pt,font=\tiny},
  ed/.style={-{Stealth[length=3.6pt]},muted!75,line width=0.7pt}]
% ---------------- (a) the roll-out ----------------
\node[font=\scriptsize\bfseries,anchor=north west] at (0,5.05) {(a) rolling the chain forward};
\node[st] (r) at (0.75,2.45) {$B^r$};
\node[st] (a) at (3.05,3.55) {$x^{\mathrm{I}}_{1}$};
\node[st] (b) at (3.05,1.95) {$x^{\mathrm{II}}_{1}$};
\node[stp] (s0) at (3.05,0.55) {$\Stop$};
\draw[ed] (r)--(a) node[midway,above,sloped,font=\tiny] {$s_1$};
\draw[ed] (r)--(b) node[midway,above,sloped,font=\tiny] {$s_2$};
\draw[ed] (r)--(s0) node[midway,below,sloped,font=\tiny] {$s_3$};
\node[st] (c) at (5.55,4.15) {$x^{\mathrm{I}}_{2}$};
\node[stp] (s1) at (5.55,3.05) {$\Stop$};
\draw[ed] (a)--(c) node[midway,above,sloped,font=\tiny] {$s_4$};
\draw[ed] (a)--(s1) node[midway,below,sloped,font=\tiny] {$s_5$};
\node[stp] (s2) at (5.55,1.75) {$\Stop$};
\draw[ed] (b)--(s2) node[midway,above,sloped,font=\tiny] {$s_6$};
\node[stp] (s3) at (7.20,4.15) {$\Stop$};
\draw[ed] (c)--(s3) node[midway,above,font=\tiny] {$s_7$};
\node[font=\tiny,anchor=west,align=left] at (6.10,0.55) {$\widehat B=B^r$: nothing to do};
\draw[ed,okc] (s0)--(5.95,0.55);
\node[font=\tiny,anchor=west] at (6.10,3.05) {$\widehat B=x^{\mathrm{I}}_{1}$};
\node[font=\tiny,anchor=west] at (6.10,1.75) {$\widehat B=x^{\mathrm{II}}_{1}$};
\node[font=\tiny,anchor=west] at (7.62,4.15) {$\widehat B=x^{\mathrm{I}}_{2}$};
\node[anchor=north west,font=\tiny,align=left,text width=8.2cm] at (0,0.05)
  {A chain stops or applies one move. The score of a candidate is the exact log-probability of its trajectory, $\sum_k\log
  p_\theta(y_k\mid x_k,k)$, so the emitted $x^{\mathrm{I}}_{2}$ above scores
  $s_1+s_4+s_7$. As the moves are sequential, the model also admits a \emph{beam}.};
% ---------------- (b) the beam pitfall ----------------
\node[font=\scriptsize\bfseries,anchor=north west] at (9.25,5.05) {(b) a beam is wider than the alphabet, sometimes};
\node[anchor=north west,font=\tiny,align=left,text width=6.3cm] at (9.25,4.60)
  {A beam of width $N_{\mathrm{beam}}$ asks each hypothesis for its $N_{\mathrm{beam}}$ best
  continuations. A small molecule can have fewer admissible classes than that, and a
  top-$N_{\mathrm{beam}}$ selection over a masked row then returns, for the surplus slots, classes
  whose log-probability is $-\infty$, which are the moves that the mask was built to
  forbid,};
\foreach \i/\v/\c in {0/{$-0.4$}/okc, 1/{$-1.8$}/okc, 2/{$-2.9$}/okc,
                      3/{$-\infty$}/nogo, 4/{$-\infty$}/nogo, 5/{$-\infty$}/nogo} {
  \node[draw=\c,fill=\c!18,minimum width=0.88cm,minimum height=0.46cm,inner sep=0pt,font=\tiny]
    at ({9.70+0.98*\i},2.20) {\v};
  \node[font=\tiny,anchor=north,text=muted!75] at ({9.70+0.98*\i},1.90) {slot \the\numexpr\i+1\relax};}
\node[font=\tiny,anchor=north west,text=nogo] at (9.25,1.58)
  {applying one of the last three would leave the state space};
\node[anchor=north west,font=\tiny,align=left,text width=6.3cm] at (9.25,1.22)
  {\textbf{The fix} reads the surplus slots off the running \emph{score}, so a slot with no finite
  score takes no move and emits its last stoppable state.};
\end{tikzpicture}
}
\caption{Sampling. The edge scores $s_1,\dots,s_7$, which are the log-probabilities of the classes
taken, are symbols rather than measurements. Every edge leaving a state is a class of one masked
softmax, and the score of a candidate is a plain sum along its trajectory. Panel~(b) shows the beam
slots that the fix of \xref{Appendix~}{app:decoder} handles.}
\label{fig:beam}
\end{figure}
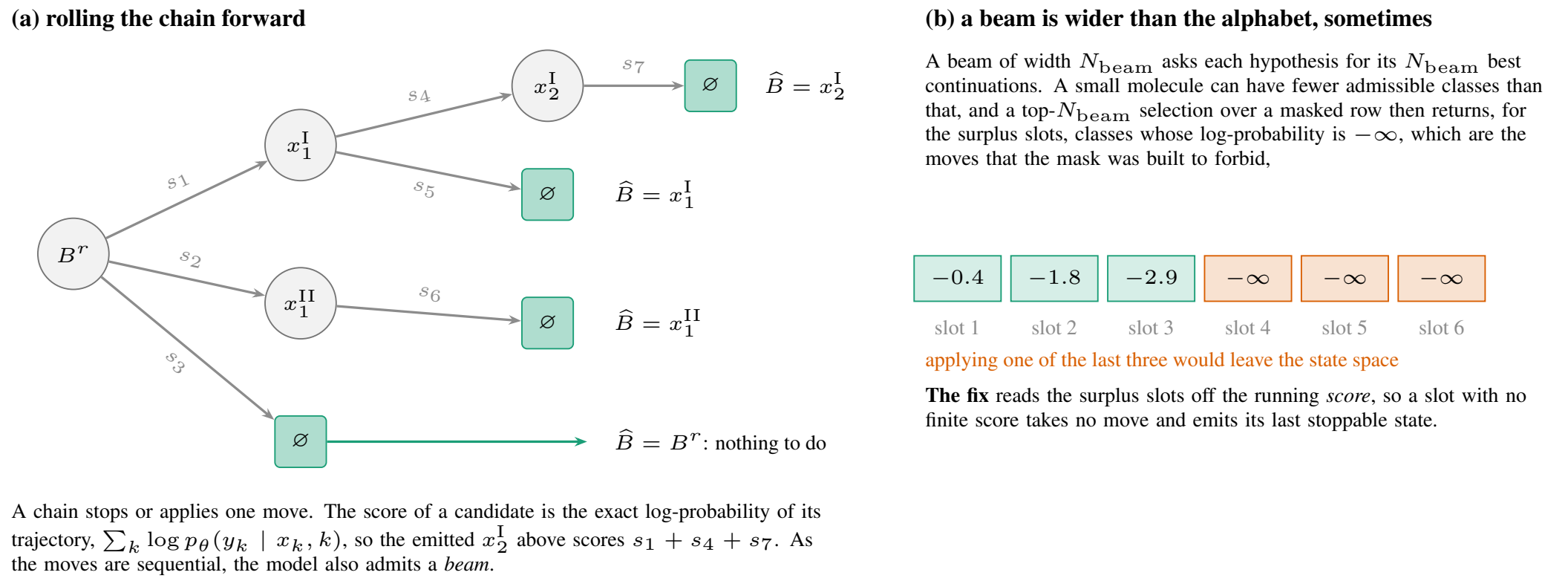

\subsection{Decoders and ranking rules of every model}
\label{app:capab}

A candidate list is produced by a \emph{decoder}, which is beam search or sampling, and ordered by a
\emph{ranking rule}, which is the trajectory score, the marginal probability over trajectories, or
the sampling frequency. A beam needs a sequential factorisation, as \xref{Appendix~}{app:decoder} explains,
and the score and the marginal probability need a log-probability per trajectory.
Continuous FlowER~\citep{joung2025} has neither. Its ODE is a one-shot map from noise, and every
draw leaves with weight one. Discrete FlowER has the score \eqref{eq:score0} but no beam, as its
entrywise head is one-shot as well. Arrow Flow Matching and the six sequence and graph baselines
have both. \xref{Table~}{tab:capab} lists which of the five evaluation regimes of
\xref{Appendix~}{app:fair} each model can fill. Sampling with frequency ranking is the only regime that
every model fills, and it is the protocol of \xref{\S}{sec:exp}.
\begin{table}[h]
\centering\footnotesize\setlength{\tabcolsep}{5pt}
\caption{The evaluation regimes that each model can fill. A dash marks a regime that the model
cannot fill.}
\label{tab:capab}
\begin{tabular}{@{}lccccc@{}}
\toprule
model & beam & sampling & sampling & beam & beam \\
      & by score & by score & by frequency & by marginal & branch-aware \\
\midrule
sequence and graph baselines & \checkmark & \checkmark & \checkmark & \checkmark & \checkmark \\
Continuous FlowER & --- & --- & \checkmark & --- & --- \\
Discrete FlowER & --- & \checkmark & \checkmark & --- & --- \\
Arrow Flow Matching & \checkmark & \checkmark & \checkmark & \checkmark & \checkmark \\
\bottomrule
\end{tabular}
\end{table}

\section{Experimental setup}
\label{app:settings}

\subsection{Data}
\label{app:data}

We use the mechanistic dataset of \citet{joung2025} exactly as released, with no filtering,
deduplication or resplitting of our own. Its splits hold $1{,}933{,}750$ training, $21{,}723$
validation and $218{,}997$ test elementary steps, and $31{,}189$ test pathways, of which $3000$
seeded ones are rolled out for the recursive pathway metric. All but six hydrogens of the test split are mapped explicitly (\xref{Remark~}{rem:nh}), and aromatic rings are
Kekul\'e-resolved before the matrix is built.

\subsection{The evaluation pipeline}
\label{app:aromatic}

The chemical validity of a candidate, in the sense of \eqref{eq:target}, is decided throughout by
one fixed implementation of the valency rules, \texttt{RDKit}~\citep{rdkit} writing and rereading a
SMILES string~\citep{weininger1988}. The capacities of $\Tab$ are enumerated with the same
implementation in \xref{Appendix~}{app:probe}. Which implementation it is matters nowhere in the
construction. The requirement is that one implementation does both jobs.

The enumeration tightens the table at stages~1 and~4 of \xref{Appendix~}{app:probe}. It also exposed a
defect that no table can fix, as it is not local at all. The reconstruction rebuilds a molecule by
copying the reactant as a template, deleting
its bonds, and installing the bonds that the predicted matrix specifies. The template was produced
by resolving aromatic rings into alternating single and double bonds, but the reconstruction leaves
its \emph{atoms} still flagged as aromatic. A bond--electron matrix knows nothing of aromaticity and
is a Kekul\'e structure, and those flags belong to the bonds of the template rather than to the ones
now being installed. Left in place, the writer emits an aromatic-looking string joined by explicit
single and double bonds, and re-reading that string fails whenever the step changed a ring. The
consequence is that a state can satisfy every local condition of \eqref{eq:sector} and still fail
the read-back half of \eqref{eq:target}, so \emph{the local characterisation of the sector is false
against the reconstruction as it stood}. On the untrained roll-out of \xref{Appendix~}{app:probe}, $9{,}573$ of $197{,}720$ candidates
($4.8\%$) that reconstruct correctly fail in this way, and clearing the flags removes all of them.
The products of the test split rarely open an aromatic ring, and only $5$ of them fail. The fix is one line and
changes no molecule that already reconstructed, so it can only raise a validity number. On
Discrete FlowER it raises validity from $\validBefore$ to $\validAfter$ and moves top-1 accuracy
by $10^{-4}$, which is why it went unnoticed. For a model whose claim is exactly one, it decides
whether the claim holds. All numbers reported in this paper are measured after the correction, for
every model.

\subsection{The scope of the guarantee}
\label{app:qualif}

This subsection states what the validity of $1$ in \xref{Table~}{tab:nano} rests on.
\xref{Proposition~}{prop:valid} guarantees that every candidate lies in $\Sector$, where every atom
has a local state in $\Tab$. The evaluation checks R4 with one implementation of the valence rules,
and $\Tab$ is enumerated against exactly this implementation (\xref{Appendix~}{app:probe}). A state
in $\Sector$ can therefore fail R4 only through a condition that involves several atoms at once. This
is rare. Of $\nBeamCand$ beam candidates of a trained model, $\nBeamRej$ lay in $\Sector$ and failed
R4, a share of $8\times10^{-5}$. In each of them the evaluation perceived a ring as aromatic and could
not assign it alternating single and double bonds. This is a condition on the whole ring, and no
per-atom table can see a ring. For such a candidate the decoder returns the last state of the same
chain at which it was allowed to stop (\xref{Appendix~}{app:decoder}). This state was visited by the
chain, but it replaces the candidate, and it should be read as a replacement.

\subsection{Training}
\label{app:train}

Every model is trained for at most $100$ epochs with AdamW, gradient clipping at $1.0$, and early
stopping on validation loss with patience $25$. The learning-rate schedule is a linear warmup
followed by cosine decay to a floor of $0.1$ of the peak rate. The inverse-square-root Noam decay
used by the originating papers is
replaced because its rate collapses to a small fraction of the peak within a few warmup lengths and
keeps falling, which under-trained the transformer baselines. Optimiser defaults follow the AdamW
convention $\beta_1=0.9$, $\beta_2=0.999$, $\varepsilon=10^{-8}$. The transformer-family models
(Continuous and Discrete FlowER, Arrow Flow Matching, the Molecular Transformer, Graph2SMILES)
override $\beta_2=0.998$ and $\varepsilon=10^{-9}$, per their published settings. The checkpoint with the best
validation loss is the one evaluated. Each model is trained at five widths, and every reported
parameter count is measured on the instantiated model rather than being nominal.

\subsection{Decoding budgets}
\label{app:budgets}

Every model emits at most ten candidates per step. Arrow Flow Matching rolls out at most
$S=\rolloutS$ moves per hypothesis, and Continuous FlowER integrates its ODE for $10$ Euler updates,
as does the entrywise chain of \xref{\S}{sec:dfm} with $S=10$. The ``marginal'' ranking rule divides
the log-probability of each trajectory by the GNMT length penalty $((5+\text{length})/6)^{0.6}$
before summing over the trajectories that reached the same product, and ELECTRO normalises its own
scores and therefore uses the exponent $0$. \rev{A FlowER model with \emph{+ filter + resample} draws
chains until ten of them are valid and keep the electron, heavy-atom and proton counts of the
reactant, at most $30$ per step, and ranks their products by frequency (\xref{Table~}{tab:filter}).}
\begin{table}[h]
\centering\footnotesize\setlength{\tabcolsep}{4pt}
\caption{Architecture and optimiser hyper-parameters at the largest width. The width knob names the
quantity that is varied across the five widths, and the ladder is given below the table. The column
$S$ is the number of updates in which a candidate is generated, namely the Euler updates of the ODE
solver of Continuous FlowER and of the chain \eqref{eq:euler} of Discrete FlowER, and the number of
moves of \eqref{eq:rollout} for Arrow Flow Matching, with a dash where a model has no such
parameter. The quantity $\sigma$ is the noise scale of Continuous FlowER.}
\label{tab:hparams}
\begin{tabular}{@{}lp{4.7cm}crrrr@{}}
\toprule
model & architecture at the base width & $S$ & width knob & peak lr & warmup & batch \\
\midrule
Molecular Transformer & $6{+}6$ layers, $\dmod{=}256$, $8$ heads, $d_{\mathrm{ff}}{=}2304$ & --- & $\dmod$, $d_{\mathrm{ff}}$ & $1\!\times\!10^{-3}$ & $1000$ & $256$ \\
Graph2SMILES & $6{+}6$ layers, $\dmod{=}384$, $8$ heads, $d_{\mathrm{ff}}{=}2304$ & --- & $\dmod$, $d_{\mathrm{ff}}$ & $4\!\times\!10^{-4}$ & $2000$ & $256$ \\
MechT5 & $2$ enc.\ ${+}\,8$ dec.\ layers, $\dmod{=}512$, $6$ heads, $d_{\mathrm{ff}}{=}768$ & --- & $\dmod$, $d_{\mathrm{ff}}$ & $3\!\times\!10^{-4}$ & $1000$ & $512$ \\
MechLLaMa & $6$ layers, $\dmod{=}512$, $4$ heads, $d_{\mathrm{ff}}{=}1088$, RoPE & --- & $\dmod$, $d_{\mathrm{ff}}$ & $3\!\times\!10^{-4}$ & $1000$ & $512$ \\
Reactron & $3$ message-passing ${+}\,3$ attention layers, $\dmod{=}608$ & --- & $\dmod$ & $2\!\times\!10^{-4}$ & $2000$ & $128$ \\
\midrule
ELECTRO & $4$ GGNN layers, $\dmod{=}1024$, path length $\le10$ & --- & $\dmod$ & $1\!\times\!10^{-4}$ & $2000$ & $128$ \\
Continuous FlowER & $6$ layers, $\dmod{=}512$, $16$ heads, $d_{\mathrm{ff}}{=}2048$, $\sigma{=}0.15$ & $10$ & $\dmod$, $d_{\mathrm{ff}}$ & $3\!\times\!10^{-4}$ & $4000$ & $96$ \\
Discrete FlowER & the same backbone, entrywise head & $10$ & $\dmod$, $d_{\mathrm{ff}}$ & $3\!\times\!10^{-4}$ & $4000$ & $96$ \\
Arrow Flow Matching & the same backbone, masked move head & $\rolloutS$ & $\dmod$, $d_{\mathrm{ff}}$ & $3\!\times\!10^{-4}$ & $4000$ & $96$ \\
\bottomrule
\end{tabular}
\end{table}

\noindent
\textbf{The width ladder.} The five widths nano $<$ micro $<$ mini $<$ small $<$ base are set by the
knobs above so that every model spans roughly $1.2$M to $21$M parameters. The three flow models
share one ladder, $(\dmod,d_{\mathrm{ff}})\in\{(128,512),(128,1536),(256,1024),(384,1536),(512,2048)\}$,
so their curves may be read against each other directly. The sequence models use
$(64,512)\dots(256,2304)$ for the Molecular Transformer and $(128,768)\dots(384,2304)$ for
Graph2SMILES, the two mechanistic language models $(128,256)\dots(512,768)$ and
$(128,320)\dots(512,1088)$, and the graph models $\dmod\in\{256,384,512,768,1024\}$ for ELECTRO,
and $\dmod\in\{160,256,384,512,608\}$ for Reactron.
Two adjustments were forced by numerical stability rather than chosen by us. Reactron
diverges at its default peak rate once its width exceeds about four times the published one, so its
two largest widths use $2\times10^{-4}$ with a $2000$-step warmup, and Continuous FlowER's ODE
produces non-finite states for embedding widths whose per-head width is not a multiple of eight, so
its micro point keeps $\dmod=128$ and grows $d_{\mathrm{ff}}$ instead of taking an intermediate width.

\section{Further results}
\label{app:further}

This appendix expands the results of \xref{\S}{sec:exp}.

\subsection{The evaluation protocol}
\label{app:fair}

\textbf{Candidate lists and how they are read.} Every model emits a ranked list of at most ten
candidates. Each of them is rebuilt into a molecule, duplicates are merged, and a short list is
padded out with failures. A recorded product counts as found when it appears among the top $k$,
compared as a canonical atom-map-free string. Two quantities appear in \xref{Figure~}{fig:nano} but not
in \xref{Table~}{tab:nano}. \emph{Pathway accuracy at $k$} is the recursive metric of \xref{\S}{sec:exp}
read at $k>1$. \emph{Teacher-forced pathway accuracy at $k$} is the stricter conjunction in which
every step of a pathway is given its recorded reactant and must rank the recorded product within
$k$. The composite score is a geometric mean rather than an arithmetic one, so that a value near zero
in one factor cannot be offset by the others.

\textbf{The five evaluation regimes.} A regime pairs a decoder with a ranking rule and a notion of the
right answer. \xref{Table~}{tab:capab} lists which regimes each model can fill, and sampling with
frequency ranking is the only one that all nine fill. Any other choice would either grant Arrow Flow Matching a decoder that its two closest competitors
do not possess, or drop a model from the comparison. The five regimes below score the same trained
models on the same test split. They differ in how candidates are generated, how they are ordered
and what counts as the right answer. The model and its weights never change.
\xref{Appendices~}{app:othercols} and~\xref{}{app:pvmsweep} give what Arrow Flow Matching scores under
the other four regimes, and record that its guarantees and accuracy are insensitive to the choice.
\begin{description}[topsep=3pt,itemsep=3pt,leftmargin=*,font=\normalfont\textbf]
\item[Beam.] Beam search over the decoder of the model itself, with each distinct product ranked by
  the single highest-scoring trajectory that reached it. The other beam regimes are read against it.
\item[Sampling, by score.] Candidates drawn independently from the model rather than searched for,
  then ranked exactly as above. Read against the first regime, this isolates what the search itself
  is worth.
\item[Sampling, by frequency.] The same draws as in the previous regime, ranked instead by how many
  of them landed on each product. The scores of the model are discarded, which is the only rule
  available to a decoder that computes none, and therefore the only regime in which all nine models
  are comparable. This is the regime of \xref{\S}{sec:exp}.
\item[Beam, by marginal probability.] The same candidates as in the first regime, reordered. A
  product is reachable by many trajectories, most visibly by the orderings of one and the same
  multiset of moves. Its probability is the sum over these trajectories rather than the largest one.
  Taking the largest discards that mass, and it discards more of it from the products with more
  routes in. Each trajectory is first divided by a length penalty, since a score that sums one
  negative term per decision otherwise prefers short trajectories for no reason beyond their being
  short. That the sum is the right quantity does not make it the better ranking, and measured here
  it is not uniformly one. It pays where a decoder really does reach one product by many distinct
  routes, and it costs where a beam instead holds near-duplicates of one route, whose mass it then
  double-counts.
\item[Beam, branch-aware ground truth.] The predictions and the ordering of the first regime, scored
  differently. The ground truth of the dataset is set-valued, as $\pctBranch\%$ of test steps sit on
  a reactant that some other step carries to a different product, and the default metric reads it as
  if it were single-valued, so a deterministic decoder is marked wrong for answering a branch point
  with the wrong one of the answers of the data itself. Here a step counts as correct when the
  model returns a product the split records for that reactant. R1--R4 are properties of a molecule
  and not of the ground truth, so those panels repeat the first regime exactly, and only the
  accuracy panels and the score change.
\end{description}
\textbf{The ceiling drawn at $k=1$.} The dashed segment at $k=1$ in every accuracy panel is the
highest top-1 value that a deterministic decoder can reach in that panel. A decoder is a function of
its input, so where the data record several products for one reactant it can satisfy only one of
them. On this split, $12{,}367$ of the $31{,}189$ test pathways carry a step whose mapped reactant
is carried to a different product by some other pathway, and $\pctBranch\%$ of test steps sit on
such a reactant, which caps the top-1 step accuracy at $\topOneCeiling$ and the teacher-forced
conjunction at $0.6035$. The recursive pathway metric is capped at $1.0000$, as it needs only its
endpoint to match. The bound constrains $k=1$ only. A top-$2$ number may exceed it, and a
\emph{sampling} decoder may exceed it even at $k=1$, by answering two occurrences of one reactant
differently, which is inconsistency rather than accuracy.

\textbf{The budget.} Every regime is given the same budget of ten candidates per test step, a beam
of ten in the beam regimes and ten independent draws in the sampled ones, and duplicates are merged
afterwards, so that no model is charged for candidates that its competitors were not allowed either.
\xref{Appendix~}{app:budgets} gives the per-model decoding budgets. \rev{\xref{Table~}{tab:search}
counts the expansions, network evaluations and time of the recursive pathway search.}

\begin{table}[h]
\centering\footnotesize\color{blue}
\caption{Recursive pathway search on $3000$ test pathways, each row one run on one V100. \emph{Own
probability} ranks the products of each state by the model's probability. \emph{Within 10} and
\emph{within 20} are the shares of pathways solved within that many expansions. \emph{Below a broken
step} is the share of expansions spent on states reached by a step that broke conservation, from
which no pathway was solved.}
\label{tab:search}
\begin{tabular}{@{}lrrrrrrr@{}}
\toprule
& & & & expansions & below a & evaluations & time per \\
& & within & within & per & broken & per & expansion \\
model & path@1 & 10 & 20 & pathway & step & expansion & (ms) \\
\midrule
Arrow Flow Matching & \second{0.938} & \second{0.786} & \first{0.887} & \first{8.3} & \first{0} & \second{39} & \first{82} \\
\quad own probability & \third{0.936} & \first{0.787} & \first{0.887} & \second{8.4} & \first{0} & \first{38} & \second{87} \\
\quad random orders & \third{0.936} & \third{0.756} & \second{0.858} & \third{9.4} & \first{0} & \third{43} & \third{94} \\
Discrete FlowER & \first{0.951} & 0.690 & 0.797 & 12.6 & 0.32 & 100 & 146 \\
\quad own probability & 0.894 & 0.680 & 0.772 & 12.5 & \third{0.30} & 100 & 152 \\
\quad + filter + resample & \first{0.951} & 0.755 & \third{0.856} & 9.8 & \first{0} & 110 & 173 \\
Continuous FlowER & 0.864 & 0.660 & 0.741 & 13.4 & \second{0.24} & 100 & 167 \\
\quad + filter + resample & 0.871 & 0.675 & 0.768 & 12.9 & \first{0} & 145 & 261 \\
\bottomrule
\end{tabular}
\end{table}

\subsection{The main comparison and the width sweep}
\label{app:mainfigs}

\xref{Figure~}{fig:nano} plots the comparison of \xref{Table~}{tab:nano}, and \xref{Figure~}{fig:sweep} repeats
the comparison at all five widths, both under the sampling decoder with frequency ranking of
\xref{\S}{sec:exp}.

\xref{Table~}{tab:nanopm} repeats \xref{Table~}{tab:nano} with the sample standard deviation of every
entry. Each entry is the mean over $10$ runs at the nano width. A run is one pair of a training seed
and an evaluation seed. The training seed fixes the randomness of training and hence the weights of
the checkpoint. The evaluation seed fixes the candidates that the sampler draws from these weights
and the subsample of test pathways on which path@1 is measured, so the spread covers the whole
measurement and not the decoder alone. Every run uses the schedule of \xref{Appendix~}{app:train},
the decoding budgets of \xref{Appendix~}{app:budgets}, and the evaluation protocol of
\xref{Appendix~}{app:fair}. The spread of Arrow Flow Matching is at most $0.0013$ on every accuracy
column except path@1 and zero on all four checks, and the differences between the top-1 step
accuracies of the three flow models exceed their standard deviations. \rev{\xref{Table~}{tab:filter}
gives the cost of the filter.}

\subsection{The other four regimes at the smallest width}
\label{app:othercols}

\xref{Figures~}{fig:col1}--\xref{}{fig:col5} repeat \xref{Figure~}{fig:nano}
under the four regimes that the main text does not report. The four guarantee panels of Arrow Flow
Matching read exactly $1$ in every one of them, as validity and conservation are properties of the
emitted molecule that no decoder or ranking rule can change. Its accuracy is insensitive to the
choice too. The beam decoder, which its two closest competitors lack, adds about half a point at
$k=10$ and nothing at $k=1$.

\subsection{The width sweep under the other regimes}
\label{app:pvmsweep}

\xref{Figures~}{fig:pvm1}--\xref{}{fig:pvm4} repeat \xref{Figure~}{fig:sweep} under the same four regimes,
and the picture is unchanged. The validity and the electron, atom and proton conservation of
Arrow Flow Matching are flat at exactly $1$ across the whole $15\times$ range of capacity under
every regime, its accuracy is flat as well, and its composite score at the smallest width stays above
every point that any other model reaches at any width.

\subsection{Generalisation}
\label{app:shift}

This subsection describes the three shifts of \rev{Q6} in \xref{\S}{sec:exp} and reports their full results.

\begin{figure}[h]
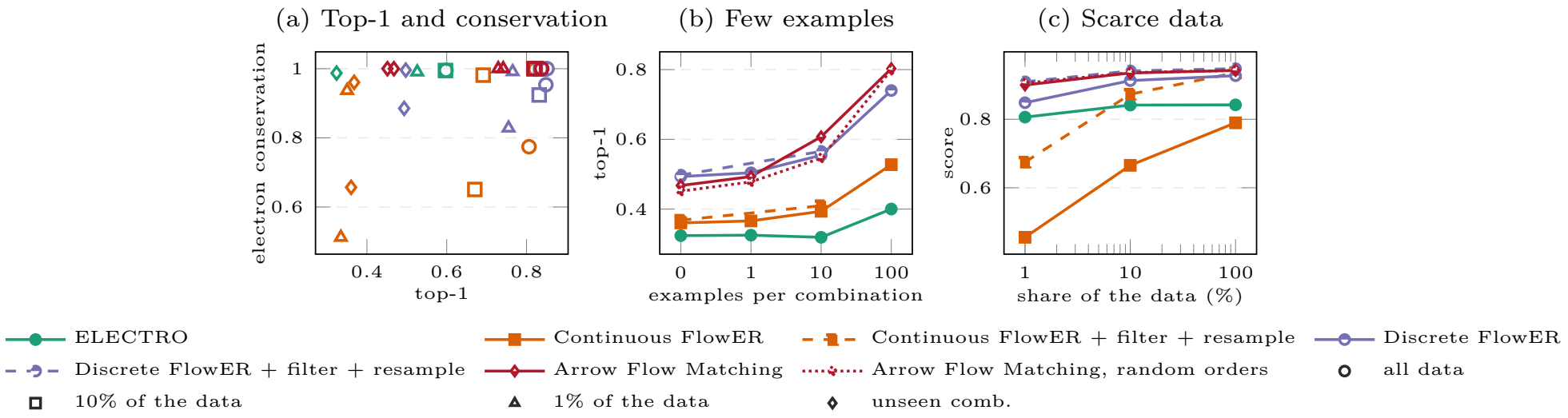

\centering
\plotfigure{4mm}{shift}
\caption{The models of \xref{Table~}{tab:shift} under the shifts, one point or line per model. (a)
Top-1 against electron conservation. Arrow Flow Matching keeps full conservation under every shift.
(b) Top-1 on unseen combinations against the examples of each. (c) Score against the share of the
training data. Arrow Flow Matching has the highest score at every share \rev{except the filtered
Discrete FlowER, which is slightly higher but needs two to three times the evaluations. \emph{+ filter +
resample} is dashed, with open marks in (a), and \emph{random orders} is dotted.}}
\label{fig:shift}
\end{figure}

\subsubsection{The move-signature split}

The move signature of a step is the multiset of the moves of its decomposition (\xref{Appendix~}{app:bridgeapp}),
each move written as its type and the elements of its two atoms. The two atoms of a homolysis or a
colligation are unordered, so their elements are sorted. Signatures are grouped by the decade of
their number of training steps, and a tenth of each group is held out in a seeded order. A signature
is held out only if each of its moves still occurs in a kept training signature, and a signature of
more than $1\%$ of the training steps is always kept, so that no single signature dominates. Every
training and validation step with a held-out signature is removed. The test split gives two parts of
$10{,}000$ steps each, drawn from the steps with at least one move. The \emph{seen part} holds steps
with a kept signature, and the \emph{held-out part} steps with a held-out signature.
\xref{Figure~}{fig:g8split} and \xref{Table~}{tab:g8split} show that the split is meaningful. Rare
and common signatures are both held out, and every held-out step is a new combination of moves that
each occur in training. Most held-out steps are one move away from a training signature. The
reactants of both parts are about as similar to the training reactants, so the held-out part
differs from training in its mechanism and not in its molecules.

\begin{figure}[h]
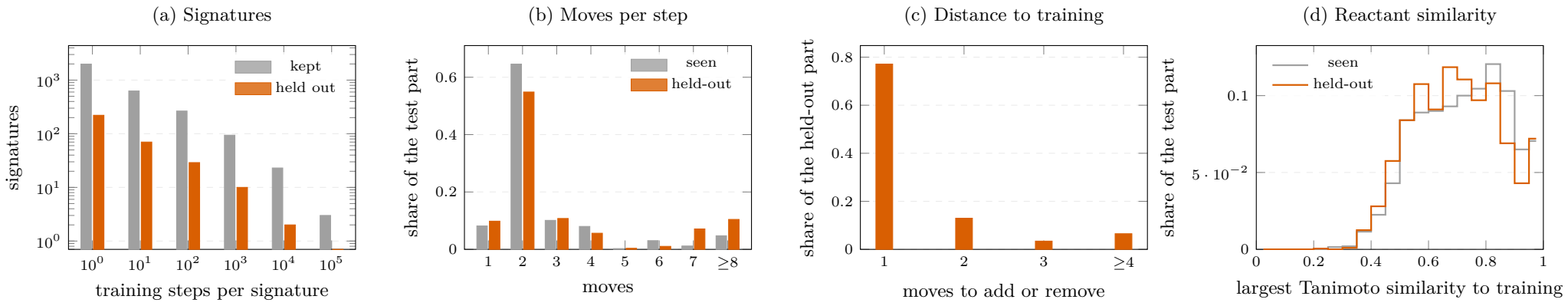

\centering
\plotfigure{4mm}{g8_split}
\caption{The move-signature split. (a) Training signatures by their number of training steps, kept
and held out. (b) Moves per step in the seen and the held-out part of the test split. (c) For each
held-out test step, the fewest moves to add or remove to turn its signature into a training
signature. (d) The largest Tanimoto similarity (Morgan fingerprints, radius $2$) of $2{,}000$
reactants of each part to the training reactants.}
\label{fig:g8split}
\end{figure}

\begin{table}[h]
\centering\footnotesize
\caption{Counts of the move-signature split. The effective number of signatures is the exponential
of the entropy of the signature distribution of a part. A reactant occurs in training when its
canonical SMILES without atom map is a training reactant.}
\label{tab:g8split}
\begin{tabular}{@{}lr@{}}\toprule quantity & value \\ \midrule training steps & 1,933,750 \\ signatures with at least one move & 3,333 \\ held-out signatures & 332 \\ training steps removed & 88,027 (4.6\%) \\ validation steps removed & 995 of 21,723 \\ test steps with a held-out signature & 10,095 \\ steps predicted, seen and held-out part & 10,000 and 10,000 \\ distinct signatures, seen and held-out part & 465 and 144 \\ effective number of signatures, seen and held-out part & 59 and 21 \\ held-out steps whose every move occurs in a kept training signature & 100.0\% \\ reactant occurs in training, seen and held-out part & 4.2\% and 4.6\% \\ median largest similarity to training, seen and held-out part & 0.729 and 0.700 \\ \bottomrule\end{tabular}

\end{table}

\subsubsection{Training and evaluation}

Every model is trained at the smallest width. Discrete FlowER and Arrow Flow
Matching take the recipe of Arrow Flow Matching, data-parallel on four GPUs with a batch of $192$ per
GPU, a peak learning rate of $8.5\times10^{-4}$ and $30$ epochs. ELECTRO and Continuous FlowER keep
their own settings (\xref{Table~}{tab:hparams}) for the same number of epochs. For ten examples, each
model retrained on the split is fine-tuned on $k\in\{1,10,100\}$ training steps of each held-out
signature together with $20{,}000$ replayed seen steps, for $20$ epochs at a constant learning rate
of $10^{-4}$. The checkpoint is chosen by the loss on the validation steps with a held-out
signature, which are disjoint from the test steps. For $1\%$ of the data, the four models train on
the same seeded $1\%$ and $10\%$ of the training split for $300$ and $100$ epochs. Discrete FlowER and
Arrow Flow Matching keep the effective batch of their recipe on one GPU through gradient
accumulation. Neither shift uses early stopping, and the lowest validation loss chooses the
checkpoint. Every model is decoded as in \xref{Table~}{tab:nano} and scored on both parts of the
move-signature split. The full-data checkpoints are those of \xref{Table~}{tab:nano}.

\subsubsection{Results}

\xref{Table~}{tab:g8} gives the models retrained on the move-signature split next to their full-data
counterparts. \emph{Retention} is the held-out top-1 as a share of the seen top-1. Held-out steps are
harder for every model even when their signatures are seen in training, and the shift adds a drop of
a similar size to both discrete heads. Many reactants react in several recorded ways, and $39\%$ of
the held-out steps have such a reactant. \emph{Any product} counts a candidate as correct when it is
any product recorded for the step's reactant. Under this reading, most held-out errors are another
recorded reaction of the same reactant.

\begin{table}[h]
\centering
\caption{Models trained on the full training split and retrained on the move-signature split, on
the seen and the held-out part. \emph{Ret.} is the retention and \emph{any} the any-product top-1,
both on the held-out part. The last four columns are validity and electron, heavy-atom and proton
conservation on the held-out part, as in \xref{Table~}{tab:nano}. \rev{\emph{+ filter + resample}
and \emph{random orders} are as in \xref{Table~}{tab:nano}, and every model is retrained with one
seed.} Coloured as in \xref{Table~}{tab:nano}.}
\label{tab:g8}
\footnotesize\setlength{\tabcolsep}{2pt}\begin{tabular}{@{}lcccccccccccc@{}}\toprule & \multicolumn{4}{c}{trained on the full split} & \multicolumn{8}{c}{trained on the move-signature split} \\ \cmidrule(lr){2-5}\cmidrule(l){6-13} model & seen & held-out & ret. & any & seen & held-out & ret. & any & valid. & elec. & atom & prot. \\ \midrule ELECTRO & 0.598 & 0.440 & 0.736 & 0.496 & 0.605 & 0.324 & 0.535 & 0.427 & {\color{okc}\bfseries 1.000} & {\color{nogo}\bfseries 0.987} & {\color{okc}\bfseries 1.000} & {\color{okc}\bfseries 1.000} \\ Continuous FlowER & 0.806 & 0.736 & {\color{nogo}\bfseries 0.912} & 0.930 & 0.775 & 0.360 & 0.465 & 0.657 & 0.670 & 0.657 & 0.670 & 0.670 \\ \color{blue}\quad + filter + resample & \color{blue}0.822 & \color{blue}0.740 & \color{blue}0.900 & \color{blue}0.939 & \color{blue}0.788 & \color{blue}0.368 & \color{blue}0.467 & \color{blue}0.678 & \color{blue}{\color{nogo}\bfseries 0.961} & \color{blue}0.961 & \color{blue}{\color{nogo}\bfseries 0.961} & \color{blue}{\color{nogo}\bfseries 0.961} \\ Discrete FlowER & {\color{elec}\bfseries 0.849} & {\color{nogo}\bfseries 0.763} & 0.899 & {\color{elec}\bfseries 0.976} & {\color{nogo}\bfseries 0.852} & {\color{elec}\bfseries 0.493} & {\color{elec}\bfseries 0.579} & {\color{elec}\bfseries 0.846} & 0.936 & 0.885 & 0.936 & 0.936 \\ \color{blue}\quad + filter + resample & \color{blue}{\color{okc}\bfseries 0.852} & \color{blue}0.760 & \color{blue}0.892 & \color{blue}{\color{okc}\bfseries 0.978} & \color{blue}{\color{okc}\bfseries 0.856} & \color{blue}{\color{okc}\bfseries 0.497} & \color{blue}{\color{okc}\bfseries 0.581} & \color{blue}{\color{okc}\bfseries 0.852} & \color{blue}{\color{elec}\bfseries 0.996} & \color{blue}{\color{elec}\bfseries 0.996} & \color{blue}{\color{elec}\bfseries 0.996} & \color{blue}{\color{elec}\bfseries 0.996} \\ Arrow Flow Matching & {\color{nogo}\bfseries 0.838} & {\color{okc}\bfseries 0.854} & {\color{okc}\bfseries 1.019} & {\color{nogo}\bfseries 0.968} & {\color{elec}\bfseries 0.854} & {\color{nogo}\bfseries 0.468} & {\color{nogo}\bfseries 0.548} & {\color{nogo}\bfseries 0.824} & {\color{okc}\bfseries 1.000} & {\color{okc}\bfseries 1.000} & {\color{okc}\bfseries 1.000} & {\color{okc}\bfseries 1.000} \\ \color{blue}\quad random orders & \color{blue}{\color{nogo}\bfseries 0.838} & \color{blue}{\color{elec}\bfseries 0.838} & \color{blue}{\color{elec}\bfseries 1.000} & \color{blue}{\color{nogo}\bfseries 0.968} & \color{blue}0.850 & \color{blue}0.451 & \color{blue}0.531 & \color{blue}0.794 & \color{blue}{\color{okc}\bfseries 1.000} & \color{blue}{\color{okc}\bfseries 1.000} & \color{blue}{\color{okc}\bfseries 1.000} & \color{blue}{\color{okc}\bfseries 1.000} \\ \bottomrule\end{tabular}

\end{table}

\xref{Figure~}{fig:g8fewshot} follows the fine-tuning on $k$ examples. On all held-out steps, Arrow
Flow Matching gains more from ten and a hundred examples than Discrete FlowER. On the held-out steps
whose reactant has one recorded product, where no choice between recorded reactions is involved, the
two discrete heads adapt at almost the same rate. The gain of Arrow Flow Matching thus lies mostly in
choosing, among the recorded reactions of a reactant, the one that the new examples show.
\xref{Table~}{tab:g4} gives the models trained on a share of the training split. The entrywise head
reaches a slightly higher top-1, and its validity and conservation fall as the share shrinks, while
those of Arrow Flow Matching stay exact. \rev{\xref{Table~}{tab:filtershift} gives the filter
under the shifts with its evaluations and time per step.}

\subsection{Interpretability}
\label{app:interp}

This subsection describes how the experiments of Q4 \rev{and Q5} in \xref{\S}{sec:exp} were performed, reports the
fine-tuning, and gives two further analyses of the mechanism that Arrow Flow Matching computes.
\rev{\xref{Appendix~}{app:uses} reports what the arrows and the exact probability are used for, and
\xref{Table~}{tab:flow} how often the arrows follow the flow of electrons.} All
results are for the smallest width.

\begin{table}[h]
\centering\footnotesize\color{blue}
\caption{Share of the $237$ polar steps of \xref{Table~}{tab:arrows} with two arrows or more whose
top-1 arrows form one chain along the flow of electrons, mean over three seeds (\%). A decomposed
product gives its arrows with no order, and \emph{best order} counts it when some order of its arrows
forms such a chain, which favours the FlowER rows.}
\label{tab:flow}
\begin{tabular}{@{}lr@{}}
\toprule
arrows & along the flow \\
\midrule
recorded product, decomposed & 100.0 \\
Arrow Flow Matching, in the order drawn, one order & \second{87.8} \\
\quad random orders & 36.8 \\
Discrete FlowER, decomposed, best order & \third{84.8} \\
\quad + filter + resample & \first{90.7} \\
Continuous FlowER, decomposed, best order & 57.8 \\
\quad + filter + resample & 60.1 \\
\bottomrule
\end{tabular}
\end{table}

\textbf{Arrows drawn by chemists.} The test split contains $294$ steps taken from the curated part of
PMechDB~\citep{tavakoli2024} and $482$ taken from RMechDB~\citep{tavakoli2023}. Each database step
carries the arrows a chemist drew. We carry these arrows onto the atoms of the matching test step and
keep the step when they give its product. This keeps $273$ polar and $455$ radical steps. Two
half-arrows that leave one bond are a \textsc{homolysis}, and two that reach one bond are a
\textsc{colligation}, so a radical step is compared in the moves of \xref{\S}{sec:cons}. Two sets of
arrows are equal when they are equal after atoms the reactant cannot tell apart, such as the
hydrogens of a methyl group, are identified.

\textbf{Reading a mechanism as arrows.} The moves of Arrow Flow Matching are arrows. A
\textsc{bond}$\to$\textsc{lone} move onto an atom followed by a \textsc{lone}$\to$\textsc{bond} move
from that atom is the single bond-shift arrow a chemist draws (\xref{Appendix~}{app:migration}). The
electron path of ELECTRO is a chain of arrows that alternately form and break bonds. For the two FlowER
models, each update of the chain that produced the top-1 candidate is factorised into arrows as the
move bridge factorises a step (\xref{Appendix~}{app:bridgeapp}). The chain gives arrows only when every
update conserves electrons. \xref{Figure~}{fig:chemist} draws two steps of Arrow Flow Matching beside the
arrows of the chemist.

\textbf{Sampling mechanisms.} For the columns \emph{first} and \emph{drawn} of
\xref{Table~}{tab:arrows}, each model draws $100$ mechanisms for every test step with its own
sampler. Mechanisms with equal arrows, after the atoms the reactant cannot tell apart are identified,
count as one, and each keeps the best score it was drawn with. The chemist's mechanism is
\emph{first} when it is drawn and no other mechanism scores higher. The FlowER models give no
probability over arrows, so they take no part.

\textbf{Fine-tuning.} The curated steps are $16{,}928$ of the $1{,}933{,}750$ training steps. Each of
the four models continues from its checkpoint at the smallest width with a fresh optimiser. It is
trained on the curated training steps of both databases together with $20{,}000$ other training
steps drawn at random, so that it keeps seeing its original task. A tenth of the curated steps is
held out for validation, taken in whole mechanisms. Two steps belong to one mechanism when the
product of one is the reactant of the other or when they share their reactant, so no held-out step
has a neighbour in training. One recipe serves all four models, a learning rate of $10^{-4}$ with
$200$ warmup updates and a cosine decay, batches of $96$ steps and at most $30$ epochs. The checkpoint
with the best top-1 step accuracy on the held-out steps is kept, and no test step is used. The
fine-tuned model is decoded and read as arrows exactly as the model it started from.

\xref{Table~}{tab:finetune} gives the top-1 step accuracy before and after fine-tuning. Fine-tuning
costs every model at most $0.006$ on the random test steps, and it raises the accuracy of every
model on the curated test steps. Discrete FlowER gains most and ends $0.031$ above Arrow
Flow Matching on the curated steps\rev{, and $0.009$ above it when Arrow Flow Matching is trained
along random orders}. \rev{The filter and resampling add $0.017$ to the fine-tuned Discrete FlowER,
at over three times the evaluations.} This small margin is the whole price of the arrows. The chain of
Discrete FlowER gives arrows on under $5\%$ of the polar steps and under $1\%$ of the radical ones,
and its candidates are valid and conserve electrons less often (\xref{Table~}{tab:nano}). Every
candidate of Arrow Flow Matching is valid, conserves every count, and comes with the arrows of the
mechanism that produced it.

\begin{table}[t]
\centering\footnotesize\setlength{\tabcolsep}{3pt}
\caption{Top-1 step accuracy of the four models whose mechanism gives arrows, at the smallest width,
as trained and fine-tuned on the curated training steps. The random test steps are the random part
of the analysis subset. The curated test steps come from PMechDB (\texttt{PM}) and RMechDB
(\texttt{RS}, \texttt{RC}), and the last column pools them. Each column gives its number of steps.
\rev{Variants as in \xref{Table~}{tab:nano}.} Coloured as in \xref{Table~}{tab:nano}.}
\label{tab:finetune}
\begin{tabular}{@{}l*{10}{r}@{}}
\toprule
& \multicolumn{2}{c}{random ($19{,}772$)} & \multicolumn{2}{c}{\texttt{PM} ($294$)} & \multicolumn{2}{c}{\texttt{RS} ($346$)}
& \multicolumn{2}{c}{\texttt{RC} ($136$)} & \multicolumn{2}{c}{curated ($776$)} \\
\cmidrule(lr){2-3}\cmidrule(lr){4-5}\cmidrule(lr){6-7}\cmidrule(lr){8-9}\cmidrule(lr){10-11}
fine-tuned & no & yes & no & yes & no & yes & no & yes & no & yes \\
\midrule
ELECTRO & 0.666 & 0.660 & 0.357 & 0.418 & 0.000 & 0.000 & 0.000 & 0.000 & 0.135 & 0.159 \\
Continuous FlowER & 0.836 & 0.833 & 0.323 & 0.337 & 0.749 & 0.746 & 0.551 & 0.544 & 0.553 & 0.555 \\
\rev{\quad + filter + resample} & \rev{0.844} & \rev{0.841} & \rev{0.340} & \rev{0.364} & \rev{0.757} & \rev{0.757} & \rev{0.544} & \rev{0.551} & \rev{0.562} & \rev{0.572} \\
Discrete FlowER & {\color{elec}\textbf{0.868}} & {\color{elec}\textbf{0.865}} & 0.435 & {\color{elec}\textbf{0.514}} & {\color{elec}\textbf{0.815}} & {\color{nogo}\textbf{0.824}} & {\color{nogo}\textbf{0.735}} & {\color{okc}\textbf{0.824}} & {\color{nogo}\textbf{0.657}} & {\color{elec}\textbf{0.706}} \\
\rev{\quad + filter + resample} & {\color{okc}\textbf{0.874}} & {\color{okc}\textbf{0.868}} & {\color{okc}\textbf{0.463}} & {\color{okc}\textbf{0.548}} & {\color{okc}\textbf{0.829}} & {\color{elec}\textbf{0.832}} & {\color{nogo}\textbf{0.735}} & {\color{okc}\textbf{0.824}} & {\color{okc}\textbf{0.674}} & {\color{okc}\textbf{0.723}} \\
\textbf{Arrow Flow Matching} & {\color{nogo}\textbf{0.867}} & {\color{nogo}\textbf{0.864}} & {\color{nogo}\textbf{0.442}} & 0.476 & 0.792 & 0.812 & {\color{okc}\textbf{0.772}} & {\color{nogo}\textbf{0.757}} & 0.656 & 0.675 \\
\rev{\quad random orders} & \rev{0.866} & \rev{0.863} & {\color{elec}\textbf{0.452}} & {\color{nogo}\textbf{0.493}} & {\color{nogo}\textbf{0.812}} & {\color{okc}\textbf{0.838}} & {\color{elec}\textbf{0.743}} & {\color{elec}\textbf{0.779}} & {\color{elec}\textbf{0.664}} & {\color{nogo}\textbf{0.697}} \\
\bottomrule
\end{tabular}
\end{table}

\begin{figure}[t]
\centering
\scalebox{0.42}{\input{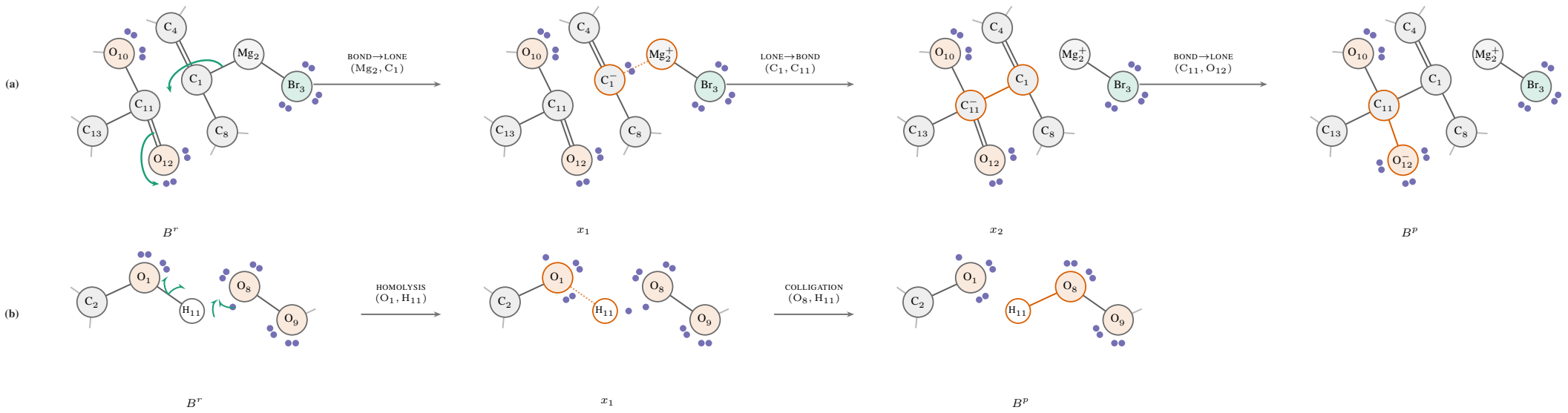}}
\caption{Two test steps whose arrows chemists drew, one per row. The first panel is the reactant with
the chemist's arrows (green), and the following panels are the top-1 trajectory of Arrow Flow
Matching, one panel per move. On both steps the arrows of the model equal the chemist's. (a) A polar
step with two arrows of the chemist. The first, from the carbon--magnesium bond to the carbonyl
carbon, is a bond shift, which the model makes as a \textsc{bond}$\to$\textsc{lone} move and a
\textsc{lone}$\to$\textsc{bond} move from the shared carbon. The second, from the carbonyl bond
onto the oxygen, is the third move. (b) A radical step. The chemist's four
half-arrows are the \textsc{homolysis} of the O--H bond and the \textsc{colligation} of the hydrogen
with the other oxygen radical, the two moves of the model. Atoms and bonds that change are orange, a
bond that breaks is dotted, and grey stubs are bonds to atoms not drawn.}
\label{fig:chemist}
\end{figure}

\textbf{Editing the first arrow.} A mechanism built arrow by arrow can be edited and continued. On
$5000$ random test steps with at least one move, the first move of Arrow Flow Matching is replaced by
its second or third most probable admissible move, and the rest of the trajectory is decoded
greedily. For ELECTRO the atom its electron path starts from is replaced in the same way.
\xref{Figure~}{fig:edit} shows where the edited mechanisms end. With the second choice forced, an
edited trajectory of Arrow Flow Matching ends in another product that the data record for the same
reactant on $13.2\%$ of the steps, against $4.3\%$ for ELECTRO, and every edited trajectory of Arrow
Flow Matching ends in a valid molecule. \rev{Trained along random orders, it ends in another
recorded product on $14.7\%$ of the steps, again always in a valid molecule.}
\xref{Figure~}{fig:editex} draws one edited mechanism.

\textbf{Where the uncertainty sits.} Before each decision the move head is a distribution over the
admissible moves and the stop, and its entropy measures how unsure the model is about the next arrow.
We read it along the top-1 trajectory of each random test step, together with its share on the moves
between atoms of the reaction centre, the atoms whose row the recorded step changes. For Discrete
FlowER the analogue is the summed entropy of its entry heads along the chain behind its top-1
candidate. \xref{Figure~}{fig:uncertainty} shows that on reactants the data resolve to several products
the uncertainty of Arrow Flow Matching sits on the first decision and on the reaction centre, while
the later moves are nearly certain. \xref{Figure~}{fig:uncertainex} draws one such step.

{\color{blue}
\subsection{The cost of the filter}
\label{app:filter}

This subsection and the next compare Arrow Flow Matching with Discrete FlowER after a filter,
resampling and post-hoc decomposition, which \xref{\S}{sec:exp} summarises. All numbers are at the
smallest width, with ten candidates per step ranked by frequency. \emph{Filter} keeps the candidates
among ten chains that are valid and keep all three counts. \emph{Filter + resample} draws chains, up
to $30$, until ten pass. \emph{Beam search} keeps the ten most probable partial mechanisms after every
move and ranks each product by the summed probability of the mechanisms that reach it. One
\emph{evaluation} is one call of the shared backbone on one state, once per Euler update of Discrete
FlowER and once per move or stop of Arrow Flow Matching. Times are per step on one H200 with $32$
steps per batch and include the checks of the filter.

\textbf{The filter makes Discrete FlowER valid at its accuracy, and Arrow Flow Matching is valid
without a filter and needs under a third of the evaluations.} \xref{Table~}{tab:filter} compares the
models in distribution. The filter alone leaves Discrete FlowER with fewer than ten candidates on a
quarter of the steps, and resampling fills them but needs over three times the evaluations of
Arrow Flow Matching. Beam search raises the top-10 of Arrow Flow Matching and still costs less.
\xref{Table~}{tab:filtershift} repeats the comparison under the shifts of \xref{Table~}{tab:shift}
and on steps longer than any seen in training. The filter keeps the order of the two models, and
beam search lifts the top-10 of Arrow Flow Matching above that of the resampled Discrete FlowER in
every condition, with fewer evaluations and less time.

\begin{table}[h]
\centering\footnotesize\color{blue}
\caption{The filter in distribution, on $19{,}772$ random test steps. \emph{Random orders} is the
mean over the three training seeds of \xref{Table~}{tab:randomorder}. \emph{Ten candidates} is the
share of steps that end with ten candidates. Validity and electron conservation are averaged over
the ten candidates of a step, and a missing candidate counts as a failure, as in \xref{Table~}{tab:nano}.}
\label{tab:filter}
\begin{tabular}{@{}lrrrrrrr@{}}
\toprule
& & & & & ten & evaluations & time per \\
model & top-1 & top-10 & valid. & elec. & candidates & per step & step (ms) \\
\midrule
Arrow Flow Matching & \third{0.866} & \third{0.988} & \first{1} & \first{1} & \first{1} & \first{31} & \first{6.5} \\
\quad beam search & \second{0.868} & \first{0.993} & \first{1} & \first{1} & \first{1} & \third{80} & 15.7 \\
\quad random orders & 0.865 & \second{0.989} & \first{1} & \first{1} & \first{1} & \second{32} & \second{7.9} \\
Discrete FlowER & \first{0.870} & 0.986 & \third{0.976} & \third{0.960} & \first{1} & 100 & \third{9.3} \\
\quad + filter & \first{0.870} & 0.986 & 0.960 & \third{0.960} & \third{0.755} & 100 & 16.5 \\
\quad + filter + resample & \first{0.870} & \third{0.988} & \first{1} & \first{1} & \first{1} & 105 & 17.3 \\
Continuous FlowER & 0.842 & 0.970 & 0.820 & 0.812 & \first{1} & 100 & 16.7 \\
\quad + filter & 0.842 & 0.970 & 0.812 & 0.812 & 0.308 & 100 & 23.8 \\
\quad + filter + resample & 0.844 & 0.980 & \second{0.999} & \second{0.999} & \second{0.994} & 128 & 30.6 \\
\bottomrule
\end{tabular}
\end{table}

\textbf{At equal evaluations, Arrow Flow Matching leads the filtered Discrete FlowER in distribution
and after ten examples.} On every step, Discrete FlowER receives the evaluations that Arrow Flow
Matching spends over its ten trajectories. A chain with $S$ Euler updates costs $S$ evaluations, so
Discrete FlowER runs this count divided by $S$ chains, rounded down, keeps those that pass the filter
and ranks their products by frequency. Fewer Euler updates allow more chains, but each chain is less
accurate, and no choice of $S$ closes the gap in distribution or after ten examples
(\xref{Table~}{tab:equal}).

\begin{table}[h]
\centering\footnotesize\color{blue}
\caption{Equal evaluations per step, as top-1 / top-10. $S$ is the number of Euler updates per chain
of Discrete FlowER + filter.}
\label{tab:equal}
\begin{tabular}{@{}lrrrrr@{}}
\toprule
& Arrow Flow & \multicolumn{4}{c}{Discrete FlowER + filter} \\
\cmidrule(l){3-6}
condition & Matching & $S=2$ & $S=3$ & $S=5$ & $S=10$ \\
\midrule
in distribution & \first{0.866} / \first{0.988} & 0.826 / \third{0.968} & 0.855 / \second{0.971} & \second{0.862} / 0.963 & \third{0.860} / 0.933 \\
unseen combination & \third{0.468} / \second{0.555} & 0.464 / 0.533 & \second{0.482} / \third{0.554} & \first{0.489} / \first{0.559} & \first{0.489} / 0.545 \\
ten examples & \first{0.607} / \first{0.808} & 0.509 / 0.650 & 0.537 / \second{0.673} & \second{0.552} / \third{0.669} & \third{0.551} / 0.641 \\
$1\%$ of the data & \third{0.729} / \first{0.891} & 0.694 / \third{0.858} & \second{0.735} / \second{0.866} & \first{0.741} / 0.857 & 0.726 / 0.808 \\
longer steps & \third{0.705} / \first{0.773} & 0.683 / 0.755 & 0.700 / \third{0.761} & \first{0.708} / \second{0.762} & \second{0.706} / 0.748 \\
\bottomrule
\end{tabular}
\end{table}

\subsection{What the arrows and the exact probability are used for}
\label{app:uses}

\textbf{Trained along random orders, Arrow Flow Matching completes a mechanism from any fixed arrow.}
Discrete FlowER has no way to start from a chosen arrow. It draws many chains and keeps those that
pass the filter and whose decomposed arrows contain the chosen arrow. \xref{Table~}{tab:steer} fixes
one recorded arrow. The model trained along one order completes the mechanism only from the first
arrow of that order. The model trained along random orders completes it from any recorded arrow, and
with $10$ draws it corrects more of its errors than Discrete FlowER with $100$. An arrow that the data
never record can lead to a product the data never record. With its first arrow forced to its second
most probable choice and the mechanism completed greedily, Arrow Flow Matching reaches such a product
on $7{,}900$ of $16{,}285$ steps. Trained along random orders, it does so on $541$ of $16{,}307$ steps,
as its second choice is mostly another arrow of the same mechanism, and \xref{Table~}{tab:whatif} counts the steps on which each model
follows the forced arrow to a product.

\begin{table}[h]
\centering\footnotesize\color{blue}
\caption{One recorded arrow fixed, chosen at random among those that can come first, on the
$16{,}315$ random test steps with at least one move. \emph{Answered} is the share of steps with a
candidate, \emph{corrected} the share of the model's own top-1 errors of free decoding made right, and
\emph{spoiled} the share of its correct top-1 products made wrong. The model trained along one order
reaches $0.992$ top-1 when the fixed arrow comes first in that order ($47.3\%$ of the steps) and
$0.093$ otherwise.}
\label{tab:steer}
\begin{tabular}{@{}llrrrr@{}}
\toprule
& decoding, & & top-1 / & & \\
model & draws per step & answered & top-10 & corrected & spoiled \\
\midrule
Arrow Flow Matching, one order & free, 10 & \first{1} & 0.841 / 0.984 &  &  \\
 & fixed, 10 & \first{1} & 0.518 / 0.555 & 0.465 & 0.472 \\
Arrow Flow Matching, random orders & free, 10 & \first{1} & 0.837 / \third{0.987} &  &  \\
 & fixed, 10 & \first{1} & \first{0.940} / \first{0.993} & \first{0.745} & \second{0.022} \\
Discrete FlowER + filter & free, 10 & \first{1} & 0.842 / 0.983 &  &  \\
\quad + decomposition & fixed, 10 & 0.964 & 0.894 / 0.950 & 0.456 & \third{0.024} \\
 & fixed, 30 & \third{0.989} & \third{0.925} / 0.982 & \third{0.633} & \first{0.020} \\
 & fixed, 100 & \second{0.995} & \second{0.931} / \second{0.991} & \second{0.683} & \second{0.022} \\
\bottomrule
\end{tabular}
\end{table}

\begin{table}[h]
\centering\footnotesize\color{blue}
\caption{Forced arrows that lead to a product the data never record, on $7{,}900$ steps for the
model trained along one order and on $541$ for random orders. Discrete FlowER follows one only when a
filtered chain contains it in its decomposed arrows.}
\label{tab:whatif}
\begin{tabular}{@{}llr@{}}
\toprule
& & steps with a product \\
model & draws per step & from the forced arrow \\
\midrule
Arrow Flow Matching, one order & 1 trajectory & \first{$7{,}900$} \\
Discrete FlowER + filter + decomposition & 10 chains & 334 \\
 & 30 chains & \third{428} \\
 & 100 chains & \second{523} \\
Arrow Flow Matching, random orders & 1 trajectory & \first{541} \\
Discrete FlowER + filter + decomposition & 10 chains & 273 \\
 & 30 chains & \third{303} \\
 & 100 chains & \second{319} \\
\bottomrule
\end{tabular}
\end{table}

\textbf{The exact probability of Arrow Flow Matching calibrates alternative products and marks the
first wrong arrow.} The alternatives of a step are its recorded product and every valid and
conserving candidate of either model. Each model scores every alternative with its own probability,
the exact probability of the trajectory for Arrow Flow Matching and, for Discrete FlowER, the
probability its last Euler update gives the product, averaged over its ten chains. Both rank the
recorded product first about equally often, and Arrow Flow Matching separates and calibrates the
alternatives better (\xref{Table~}{tab:alternatives}).

\begin{table}[h]
\centering\footnotesize\color{blue}
\caption{Alternatives on the random test steps with two or more, and the arrows of wrong top-1
mechanisms. The candidates of each Arrow Flow Matching model, one order or random orders, propose
its own alternatives, and both Discrete FlowER models score them. Discrete FlowER + filter + resample
averages its probability over the first ten of $30$ chains that pass the filter. \emph{Steps} have two alternatives or more. \emph{Recorded first} is the share
of steps on which the recorded product is the most probable alternative, and \emph{AUROC} separates
the recorded product from the others. \emph{Calibration error} is that of the probabilities
normalised over the alternatives of each step. \emph{First wrong found} is how often the least probable arrow of a
wrong top-1 mechanism is its first arrow outside the recorded mechanism, which chance would give on
about $0.45$ of the steps for Arrow Flow Matching and $0.43$ for Discrete FlowER.}
\label{tab:alternatives}
\begin{tabular}{@{}lrrrrrr@{}}
\toprule
& \multicolumn{3}{c}{one order} & \multicolumn{3}{c}{random orders} \\
\cmidrule(lr){2-4}\cmidrule(l){5-7}
& Arrow Flow & Discrete & + filter + & Arrow Flow & Discrete & + filter + \\
& Matching & FlowER & resample & Matching & FlowER & resample \\
\midrule
steps & $6{,}139$ & $6{,}139$ & $6{,}139$ & $6{,}515$ & $6{,}515$ & $6{,}515$ \\
recorded first & 0.572 & 0.568 & 0.571 & \third{0.588} & \second{0.592} & \first{0.596} \\
AUROC & \second{0.802} & 0.766 & 0.767 & \first{0.811} & 0.787 & \third{0.792} \\
calibration error & \first{0.066} & 0.117 & 0.112 & \second{0.085} & 0.113 & \third{0.107} \\
first wrong found & \first{0.948} & \third{0.774} & 0.740 & \second{0.943} & 0.743 & 0.746 \\
\bottomrule
\end{tabular}
\end{table}

\textbf{A low exact probability flags an unseen combination of arrows.} Both models are retrained
without $332$ of the $3{,}334$ move signatures, as for the unseen combination of
\xref{Table~}{tab:shift}, and each scores the recorded test steps by its own probability. Trained
on all data, both models score near chance, so the split measures novelty, and the exact probability
of Arrow Flow Matching detects it better (\xref{Table~}{tab:novelty}).

\begin{table}[h]
\centering\footnotesize\color{blue}
\caption{AUROC with which a low probability separates $10{,}000$ held-out test steps from $10{,}000$
seen ones. The split is the mean over three training seeds. Models trained on all data see every
signature.}
\label{tab:novelty}
\begin{tabular}{@{}lrrr@{}}
\toprule
& \multicolumn{2}{c}{Arrow Flow Matching} & \\
\cmidrule(lr){2-3}
trained on & one order & random orders & Discrete FlowER \\
\midrule
split & \first{0.926} & \second{0.901} & \third{0.882} \\
all data & 0.589 & 0.562 & 0.610 \\
\bottomrule
\end{tabular}
\end{table}

\textbf{Within a budget of expansions, Arrow Flow Matching solves the most pathways.} The recursive
pathway search of \xref{Table~}{tab:nano} is run here with a count of every expansion, every
backbone evaluation and its time, and of the expansions spent below a step that broke conservation.
With unlimited expansions, Discrete FlowER keeps its path@1 lead. Its errors accumulate in the
budget. A third of its expansions go to states reached by a step that broke conservation, and no
pathway is solved from them. Removing these states with the filter raises its pathways solved within
$10$ expansions from $0.690$ to $0.755$ and lowers its expansions per pathway from $12.6$ to $9.8$, but
each expansion then costs more. Within $10$ or $20$ expansions,
Arrow Flow Matching solves the most pathways, with the fewest expansions per pathway, each at about a
third of the evaluations and half the time of Discrete FlowER + filter + resample
(\xref{Table~}{tab:search}). Ranking by its exact probability works as well for Arrow Flow Matching
as ranking by frequency, and ranking by its own probability lowers the path@1 of Discrete FlowER.

\subsection{Random orders, arrow order and intermediate states}
\label{app:orders}

\textbf{Random orders keep accuracy and validity.} \xref{Table~}{tab:randomorder} compares Arrow Flow
Matching trained along one order with the model trained along a fresh random admissible order of the
moves of every step in every batch (\xref{\S}{sec:cons}). A few trajectories become longer, so a
batch runs more rounds and takes slightly longer.

\begin{table}[h]
\centering\footnotesize\color{blue}
\caption{Arrow Flow Matching trained along one order and along random orders, the latter averaged
over three training seeds. \emph{Rounds} are the backbone calls that a batch of $32$ steps makes one
after another.}
\label{tab:randomorder}
\begin{tabular}{@{}lrrrrrr@{}}
\toprule
& & & & evaluations & rounds & time per \\
training order & top-1 & top-10 & valid. & per step & per batch & step (ms) \\
\midrule
one order & \first{0.866} & \second{0.988} & 1 & \first{31} & \first{19} & \first{6.5} \\
random orders & \second{0.865} & \first{0.989} & 1 & \second{32} & \second{33} & \second{7.9} \\
\bottomrule
\end{tabular}
\end{table}

\textbf{Trained along one order, Arrow Flow Matching draws its arrows along the flow of electrons.}
A sequence of arrows follows the flow of electrons when every arrow starts where the previous one
ends. On the polar steps of \xref{Table~}{tab:arrows} with two arrows or more, the top-1 arrows of
Arrow Flow Matching trained along one order form such a chain in the order it draws them on most
steps (\xref{Table~}{tab:flow}). A decomposed product of a FlowER model has no order of its own, and
is counted when any order of its arrows forms such a chain. In this most favourable order, Discrete
FlowER does so about as often, slightly less as decoded and slightly more after the filter. Trained
along random orders, Arrow Flow Matching draws the same arrows in an order that rarely follows the
flow.

\textbf{Moves make more intermediate states valid than the chemist's arrows.} A concerted step read
one chemist's arrow at a time passes through states that are not molecules. Splitting bond migrations
into two moves makes more intermediate states valid, and every intermediate state keeps the electron
count of the reactant (\xref{Table~}{tab:intermediate}).

\begin{table}[h]
\centering\footnotesize\color{blue}
\caption{Intermediate states of the random test steps with two moves or more.}
\label{tab:intermediate}
\begin{tabular}{@{}lrr@{}}
\toprule
read by & intermediate states & valid \\
\midrule
moves of the bridge & $28{,}772$ & \first{0.347} \\
chemist's arrows, one at a time & $20{,}687$ & \second{0.093} \\
\bottomrule
\end{tabular}
\end{table}

\subsection{Validity, fallbacks, the composite score and Theorem~\ref{thm:product}}
\label{app:checks}

\textbf{Validity holds under a second checker.} \xref{Table~}{tab:checker} reads every candidate
again with Open Babel and Lewis rules from first principles, which share no code with RDKit. The $15$
candidates of Arrow Flow Matching that fail it are hypervalent boron anions. \rev{The filter of
Discrete FlowER reads validity with RDKit, so it keeps $1{,}854$ candidates that the Lewis rules
reject, and that of Continuous FlowER keeps $1{,}140$.} Building the table of
valid atom states from the Lewis rules removes them without retraining.

\begin{table}[h]
\centering\footnotesize\color{blue}
\caption{Validity under RDKit and under Open Babel with Lewis rules, ten candidates per step.
\emph{Table under Lewis rules} builds the table of valid atom states from the Lewis rules. The last
column counts the candidates that RDKit accepts and the Lewis rules reject.}
\label{tab:checker}
\begin{tabular}{@{}lrrrr@{}}
\toprule
& & Lewis & RDKit & RDKit-valid, \\
candidates & top-1 & valid & valid & Lewis-invalid \\
\midrule
recorded products &  & 1 & 1 & 0 \\
Arrow Flow Matching & \second{0.866} & \second{0.99992} & \first{1} & \second{15} \\
\quad table under Lewis rules & \third{0.865} & \first{1} & \first{1} & \first{0} \\
Discrete FlowER & \first{0.870} & 0.96664 & 0.97580 & $1{,}811$ \\
\quad + filter + resample & \first{0.870} & 0.99062 & \second{0.99999} & $1{,}854$ \\
Continuous FlowER & 0.842 & 0.81431 & 0.81992 & \third{$1{,}109$} \\
\quad + filter + resample & 0.844 & \third{0.99283} & \third{0.99859} & $1{,}140$ \\
\bottomrule
\end{tabular}
\end{table}

\textbf{The fallbacks almost never fire.} A trajectory takes at most $40$ moves. A trajectory that
has not stopped by then returns the last valid state it passed through, and it counts as invalid.
Every trajectory that stopped on its own gave a valid molecule, and the read-back check never
rejected a candidate, also on the steps with an aromatic reactant or product
(\xref{Table~}{tab:audit}). Most emitted reactants belong to the last step of a pathway, where the
correct product is the reactant itself.

\begin{table}[h]
\centering\footnotesize\color{blue}
\caption{Every candidate of Arrow Flow Matching on the whole test split of $218{,}997$ steps, sampled
as in \xref{Table~}{tab:nano}. \emph{Aromatic steps} are the $208{,}992$ steps with an aromatic atom in
the reactant or the product.}
\label{tab:audit}
\begin{tabular}{@{}lrr@{}}
\toprule
quantity & all steps & aromatic steps \\
\midrule
candidates & $2{,}189{,}970$ & $2{,}089{,}920$ \\
trajectory did not stop within $40$ moves & $2{,}017$ ($0.092\%$) & $1{,}899$ ($0.091\%$) \\
rejected by the read-back check & 0 & 0 \\
valid before the fallback & $99.91\%$ & $99.91\%$ \\
emitted the reactant & $397{,}777$ ($18.2\%$) & $378{,}531$ ($18.1\%$) \\
\quad on a step that changes the reactant & $6{,}822$ ($0.31\%$) & $6{,}268$ ($0.30\%$) \\
\quad emitted by the fallback & 81 ($0.004\%$) & 75 ($0.004\%$) \\
\bottomrule
\end{tabular}
\end{table}

\textbf{Under every definition of the composite score that counts a guarantee, Arrow Flow
Matching ranks second only to Discrete FlowER + filter + resample, which needs over three times the
evaluations.} For a matrix model an invalid candidate
also fails the conservation checks, so the score of \xref{\S}{sec:exp} counts validity twice.
\xref{Table~}{tab:scores} recomputes the score of \xref{Table~}{tab:nano} under four other
definitions (\xref{Table~}{tab:filter}).

\begin{table}[h]
\centering\footnotesize\color{blue}
\caption{The composite score of the flow models and of the best other model under the score of
\xref{Table~}{tab:nano} and four other definitions. Each definition takes the geometric mean of top-1,
path@1 and the quantities in its column head. \emph{Accuracy only} takes top-1 and path@1 alone, and
the last column takes top-10, path@1 and electron conservation. The rank among all rows of
\xref{Table~}{tab:nano} is in brackets.}
\label{tab:scores}
\begin{tabular}{@{}lrrrrr@{}}
\toprule
& as in & & valid., & accuracy & top-10, \\
model & \xref{Table~}{tab:nano} & elec. & elec. & only & elec. \\
\midrule
Continuous FlowER & 0.8323 (8) & 0.8366 (7) & 0.8310 (8) & 0.8520 (6) & 0.8763 (7) \\
\quad + filter + resample & 0.9233 (5) & 0.8996 (5) & 0.9232 (5) & 0.8540 (5) & 0.9443 (5) \\
Discrete FlowER & 0.9408 (4) & 0.9246 (4) & 0.9374 (4) & \second{0.9097 (2)} & 0.9629 (4) \\
\quad + filter + resample & \first{0.9542 (1)} & \first{0.9395 (1)} & \first{0.9542 (1)} & \first{0.9107 (1)} & \first{0.9790 (1)} \\
Arrow Flow Matching & \third{0.9491 (3)} & \third{0.9327 (3)} & \third{0.9491 (3)} & 0.9007 (4) & \third{0.9726 (3)} \\
\quad random orders & \second{0.9518 (2)} & \second{0.9362 (2)} & \second{0.9518 (2)} & \third{0.9059 (3)} & \second{0.9769 (2)} \\
Reactron & 0.8898 (6) & 0.8610 (6) & 0.8897 (6) & 0.8070 (7) & 0.8984 (6) \\
\bottomrule
\end{tabular}
\end{table}

\textbf{The chains of Discrete FlowER break conservation where its head is uncertain.} The candidate
of Discrete FlowER is an arg-max and is not covered by \xref{Theorem~}{thm:product}, but it inherits
the spread of the head. \xref{Table~}{tab:chains} groups its chains by $p$, the probability its last
Euler update gives the matrix it emits. Violations occur where the head is uncertain and in the
alternatives to the top-1 product, so Discrete FlowER looks clean at top-1 and loses validity in the
rest of its list and under shift.

\begin{table}[h]
\centering\footnotesize\color{blue}
\caption{The ten chains per step of Discrete FlowER, grouped by $p$ or by the product they emit.
\emph{Share} is the fraction of all chains in the group, and \emph{breaks elec.} and \emph{invalid}
the fractions of its chains that break electron conservation or are invalid.}
\label{tab:chains}
\begin{tabular}{@{}lrrr@{}}
\toprule
chains & share & breaks elec. & invalid \\
\midrule
$p\ge0.99$ & 0.930 & 0.018 & 0.012 \\
$0.90\le p<0.99$ & 0.046 & 0.211 & 0.108 \\
$p<0.90$ & 0.025 & 0.563 & 0.348 \\
emitting the step's top-1 product & 0.863 & 0.0002 & 0 \\
emitting another product & 0.137 & 0.295 & 0.177 \\
\bottomrule
\end{tabular}
\end{table}
}

\subsection{\rev{An alphabet that does not conserve}}
\label{app:increments}

\rev{\textbf{The ablation changes the alphabet and nothing else.} Arrow Flow Matching differs from
the FlowER models in more than conservation, so we retrain it with one change, its elementary
event. The four \emph{unit increments} are $x_{ii}\pm1$, one lone-pair electron more or less on
atom $i$, and $x_{ij}\pm1$, one bond order more or less between atoms $i$ and $j$. Every move of
\xref{Table~}{tab:moves} changes its entries by three units in total, so it is the sum of three
increments. A single increment changes $\Nfun$ by one or two and so breaks conservation. For
training, each move of a step's path is written as its three increments, decreases first, so that
every partial path stays admissible. Both models thus train on the same steps, orders and products. The
backbone, the head, the loss, the stop gated by the table, the exact probability, and the training
recipe are those of Arrow Flow Matching, and the roll-out budget is three times its
budget of moves. The increments model can stop at a valid molecule with the wrong electron count,
so it is also reported with the filter and resampling of \xref{Appendix~}{app:filter}.}

\rev{\textbf{Without conservation, the step accuracy stays and the pathway search loses.} The
increments keep the step accuracy within $0.002$ at every $k$, and validity, heavy-atom and proton
conservation at $1$ (\xref{Table~}{tab:increments}). Electron conservation falls to $0.9986$. This is
rare within one step, but a pathway chains many steps, and every step after a broken one builds on
a molecule that no reaction of the reactant can reach. In the search of \xref{Table~}{tab:search},
the increments model spends $9.0\%$ of its expansions on such states and solves fewer pathways,
$0.925$ against $0.938$, at $2.5$ times the evaluations per expansion
(\xref{Table~}{tab:incsearch}). The filter discards the broken candidates once they are drawn. This
restores conservation and stops the waste, but it recovers neither the pathway accuracy nor the
cost. A move does the work of three increments in one event, which is where most of the saving in
evaluations comes from. A single increment is also no arrow, so the mechanism of the increments
model gives arrows only by decomposing its product (\xref{Appendix~}{app:bridgeapp}), and a
product that breaks conservation has none.}

\begin{table}[h]
\centering\tablefont\color{blue}
\caption{Arrow Flow Matching over its moves and over unit increments, on the whole test split. Cost
per step is measured on one H200.}
\label{tab:increments}
\begin{tabular}{@{}lrrrrrrrrrrr@{}}
\toprule
& & & & & & & & & & evaluations & time per \\
alphabet & top-1 & top-3 & top-5 & top-10 & path@1 & valid. & elec. & atom & prot. & per step & step (ms) \\
\midrule
moves & \first{0.869} & \first{0.978} & \first{0.985} & \first{0.986} & \first{0.934} & \first{1.0000} & \first{1.0000} & \first{1.0000} & \first{1.0000} & \first{31} & \first{6.5} \\
unit increments & \second{0.868} & \first{0.978} & \first{0.985} & \first{0.986} & \second{0.926} & \first{1.0000} & \second{0.9986} & \first{1.0000} & \first{1.0000} & \second{75} & \second{13.2} \\
\quad + filter + resample & \second{0.868} & \second{0.977} & \first{0.985} & \first{0.986} & \third{0.925} & \first{1.0000} & \first{1.0000} & \first{1.0000} & \first{1.0000} & \second{75} & \third{14.0} \\
\bottomrule
\end{tabular}
\end{table}

\begin{table}[h]
\centering\footnotesize\color{blue}
\caption{The recursive pathway search of \xref{Table~}{tab:search} for the models of
\xref{Table~}{tab:increments}, on the same $3000$ test pathways and one V100.}
\label{tab:incsearch}
\begin{tabular}{@{}lrrrrrrr@{}}
\toprule
& & & & expansions & below a & evaluations & time per \\
& & within & within & per & broken & per & expansion \\
alphabet & path@1 & 10 & 20 & pathway & step & expansion & (ms) \\
\midrule
moves & \first{0.938} & \first{0.786} & \first{0.887} & \first{8.3} & \first{0} & \first{39} & \first{82} \\
unit increments & \second{0.925} & \third{0.775} & \third{0.877} & \third{8.8} & \second{0.090} & \second{96} & \third{180} \\
\quad + filter + resample & \third{0.924} & \second{0.782} & \second{0.880} & \second{8.5} & \first{0} & \third{97} & \second{168} \\
\bottomrule
\end{tabular}
\end{table}

\clearpage
\begin{sidewaystable}[p]
\centering\footnotesize\setlength{\tabcolsep}{3pt}
\caption{\xref{Table~}{tab:nano} with the sample standard deviation over the $10$ runs as a subscript.
The colouring ranks the means, as in \xref{Table~}{tab:nano}.}
\label{tab:nanopm}
\begin{tabular}{@{}lrrrrrrrrrrr@{}}
\toprule
model & params & top-1 & top-3 & top-5 & top-10 & path@1 & valid. & elec. & atom & prot. & score \\
\midrule
Molecular Transformer & 1.29\,M & \shortstack{$0.6446$\\$\scriptstyle\pm0.0469$} & \shortstack{$0.7540$\\$\scriptstyle\pm0.0503$} & \shortstack{$0.7758$\\$\scriptstyle\pm0.0495$} & \shortstack{$0.7855$\\$\scriptstyle\pm0.0488$} & \shortstack{$0.3770$\\$\scriptstyle\pm0.0776$} & \shortstack{$0.9036$\\$\scriptstyle\pm0.0223$} & \shortstack{$0.7303$\\$\scriptstyle\pm0.0536$} & \shortstack{$0.7237$\\$\scriptstyle\pm0.0550$} & \shortstack{$0.6939$\\$\scriptstyle\pm0.0598$} & \shortstack{$0.6284$\\$\scriptstyle\pm0.0602$} \\
Graph2SMILES & 2.36\,M & \shortstack{$0.7347$\\$\scriptstyle\pm0.0132$} & \shortstack{$0.8549$\\$\scriptstyle\pm0.0128$} & \shortstack{$0.8745$\\$\scriptstyle\pm0.0116$} & \shortstack{$0.8841$\\$\scriptstyle\pm0.0106$} & \shortstack{$0.6858$\\$\scriptstyle\pm0.0240$} & \shortstack{$0.9584$\\$\scriptstyle\pm0.0044$} & \shortstack{$0.8066$\\$\scriptstyle\pm0.0183$} & \shortstack{$0.8036$\\$\scriptstyle\pm0.0186$} & \shortstack{$0.7894$\\$\scriptstyle\pm0.0201$} & \shortstack{$0.7883$\\$\scriptstyle\pm0.0158$} \\
MechT5 & 3.77\,M & \shortstack{$0.8414$\\$\scriptstyle\pm0.0005$} & \shortstack{$0.9404$\\$\scriptstyle\pm0.0004$} & \shortstack{$0.9474$\\$\scriptstyle\pm0.0003$} & \shortstack{$0.9482$\\$\scriptstyle\pm0.0004$} & \shortstack{$0.7152$\\$\scriptstyle\pm0.0126$} & \shortstack{$0.9637$\\$\scriptstyle\pm0.0012$} & \shortstack{$0.9628$\\$\scriptstyle\pm0.0012$} & \shortstack{$0.9637$\\$\scriptstyle\pm0.0012$} & \shortstack{$0.9637$\\$\scriptstyle\pm0.0012$} & \shortstack{$0.8646$\\$\scriptstyle\pm0.0036$} \\
MechLLaMa & 2.05\,M & \shortstack{$0.7895$\\$\scriptstyle\pm0.0127$} & \shortstack{$0.8824$\\$\scriptstyle\pm0.0146$} & \shortstack{$0.8887$\\$\scriptstyle\pm0.0145$} & \shortstack{$0.8892$\\$\scriptstyle\pm0.0145$} & \shortstack{$0.5084$\\$\scriptstyle\pm0.0232$} & \shortstack{$0.8845$\\$\scriptstyle\pm0.0135$} & \shortstack{$0.8830$\\$\scriptstyle\pm0.0138$} & \shortstack{$0.8845$\\$\scriptstyle\pm0.0135$} & \shortstack{$0.8845$\\$\scriptstyle\pm0.0135$} & \shortstack{$0.7484$\\$\scriptstyle\pm0.0166$} \\
Reactron & 1.48\,M & \shortstack{$0.8147$\\$\scriptstyle\pm0.0031$} & \shortstack{$0.9198$\\$\scriptstyle\pm0.0050$} & \shortstack{$0.9252$\\$\scriptstyle\pm0.0052$} & \shortstack{$0.9254$\\$\scriptstyle\pm0.0052$} & \shortstack{$0.7993$\\$\scriptstyle\pm0.0113$} & \shortstack{$0.9814$\\$\scriptstyle\pm0.0017$} & \shortstack{$0.9803$\\$\scriptstyle\pm0.0019$} & \shortstack{$0.9814$\\$\scriptstyle\pm0.0017$} & \shortstack{$0.9814$\\$\scriptstyle\pm0.0017$} & \shortstack{$0.8898$\\$\scriptstyle\pm0.0046$} \\
\midrule
ELECTRO & 1.27\,M & \shortstack{$0.6622$\\$\scriptstyle\pm0.0015$} & \shortstack{$0.7590$\\$\scriptstyle\pm0.0011$} & \shortstack{$0.7653$\\$\scriptstyle\pm0.0011$} & \shortstack{$0.7656$\\$\scriptstyle\pm0.0011$} & \shortstack{$0.3159$\\$\scriptstyle\pm0.0348$} & {\color{okc}\boldmath \shortstack{$1.0000$\\$\scriptstyle\pm0.0000$}} & \shortstack{$0.9954$\\$\scriptstyle\pm0.0001$} & {\color{okc}\boldmath \shortstack{$1.0000$\\$\scriptstyle\pm0.0000$}} & {\color{okc}\boldmath \shortstack{$1.0000$\\$\scriptstyle\pm0.0000$}} & \shortstack{$0.6754$\\$\scriptstyle\pm0.0190$} \\
Continuous FlowER & 1.30\,M & \shortstack{$0.8432$\\$\scriptstyle\pm0.0018$} & \shortstack{$0.9590$\\$\scriptstyle\pm0.0004$} & \shortstack{$0.9682$\\$\scriptstyle\pm0.0002$} & \shortstack{$0.9688$\\$\scriptstyle\pm0.0002$} & \shortstack{$0.8609$\\$\scriptstyle\pm0.0075$} & \shortstack{$0.8144$\\$\scriptstyle\pm0.0009$} & \shortstack{$0.8067$\\$\scriptstyle\pm0.0009$} & \shortstack{$0.8144$\\$\scriptstyle\pm0.0009$} & \shortstack{$0.8144$\\$\scriptstyle\pm0.0009$} & \shortstack{$0.8323$\\$\scriptstyle\pm0.0019$} \\
\rev{\quad + filter + resample} & \rev{1.30\,M} & {\color{blue}\shortstack{$0.8447$\\$\scriptstyle\pm0.0024$}} & {\color{blue}\shortstack{$0.9647$\\$\scriptstyle\pm0.0013$}} & {\color{blue}\shortstack{$0.9758$\\$\scriptstyle\pm0.0017$}} & {\color{blue}\shortstack{$0.9772$\\$\scriptstyle\pm0.0019$}} & {\color{blue}\shortstack{$0.8634$\\$\scriptstyle\pm0.0115$}} & {\color{nogo}\boldmath \shortstack{$0.9981$\\$\scriptstyle\pm0.0005$}} & {\color{nogo}\boldmath \shortstack{$0.9981$\\$\scriptstyle\pm0.0005$}} & {\color{nogo}\boldmath \shortstack{$0.9981$\\$\scriptstyle\pm0.0005$}} & {\color{nogo}\boldmath \shortstack{$0.9981$\\$\scriptstyle\pm0.0005$}} & {\color{blue}\shortstack{$0.9233$\\$\scriptstyle\pm0.0039$}} \\
Discrete FlowER (\xref{\S}{sec:dfm}) & 1.26\,M & {\color{elec}\boldmath \shortstack{$0.8719$\\$\scriptstyle\pm0.0008$}} & \shortstack{$0.9732$\\$\scriptstyle\pm0.0007$} & \shortstack{$0.9830$\\$\scriptstyle\pm0.0007$} & \shortstack{$0.9847$\\$\scriptstyle\pm0.0008$} & {\color{elec}\boldmath \shortstack{$0.9491$\\$\scriptstyle\pm0.0086$}} & \shortstack{$0.9767$\\$\scriptstyle\pm0.0017$} & \shortstack{$0.9553$\\$\scriptstyle\pm0.0017$} & \shortstack{$0.9767$\\$\scriptstyle\pm0.0017$} & \shortstack{$0.9767$\\$\scriptstyle\pm0.0017$} & \shortstack{$0.9408$\\$\scriptstyle\pm0.0030$} \\
\rev{\quad + filter + resample} & \rev{1.26\,M} & {\color{okc}\boldmath \shortstack{$0.8721$\\$\scriptstyle\pm0.0005$}} & {\color{elec}\boldmath \shortstack{$0.9778$\\$\scriptstyle\pm0.0002$}} & {\color{elec}\boldmath \shortstack{$0.9860$\\$\scriptstyle\pm0.0003$}} & {\color{elec}\boldmath \shortstack{$0.9870$\\$\scriptstyle\pm0.0003$}} & {\color{okc}\boldmath \shortstack{$0.9510$\\$\scriptstyle\pm0.0041$}} & {\color{elec}\boldmath \shortstack{$0.9998$\\$\scriptstyle\pm0.0001$}} & {\color{elec}\boldmath \shortstack{$0.9998$\\$\scriptstyle\pm0.0001$}} & {\color{elec}\boldmath \shortstack{$0.9998$\\$\scriptstyle\pm0.0001$}} & {\color{elec}\boldmath \shortstack{$0.9998$\\$\scriptstyle\pm0.0001$}} & {\color{okc}\boldmath \shortstack{$0.9542$\\$\scriptstyle\pm0.0010$}} \\
\textbf{Arrow Flow Matching} (\xref{\S}{sec:cons}) & 1.27\,M & \shortstack{$0.8690$\\$\scriptstyle\pm0.0013$} & {\color{nogo}\boldmath \shortstack{$0.9777$\\$\scriptstyle\pm0.0011$}} & {\color{nogo}\boldmath \shortstack{$0.9851$\\$\scriptstyle\pm0.0006$}} & {\color{nogo}\boldmath \shortstack{$0.9855$\\$\scriptstyle\pm0.0006$}} & \shortstack{$0.9336$\\$\scriptstyle\pm0.0062$} & {\color{okc}\boldmath \shortstack{$1.0000$\\$\scriptstyle\pm0.0000$}} & {\color{okc}\boldmath \shortstack{$1.0000$\\$\scriptstyle\pm0.0000$}} & {\color{okc}\boldmath \shortstack{$1.0000$\\$\scriptstyle\pm0.0000$}} & {\color{okc}\boldmath \shortstack{$1.0000$\\$\scriptstyle\pm0.0000$}} & {\color{nogo}\boldmath \shortstack{$0.9491$\\$\scriptstyle\pm0.0018$}} \\
\rev{\quad random orders} & \rev{1.27\,M} & {\color{nogo}\boldmath \shortstack{$0.8701$\\$\scriptstyle\pm0.0010$}} & {\color{okc}\boldmath \shortstack{$0.9799$\\$\scriptstyle\pm0.0006$}} & {\color{okc}\boldmath \shortstack{$0.9878$\\$\scriptstyle\pm0.0004$}} & {\color{okc}\boldmath \shortstack{$0.9883$\\$\scriptstyle\pm0.0004$}} & {\color{nogo}\boldmath \shortstack{$0.9432$\\$\scriptstyle\pm0.0056$}} & {\color{okc}\boldmath \shortstack{$1.0000$\\$\scriptstyle\pm0.0000$}} & {\color{okc}\boldmath \shortstack{$1.0000$\\$\scriptstyle\pm0.0000$}} & {\color{okc}\boldmath \shortstack{$1.0000$\\$\scriptstyle\pm0.0000$}} & {\color{okc}\boldmath \shortstack{$1.0000$\\$\scriptstyle\pm0.0000$}} & {\color{elec}\boldmath \shortstack{$0.9518$\\$\scriptstyle\pm0.0016$}} \\
\bottomrule
\end{tabular}
\end{sidewaystable}

\begin{table}[p]
\centering
\caption{Models trained on $1\%$, $10\%$ and all of the training split. \emph{One product} keeps the
held-out steps whose reactant has one recorded product. The last four columns are validity and
electron, heavy-atom and proton conservation on the seen part, as in \xref{Table~}{tab:nano}.
\rev{\emph{+ filter + resample} and \emph{random orders} are as in \xref{Table~}{tab:nano}.} Coloured
as in \xref{Table~}{tab:nano}.}
\label{tab:g4}
\footnotesize\begin{tabular}{@{}lrccccccc@{}}\toprule & & \multicolumn{3}{c}{top-1} & \multicolumn{4}{c}{seen part} \\ \cmidrule(lr){3-5}\cmidrule(l){6-9} model & data (\%) & seen & held-out & one product & valid. & elec. & atom & prot. \\ \midrule ELECTRO & 1 & 0.526 & 0.404 & 0.388 & {\color{okc}\bfseries 1.000} & 0.990 & {\color{okc}\bfseries 1.000} & {\color{okc}\bfseries 1.000} \\ Continuous FlowER & 1 & 0.335 & 0.297 & 0.357 & 0.535 & 0.512 & 0.535 & 0.535 \\ \color{blue}\quad + filter + resample & \color{blue}1 & \color{blue}0.350 & \color{blue}0.322 & \color{blue}0.383 & \color{blue}0.937 & \color{blue}0.937 & \color{blue}0.937 & \color{blue}0.937 \\ Discrete FlowER & 1 & 0.755 & 0.621 & 0.812 & 0.914 & 0.828 & 0.914 & 0.914 \\ \color{blue}\quad + filter + resample & \color{blue}1 & \color{blue}0.765 & \color{blue}0.648 & \color{blue}0.841 & \color{blue}{\color{nogo}\bfseries 0.991} & \color{blue}0.991 & \color{blue}{\color{nogo}\bfseries 0.991} & \color{blue}{\color{nogo}\bfseries 0.991} \\ Arrow Flow Matching & 1 & 0.729 & 0.586 & 0.721 & {\color{okc}\bfseries 1.000} & {\color{okc}\bfseries 1.000} & {\color{okc}\bfseries 1.000} & {\color{okc}\bfseries 1.000} \\ \color{blue}\quad random orders & \color{blue}1 & \color{blue}0.742 & \color{blue}0.698 & \color{blue}0.792 & \color{blue}{\color{okc}\bfseries 1.000} & \color{blue}{\color{okc}\bfseries 1.000} & \color{blue}{\color{okc}\bfseries 1.000} & \color{blue}{\color{okc}\bfseries 1.000} \\ ELECTRO & 10 & 0.597 & 0.428 & 0.444 & {\color{okc}\bfseries 1.000} & {\color{nogo}\bfseries 0.995} & {\color{okc}\bfseries 1.000} & {\color{okc}\bfseries 1.000} \\ Continuous FlowER & 10 & 0.670 & 0.626 & 0.701 & 0.666 & 0.651 & 0.666 & 0.666 \\ \color{blue}\quad + filter + resample & \color{blue}10 & \color{blue}0.691 & \color{blue}0.651 & \color{blue}0.728 & \color{blue}0.981 & \color{blue}0.981 & \color{blue}0.981 & \color{blue}0.981 \\ Discrete FlowER & 10 & 0.832 & 0.704 & 0.949 & 0.963 & 0.924 & 0.963 & 0.963 \\ \color{blue}\quad + filter + resample & \color{blue}10 & \color{blue}0.836 & \color{blue}0.714 & \color{blue}0.955 & \color{blue}{\color{elec}\bfseries 0.999} & \color{blue}{\color{elec}\bfseries 0.999} & \color{blue}{\color{elec}\bfseries 0.999} & \color{blue}{\color{elec}\bfseries 0.999} \\ Arrow Flow Matching & 10 & 0.818 & {\color{nogo}\bfseries 0.801} & 0.928 & {\color{okc}\bfseries 1.000} & {\color{okc}\bfseries 1.000} & {\color{okc}\bfseries 1.000} & {\color{okc}\bfseries 1.000} \\ \color{blue}\quad random orders & \color{blue}10 & \color{blue}0.821 & \color{blue}{\color{nogo}\bfseries 0.801} & \color{blue}0.938 & \color{blue}{\color{okc}\bfseries 1.000} & \color{blue}{\color{okc}\bfseries 1.000} & \color{blue}{\color{okc}\bfseries 1.000} & \color{blue}{\color{okc}\bfseries 1.000} \\ ELECTRO & 100 & 0.598 & 0.440 & 0.461 & {\color{okc}\bfseries 1.000} & {\color{nogo}\bfseries 0.995} & {\color{okc}\bfseries 1.000} & {\color{okc}\bfseries 1.000} \\ Continuous FlowER & 100 & 0.806 & 0.736 & 0.916 & 0.783 & 0.774 & 0.783 & 0.783 \\ \color{blue}\quad + filter + resample & \color{blue}100 & \color{blue}0.822 & \color{blue}0.740 & \color{blue}0.928 & \color{blue}{\color{elec}\bfseries 0.999} & \color{blue}{\color{elec}\bfseries 0.999} & \color{blue}{\color{elec}\bfseries 0.999} & \color{blue}{\color{elec}\bfseries 0.999} \\ Discrete FlowER & 100 & {\color{elec}\bfseries 0.849} & 0.763 & {\color{elec}\bfseries 0.974} & 0.973 & 0.953 & 0.973 & 0.973 \\ \color{blue}\quad + filter + resample & \color{blue}100 & \color{blue}{\color{okc}\bfseries 0.852} & \color{blue}0.760 & \color{blue}{\color{okc}\bfseries 0.976} & \color{blue}{\color{okc}\bfseries 1.000} & \color{blue}{\color{okc}\bfseries 1.000} & \color{blue}{\color{okc}\bfseries 1.000} & \color{blue}{\color{okc}\bfseries 1.000} \\ Arrow Flow Matching & 100 & {\color{nogo}\bfseries 0.838} & {\color{okc}\bfseries 0.854} & 0.966 & {\color{okc}\bfseries 1.000} & {\color{okc}\bfseries 1.000} & {\color{okc}\bfseries 1.000} & {\color{okc}\bfseries 1.000} \\ \color{blue}\quad random orders & \color{blue}100 & \color{blue}{\color{nogo}\bfseries 0.838} & \color{blue}{\color{elec}\bfseries 0.838} & \color{blue}{\color{nogo}\bfseries 0.967} & \color{blue}{\color{okc}\bfseries 1.000} & \color{blue}{\color{okc}\bfseries 1.000} & \color{blue}{\color{okc}\bfseries 1.000} & \color{blue}{\color{okc}\bfseries 1.000} \\ \bottomrule\end{tabular}

\end{table}

\begin{table}[p]
\centering\footnotesize\color{blue}
\caption{The filter under the shifts of \xref{Table~}{tab:shift} and on longer steps. Top-1 and
top-10 under the shifts come from the predictions of \xref{Table~}{tab:shift}, and the variants are
as in \xref{Table~}{tab:nano}. Continuous FlowER and random orders are not retrained on the short
steps. For
\emph{longer steps}, both models are retrained on the training steps with at most $5$ moves
($92.2\%$ of the training split) and tested on $10{,}000$ random test steps with $6$ moves or more.}
\label{tab:filtershift}
\begin{tabular}{@{}llrrrr@{}}
\toprule
& & & & evaluations & time per \\
shift & model & top-1 & top-10 & per step & step (ms) \\
\midrule
unseen combination & Arrow Flow Matching & 0.468 & 0.555 & \first{61} & \second{9.8} \\
 & \quad random orders & 0.451 & 0.575 & \second{65} & \third{10.8} \\
 & \quad beam search & \third{0.476} & \first{0.791} & \third{96} & 14.1 \\
 & Discrete FlowER & \second{0.493} & \third{0.581} & 100 & \first{8.5} \\
 & \quad + filter + resample & \first{0.497} & \second{0.589} & 117 & 17.1 \\
 & Continuous FlowER & 0.360 & 0.492 & 100 & 13.7 \\
 & \quad + filter + resample & 0.368 & 0.538 & 167 & 33.1 \\
ten examples & Arrow Flow Matching & \first{0.607} & \third{0.808} & \first{54} & \second{10.0} \\
 & \quad random orders & 0.546 & \second{0.824} & \second{67} & \third{11.7} \\
 & \quad beam search & \second{0.594} & \first{0.942} & \third{96} & 14.2 \\
 & Discrete FlowER & 0.554 & 0.708 & 100 & \first{8.6} \\
 & \quad + filter + resample & \third{0.566} & 0.723 & 119 & 17.7 \\
 & Continuous FlowER & 0.394 & 0.543 & 100 & 13.4 \\
 & \quad + filter + resample & 0.410 & 0.606 & 166 & 32.6 \\
$1\%$ of the data & Arrow Flow Matching & 0.729 & 0.891 & \first{43} & \second{10.2} \\
 & \quad random orders & \third{0.742} & \third{0.899} & \second{44} & \third{10.6} \\
 & \quad beam search & 0.736 & \first{0.940} & \third{94} & 16.9 \\
 & Discrete FlowER & \second{0.755} & 0.896 & 100 & \first{10.1} \\
 & \quad + filter + resample & \first{0.765} & \second{0.915} & 126 & 21.4 \\
 & Continuous FlowER & 0.335 & 0.500 & 100 & 16.2 \\
 & \quad + filter + resample & 0.350 & 0.593 & 204 & 47.3 \\
longer steps & Arrow Flow Matching & \third{0.705} & 0.773 & \first{34} & \first{5.2} \\
 & \quad beam search & \third{0.705} & \first{0.805} & \second{75} & \third{14.2} \\
 & Discrete FlowER & \first{0.710} & \third{0.779} & \third{100} & \second{8.7} \\
 & \quad + filter + resample & \second{0.709} & \second{0.782} & 107 & 16.8 \\
\bottomrule
\end{tabular}
\end{table}

\begin{figure}[p]
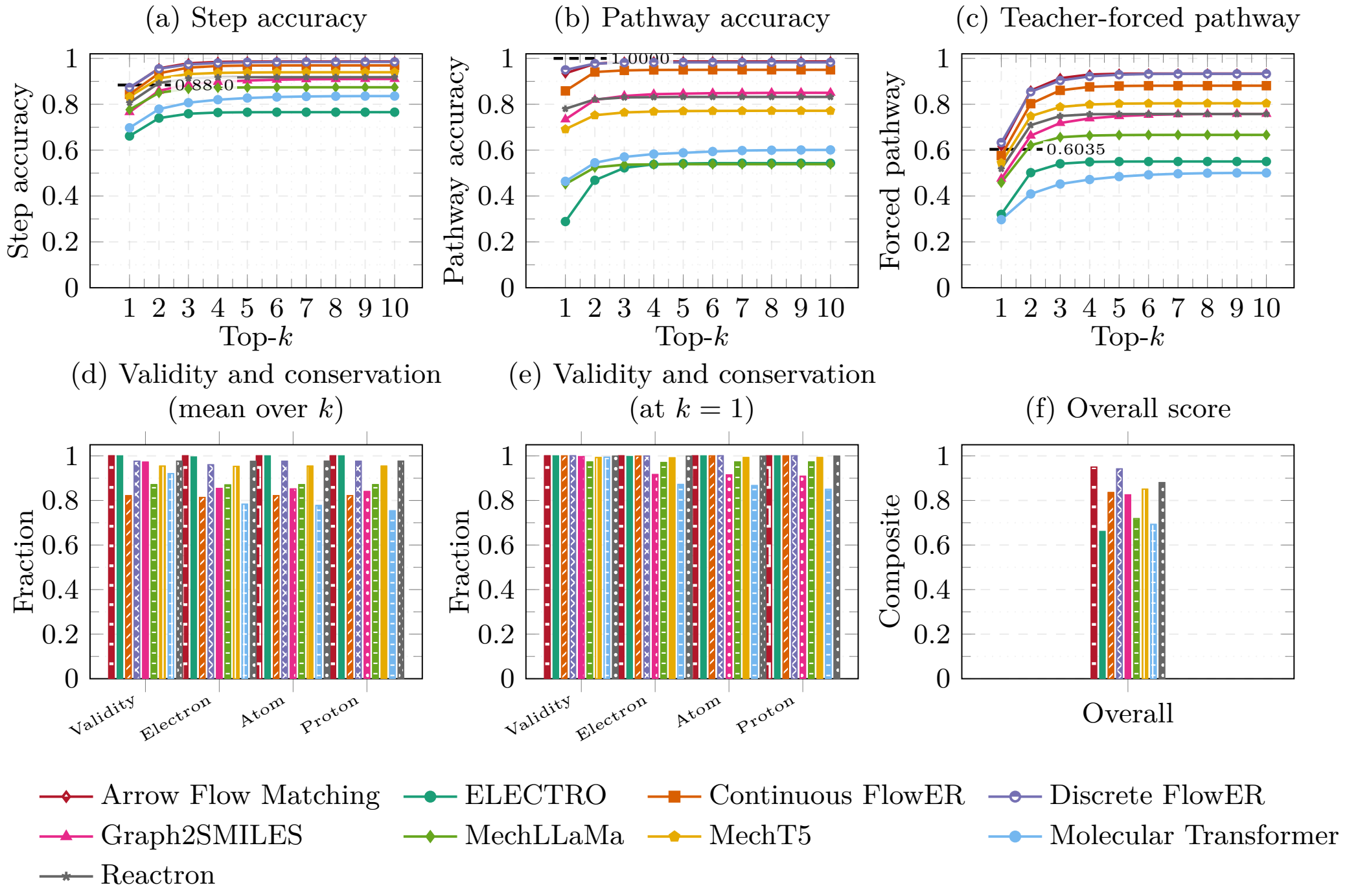

\centering
\plotfigure{0pt}{col3}
\caption{All nine models at the smallest width, the nano rung of the ladder at roughly $1.3$M
parameters, under the one protocol that every model can fill, with candidates drawn by sampling,
ranked by frequency and scored against the recorded product. The key gives each model its short
name. \textbf{(a)}--\textbf{(c)} Accuracy against
the candidate budget $k$, with the dashed segment at $k=1$ marking the ceiling that branching in the
data imposes on a deterministic decoder. \textbf{(d)}--\textbf{(e)} Validity and the three
conservation checks, averaged over $k$ and at $k=1$. \textbf{(f)} The composite score. Arrow Flow
Matching is the only model at $1.0000$ on all four checks of (d) while matching the best accuracy
curves, and its composite score in (f) is the highest \rev{of the nine models}, at this width and at every other.
ELECTRO reaches validity $1$ by construction but falls well below on accuracy, and Continuous
FlowER is the weakest of the nine on validity. The figure shows one independent run of every model,
so its numbers differ from the means over $10$ runs in \xref{Table~}{tab:nano}.}
\label{fig:nano}
\end{figure}

\begin{figure}[p]
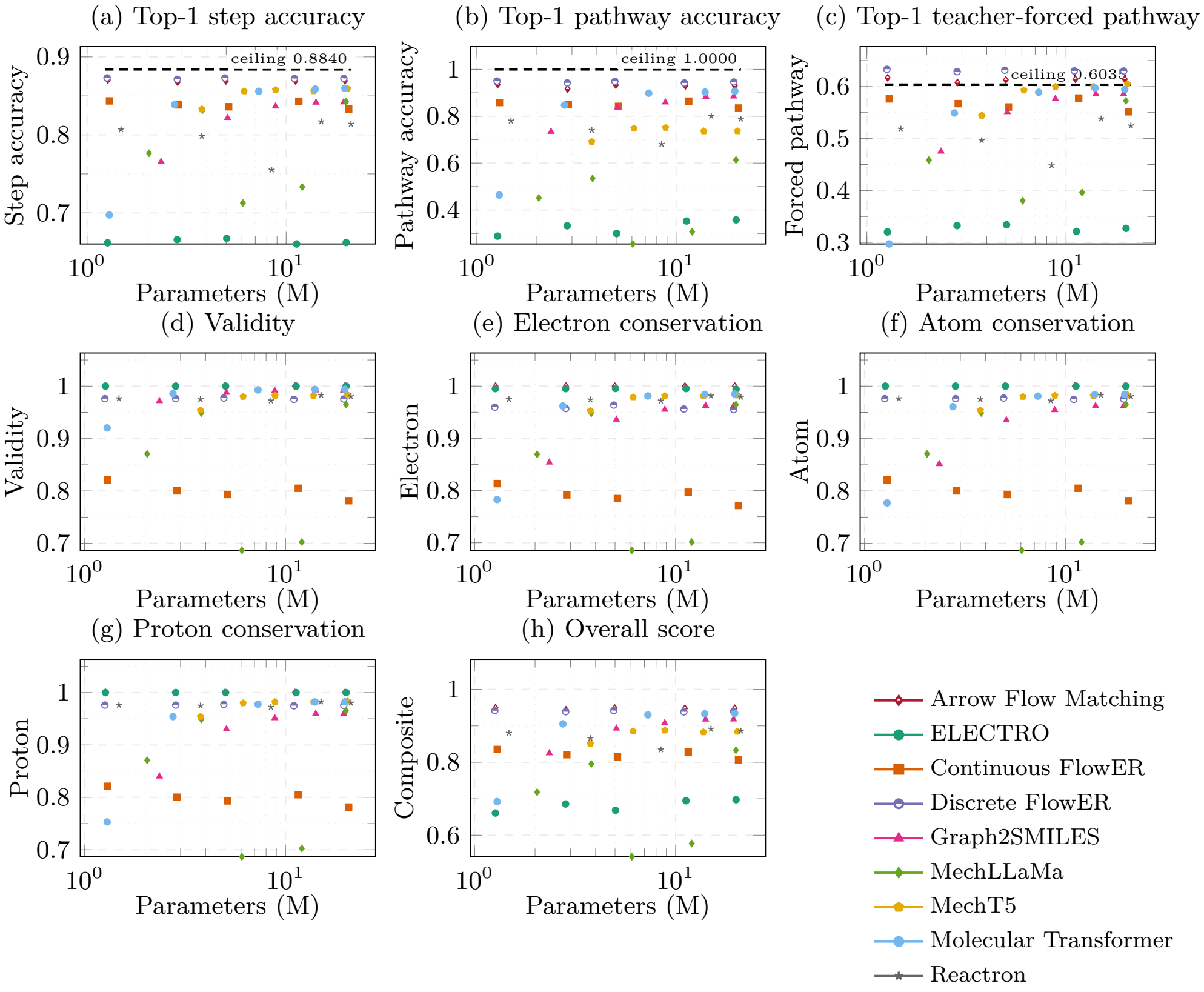

\centering
\plotfigure{4mm}{pvm_sample_frequency}
\caption{Every model at five widths spanning $1.2$--$21$M parameters, under sampling with frequency
ranking and scored against the recorded product. Panels \textbf{(d)}--\textbf{(g)} are validity and the
three conservation checks, and panel \textbf{(h)} is the composite score. The four guarantee panels of
Arrow Flow Matching are exactly $1$ across the whole range, and its accuracy panels are flat. The
validity and the electron conservation of Continuous FlowER \emph{fall} as it grows. ELECTRO is the
only other model that reaches $1$ on a conservation panel.}
\label{fig:sweep}
\end{figure}

\begin{figure}[p]
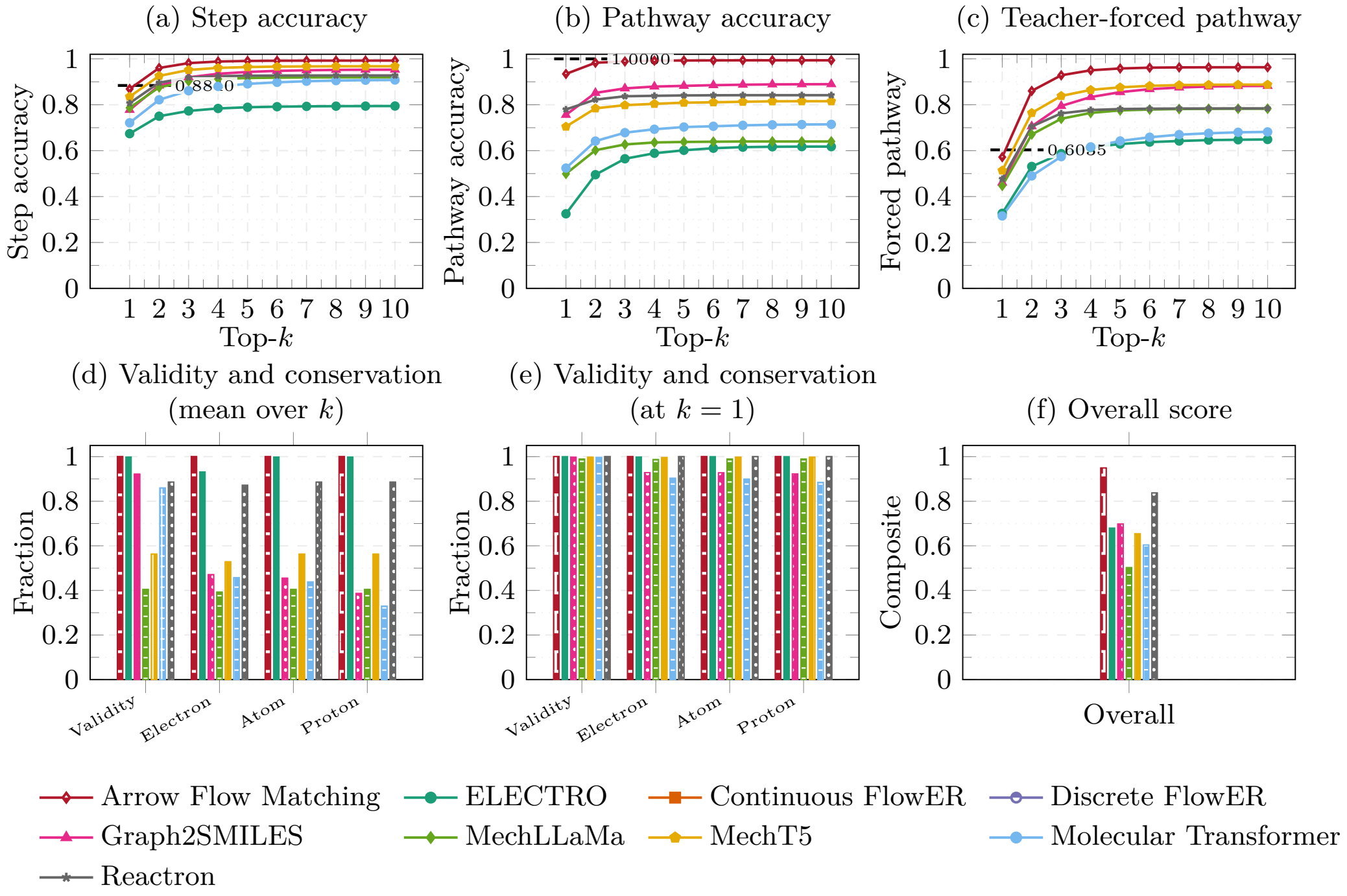

\centering\plotfigure{0pt}{col1}
\caption{The comparison at the smallest width under beam search ranked by trajectory score, panel by
panel as in \xref{Figure~}{fig:nano}. Continuous and Discrete FlowER are absent (\xref{Table~}{tab:capab}).}
\label{fig:col1}
\end{figure}

\begin{figure}[p]
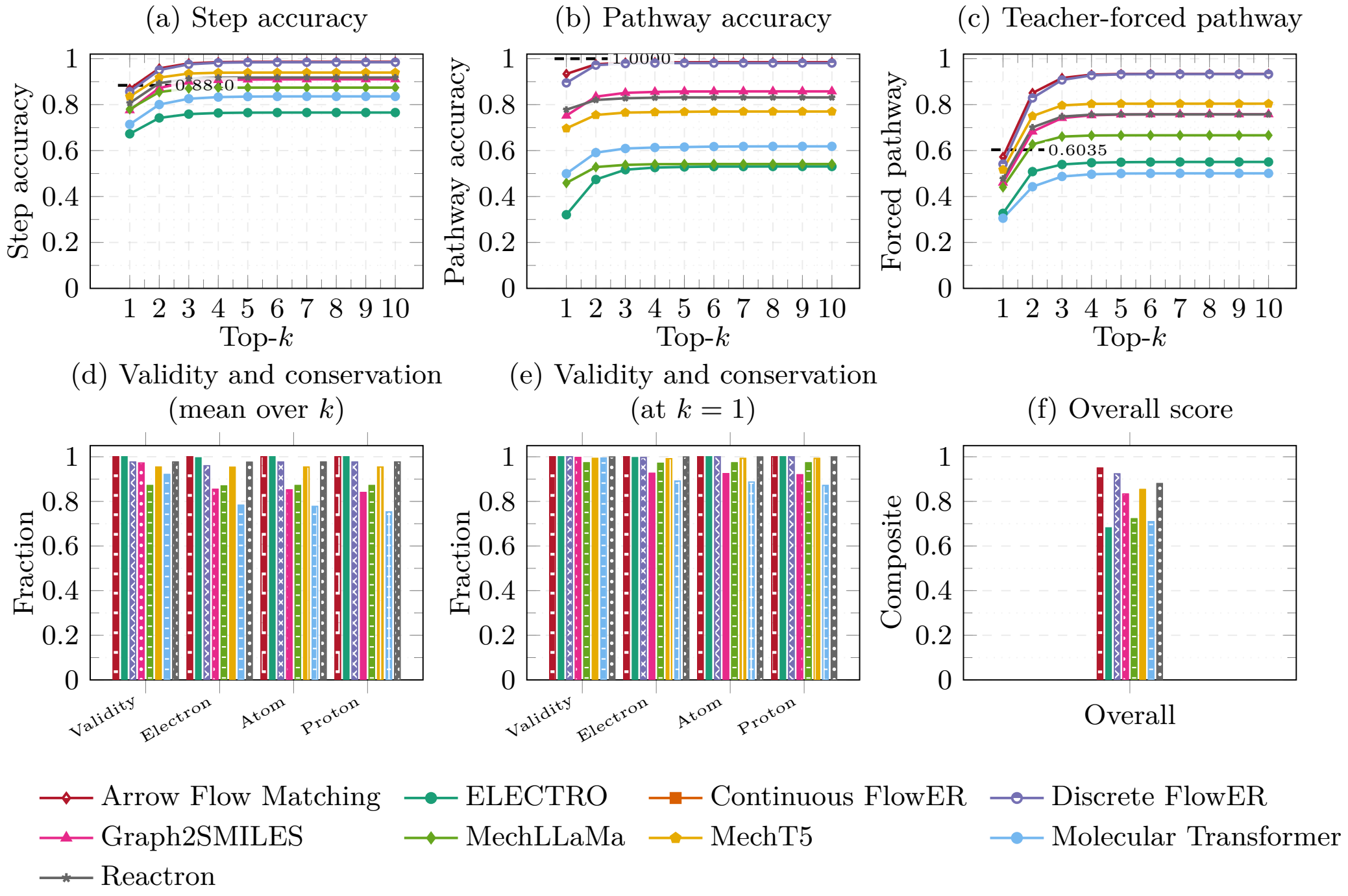

\centering\plotfigure{0pt}{col2}
\caption{The comparison at the smallest width under sampling ranked by trajectory score. Continuous
FlowER is absent (\xref{Table~}{tab:capab}). Read against \xref{Figure~}{fig:nano}, this isolates what the ranking rule is worth at a fixed
set of draws.}
\label{fig:col2}
\end{figure}

\begin{figure}[p]
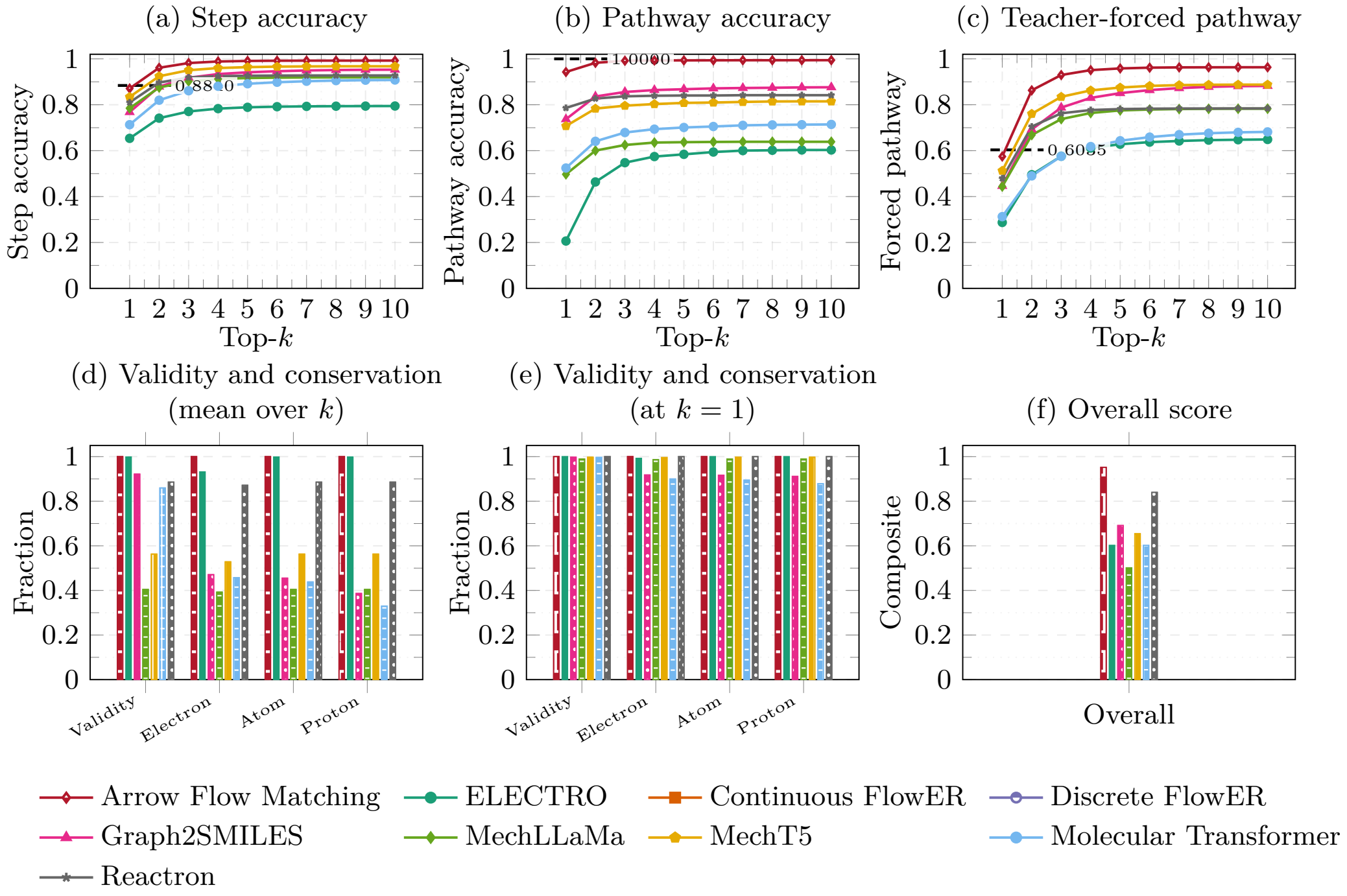

\centering\plotfigure{0pt}{col4}
\caption{The comparison at the smallest width under beam search ranked by marginal probability over
trajectories. Read against \xref{Figure~}{fig:col1}, this isolates the ranking rule at a fixed set of
candidates.}
\label{fig:col4}
\end{figure}

\begin{figure}[p]
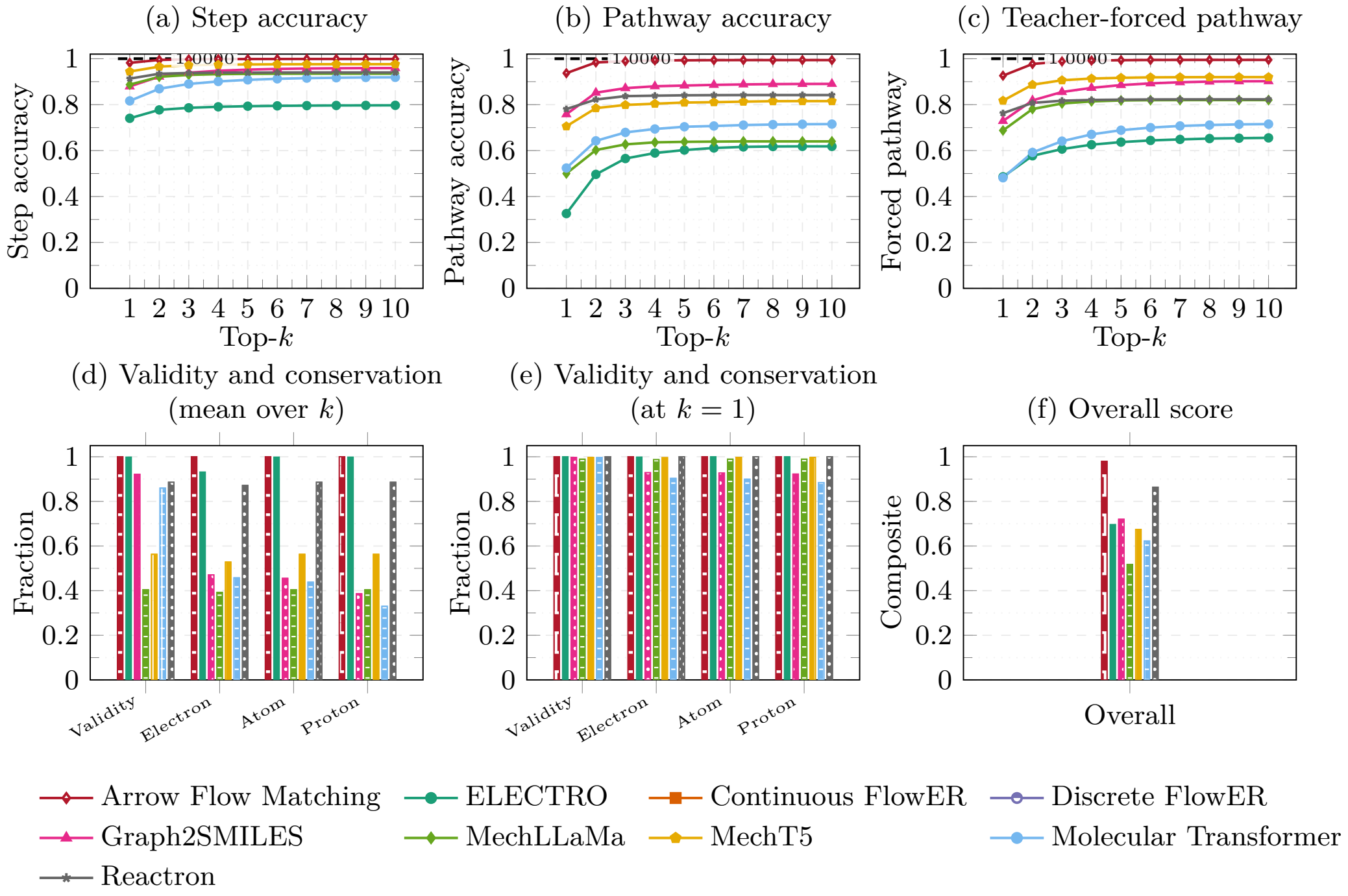

\centering\plotfigure{0pt}{col5}
\caption{The comparison at the smallest width under beam search scored against the branch-aware
ground truth. The predictions and the ordering are those of \xref{Figure~}{fig:col1}, and only what
counts as correct changes, so the validity and conservation panels repeat that figure exactly.}
\label{fig:col5}
\end{figure}

\begin{figure}[p]
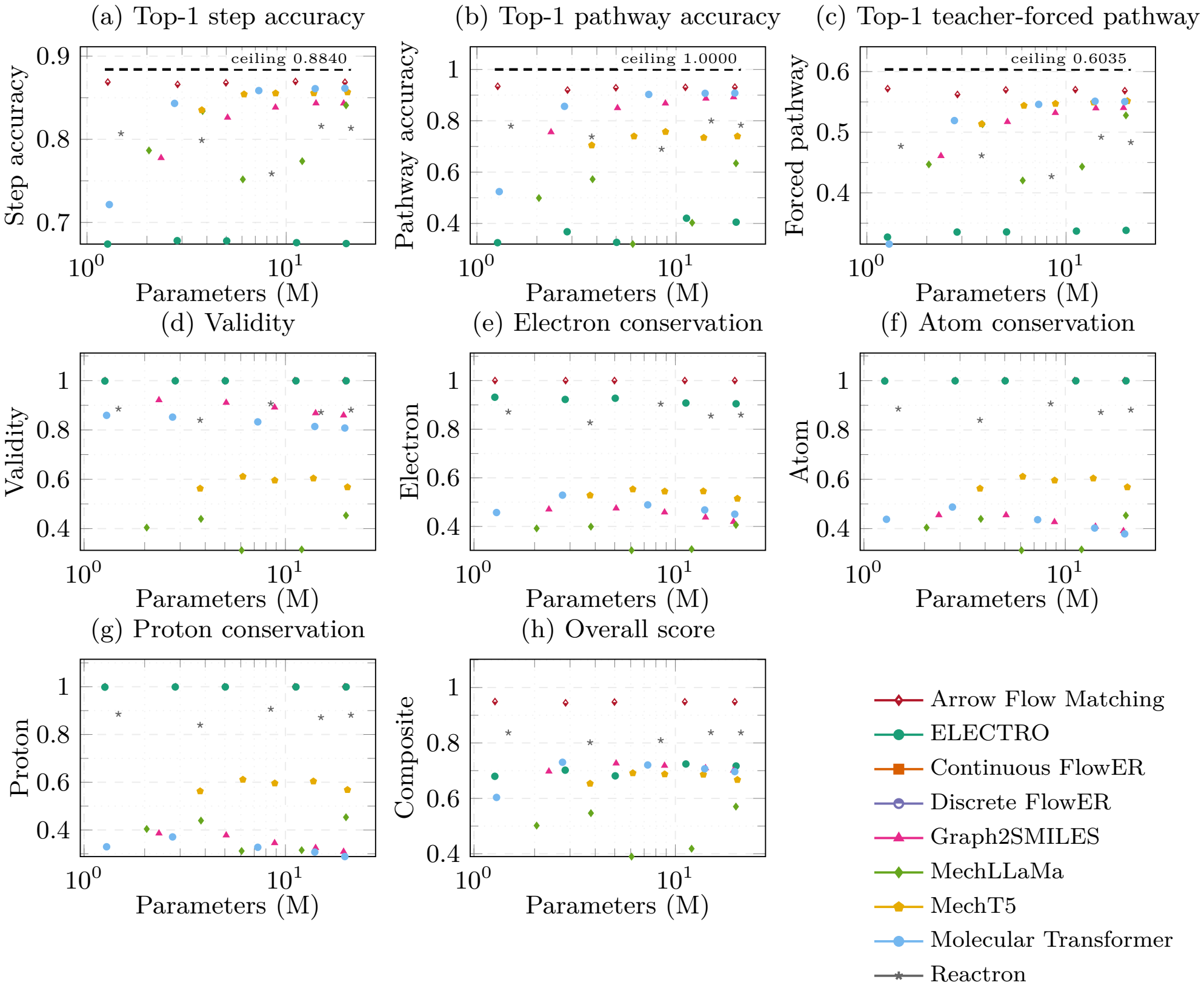

\centering\plotfigure{4mm}{pvm_beam_score}
\caption{The width sweep under beam search ranked by trajectory score.}
\label{fig:pvm1}
\end{figure}

\begin{figure}[p]
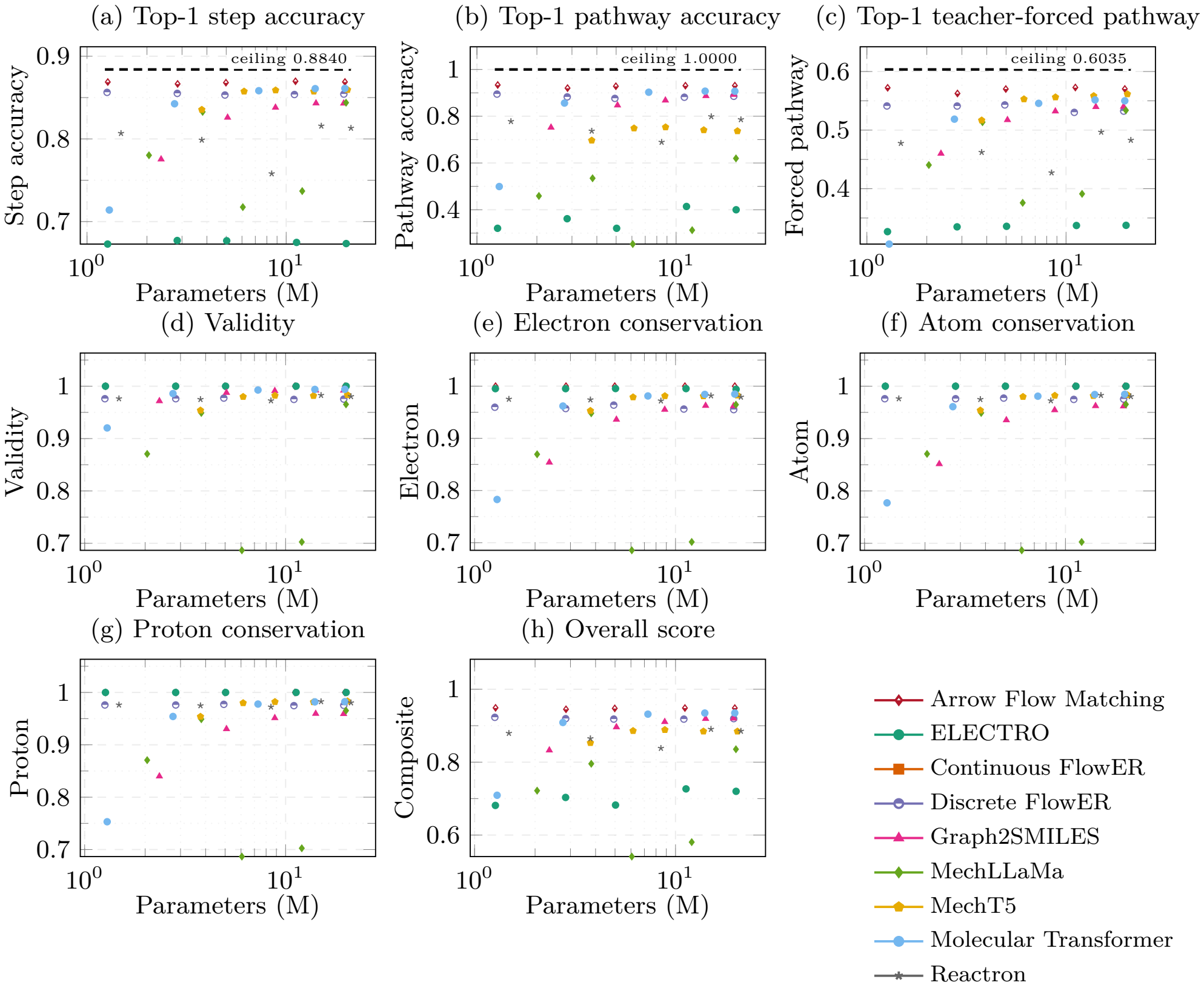

\centering\plotfigure{4mm}{pvm_sample_score}
\caption{The width sweep under sampling ranked by trajectory score.}
\label{fig:pvm2}
\end{figure}

\begin{figure}[p]
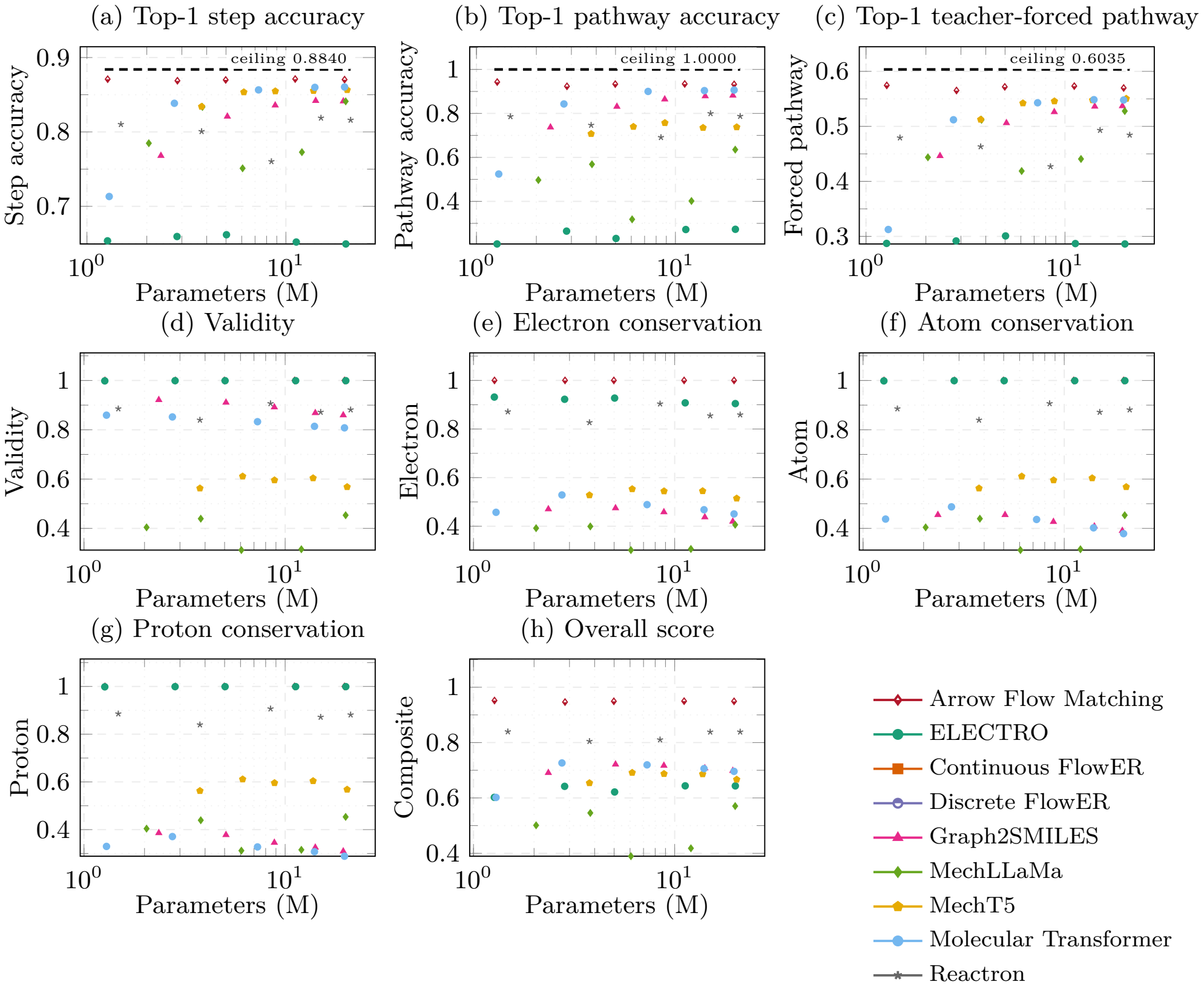

\centering\plotfigure{4mm}{pvm_beam_marginal}
\caption{The width sweep under beam search ranked by marginal probability over trajectories.}
\label{fig:pvm3}
\end{figure}

\begin{figure}[p]
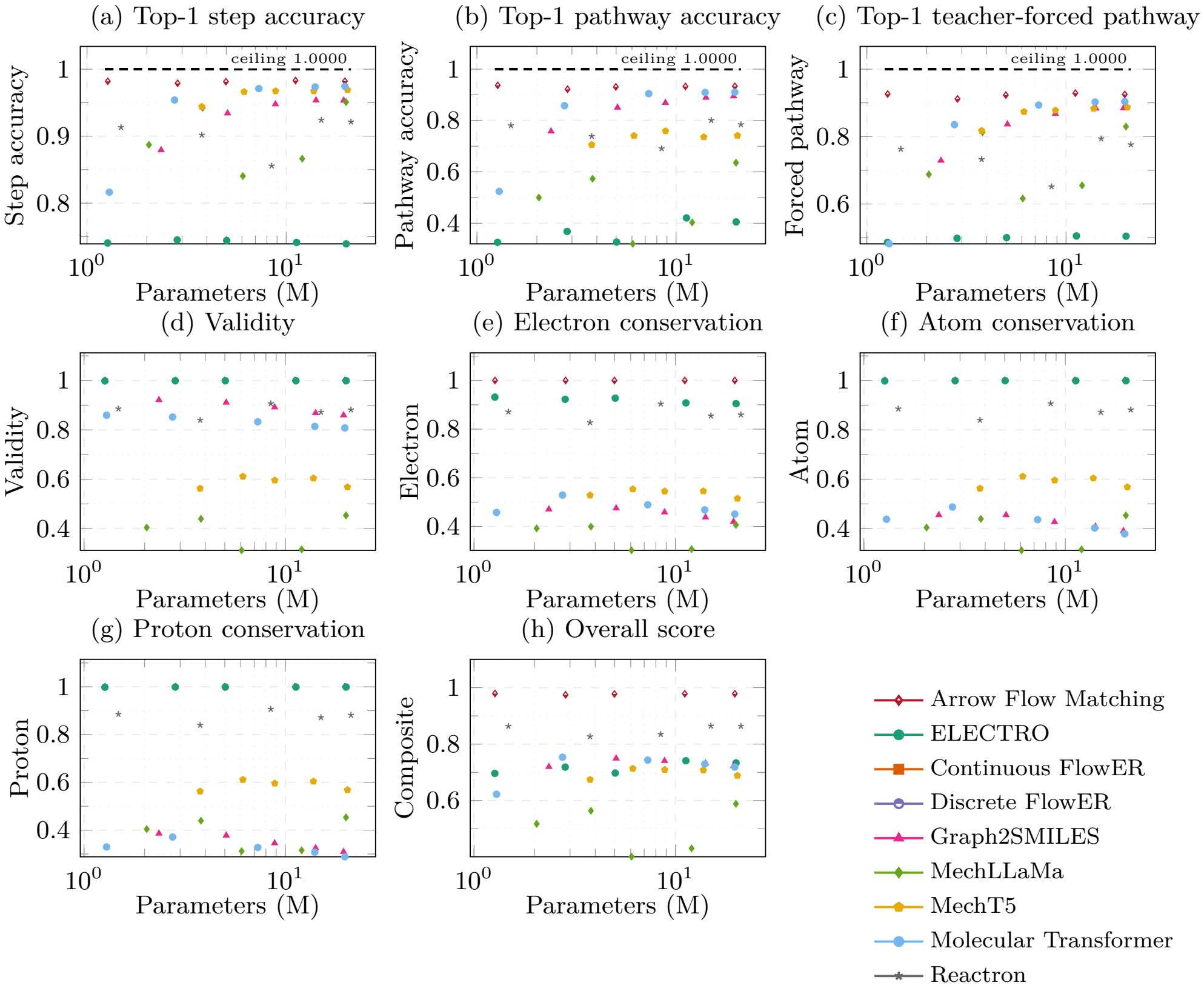

\centering\plotfigure{4mm}{pvm_beam_score_branch}
\caption{The width sweep under beam search scored against the branch-aware ground truth.}
\label{fig:pvm4}
\end{figure}

\begin{figure}[p]
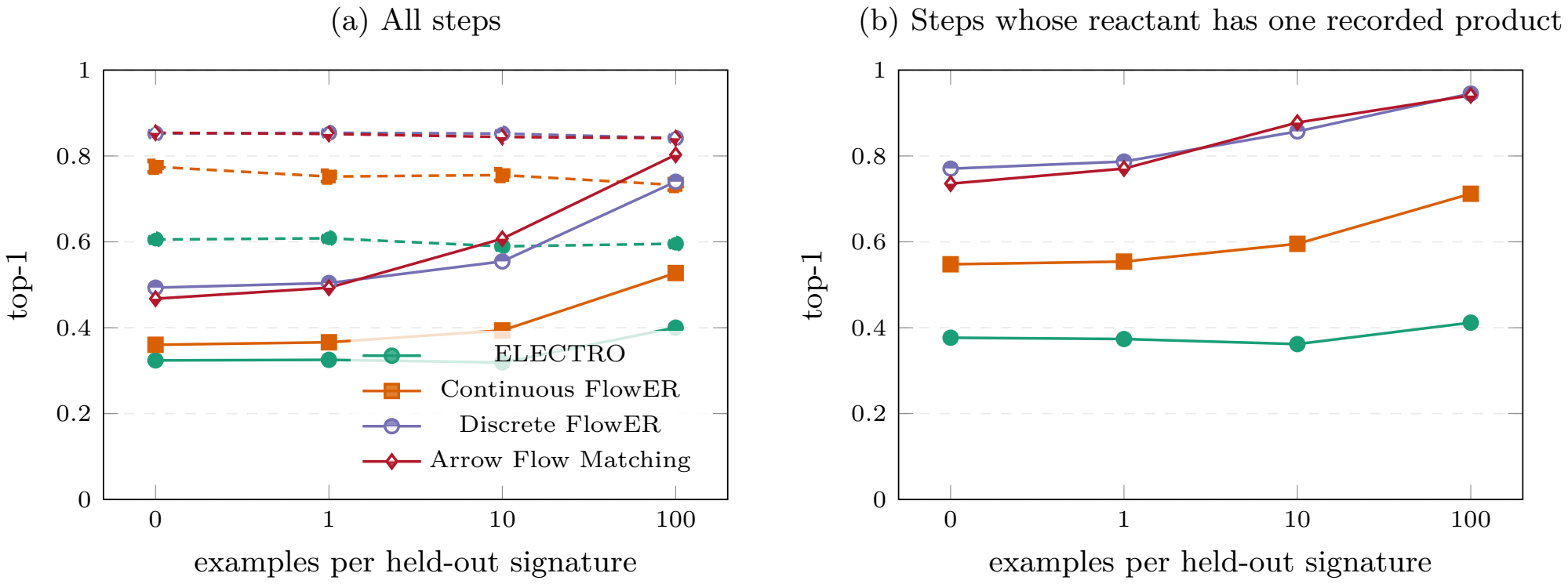

\centering
\plotfigure{4mm}{g8_fewshot}
\caption{Top-1 after fine-tuning on $k$ training steps of each held-out signature, on the held-out part
(solid) and the seen part (dashed). (a) All steps. (b) The
held-out steps whose reactant has one recorded product.}
\label{fig:g8fewshot}
\end{figure}

\begin{figure}[p]
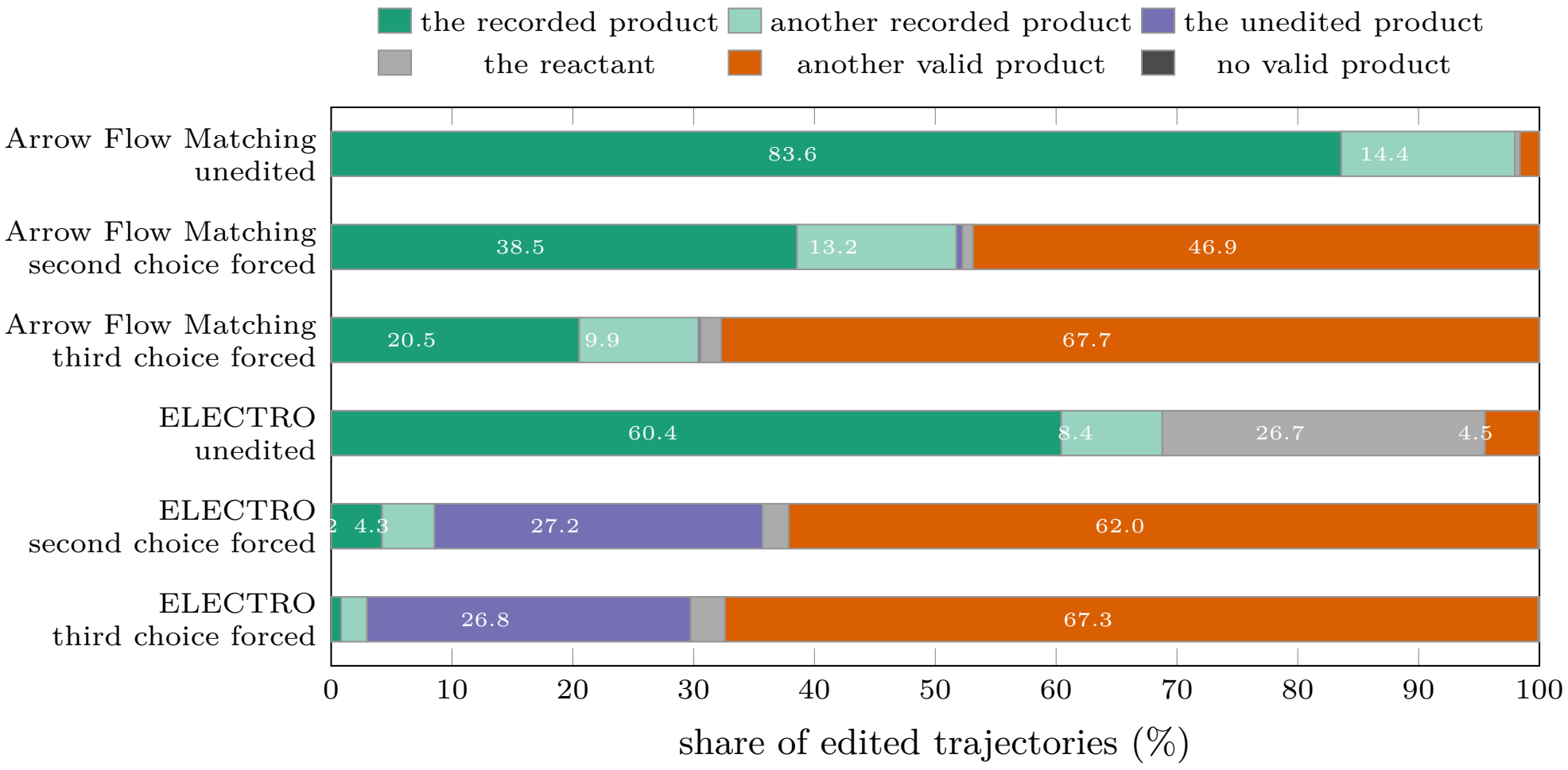

\centering\plotfigure{4mm}{counterfactual_outcomes}
\caption{Where a mechanism ends when its first decision is forced to the second or third choice of the
model, on $5000$ random test steps. Each trajectory counts in the first class it fits, in the order of
the key. For Arrow Flow Matching the first decision is a move, and for ELECTRO it is the atom its
electron path starts from.}
\label{fig:edit}
\end{figure}

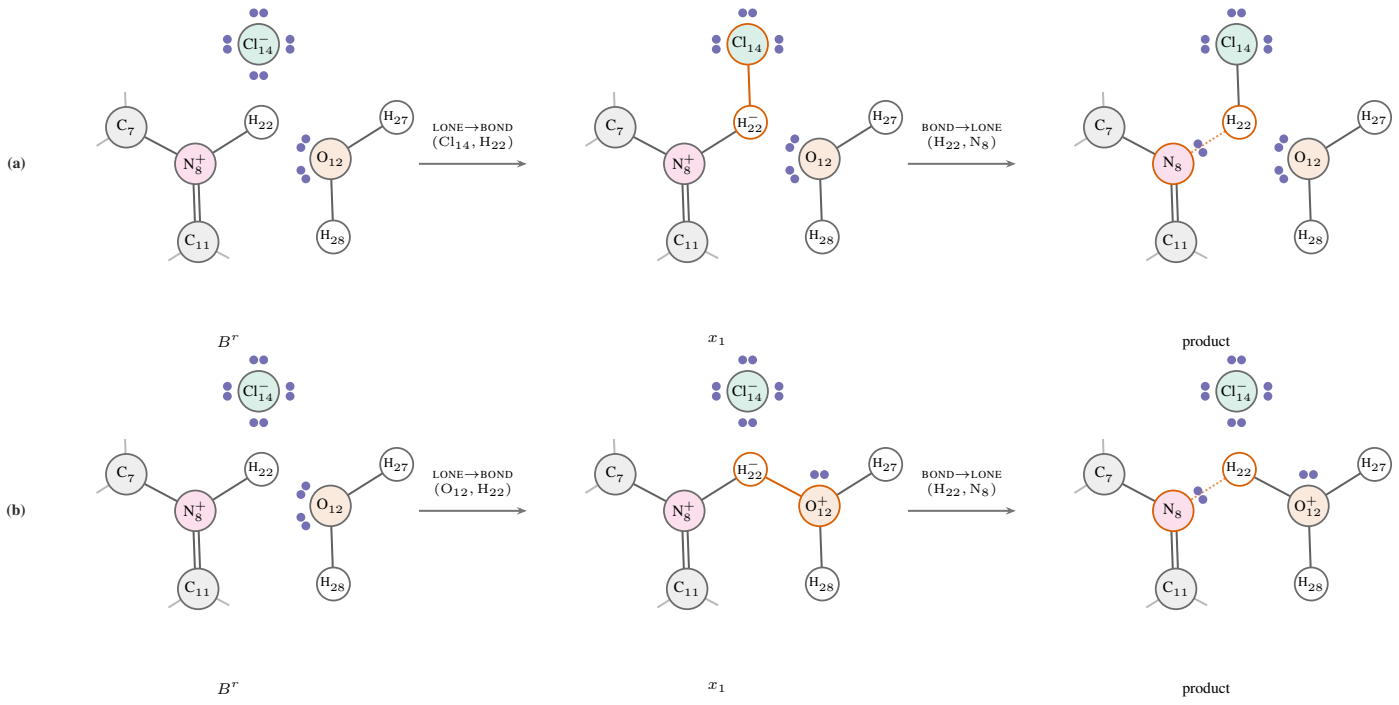
\begin{figure}[p]
\centering
\scalebox{0.42}{\begin{tikzpicture}[font=\small]\begin{scope}[shift={(0,-3.765)}]\node[pcap,anchor=east] at (-0.5,1.882) {(a)};\coordinate (k0s0-7) at (2.129,1.882);
\coordinate (k0s0-11) at (4.258,1.960);
\coordinate (k0s0-13) at (3.127,3.765);
\coordinate (k0s0-21) at (3.171,2.536);
\coordinate (k0s0-6) at (1.042,2.458);
\coordinate (k0s0-10) at (2.174,0.653);
\coordinate (k0s0-26) at (5.300,2.613);
\coordinate (k0s0-27) at (4.303,0.730);
\draw[bnd,muted!45] (k0s0-6) -- (1.022,3.012);
\draw[bnd,muted!45] (k0s0-6) -- (0.573,2.164);
\draw[bnd,muted!45] (k0s0-10) -- (2.663,0.394);
\draw[bnd,muted!45] (k0s0-10) -- (1.705,0.359);
\draw[bnd] (k0s0-7) -- (k0s0-21);
\draw[bnd,double,double distance=1.4pt] (k0s0-7) -- (k0s0-10);
\draw[bnd] (k0s0-11) -- (k0s0-26);
\draw[bnd] (k0s0-11) -- (k0s0-27);
\draw[bnd] (k0s0-6) -- (k0s0-7);
\node[Natom] (k0s0-7a) at (k0s0-7) {N$_{8}^{+}$};
\node[Oatom] (k0s0-11a) at (k0s0-11) {O$_{12}^{}$};
\lp{k0s0-11}{150,210}{0.5}
\node[Xatom] (k0s0-13a) at (k0s0-13) {Cl$_{14}^{-}$};
\lp{k0s0-13}{0,180,90,270}{0.5}
\node[Hatom] (k0s0-21a) at (k0s0-21) {H$_{22}^{}$};
\node[Catom] (k0s0-6a) at (k0s0-6) {C$_{7}^{}$};
\node[Catom] (k0s0-10a) at (k0s0-10) {C$_{11}^{}$};
\node[Hatom] (k0s0-26a) at (k0s0-26) {H$_{27}^{}$};
\node[Hatom] (k0s0-27a) at (k0s0-27) {H$_{28}^{}$};
\node[font=\scriptsize,anchor=north] at (2.650,-0.7) {$B^r$};
\coordinate (k0s1-7) at (9.829,1.882);
\coordinate (k0s1-11) at (11.958,1.960);
\coordinate (k0s1-13) at (10.827,3.765);
\coordinate (k0s1-21) at (10.872,2.536);
\coordinate (k0s1-6) at (8.743,2.458);
\coordinate (k0s1-10) at (9.874,0.653);
\coordinate (k0s1-26) at (13.001,2.613);
\coordinate (k0s1-27) at (12.003,0.730);
\draw[bnd,muted!45] (k0s1-6) -- (8.722,3.012);
\draw[bnd,muted!45] (k0s1-6) -- (8.274,2.164);
\draw[bnd,muted!45] (k0s1-10) -- (10.363,0.394);
\draw[bnd,muted!45] (k0s1-10) -- (9.405,0.359);
\draw[bnd] (k0s1-7) -- (k0s1-21);
\draw[bnd,double,double distance=1.4pt] (k0s1-7) -- (k0s1-10);
\draw[bnd] (k0s1-11) -- (k0s1-26);
\draw[bnd] (k0s1-11) -- (k0s1-27);
\draw[bnd,nogo] (k0s1-13) -- (k0s1-21);
\draw[bnd] (k0s1-6) -- (k0s1-7);
\node[Natom] (k0s1-7a) at (k0s1-7) {N$_{8}^{+}$};
\node[Oatom] (k0s1-11a) at (k0s1-11) {O$_{12}^{}$};
\lp{k0s1-11}{150,210}{0.5}
\node[Xatom,draw=nogo] (k0s1-13a) at (k0s1-13) {Cl$_{14}^{}$};
\lp{k0s1-13}{90,180,0}{0.5}
\node[Hatom,draw=nogo] (k0s1-21a) at (k0s1-21) {H$_{22}^{-}$};
\node[Catom] (k0s1-6a) at (k0s1-6) {C$_{7}^{}$};
\node[Catom] (k0s1-10a) at (k0s1-10) {C$_{11}^{}$};
\node[Hatom] (k0s1-26a) at (k0s1-26) {H$_{27}^{}$};
\node[Hatom] (k0s1-27a) at (k0s1-27) {H$_{28}^{}$};
\node[font=\scriptsize,anchor=north] at (10.350,-0.7) {$x_{1}$};
\draw[mv] (5.650,1.882) -- (7.350,1.882);
\node[font=\tiny,anchor=south,align=center] at (6.500,1.982) {\textsc{lone}$\to$\textsc{bond}\\$(\mathrm{Cl}_{14},\mathrm{H}_{22})$};
\coordinate (k0s2-7) at (17.530,1.882);
\coordinate (k0s2-11) at (19.659,1.960);
\coordinate (k0s2-13) at (18.527,3.765);
\coordinate (k0s2-21) at (18.572,2.536);
\coordinate (k0s2-6) at (16.443,2.458);
\coordinate (k0s2-10) at (17.574,0.653);
\coordinate (k0s2-26) at (20.701,2.613);
\coordinate (k0s2-27) at (19.703,0.730);
\draw[bnd,muted!45] (k0s2-6) -- (16.423,3.012);
\draw[bnd,muted!45] (k0s2-6) -- (15.974,2.164);
\draw[bnd,muted!45] (k0s2-10) -- (18.063,0.394);
\draw[bnd,muted!45] (k0s2-10) -- (17.105,0.359);
\draw[nogo!70,densely dotted,line width=0.9pt] (k0s2-7) -- (k0s2-21);
\draw[bnd,double,double distance=1.4pt] (k0s2-7) -- (k0s2-10);
\draw[bnd] (k0s2-11) -- (k0s2-26);
\draw[bnd] (k0s2-11) -- (k0s2-27);
\draw[bnd] (k0s2-13) -- (k0s2-21);
\draw[bnd] (k0s2-6) -- (k0s2-7);
\node[Natom,draw=nogo] (k0s2-7a) at (k0s2-7) {N$_{8}^{}$};
\lp{k0s2-7}{30}{0.5}
\node[Oatom] (k0s2-11a) at (k0s2-11) {O$_{12}^{}$};
\lp{k0s2-11}{150,210}{0.5}
\node[Xatom] (k0s2-13a) at (k0s2-13) {Cl$_{14}^{}$};
\lp{k0s2-13}{90,180,0}{0.5}
\node[Hatom,draw=nogo] (k0s2-21a) at (k0s2-21) {H$_{22}^{}$};
\node[Catom] (k0s2-6a) at (k0s2-6) {C$_{7}^{}$};
\node[Catom] (k0s2-10a) at (k0s2-10) {C$_{11}^{}$};
\node[Hatom] (k0s2-26a) at (k0s2-26) {H$_{27}^{}$};
\node[Hatom] (k0s2-27a) at (k0s2-27) {H$_{28}^{}$};
\node[font=\scriptsize,anchor=north] at (18.051,-0.7) {product};
\draw[mv] (13.351,1.882) -- (15.051,1.882);
\node[font=\tiny,anchor=south,align=center] at (14.201,1.982) {\textsc{bond}$\to$\textsc{lone}\\$(\mathrm{H}_{22},\mathrm{N}_{8})$};\end{scope}\begin{scope}[shift={(0,-9.230)}]\node[pcap,anchor=east] at (-0.5,1.882) {(b)};\coordinate (k1s0-7) at (2.129,1.882);
\coordinate (k1s0-11) at (4.258,1.960);
\coordinate (k1s0-13) at (3.127,3.765);
\coordinate (k1s0-21) at (3.171,2.536);
\coordinate (k1s0-6) at (1.042,2.458);
\coordinate (k1s0-10) at (2.174,0.653);
\coordinate (k1s0-26) at (5.300,2.613);
\coordinate (k1s0-27) at (4.303,0.730);
\draw[bnd,muted!45] (k1s0-6) -- (1.022,3.012);
\draw[bnd,muted!45] (k1s0-6) -- (0.573,2.164);
\draw[bnd,muted!45] (k1s0-10) -- (2.663,0.394);
\draw[bnd,muted!45] (k1s0-10) -- (1.705,0.359);
\draw[bnd] (k1s0-7) -- (k1s0-21);
\draw[bnd,double,double distance=1.4pt] (k1s0-7) -- (k1s0-10);
\draw[bnd] (k1s0-11) -- (k1s0-26);
\draw[bnd] (k1s0-11) -- (k1s0-27);
\draw[bnd] (k1s0-6) -- (k1s0-7);
\node[Natom] (k1s0-7a) at (k1s0-7) {N$_{8}^{+}$};
\node[Oatom] (k1s0-11a) at (k1s0-11) {O$_{12}^{}$};
\lp{k1s0-11}{150,210}{0.5}
\node[Xatom] (k1s0-13a) at (k1s0-13) {Cl$_{14}^{-}$};
\lp{k1s0-13}{0,180,90,270}{0.5}
\node[Hatom] (k1s0-21a) at (k1s0-21) {H$_{22}^{}$};
\node[Catom] (k1s0-6a) at (k1s0-6) {C$_{7}^{}$};
\node[Catom] (k1s0-10a) at (k1s0-10) {C$_{11}^{}$};
\node[Hatom] (k1s0-26a) at (k1s0-26) {H$_{27}^{}$};
\node[Hatom] (k1s0-27a) at (k1s0-27) {H$_{28}^{}$};
\node[font=\scriptsize,anchor=north] at (2.650,-0.7) {$B^r$};
\coordinate (k1s1-7) at (9.829,1.882);
\coordinate (k1s1-11) at (11.958,1.960);
\coordinate (k1s1-13) at (10.827,3.765);
\coordinate (k1s1-21) at (10.872,2.536);
\coordinate (k1s1-6) at (8.743,2.458);
\coordinate (k1s1-10) at (9.874,0.653);
\coordinate (k1s1-26) at (13.001,2.613);
\coordinate (k1s1-27) at (12.003,0.730);
\draw[bnd,muted!45] (k1s1-6) -- (8.722,3.012);
\draw[bnd,muted!45] (k1s1-6) -- (8.274,2.164);
\draw[bnd,muted!45] (k1s1-10) -- (10.363,0.394);
\draw[bnd,muted!45] (k1s1-10) -- (9.405,0.359);
\draw[bnd] (k1s1-7) -- (k1s1-21);
\draw[bnd,double,double distance=1.4pt] (k1s1-7) -- (k1s1-10);
\draw[bnd,nogo] (k1s1-11) -- (k1s1-21);
\draw[bnd] (k1s1-11) -- (k1s1-26);
\draw[bnd] (k1s1-11) -- (k1s1-27);
\draw[bnd] (k1s1-6) -- (k1s1-7);
\node[Natom] (k1s1-7a) at (k1s1-7) {N$_{8}^{+}$};
\node[Oatom,draw=nogo] (k1s1-11a) at (k1s1-11) {O$_{12}^{+}$};
\lp{k1s1-11}{90}{0.5}
\node[Xatom] (k1s1-13a) at (k1s1-13) {Cl$_{14}^{-}$};
\lp{k1s1-13}{0,180,90,270}{0.5}
\node[Hatom,draw=nogo] (k1s1-21a) at (k1s1-21) {H$_{22}^{-}$};
\node[Catom] (k1s1-6a) at (k1s1-6) {C$_{7}^{}$};
\node[Catom] (k1s1-10a) at (k1s1-10) {C$_{11}^{}$};
\node[Hatom] (k1s1-26a) at (k1s1-26) {H$_{27}^{}$};
\node[Hatom] (k1s1-27a) at (k1s1-27) {H$_{28}^{}$};
\node[font=\scriptsize,anchor=north] at (10.350,-0.7) {$x_{1}$};
\draw[mv] (5.650,1.882) -- (7.350,1.882);
\node[font=\tiny,anchor=south,align=center] at (6.500,1.982) {\textsc{lone}$\to$\textsc{bond}\\$(\mathrm{O}_{12},\mathrm{H}_{22})$};
\coordinate (k1s2-7) at (17.530,1.882);
\coordinate (k1s2-11) at (19.659,1.960);
\coordinate (k1s2-13) at (18.527,3.765);
\coordinate (k1s2-21) at (18.572,2.536);
\coordinate (k1s2-6) at (16.443,2.458);
\coordinate (k1s2-10) at (17.574,0.653);
\coordinate (k1s2-26) at (20.701,2.613);
\coordinate (k1s2-27) at (19.703,0.730);
\draw[bnd,muted!45] (k1s2-6) -- (16.423,3.012);
\draw[bnd,muted!45] (k1s2-6) -- (15.974,2.164);
\draw[bnd,muted!45] (k1s2-10) -- (18.063,0.394);
\draw[bnd,muted!45] (k1s2-10) -- (17.105,0.359);
\draw[nogo!70,densely dotted,line width=0.9pt] (k1s2-7) -- (k1s2-21);
\draw[bnd,double,double distance=1.4pt] (k1s2-7) -- (k1s2-10);
\draw[bnd] (k1s2-11) -- (k1s2-21);
\draw[bnd] (k1s2-11) -- (k1s2-26);
\draw[bnd] (k1s2-11) -- (k1s2-27);
\draw[bnd] (k1s2-6) -- (k1s2-7);
\node[Natom,draw=nogo] (k1s2-7a) at (k1s2-7) {N$_{8}^{}$};
\lp{k1s2-7}{30}{0.5}
\node[Oatom] (k1s2-11a) at (k1s2-11) {O$_{12}^{+}$};
\lp{k1s2-11}{90}{0.5}
\node[Xatom] (k1s2-13a) at (k1s2-13) {Cl$_{14}^{-}$};
\lp{k1s2-13}{0,180,90,270}{0.5}
\node[Hatom,draw=nogo] (k1s2-21a) at (k1s2-21) {H$_{22}^{}$};
\node[Catom] (k1s2-6a) at (k1s2-6) {C$_{7}^{}$};
\node[Catom] (k1s2-10a) at (k1s2-10) {C$_{11}^{}$};
\node[Hatom] (k1s2-26a) at (k1s2-26) {H$_{27}^{}$};
\node[Hatom] (k1s2-27a) at (k1s2-27) {H$_{28}^{}$};
\node[font=\scriptsize,anchor=north] at (18.051,-0.7) {product};
\draw[mv] (13.351,1.882) -- (15.051,1.882);
\node[font=\tiny,anchor=south,align=center] at (14.201,1.982) {\textsc{bond}$\to$\textsc{lone}\\$(\mathrm{H}_{22},\mathrm{N}_{8})$};\end{scope}\end{tikzpicture}}
\caption{A test step whose reactant the data resolve to two products. (a) The greedy trajectory of
Arrow Flow Matching reaches the recorded product. (b) With its first move replaced by the second most
probable admissible move, the model completes the edited mechanism to the other recorded product.
Atoms and bonds that change are orange, and grey stubs are bonds to atoms not drawn.}
\label{fig:editex}
\end{figure}

\begin{figure}[p]
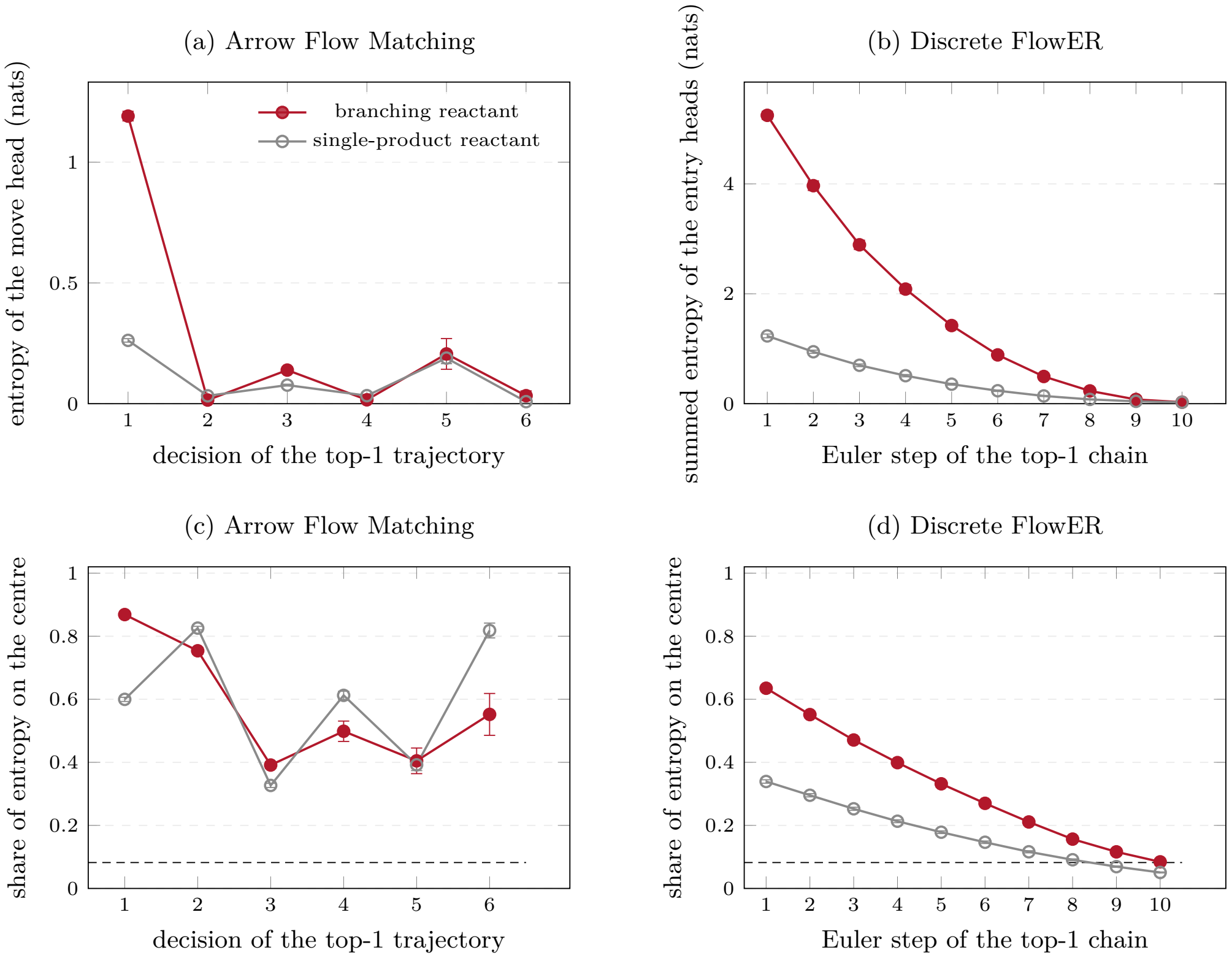

\centering\plotfigure{4mm}{move_entropy}
\caption{Uncertainty along the chain that produced the top-1 candidate, on $19{,}772$ random test
steps, with $95\%$ bootstrap intervals, for reactants with several recorded products and with one.
(a) Entropy of the move head of Arrow Flow Matching before each decision. (b) Summed entropy of the
entry heads of Discrete FlowER at each Euler step. (c, d) The share of the entropy on the moves or
entries that touch the reaction centre, which puts both models on one scale. The dashed line is the
share for uncertainty spread evenly over all atom pairs.}
\label{fig:uncertainty}
\end{figure}

\begin{figure}[p]
\centering
\scalebox{0.42}{\begin{tikzpicture}[font=\small]\coordinate (s0-1) at (9.221,1.383);
\coordinate (s0-4) at (8.401,1.899);
\coordinate (s0-14) at (2.460,6.178);
\coordinate (s0-38) at (6.467,1.005);
\coordinate (s0-45) at (3.525,2.613);
\coordinate (s0-76) at (3.525,1.178);
\coordinate (s0-78) at (7.176,2.011);
\coordinate (s0-11) at (2.460,1.793);
\coordinate (s0-12) at (2.460,3.228);
\coordinate (s0-13) at (3.075,5.113);
\coordinate (s0-15) at (3.075,7.243);
\coordinate (s0-17) at (1.230,6.178);
\coordinate (s0-39) at (5.462,1.714);
\coordinate (s0-79) at (7.472,0.297);
\coordinate (s0-80) at (5.758,0.000);
\draw[bnd,muted!45] (s0-11) -- (1.981,1.516);
\draw[bnd,muted!45] (s0-12) -- (1.981,2.951);
\draw[bnd,muted!45] (s0-13) -- (2.596,4.836);
\draw[bnd,muted!45] (s0-13) -- (3.554,5.390);
\draw[bnd,muted!45] (s0-13) -- (3.352,4.634);
\draw[bnd,muted!45] (s0-15) -- (2.596,7.520);
\draw[bnd,muted!45] (s0-15) -- (3.554,6.967);
\draw[bnd,muted!45] (s0-15) -- (3.352,7.723);
\draw[bnd,muted!45] (s0-17) -- (1.230,6.732);
\draw[bnd,muted!45] (s0-17) -- (1.230,5.625);
\draw[bnd,muted!45] (s0-17) -- (0.676,6.178);
\draw[bnd,muted!45] (s0-39) -- (5.512,2.265);
\draw[bnd,muted!45] (s0-39) -- (4.959,1.482);
\draw[bnd] (s0-14) -- (s0-15);
\draw[bnd] (s0-14) -- (s0-17);
\draw[bnd] (s0-38) -- (s0-78);
\draw[bnd] (s0-38) -- (s0-39);
\draw[bnd] (s0-38) -- (s0-79);
\draw[bnd] (s0-38) -- (s0-80);
\draw[bnd] (s0-11) -- (s0-76);
\draw[bnd] (s0-12) -- (s0-45);
\draw[bnd] (s0-13) -- (s0-14);
\node[Xatom] (s0-1a) at (s0-1) {Cl$_{2}^{-}$};
\lp{s0-1}{0,180,90,270}{0.5}
\node[Xatom] (s0-4a) at (s0-4) {Cl$_{5}^{-}$};
\lp{s0-4}{0,180,90,270}{0.5}
\node[Natom] (s0-14a) at (s0-14) {N$_{15}^{}$};
\lp{s0-14}{0}{0.5}
\node[Catom] (s0-38a) at (s0-38) {C$_{39}^{}$};
\node[Hatom] (s0-45a) at (s0-45) {H$_{46}^{}$};
\node[Hatom] (s0-76a) at (s0-76) {H$_{77}^{}$};
\node[Hatom] (s0-78a) at (s0-78) {H$_{79}^{}$};
\node[Oatom] (s0-11a) at (s0-11) {O$_{12}^{}$};
\lp{s0-11}{90,30}{0.5}
\node[Oatom] (s0-12a) at (s0-12) {O$_{13}^{}$};
\lp{s0-12}{90,30}{0.5}
\node[Catom] (s0-13a) at (s0-13) {C$_{14}^{}$};
\node[Catom] (s0-15a) at (s0-15) {C$_{16}^{}$};
\node[Catom] (s0-17a) at (s0-17) {C$_{18}^{}$};
\node[atom] (s0-39a) at (s0-39) {S$_{40}^{+}$};
\lp{s0-39}{150}{0.5}
\node[Hatom] (s0-79a) at (s0-79) {H$_{80}^{}$};
\node[Hatom] (s0-80a) at (s0-80) {H$_{81}^{}$};
\node[font=\scriptsize,anchor=north] at (4.610,-0.7) {$B^r$};
\coordinate (s1-1) at (20.841,1.383);
\coordinate (s1-4) at (20.021,1.899);
\coordinate (s1-14) at (14.081,6.178);
\coordinate (s1-38) at (18.088,1.005);
\coordinate (s1-45) at (15.146,2.613);
\coordinate (s1-76) at (15.146,1.178);
\coordinate (s1-78) at (18.796,2.011);
\coordinate (s1-11) at (14.081,1.793);
\coordinate (s1-12) at (14.081,3.228);
\coordinate (s1-13) at (14.696,5.113);
\coordinate (s1-15) at (14.696,7.243);
\coordinate (s1-17) at (12.851,6.178);
\coordinate (s1-39) at (17.082,1.714);
\coordinate (s1-79) at (19.093,0.297);
\coordinate (s1-80) at (17.379,0.000);
\draw[bnd,muted!45] (s1-11) -- (13.601,1.516);
\draw[bnd,muted!45] (s1-12) -- (13.601,2.951);
\draw[bnd,muted!45] (s1-13) -- (14.216,4.836);
\draw[bnd,muted!45] (s1-13) -- (15.175,5.390);
\draw[bnd,muted!45] (s1-13) -- (14.972,4.634);
\draw[bnd,muted!45] (s1-15) -- (14.216,7.520);
\draw[bnd,muted!45] (s1-15) -- (15.175,6.967);
\draw[bnd,muted!45] (s1-15) -- (14.972,7.723);
\draw[bnd,muted!45] (s1-17) -- (12.851,6.732);
\draw[bnd,muted!45] (s1-17) -- (12.851,5.625);
\draw[bnd,muted!45] (s1-17) -- (12.297,6.178);
\draw[bnd,muted!45] (s1-39) -- (17.132,2.265);
\draw[bnd,muted!45] (s1-39) -- (16.580,1.482);
\draw[bnd,nogo] (s1-4) -- (s1-78);
\draw[bnd] (s1-14) -- (s1-15);
\draw[bnd] (s1-14) -- (s1-17);
\draw[bnd] (s1-38) -- (s1-78);
\draw[bnd] (s1-38) -- (s1-39);
\draw[bnd] (s1-38) -- (s1-79);
\draw[bnd] (s1-38) -- (s1-80);
\draw[bnd] (s1-11) -- (s1-76);
\draw[bnd] (s1-12) -- (s1-45);
\draw[bnd] (s1-13) -- (s1-14);
\node[Xatom] (s1-1a) at (s1-1) {Cl$_{2}^{-}$};
\lp{s1-1}{0,180,90,270}{0.5}
\node[Xatom,draw=nogo] (s1-4a) at (s1-4) {Cl$_{5}^{}$};
\lp{s1-4}{0,270,90}{0.5}
\node[Natom] (s1-14a) at (s1-14) {N$_{15}^{}$};
\lp{s1-14}{0}{0.5}
\node[Catom] (s1-38a) at (s1-38) {C$_{39}^{}$};
\node[Hatom] (s1-45a) at (s1-45) {H$_{46}^{}$};
\node[Hatom] (s1-76a) at (s1-76) {H$_{77}^{}$};
\node[Hatom,draw=nogo] (s1-78a) at (s1-78) {H$_{79}^{-}$};
\node[Oatom] (s1-11a) at (s1-11) {O$_{12}^{}$};
\lp{s1-11}{90,30}{0.5}
\node[Oatom] (s1-12a) at (s1-12) {O$_{13}^{}$};
\lp{s1-12}{90,30}{0.5}
\node[Catom] (s1-13a) at (s1-13) {C$_{14}^{}$};
\node[Catom] (s1-15a) at (s1-15) {C$_{16}^{}$};
\node[Catom] (s1-17a) at (s1-17) {C$_{18}^{}$};
\node[atom] (s1-39a) at (s1-39) {S$_{40}^{+}$};
\lp{s1-39}{150}{0.5}
\node[Hatom] (s1-79a) at (s1-79) {H$_{80}^{}$};
\node[Hatom] (s1-80a) at (s1-80) {H$_{81}^{}$};
\node[font=\scriptsize,anchor=north] at (16.231,-0.7) {$x_{1}$};
\draw[mv] (9.571,4.154) -- (11.271,4.154);
\node[font=\tiny,anchor=south,align=center] at (10.421,4.254) {\textsc{lone}$\to$\textsc{bond}\\$(\mathrm{Cl}_{5},\mathrm{H}_{79})$};
\coordinate (s2-1) at (32.462,1.383);
\coordinate (s2-4) at (31.642,1.899);
\coordinate (s2-14) at (25.701,6.178);
\coordinate (s2-38) at (29.708,1.005);
\coordinate (s2-45) at (26.766,2.613);
\coordinate (s2-76) at (26.766,1.178);
\coordinate (s2-78) at (30.417,2.011);
\coordinate (s2-11) at (25.701,1.793);
\coordinate (s2-12) at (25.701,3.228);
\coordinate (s2-13) at (26.316,5.113);
\coordinate (s2-15) at (26.316,7.243);
\coordinate (s2-17) at (24.471,6.178);
\coordinate (s2-39) at (28.703,1.714);
\coordinate (s2-79) at (30.713,0.297);
\coordinate (s2-80) at (28.999,0.000);
\draw[bnd,muted!45] (s2-11) -- (25.222,1.516);
\draw[bnd,muted!45] (s2-12) -- (25.222,2.951);
\draw[bnd,muted!45] (s2-13) -- (25.837,4.836);
\draw[bnd,muted!45] (s2-13) -- (26.796,5.390);
\draw[bnd,muted!45] (s2-13) -- (26.593,4.634);
\draw[bnd,muted!45] (s2-15) -- (25.837,7.520);
\draw[bnd,muted!45] (s2-15) -- (26.796,6.967);
\draw[bnd,muted!45] (s2-15) -- (26.593,7.723);
\draw[bnd,muted!45] (s2-17) -- (24.471,6.732);
\draw[bnd,muted!45] (s2-17) -- (24.471,5.625);
\draw[bnd,muted!45] (s2-17) -- (23.918,6.178);
\draw[bnd,muted!45] (s2-39) -- (28.753,2.265);
\draw[bnd,muted!45] (s2-39) -- (28.201,1.482);
\draw[bnd] (s2-4) -- (s2-78);
\draw[bnd] (s2-14) -- (s2-15);
\draw[bnd] (s2-14) -- (s2-17);
\draw[nogo!70,densely dotted,line width=0.9pt] (s2-38) -- (s2-78);
\draw[bnd] (s2-38) -- (s2-39);
\draw[bnd] (s2-38) -- (s2-79);
\draw[bnd] (s2-38) -- (s2-80);
\draw[bnd] (s2-11) -- (s2-76);
\draw[bnd] (s2-12) -- (s2-45);
\draw[bnd] (s2-13) -- (s2-14);
\node[Xatom] (s2-1a) at (s2-1) {Cl$_{2}^{-}$};
\lp{s2-1}{0,180,90,270}{0.5}
\node[Xatom] (s2-4a) at (s2-4) {Cl$_{5}^{}$};
\lp{s2-4}{0,270,90}{0.5}
\node[Natom] (s2-14a) at (s2-14) {N$_{15}^{}$};
\lp{s2-14}{0}{0.5}
\node[Catom,draw=nogo] (s2-38a) at (s2-38) {C$_{39}^{-}$};
\lp{s2-38}{60}{0.5}
\node[Hatom] (s2-45a) at (s2-45) {H$_{46}^{}$};
\node[Hatom] (s2-76a) at (s2-76) {H$_{77}^{}$};
\node[Hatom,draw=nogo] (s2-78a) at (s2-78) {H$_{79}^{}$};
\node[Oatom] (s2-11a) at (s2-11) {O$_{12}^{}$};
\lp{s2-11}{90,30}{0.5}
\node[Oatom] (s2-12a) at (s2-12) {O$_{13}^{}$};
\lp{s2-12}{90,30}{0.5}
\node[Catom] (s2-13a) at (s2-13) {C$_{14}^{}$};
\node[Catom] (s2-15a) at (s2-15) {C$_{16}^{}$};
\node[Catom] (s2-17a) at (s2-17) {C$_{18}^{}$};
\node[atom] (s2-39a) at (s2-39) {S$_{40}^{+}$};
\lp{s2-39}{150}{0.5}
\node[Hatom] (s2-79a) at (s2-79) {H$_{80}^{}$};
\node[Hatom] (s2-80a) at (s2-80) {H$_{81}^{}$};
\node[font=\scriptsize,anchor=north] at (27.852,-0.7) {$B^p$};
\draw[mv] (21.191,4.154) -- (22.891,4.154);
\node[font=\tiny,anchor=south,align=center] at (22.041,4.254) {\textsc{bond}$\to$\textsc{lone}\\$(\mathrm{H}_{79},\mathrm{C}_{39})$};\draw[pairarrow] (2.960,6.178) .. controls (4.030,5.467) and (4.459,4.371) .. (4.156,3.123);\node[font=\tiny,fill=white,inner sep=0.6pt] at (4.073,4.852) {0.12};
\draw[pairarrow,opacity=0.35] (2.960,6.178) .. controls (3.727,5.703) and (4.053,4.944) .. (3.869,4.061);\node[font=\tiny,fill=white,inner sep=0.6pt] at (3.771,5.273) {0.12};
\draw[pairarrow,opacity=0.35] (9.721,1.383) .. controls (9.587,0.626) and (7.891,0.628) .. (7.759,1.384);\node[font=\tiny,fill=white,inner sep=0.6pt] at (8.739,0.816) {0.04};\end{tikzpicture}}
\caption{A test step whose reactant the data resolve to several products. The first panel draws on the
reactant the three most probable first moves of Arrow Flow Matching, the chosen one solid and the
others faded, each labelled with its probability under the move head. The following panels are the
top-1 trajectory, whose product is the recorded one. The entropies of its decisions are $3.09$,
$0.00$ and $0.00$ nats, so the uncertainty sits on the first arrow. Atoms and bonds that change are
orange, and grey stubs are bonds to atoms not drawn.}
\label{fig:uncertainex}
\end{figure}
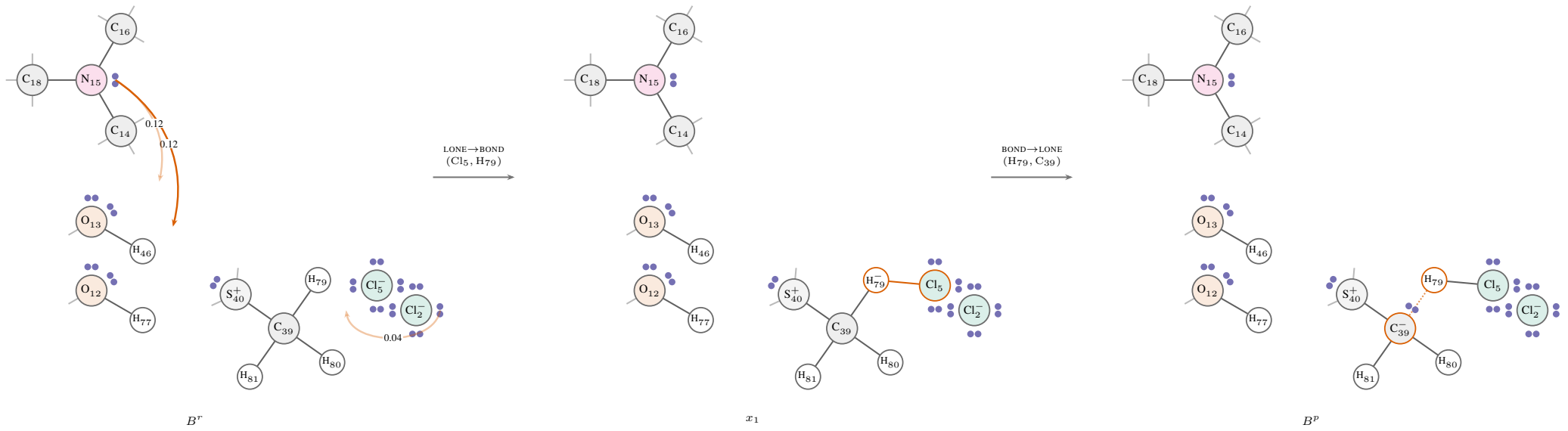

\end{document}